\documentclass[10pt,twocolumn,letterpaper]{article}
\usepackage[T1]{fontenc}

    \usepackage[pagenumbers]{cvpr}

\usepackage{todonotes}

\newcommand{\ourmethod}{Fovea3D}
\newcommand{\agbaseline}{\ourmethod{} w/o allocation}
\newcommand{\suppmat}{Supp.\ Mat.}

\newwrite\submissionpages
\AtBeginDocument{\immediate\openout\submissionpages=\jobname.submission}
\newcommand{\recordsubmissionboundary}[1]{%
    \immediate\write\submissionpages{#1=\number\value{page}}%
}
\AtEndDocument{\immediate\closeout\submissionpages}

\usepackage{tcolorbox}
\definecolor{FindingFill}{HTML}{EEE6FF}
\newcounter{finding}

\tcbuselibrary{skins}
\definecolor{InstructionFill}{HTML}{F7F4FB}
\definecolor{InstructionFrame}{HTML}{D8CFE6}
\newcommand{\instructionbox}[2]{%
    \begin{tcolorbox}[enhanced, nobeforeafter, box align=center, width=#1,
        colback=InstructionFill, colframe=InstructionFrame, boxrule=0.4pt, arc=2.5pt,
        left=2.5pt, right=2.5pt, top=1.5pt, bottom=1.5pt, boxsep=0pt,
        drop fuzzy shadow=black!35]%
    \raggedright\footnotesize #2%
    \end{tcolorbox}}
\AtBeginDocument{%
    \crefname{finding}{finding}{findings}%
    \Crefname{finding}{Finding}{Findings}%
}

\usepackage{colortbl}
\definecolor{perfseg}{HTML}{B44F78}        
\definecolor{perfqa}{HTML}{5E62A6}         
\definecolor{perfcap}{HTML}{9C6D24}        
\definecolor{perfbest}{HTML}{CEC3F6}       
\definecolor{perfsecond}{HTML}{E4DDFB}     
\definecolor{perfours}{HTML}{FCF3F7}       
\definecolor{perffinetuned}{HTML}{F2F1F5}  
\definecolor{perfgeneralist}{HTML}{EBECF8} 
\colorlet{perfgroup}{perffinetuned}        
\colorlet{perfspecialist}{perffinetuned}
\newcommand{\perfbestcell}[1]{\cellcolor{perfbest}\textbf{#1}}
\newcommand{\perfsecondcell}[1]{\cellcolor{perfsecond}#1}
\newcommand{\perfna}{\textcolor{black!45}{--}}

\newcommand{\mypara}[1]{\par\noindent\textbf{#1}}
\usepackage{multirow}
\usepackage{algorithm}
\usepackage{algpseudocode}

\definecolor{RevisedText}{HTML}{D55E00}

\definecolor{cvprblue}{rgb}{0.21,0.49,0.74}
    \usepackage[breaklinks,colorlinks,allcolors=cvprblue]{hyperref}

\def\confName{CVPR}
\def\confYear{2027}

\title{\ourmethod{}~\raisebox{-0.2em}{\includegraphics[height=1.5em]{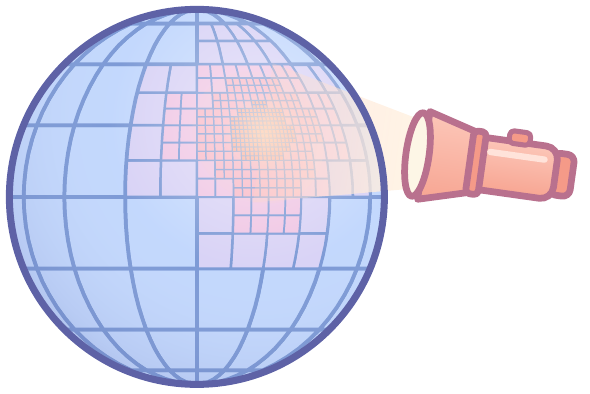}}: Where to spend scene tokens in 3D large multimodal models}

\newcommand{\arxivAuthorNames}{Guofeng Mei, Qinfeng Xiao, Wentao Qu, Zanxi Ruan,
Chenhan Jiang, Bo Yang, Kit-lun Yick, Marco Cristani, Yiming Wang, Fabio Poiesi}
\author{%
Guofeng Mei\textsuperscript{1}\quad
Qinfeng Xiao\textsuperscript{2}\quad
Wentao Qu\textsuperscript{3}\quad
Zanxi Ruan\textsuperscript{4}\quad
Chenhan Jiang\textsuperscript{5}\\
Bo Yang\textsuperscript{2}\quad
Kit-lun Yick\textsuperscript{2}\quad
Marco Cristani\textsuperscript{4,6}\quad
Yiming Wang\textsuperscript{1}\quad
Fabio Poiesi\textsuperscript{1}\\[3pt]
\small\textsuperscript{1}\raisebox{-3pt}{\includegraphics[height=12pt,trim=0 0 320 0,clip]{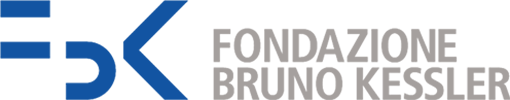}}\,Fondazione Bruno Kessler\hspace{6pt}
\small\textsuperscript{2}\raisebox{-3pt}{\includegraphics[height=13pt,trim=0 0 797 0,clip]{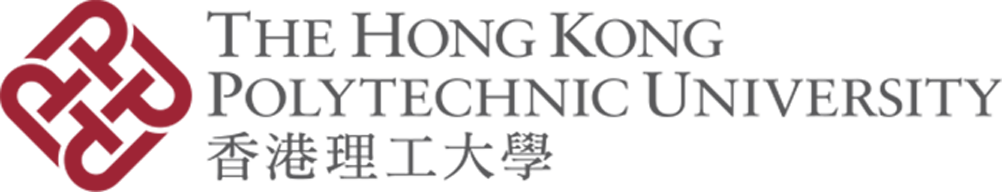}}\,Hong Kong Polytechnic University\hspace{6pt}
\small\textsuperscript{3}\raisebox{-3pt}{\includegraphics[height=13pt]{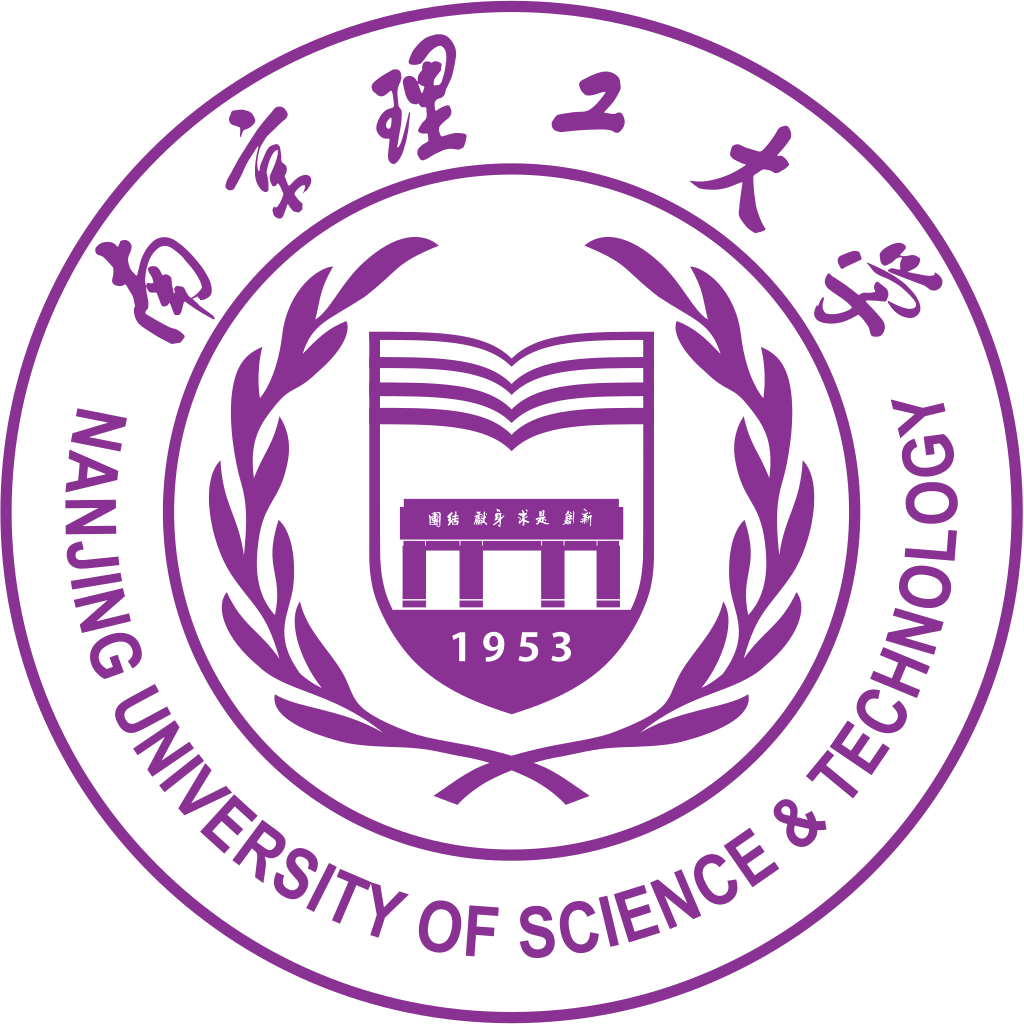}}\,Nanjing University of Science and Technology\\
\small\textsuperscript{4}\raisebox{-3pt}{\includegraphics[height=13pt,trim=0 0 183 0,clip]{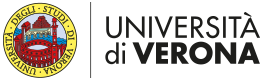}}\,University of Verona\hspace{4pt}
\small\textsuperscript{5}\raisebox{-3pt}{\includegraphics[height=13pt,trim=0 0 110 0,clip]{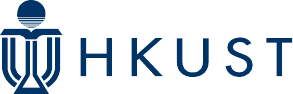}}\,Hong Kong University of Science and Technology\hspace{6pt}
\small\textsuperscript{6}\raisebox{-3pt}{\includegraphics[height=13pt]{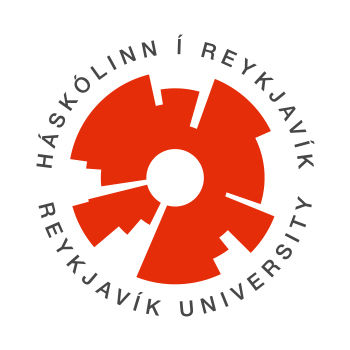}}\,Reykjav\'{i}k University\\[1pt]
{\footnotesize Email: \href{mailto:gmei@fbk.eu}{ \texttt{gmei@fbk.eu}}\qquad Project page: \href{https://tev-fbk.github.io/fovea3d/}{\texttt{tev-fbk.github.io/fovea3d}}}
}

\patchcmd{\endabstract}{\vspace*{12pt}}{\vspace{12pt}}{}{}

\hypersetup{
    pdftitle={Fovea3D: Where to spend scene tokens in 3D large multimodal models},
    pdfauthor={\arxivAuthorNames},
    pdfsubject={Instruction-steered scene token allocation for 3D large multimodal models}
}

\begin{document}
\vspace{-2mm}
\twocolumn[{%
\renewcommand\twocolumn[1][]{#1}%
\maketitle
\begin{center}
    \centering
    \captionsetup{type=figure}
    \vspace{-4mm}
    \includegraphics[width=\textwidth]{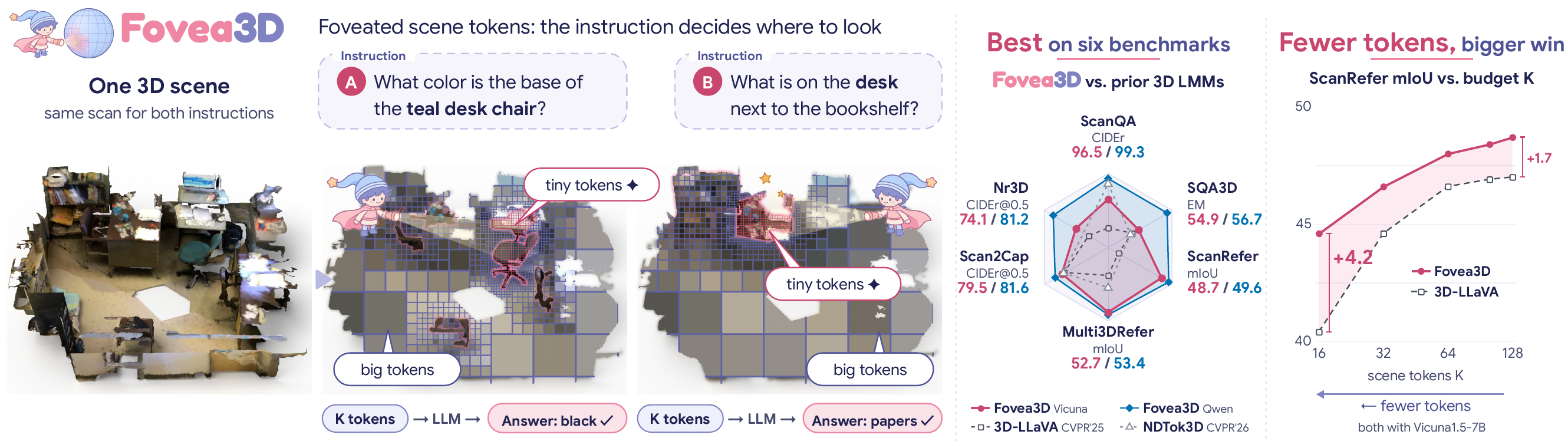}
    \vspace{-6mm}
    \captionof{figure}{\textit{\ourmethod{} at a glance.}
Left: instruction-steered foveation on a real scan, allocating fine tokens in high-relevance regions and coarse tokens elsewhere.
Right: performance across six benchmarks and ScanRefer mIoU under decreasing token budgets.}
    \label{fig:teaser}
    \vspace{-2mm}
\end{center}%
}]

\begin{abstract}
3D large multimodal models compress dense point clouds into a limited
number of scene tokens. Geometry- and objectness-based tokenizers
allocate these tokens independently of the instruction, although
different instructions require detail in different regions.
Inspired by foveal vision, we introduce \ourmethod{}, an
instruction-conditioned scene tokenizer that preserves fine detail in
relevant regions while retaining the surrounding scene as coarse
context. A lightweight steering stream estimates region relevance
from the instruction and frozen multiscale 3D features. This relevance
guides the merging of whole superpoints along a Hilbert curve,
adapting the spatial extent of scene tokens to the instruction within
a fixed budget. During training, object annotations supervise both
relevance prediction and the language model's attention to tokens
containing the related objects, with targets computed from the
superpoints grouped into each token.
Experiments on six benchmarks show that \ourmethod{} achieves superior performance in referring segmentation, dense captioning, and question answering. 
Detailed ablations validate the efficacy of our designs, demonstrating that under a fixed token budget, \ourmethod{} retains more instruction-relevant scene information, with gains widening as the budget shrinks.
\end{abstract}

\section{Introduction}
\label{sec:intro}

The detail needed to understand a 3D scene depends on the instruction.
As shown in \cref{fig:teaser} (left), answering ``What color is the base of the teal desk chair?'' requires fine detail on one part of a chair, and some context on other candidate chairs in the scene. In contrast, answering ``What is on the desk next to the bookshelf?'' requires not only detail on the candidate desk, but also its spatial context.
Yet a 3D large multimodal model (LMM) must serve every instruction from one compact scene representation~\cite{hong20233dllm,chen2024ll3da,deng20253dllava}.
For point clouds, this means downsampling dense features to a fixed number of scene tokens~\cite{mei2025perla} or selecting a subset~\cite{deng20253dllava}. 
This budget raises a central question: \textit{where should the representation
preserve detail for the current instruction?}

Existing scene tokenizers fix this allocation before reading the instruction: objectness or geometry decides which regions keep detail, regardless of the
instruction~\cite{deng20253dllava,tang2026scenes}. Even when Q-Former~\cite{li2023blip2} queries bring in the instruction after the tokenizer~\cite{chen2024ll3da}, each query pools the scene by soft attention, without explicit spatial support. Under a tight
budget, such allocation can drop the target together with its
context, and regions that are not object-like, such as the space
between furniture, rarely keep detail. Language attention
can reweight these tokens but cannot restore discarded or
merged detail without additional tokens. A larger budget can mitigate the detail loss. For instance, our reproduced 3D-LLaVA~\cite{deng20253dllava} rises from 40.4 ScanRefer mIoU with 16 tokens to 47.0 with 128 tokens (\cref{fig:teaser},
right). However, the extra tokens add detail everywhere, not necessarily on the parts the instruction needs~\cite{mei2025perla}.

Prior instruction-conditioned approaches pool encoder features into latent queries via Q-Formers~\cite{li2023blip2}, prune uninformative tokens~\cite{zhang2025sparsevlm}, or inject dense tokens in attended regions~\cite{zhi2025lscenellm}. However, none partitions the scene into disjoint, instruction-adaptive spatial groups under a fixed token budget. We instead take inspiration from human foveal vision, which resolves a small focal region at high acuity while retaining a coarse representation of the surrounding periphery~\cite{strasburger2011peripheral}. Crucially, fixation is task-driven, as the eye inspects the same scene differently depending on the question~\cite{yarbus1967eye}. Unlike biological vision, which fixates a single spot at a time, a scene tokenizer can foveate multiple regions simultaneously, preserving detail across all candidate objects that an instruction must distinguish.

We bring this principle to 3D LMMs and propose \ourmethod{}, which performs \textit{instruction-conditioned spatial budget allocation}. Within a fixed token budget, the instruction decides where the scene needs more tokens and where a \textit{coarser representation is sufficient} as context. 
However, realizing foveation in a 3D LMM raises two challenges. First, the focus must be chosen from the inputs alone, before the scene reaches the language model. It must also keep enough peripheral context, since the surroundings often disambiguate the target.
Second, where to focus must be learned. Response and mask supervision do not directly specify where detail is needed, nor which tokens the language model should use.
To address the first challenge, we introduce a lightweight \textit{steering stream} that follows the 3D U-Net~\cite{graham20183d} decoder from coarse to fine. It reads the frozen multiscale 3D features, the instruction, and an optional visual prompt to predict \textit{superpoint relevance}. In \textit{fovea token allocation}, relevance and a reserved coverage share form the allocation mass, and \textit{whole-superpoint Hilbert merging} partitions the superpoints into a fixed number of tokens. To address the second challenge, object annotations supervise two grounding objectives. \textit{Relevance grounding} teaches the steering stream where detail is needed, and \textit{attention grounding} teaches the language model to use these tokens.

We build \ourmethod{} on 3D-LLaVA's 3D modules~\cite{deng20253dllava}, with two large language model (LLM) backbones, Vicuna1.5-7B~\cite{chiang2023vicuna} and Qwen3.5-9B~\cite{qwen2026qwen35}. With the same Vicuna backbone (\cref{fig:teaser}), \ourmethod{} outperforms 3D-LLaVA on all six ScanNet-based benchmarks of referring segmentation, dense captioning, and question answering. With the more recent Qwen3.5-9B, \ourmethod{} outperforms all compared point-cloud 3D LMMs~\cite{deng20253dllava,tang2026scenes} on all six benchmarks. Under a fixed token budget, \ourmethod{} produces scene tokens that are more useful for the instructed task, and this advantage grows as the budget shrinks.

To summarize, our main contributions are listed below:
\begin{itemize}
    \item We propose \ourmethod{} with instruction-conditioned spatial budget allocation, predicting superpoint relevance from the instruction and multiscale 3D features.
    \item We introduce whole-superpoint Hilbert merging to map relevance and coverage to a fixed-budget partition.
    \item We introduce relevance and attention grounding to jointly learn token allocation and token use.
    \item We outperform point-cloud 3D LMMs on six benchmarks, with gains that grow as the token budget shrinks.
\end{itemize}

\section{Related work}
\label{sec:related_work}

\mypara{3D scene representations.}
3D LMMs use lifted or interactive 3D features~\cite{hong20233dllm,chen2024ll3da},
object- or instance-level tokens~\cite{huang2023leo,huang2024chatscene,yu2025inst3d},
or image/video features augmented with 3D information~\cite{zheng2025video3dllm,zhu2025llava3d,qi2026gpt4scene,wang2025ross3d,huang2025threedrs}.
Among point-cloud models, 3D-LLaVA~\cite{deng20253dllava} selects
objectness-ranked superpoints, NDTok3D~\cite{tang2026scenes} aggregates
multiscale geometry into scene queries, and PerLA~\cite{mei2025perla}
combines high-resolution local features with coarse global context.
Differently, we retain 3D-LLaVA's pretrained 3D modules and replace its instruction-independent objectness selection with spatial allocation conditioned on the instruction.

\mypara{Adaptive tokenization and conditioning.}
Token reduction merges similar features~\cite{bolya2023tome}, prunes or
merges through attention~\cite{chen2024fastv,shang2024llavaprumerge,yang2025visionzip},
scores tokens by text relevance~\cite{zhang2025sparsevlm}, or learns nested token
budgets~\cite{cai2025matryoshka}. For 2D segmentation from a clicked
point, foveated tokenization uses fine patches around that
point~\cite{schmidt2025segment}. In 3D,
AdaToken-3D~\cite{zhang2025adatoken3d} prunes using attention
patterns, and Fase3D~\cite{mei2026fase3d} combines
space-filling-curve serialization, Fourier contextualization, and
graph-based superpoint pooling. LL3DA~\cite{chen2024ll3da} and
LSceneLLM~\cite{zhi2025lscenellm} both bring in the instruction after
the 3D encoder. LL3DA builds on the Q-Former~\cite{li2023blip2}: 32
learned queries interact with the instruction and any visual prompt, then
aggregate the encoded 3D features for the LLM. LSceneLLM adds dense tokens from the regions that
the LLM attends to.
InstructBLIP~\cite{dai2023instructblip} similarly conditions its
Q-Former on instructions, and later encoders extend conditioning to visual
features~\cite{xiao2025flair,thirukovalluru2025text,ruthardt2026steerable}.
Building on instruction-aware feature extraction, \ourmethod{}
brings in the instruction along the 3D U-Net decoder's coarse-to-fine stages
in a parallel stream, and uses the resulting relevance to control
explicit, disjoint spatial groups through whole-superpoint merging, so every superpoint remains represented within a fixed token budget.

\mypara{Grounding visual evidence.}
Referring segmentation models match language to 3D instances or superpoints~\cite{huang2021tgnn,qian2024xrefseg,wu2024stmn}. Among 3D LMMs,
Grounded 3D-LLM~\cite{chen2024grounded} links referent tokens to 3D
regions, while SegPoint~\cite{he2024segpoint} predicts point-cloud masks.
KLAL~\cite{esmaeilkhani2025direct} additionally supervises
answer-to-visual-token attention with annotation-derived targets.
With adaptive tokenization, however, these targets must follow changing groups.
\ourmethod{} transfers object support through superpoint-to-token
membership to supervise LLM attention, and separately supervises the
relevance that forms the groups. The two losses ground both allocation
and subsequent evidence use.

\begin{figure*}[t]
    \centering
    \includegraphics[width=\textwidth]{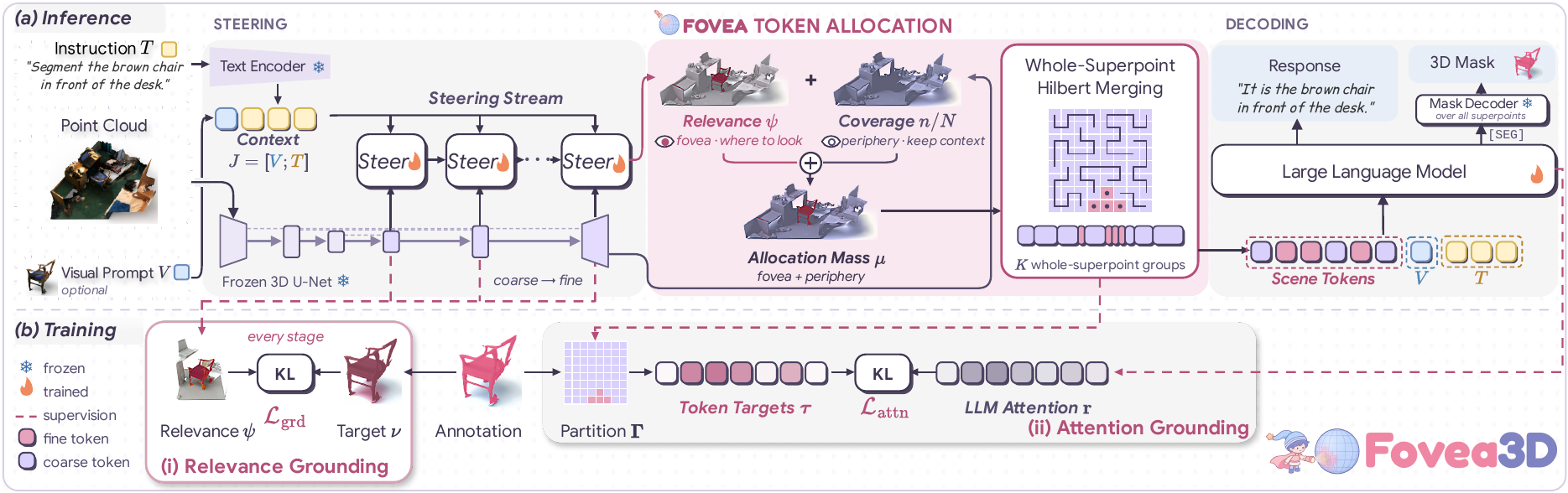}
    \vspace{-6mm}
    \caption{\textit{\ourmethod{}'s architecture.}
    (a) Inference. \textit{Steering}: a steering stream reads frozen
    multiscale 3D features, the instruction $T$, and an optional visual
    prompt $V$ to predict superpoint relevance $\psi$. \textit{Fovea token
    allocation}: relevance and coverage $n/N$ form the allocation mass $\mu$, and
    whole-superpoint Hilbert merging builds $K$ scene tokens.
    \textit{Decoding}: the LLM generates a response or a \texttt{[SEG]}
    token, whose hidden state queries the frozen mask decoder to predict the segmentation mask. (b) Training. (i) Relevance grounding aligns
    each stage's relevance with the target $\nu$, and (ii) attention grounding aligns LLM attention $\mathbf r$ with
    token targets $\boldsymbol\tau$ from the current partition
    $\boldsymbol\Gamma$.}
    \label{fig:framework}
    \vspace{-3mm}
\end{figure*}
\section{Method}
\label{sec:method}

\ourmethod{} constructs $K$ instruction-conditioned scene tokens ($K=128$ by default) from an $N$-point cloud with 3D coordinates and RGB colors, a language instruction, and an optional point or region visual prompt on an object.
Building on 3D-LLaVA~\cite{deng20253dllava}, a sparse convolutional U-Net~\cite{graham20183d} extracts multiscale voxel features, which an Omni Superpoint Transformer (OST)~\cite{deng20253dllava} aggregates over $S$ precomputed, instruction-independent superpoints. Each superpoint $s$ has centroid $\mathbf c_s$, point count $n_s$, OST feature $\mathbf h_s$ (passed to the LLM in 3D-LLaVA), and objectness score $o_s$. All pretrained extractors, normalization statistics, and the mask decoder remain frozen. Whereas 3D-LLaVA passes only top object-like superpoints to the LLM, \ourmethod{} groups all superpoints by instruction relevance and scene coverage, keeping relevant superpoints in small groups, down to single ones, and merging others without splitting them.

\Cref{fig:framework}(a) shows the three inference stages. In \textit{steering}, a steering stream predicts superpoint relevance from frozen features, the instruction, and any visual prompt. In \textit{fovea token allocation}, each superpoint receives an allocation mass from its relevance and its share of scene points (coverage). Whole-superpoint Hilbert merging joins adjacent superpoints along a Hilbert curve into $K$ groups of similar mass, keeping groups small in each relevant region and larger elsewhere. Each group's mass-weighted mean feature forms one scene token. In \textit{decoding}, the LLM reads these tokens, any visual prompt, and the instruction to generate a response or a \texttt{[SEG]} token whose hidden state queries the mask decoder.
During training, object annotations supervise relevance grounding, teaching the stream where detail is needed, and attention grounding, guiding LLM attention to the tokens covering the annotated objects.

\subsection{Instruction-conditioned steering}
\label{sec:prompt_steering}
We introduce a parallel steering stream that guides token allocation. It propagates the instruction from coarse spatial features to fine superpoint queries. A parallel stream
leaves the pretrained features, and thus the frozen mask decoder,
unchanged. Coarse stages offer large receptive fields and cheap
attention, so the instruction can first locate relevant regions and
then refine them. Unlike LSceneLLM~\cite{zhi2025lscenellm}, which enhances region tokens selected from LLM attention maps, our stream acts inside the tokenizer before the LLM to preserve fine-grained scene information.

\mypara{Hierarchical queries.}
To locate relevant regions coarsely and then refine them, each stage starts from the states of the coarser stage. The stream follows the 3D sparse U-Net~\cite{graham20183d} decoder through stages
$l=1,\ldots,D$ ($D=4$), from coarse to fine. To keep it lightweight, each stage has one attention layer and no feed-forward block. At stages $l<D$, queries are voxels. Voxel $q$
has frozen feature $\mathbf f_q^{(l)}$ and inherits the updated state $\mathbf z_q^{(l)}\in\mathbb R^{d_z}$ of its parent voxel at stage $l-1$, where $d_z$ is the steering width and $\mathbf z^{(1)}=\mathbf 0$. Since scene tokens are built from superpoints, the finest stage uses $S$ superpoint queries. Each pools the features and inherited states of the finest voxels, weighted by the number of the superpoint's points in each voxel. For query $q$ at
location $\mathbf c_q$, we form
$\mathbf u_q^{(l)}=\phi_f^{(l)}(\operatorname{LN}(\mathbf f_q^{(l)}))+\mathbf z_q^{(l)}$,
where $\operatorname{LN}$ is layer normalization and $\phi_f^{(l)}$ projects frozen features to width $d_z$. At the finest stage, $\operatorname{LN}$ is applied after pooling. The sum combines current-scale features with
instruction-conditioned states from coarser stages.

\mypara{Instruction and visual context.}
A frozen T5-small encoder~\cite{raffel2020t5} contextualizes the instruction without running the LLM. Stage-specific connectors map its output to $L$ instruction tokens $\mathbf T^{(l)}$.
Each visual prompt pools encoder features around its point or across its region. A linear connector maps the pooled feature to one token,
positioned at the visual-prompt centroid $\mathbf p_j$. Collecting
the $M$ visual-prompt tokens in $\mathbf V^{(l)}$ gives context
$\mathbf J^{(l)}=[\mathbf V^{(l)};\mathbf T^{(l)}]$.
The same context conditions every query of a stage.

\mypara{Spatial attention and state propagation.}
Relevance often depends on where a region lies relative to a prompted object or within the room, so attention encodes 3D position. Each query attends to the context with $H_a$ heads. Dropping the stage index, head $h$ scores query $q$ against token $j$ by
\begin{equation*}
    e_{qj}^{h}=\bigl(\mathbf R(\mathbf c_q)\mathbf W_Q^h\mathbf u_q\bigr)^{\!\top}
    \mathbf R_j\mathbf W_K^h\mathbf J_j/\sqrt{d_h},
\end{equation*}
where $\mathbf W_Q^h$ and $\mathbf W_K^h$ are the query and key projections of head $h$, $d_h$ is the head width, $\mathbf R(\cdot)$ is a 3D rotary embedding~\cite{su2021roformer},
$\mathbf R_j=\mathbf R(\mathbf p_j)$ for visual-prompt keys, and
$\mathbf R_j=\mathbf I$ for text keys. Visual compatibility thus
depends on the offset $\mathbf p_j-\mathbf c_q$, so a query can relate its region to the prompted object. Text compatibility also depends on the query's position in the
scene-centered frame. Because training rotates scenes only about the vertical axis and keeps their height above the floor, this term is intended to relate the instruction mainly to height, as in ``on the floor''
or ``on the shelf''.
Attention normalizes over context tokens (softmax over $j$) and
yields
$\Delta\mathbf z_q=\mathbf W_O\operatorname{Concat}_h\sum_j\operatorname{softmax}_j(e_{qj}^h)\mathbf W_V^h\mathbf J_j$, with value projections $\mathbf W_V^h$ and output projection $\mathbf W_O$.
To start training from the frozen representation, a learned stage gate $g_l=\tanh(\gamma_l)$ controls its contribution through a residual~\cite{alayrac2022flamingo,ruthardt2026steerable} as
$ \hat{\mathbf z}_q=\mathbf z_q+g_l\Delta\mathbf z_q,
    \hat{\mathbf u}_q=\phi_f(\operatorname{LN}(\mathbf f_q))+\hat{\mathbf z}_q.$
With $\gamma_l$ initialized to $\ln 2$ ($g_l=0.6$) and
$\mathbf W_O$ to zero, the update is zero at initialization. A nonzero gate keeps $\mathbf W_O$ trainable, since with both at zero neither
would receive a gradient.
States then propagate to finer stages, and the final superpoint queries yield superpoint relevance.

\mypara{From attention to superpoint relevance.}
The state update distributes attention over context tokens for each
spatial query. Token allocation requires a distribution over the
scene: superpoints must compete for the relevance assigned by each
context token. Following query competition in slot
attention~\cite{locatello2020slot}, we recompute finest-stage
logits $\hat e_{sj}^{h}$ from updated queries $\hat{\mathbf u}_s$
with the same projections and rotary embedding. We then normalize them over superpoints (softmax over $s$). To retain 3D-LLaVA's knowledge of object-like regions, we incorporate the frozen objectness prior $\pi_s\propto\max(o_s,\epsilon)^\beta$, where $\beta$ controls its strength. The floor $\epsilon$ keeps
superpoints with near-zero objectness, such as walls or missed small
objects, selectable by the instruction.
We compute the relevance $\boldsymbol\psi$ at temperature $\eta$ as 
\begin{equation}
\begin{aligned}
    B_{sj}^{h}
    &=\operatorname{softmax}_{s}
      \left(\hat e_{sj}^{h}/\eta+\log\pi_s\right),\\
    \psi_s&=\frac{1}{H_a}\sum_{h=1}^{H_a}\Bigl(
          \frac{\lambda_v}{M}\sum_{j=1}^{M}B_{sj}^{h}
          +\frac{1-\lambda_v}{L}\sum_{j=M+1}^{M+L}B_{sj}^{h}\Bigr).
\end{aligned}
    \label{eq:posterior}
\end{equation}
Here $B_{sj}^{h}$ is a posterior over superpoints given context
token $j$ in head $h$, with prior $\pi_s$. Following
$\mathbf J=[\mathbf V;\mathbf T]$, tokens $1,\dots,M$ are visual and
$M+1,\dots,M+L$ are text. The visual tokens share a fixed total
weight $\lambda_v$ and the text tokens share $1-\lambda_v$, so a long
instruction cannot outweigh the visual prompt. Text tokens, which
include task templates and function words, are weighted equally.
Without a visual
prompt ($M=0$ for referring segmentation and QA), the visual term is dropped and $\lambda_v=0$. Each $B_{sj}^{h}$ sums to one over
superpoints, so $\sum_s\psi_s=1$. The allocation stage turns this distribution into allocation mass.

\subsection{Fovea token allocation}
\label{sec:token_selection}

We use relevance to control spatial grouping across the entire scene.
Like the fovea, relevance concentrates tokens on the regions the
instruction needs. Peripheral vision pools features over large regions rather than discarding them~\cite{freeman2011metamers,rosenholtz2016capabilities}. Likewise, a coverage term keeps supporting landmarks in merged tokens. The construction has
two steps: assign allocation mass to superpoints, then merge neighboring groups by that mass until the budget is met.

\mypara{Relevance and scene coverage.}
Early in training, the steering stream is not yet reliable. We therefore convert the relevance $\boldsymbol\psi$ into normalized weights
$w_s\propto\pi_s^{1-\lambda_t}(\psi_s+\epsilon)^{\lambda_t}$, with the same floor $\epsilon$ as in $\pi_s$. The exponent $\lambda_t$ rises linearly from 0 to 1 over the first third of training and stays 1 afterwards. This warm-up anchors allocation in the objectness prior. Even at $\lambda_t=0$, the relevance grounding loss $\mathcal L_{\mathrm{grd}}$ (\cref{sec:training}) trains the stream. After warm-up, objectness still enters $\psi_s$ through its prior.
To retain context outside the most relevant regions, we reserve a
share $\rho$ ($0.5$ by default) of allocation mass for coverage in
proportion to point counts. The allocation mass of superpoint $s$ is
\begin{equation}
    \mu_s=(1-\rho)\,w_s+\rho\,\frac{n_s}{N},
    \label{eq:point_mass}
\end{equation}
so $\sum_s\mu_s=1$ and every point receives the same coverage share.
Point counts are the simplest coverage measure. They assign more mass
to large, densely scanned surfaces such as floors and walls, while
relevance can emphasize small objects. Setting $\rho=0$ uses relevance alone, and setting $\rho=1$ uses point counts alone. The mixture balances the two
through allocation mass, without fixing the number of tokens given to either term.

\mypara{Whole-superpoint Hilbert merging.}
Groups should be spatially compact and carry similar allocation mass, so that each token covers a comparable share of what the instruction needs. For $S\geq K$, we order superpoints by the Hilbert codes~\cite{wu2024ptv3,mei2026fase3d} of their centroids $\mathbf c_s$ on a 2\,cm grid, so that neighbors in this order are mostly close in space. Starting from $S$ singleton groups in this order, we repeatedly
merge the adjacent pair with the smallest combined mass until $K$
groups $\mathcal C_1,\dots,\mathcal C_K$ remain. A priority
queue with lazy deletion performs the $S-K$ merges in $O(S\log S)$
time. The greedy rule yields groups of roughly equal mass, about $1/K$. High-mass regions keep many small groups, down to single
superpoints, while low-mass regions merge into large ones. Each
superpoint belongs to exactly one group, preserving the superpoint as
the finest token unit.
When $S<K$, each superpoint forms one token, and unused slots are zeroed before projection without attention masking.

\mypara{Token generation and decoding.}
Each group $\mathcal C_k$ forms one token by mass-weighted pooling,
so relevant superpoints dominate the mixed groups they fall in:
\begin{equation}
    \Gamma_{ks}
    =\frac{\mathbb I[s\in\mathcal C_k]\,\mu_s}
           {\sum_{v\in\mathcal C_k}\mu_v},
    \qquad
    \tilde{\mathbf h}_k=\sum_s\Gamma_{ks}\mathbf h_s.
    \label{eq:curve_tokens}
\end{equation}
Here $\mathbb I[\cdot]$ is the indicator function, and the
row-normalized $\boldsymbol\Gamma\in\mathbb R^{K\times S}$ records
superpoint $s$'s contribution to token $k$. Since merging is discrete, we treat the partition as constant (stop-gradient), while pooling weights remain differentiable.
Task losses update the steering stream through the within-group
weights in $\boldsymbol\Gamma$, while group membership and singleton weights stay fixed along this gradient path. Relevance grounding
(below) supervises superpoint relevance directly.
The LLM projector maps the pooled features $\tilde{\mathbf h}_k$ to scene tokens. The LLM reads them in Hilbert order, followed by the visual-prompt and instruction tokens. We add no positional encoding, since the OST features already encode position. The LLM generates a response
or a \texttt{[SEG]} token. For segmentation, the frozen mask decoder
uses its hidden state as the query over the full superpoint memory, as in 3D-LLaVA. The token budget thus affects only the input from which the LLM generates the mask query.

\subsection{Grounding allocation and token use}
\label{sec:training}
Response and mask losses reach the steering stream only through the
within-group weights of $\boldsymbol\Gamma$. Without relevance grounding,
relevance can miss the instructed target, as illustrated in
\cref{fig:grounding_main}\subref{fig:grounding_main_losses}. We therefore augment these losses
with object-level grounding to supervise both superpoint relevance and scene-token attention directly. These complementary objectives teach
the tokenizer where to allocate detail and the LLM how to use the
resulting evidence.

\mypara{Object support and token targets.}
For each annotated object $a$, let $\mathcal T_a$ contain the
superpoints with a majority of points on that object, so the
supports are disjoint. These annotations
identify referred objects in segmentation and captioning, or answer objects in ScanQA. Unsupervised anchors and distractors can still receive relevance, and the coverage share $\rho$ retains their context. We discard objects
with empty support and define
$\mathcal T=\bigcup_a\mathcal T_a$. Because scene tokens change with the partition, attention targets are defined per token. The pooling-weighted target share of token $k$ is
$\tau_k=\sum_s\Gamma_{ks}\mathbb I[s\in\mathcal T]$, collected in
$\boldsymbol\tau=(\tau_1,\dots,\tau_K)$.
A token of only target superpoints has share one, and a mixed token has a fractional share. The shares are
recomputed from the current $\boldsymbol\Gamma$ at every forward pass, so they follow the partition, but no gradient flows through them. Otherwise, $\mathcal L_{\mathrm{attn}}$ could move the pooling weights toward the LLM's
attention rather than the attention toward the target.

\mypara{Relevance grounding.}
Every supported object should receive equal relevance regardless of its size. The target
$\nu_s=\frac{1}{|\mathcal A|}\sum_{a\in\mathcal A}\mathbb I[s\in\mathcal T_a]/|\mathcal T_a|$,
with $\mathcal A$ the supported objects, gives each object equal mass,
spread uniformly over its superpoints to match $\boldsymbol\psi$.
To give direct spatial supervision to the states that propagate through the hierarchy, we supervise the earlier steering stages in addition to the final relevance $\boldsymbol\psi$, as in deep supervision~\cite{lee2015deeply}. At each
stage $l<D$, we compute \cref{eq:posterior} over voxels without
the objectness prior, which is defined only for superpoints. We then distribute each voxel's mass to superpoints in proportion to their
points within it. The resulting relevance $\boldsymbol\psi^{(l)}$
is compared with the same target:
\begin{equation}
    \mathcal L_{\mathrm{grd}}
    =\operatorname{KL}\left(\boldsymbol\nu\,\|\,\boldsymbol\psi\right)
    +\frac{1}{D-1}\sum_{l=1}^{D-1}
     \operatorname{KL}\bigl(\boldsymbol\nu\,\|\,\boldsymbol\psi^{(l)}\bigr).
    \label{eq:relevance_grounding}
\end{equation}
The forward Kullback--Leibler (KL) divergence encourages coverage of all target superpoints.
The coarse-stage terms guide voxel-level relevance through the
hierarchy, and the final term supervises the relevance that drives allocation.

\mypara{Attention grounding.}
Attention grounding connects token allocation to the LLM's use of
the retained evidence. Following KLAL~\cite{esmaeilkhani2025direct}, we supervise the LLM's relative attention within the scene tokens.
Let $\mathcal Y$ index positions
whose next-token prediction is a response token. Let $\alpha_{t,k}^{h}$ denote attention from $t\in\mathcal Y$ to scene token $k$ in head $h$ of a middle LLM layer, as in KLAL. We use layer 16 of 32 for Vicuna and layer 15 for Qwen3.5, in which only every fourth layer uses softmax attention. We aggregate these values over response positions and all $H$ heads as $r_k\propto\sum_{h=1}^{H}\sum_{t\in\mathcal Y}\alpha_{t,k}^{h}$. We recompute these attention rows from that layer's queries and keys, so training can still use FlashAttention.
We align the normalized $\mathbf r=(r_1,\dots,r_K)$ with the normalized target shares:
\begin{equation}
    \mathcal L_{\mathrm{attn}}
    =\operatorname{KL}\left(
       \frac{\boldsymbol\tau}{\sum_k\tau_k}\,\Big\|\,\mathbf r
      \right).
    \label{eq:llm_grounding}
\end{equation}
Only the attention distribution over scene tokens is supervised. The total scene attention and individual heads remain free.
The target accounts for each token's mixture of target
and context, connecting LLM attention to the evidence produced by
merging. Because merging places every superpoint in some token,
$\boldsymbol\tau$ is nonzero whenever the target has support, whereas top-$K$ selection may drop it.

\mypara{Joint optimization and inference.}
The objective combines the response, segmentation, and grounding
losses:
\begin{equation}
    \mathcal L=\mathcal L_{\mathrm{text}}
    +\delta_m\mathcal L_{\mathrm{mask}}
    +\delta_o\bigl(
      \lambda_g\mathcal L_{\mathrm{grd}}
      +\lambda_a\mathcal L_{\mathrm{attn}}\bigr).
\end{equation}
Here $\mathcal L_{\mathrm{text}}$ is the response cross-entropy and $\mathcal L_{\mathrm{mask}}$ the inherited mask loss. The per-sample flags $\delta_m,\delta_o\in\{0,1\}$ activate
mask and object grounding supervision, respectively. The weights $\lambda_g$ and $\lambda_a$ balance the two grounding losses.
Samples without object support retain applicable task losses,
while SQA3D uses only response supervision.
We jointly train the steering stream and its connectors, 3D-LLaVA's
projection and segmentation-query layers, the LLM's embedding and
output layers, and rank-32 LoRA adapters. We set $\lambda_g=1$ and $\lambda_a=0.05$. Object annotations are used only for training. Inference uses the benchmark inputs, including the visual prompt for dense captioning.

\section{Experiments}
\label{sec:experiments}

We evaluate whether instruction-conditioned tokenization
preserves the spatial evidence needed for 3D scene understanding.
We first establish performance across six benchmarks and two language
backbones. Ablations then
examine how steering, merging, and grounding contribute
to the results, and compare models at equal token budgets to separate
allocation from token count.

\mypara{Benchmarks and metrics.}
We evaluate three task families on six ScanNet-based
benchmarks~\cite{dai2017scannet}. Referring segmentation on
ScanRefer~\cite{chen2020scanrefer} and
Multi3DRefer~\cite{zhang2023multi3drefer} measures how accurately the
model localizes described objects. Dense captioning on
Scan2Cap~\cite{chen2021scan2cap} and Nr3D~\cite{achlioptas2020referit3d}
tests describing an object marked by a visual prompt. Question answering on
ScanQA~\cite{azuma2022scanqa} and SQA3D~\cite{ma2023sqa3d} evaluates
scene understanding and situated reasoning. We follow
3D-LLaVA's evaluation protocol~\cite{deng20253dllava}, extending dense
captioning to Nr3D. We use the SQA3D test split and the validation split
elsewhere. Primary metrics are mask mIoU for
segmentation, CIDEr (C) at a proposal box IoU of 0.5 for
captioning, CIDEr for ScanQA, and exact match (EM) for SQA3D. The tables also report BLEU-4 (B-4), METEOR (M), ROUGE-L (R), and ScanQA EM in the ablations.

\mypara{Models and training.}
We build on 3D-LLaVA's pretrained 3D modules and evaluate
Vicuna1.5-7B initialized from LLaVA-1.5~\cite{liu2024llava15} and
Qwen3.5-9B~\cite{qwen2026qwen35}. Each backbone configuration is
jointly trained on the same instruction mixture for one epoch
(301,068 examples), with batch size 128 and rank-32
LoRA~\cite{hu2022lora}. The pretrained 3D encoder and mask decoder
remain frozen. Unless stated otherwise, \ourmethod{}
merges all superpoints into $K=128$ tokens with coverage share
$\rho=0.5$. Other budgets are set at inference.

\mypara{Baselines and comparison protocol.}
We compare \ourmethod{} with existing \textit{point-cloud-based LMM baselines},
which take a reconstructed point cloud as the scene input. Methods built on
multi-view images or videos~\cite{zheng2025video3dllm,zhu2025llava3d,qi2026gpt4scene,wang2025ross3d,huang2025threedrs}
instead encode posed RGB-D frames with pretrained 2D vision encoders,
a different input setting, and are not included. 
We also train \agbaseline{}, which replaces allocation and merging with 3D-LLaVA's
objectness top-$K$ selection but keeps our attention grounding.

\providecommand{\pend}{\textcolor{red}{?}}
\begin{table}[t]
    \centering
    \caption{\textit{Referring segmentation} results.
    Dark/light purple: best/second best. $*$: task-specific finetuning.}
    \vspace{-3mm}
    \label{tab:segmentation_results}
    \tabcolsep 9.8pt
    \scriptsize
    \renewcommand{\arraystretch}{.95}
    \begin{tabular}{llcc}
        \toprule
        & & \multicolumn{1}{c}{\textcolor{perfseg}{\textbf{ScanRefer}}}
        & \multicolumn{1}{c}{\textcolor{perfseg}{\textbf{Multi3DRefer}}} \\
        \cmidrule(lr){3-3} \cmidrule(l){4-4}
        \textbf{Method} & \textbf{LLM}
        & mIoU & mIoU \\
        \midrule
        \rowcolor{perffinetuned}
        \multicolumn{2}{l}{\textit{Task-finetuned 3D LMMs}} & & \\
        SegPoint$^{*}$~\cite{he2024segpoint} & Llama-2-7B & 41.7 & 36.1 \\
        \rowcolor{perfgeneralist}
        \multicolumn{2}{l}{\textit{Jointly trained 3D LMMs}} & & \\
        3D-LLaVA~\cite{deng20253dllava} & \multirow{2}{*}{Vicuna1.5-7B} & 43.3 & 42.7 \\
        NDTok3D~\cite{tang2026scenes} & & \perfna & 46.0 \\
        \midrule
        \rowcolor{perfours}
        & Vicuna1.5-7B & \perfsecondcell{48.7} & \perfsecondcell{52.7} \\
        \rowcolor{perfours}
        \multirow{-2}{*}{\textbf{\ourmethod{}}} & Qwen3.5-9B & \perfbestcell{49.6} & \perfbestcell{53.4} \\
        \bottomrule
    \end{tabular}
\end{table}

\providecommand{\pend}{\textcolor{red}{?}}
\begin{table}[t]
    \centering
    \caption{\textit{Dense captioning} (box IoU 0.5) results.
    Dark/light purple: best/second best. $^\dagger$: reproduced by us.}
    \vspace{-3mm}
    \label{tab:captioning_results}
    \tabcolsep 2pt
    \scriptsize
    \renewcommand{\arraystretch}{.95}
    \begin{tabular}{llcccccccc}
        \toprule
        & & \multicolumn{4}{c}{\textcolor{perfcap}{\textbf{Scan2Cap}}}
        & \multicolumn{4}{c}{\textcolor{perfcap}{\textbf{Nr3D}}} \\
        \cmidrule(lr){3-6} \cmidrule(l){7-10}
        \textbf{Method} & \textbf{LLM}
        & C & B-4 & M & R
        & C & B-4 & M & R \\
        \midrule
        \rowcolor{perffinetuned}
        \multicolumn{2}{l}{\textit{Task-finetuned 3D LMMs}} & & & & & & & & \\
        LL3DA~\cite{chen2024ll3da} & \multirow{2}{*}{OPT-1.3B} & 65.2 & 36.8 & 26.0 & 55.1 & 51.2 & 28.8 & 25.9 & 56.6 \\
        PerLA~\cite{mei2025perla} & & 69.4 & 38.0 & 27.1 & 56.8 & 55.1 & 31.2 & 28.5 & 59.1 \\
        Fase3D~\cite{mei2026fase3d} & Qwen2.5-3B & 78.1 & \perfbestcell{41.3} & \perfbestcell{27.9} & 57.6 & 54.9 & 30.2 & 26.5 & 57.1 \\
        \rowcolor{perfgeneralist}
        \multicolumn{2}{l}{\textit{Jointly trained 3D LMMs}} & & & & & & & & \\
        3D-LLaVA~\cite{deng20253dllava} & \multirow{2}{*}{Vicuna1.5-7B} & 78.8 & 36.9 & 27.1 & 57.7 & 70.1$^\dagger$ & 34.2$^\dagger$ & 29.0$^\dagger$ & 62.1$^\dagger$ \\
        NDTok3D~\cite{tang2026scenes} & & 79.0 & 36.7 & 27.1 & 57.7 & \perfna & \perfna & \perfna & \perfna \\
        \midrule
        \rowcolor{perfours}
        & Vicuna1.5-7B & \perfsecondcell{79.5} & 37.9 & 27.4 & \perfsecondcell{58.1} & \perfsecondcell{74.1} & \perfsecondcell{35.4} & \perfsecondcell{29.5} & \perfsecondcell{62.7} \\
        \rowcolor{perfours}
        \multirow{-2}{*}{\textbf{\ourmethod{}}} & Qwen3.5-9B & \perfbestcell{81.6} & \perfsecondcell{38.4} & \perfsecondcell{27.7} & \perfbestcell{58.3} & \perfbestcell{81.2} & \perfbestcell{38.9} & \perfbestcell{30.3} & \perfbestcell{64.1} \\
        \bottomrule
    \end{tabular}
    \vspace{-2mm}
\end{table}

\providecommand{\pend}{\textcolor{red}{?}}
\begin{table*}[t]
    \centering
    \caption{\textit{Question answering} results on ScanQA and SQA3D.
    Dark/light purple: best/second best. EM-R: refined exact match.}
    \vspace{-3mm}
    \label{tab:vqa_results}
    \tabcolsep 14.6pt
    \scriptsize
    \renewcommand{\arraystretch}{.95}
    \begin{tabular}{llccccccc}
        \toprule
        & & & \multicolumn{4}{c}{\textcolor{perfqa}{\textbf{ScanQA} (val)}}
        & \multicolumn{2}{c}{\textcolor{perfqa}{\textbf{SQA3D} (test)}} \\
        \cmidrule(lr){4-7} \cmidrule(l){8-9}
        \textbf{Method} & \textbf{LLM} & \textbf{Venue}
        & C & B-4 & M & R
        & EM & EM-R \\
        \midrule
        \rowcolor{perffinetuned}
        \multicolumn{3}{l}{\textit{Task-finetuned 3D LMMs}} & & & & & & \\
        LL3DA~\cite{chen2024ll3da} & OPT-1.3B~\cite{zhang2022opt} & CVPR'24 & 76.8 & 13.5 & 15.9 & 37.3 & \perfna & \perfna \\
        PerLA~\cite{mei2025perla} & OPT-1.3B~\cite{zhang2022opt} & CVPR'25 & 78.1 & 14.5 & 17.4 & 39.6 & \perfna & \perfna \\
        Fase3D~\cite{mei2026fase3d} & Qwen2.5-3B~\cite{yang2025qwen25} & CVPR'26 & 90.1 & \perfsecondcell{17.1} & 18.2 & 42.6 & 53.9 & \perfna \\
        Fase3D~\cite{mei2026fase3d} & Vicuna1.5-7B~\cite{chiang2023vicuna} & CVPR'26 & 91.7 & 16.9 & 18.6 & 43.4 & 54.3 & \perfna \\
        \rowcolor{perfgeneralist}
        \multicolumn{3}{l}{\textit{Jointly trained 3D LMMs}} & & & & & & \\
        LSceneLLM~\cite{zhi2025lscenellm} & Llama-2-7B~\cite{touvron2023llama2} & CVPR'25 & 88.2 & \perfna & 18.0 & 40.8 & \perfna & \perfna \\
        3D-LLaVA~\cite{deng20253dllava} & \multirow{2}{*}{Vicuna1.5-7B~\cite{chiang2023vicuna}} & CVPR'25 & 92.6 & \perfsecondcell{17.1} & 18.4 & 43.1 & 54.5 & 56.6 \\
        NDTok3D~\cite{tang2026scenes} & & CVPR'26 & \perfsecondcell{98.6} & 17.0 & \perfsecondcell{19.4} & 44.9 & 54.4 & 57.1 \\
        \midrule
        \rowcolor{perfours}
        & Vicuna1.5-7B~\cite{chiang2023vicuna} & & 96.5 & 16.2 & 19.1 & \perfsecondcell{45.3} & \perfsecondcell{54.9} & \perfsecondcell{57.5} \\
        \rowcolor{perfours}
        \multirow{-2}{*}{\textbf{\ourmethod{}}} & Qwen3.5-9B~\cite{qwen2026qwen35} & \multirow{-2}{*}{\perfna} & \perfbestcell{99.3} & \perfbestcell{17.3} & \perfbestcell{19.6} & \perfbestcell{46.4} & \perfbestcell{56.7} & \perfbestcell{59.7} \\
        \bottomrule
    \end{tabular}
    \vspace{-2mm}
\end{table*}

\subsection{Result analysis}
\label{sec:main_results}
\Cref{tab:segmentation_results,tab:captioning_results,tab:vqa_results} compare our two \ourmethod{} variants against prior 3D LMMs across all three task families.

\mypara{Referring segmentation.}
\ourmethod{} achieves the highest mIoU on both segmentation benchmarks (\cref{tab:segmentation_results}).
Our Qwen model reaches 49.6 on ScanRefer and 53.4 on Multi3DRefer, while our Vicuna variant attains 48.7 and 52.7 mIoU.
With the same Vicuna1.5-7B backbone, \ourmethod{} outperforms the reported 3D-LLaVA~\cite{deng20253dllava} results by 5.4 and 10.0 mIoU points, respectively, and surpasses NDTok3D~\cite{tang2026scenes} by 6.7 mIoU on Multi3DRefer.
These gains demonstrate that instruction-steered foveation preserves the target-relevant detail needed for accurate mask query generation across single- and multi-target expressions.

\mypara{Dense captioning.}
\ourmethod{} achieves the strongest overall captioning results (\cref{tab:captioning_results}), with our Qwen-based model reaching 81.6 Scan2Cap CIDEr and 81.2 Nr3D CIDEr while leading on Scan2Cap ROUGE-L and all four Nr3D metrics.
With Vicuna, \ourmethod{} attains 79.5 Scan2Cap CIDEr (vs.\ 78.8 for reported 3D-LLaVA and 79.0 for NDTok3D) and 74.1 Nr3D CIDEr (vs.\ 70.1 for reproduced 3D-LLaVA), confirming that conditioned allocation retains both object detail and surrounding relational context.

\mypara{Question answering.}
With Qwen, \ourmethod{} obtains the best scores on all six QA
metrics, including 99.3 ScanQA CIDEr
against 98.6 for NDTok3D and 56.7 SQA3D EM against 54.5 for
3D-LLaVA. With Vicuna, \ourmethod{} achieves 96.5 ScanQA
CIDEr and 54.9 SQA3D EM, exceeding the reported 3D-LLaVA scores by
3.9 and 0.4 points on ScanQA and SQA3D, respectively.

\begin{figure}[t]
\centering
\usetikzlibrary{fit}
\definecolor{qualcaption}{HTML}{3F7FE3}\definecolor{qualseg}{HTML}{2BA84A}\definecolor{qualseg_base}{HTML}{E8743B}\definecolor{qualqa}{HTML}{8E5BC4}
\begin{tikzpicture}[x=\columnwidth, y=\columnwidth,
  qualcallout/.style={rectangle, rounded corners=2pt, line width=0.5pt, fill=white,
    inner sep=2.2pt, align=left, font={\scriptsize\hyphenpenalty=10000\exhyphenpenalty=10000}},
  qualline/.style={line width=0.8pt}]
\node[anchor=north west, inner sep=0] (img0) at (0,0) {\includegraphics[width=0.3696\columnwidth]{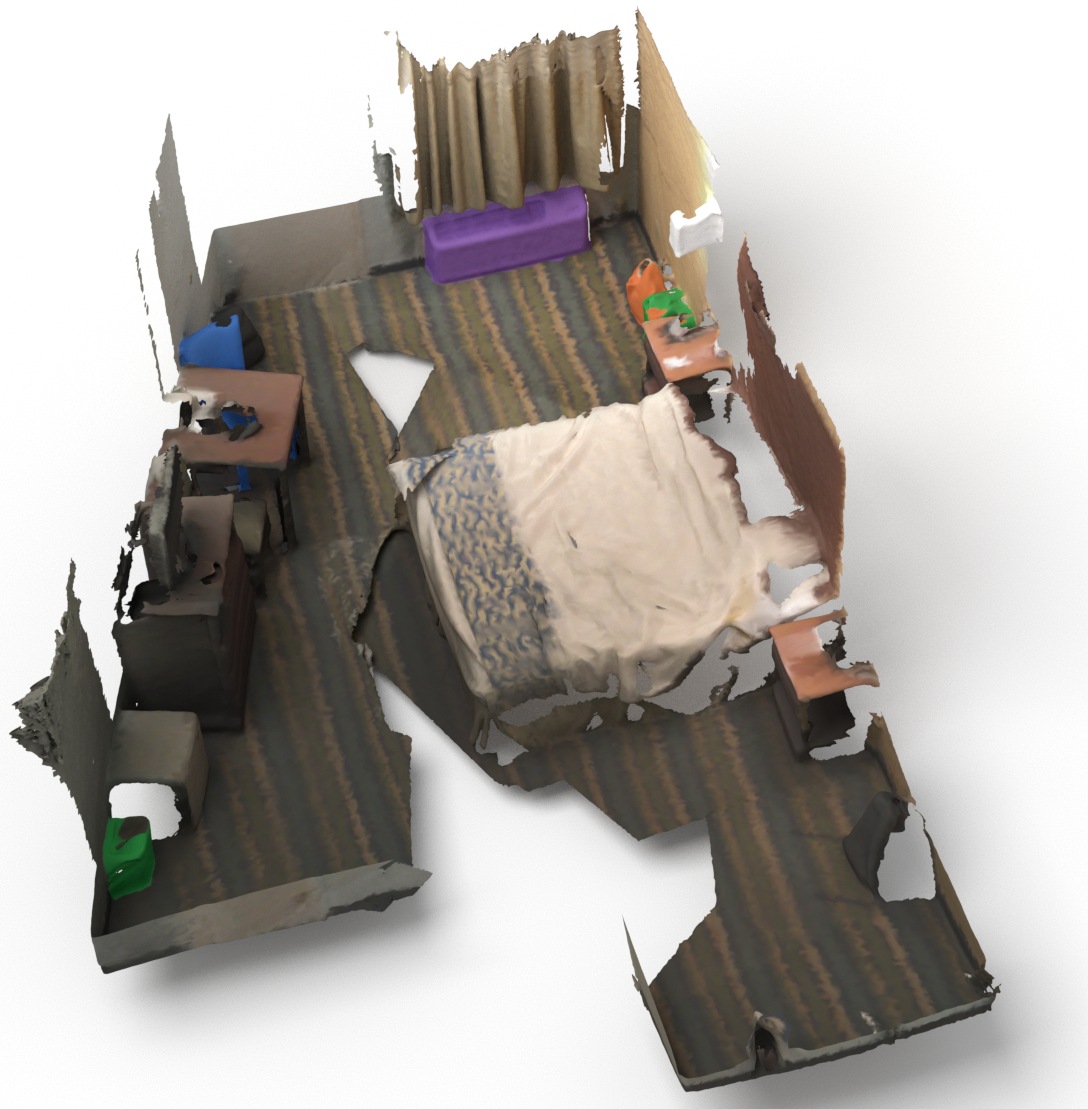}};
\node[qualcallout, draw=qualqa, text width=0.5904\columnwidth, anchor=north east] (ex0qa) at ([xshift=-0.6pt]1,0) {{\bfseries\color[HTML]{8E5BC4}QA} {\color{black!60}\textit{ScanQA}}\\[1pt]``What item is touching the wall and the floor and cannot be moved?''\\[1pt]\ourmethod{}: radiator~\textcolor[HTML]{2BA84A}{$\checkmark$}\enspace 3D-LLaVA: radiator~\textcolor[HTML]{2BA84A}{$\checkmark$}};
\node[qualcallout, draw=qualcaption, text width=0.5904\columnwidth, anchor=north east, yshift=-3pt] (ex0caption) at (ex0qa.south east) {{\bfseries\color[HTML]{3F7FE3}Captioning} {\color{black!60}\textit{Nr3D}} \\[1pt]\ourmethod{}: ``The chair closest to the door.''\\[1pt]3D-LLaVA: ``The chair closest to the window.''};
\node[fit=(img0)(ex0qa)(ex0caption), inner sep=0] (bedupper) {};
\node[qualcallout, draw=qualseg, text width=0.9750\columnwidth, anchor=north west, yshift=-3pt] (ex0seg) at (bedupper.south west) {{\bfseries\color[HTML]{2BA84A}Segmentation} {\color{black!60}\textit{ScanRefer}} \\[1pt]``this is a bin in contact with a wall surface behind it, and near the corner of a room. it is beside a box and is hollow or solid.''\\[1pt]IoU: \ourmethod{} \textbf{0.44}, 3D-LLaVA \textcolor[HTML]{E8743B}{0.30}};
\draw[qualline, draw=qualqa] (ex0qa.west) .. controls +(-0.06,0) and +(0.06,0.02) .. ([shift={(img0.north west)}] 0.1723,-0.0716);
\fill[white] ([shift={(img0.north west)}] 0.1723,-0.0716) circle (2.2pt); \fill[qualqa] ([shift={(img0.north west)}] 0.1723,-0.0716) circle (1.4pt);
\draw[qualline, draw=qualcaption] (ex0caption.west) .. controls +(-0.08,0) and +(0.08,0) .. ([shift={(img0.north west)}] 0.0748,-0.1193);
\fill[white] ([shift={(img0.north west)}] 0.0748,-0.1193) circle (2.2pt); \fill[qualcaption] ([shift={(img0.north west)}] 0.0748,-0.1193) circle (1.4pt);
\coordinate (bedseg) at ([shift={(img0.north west)}] 0.0431,-0.2863);
\draw[qualline, draw=qualseg] (ex0seg.north -| bedseg) -- (bedseg);
\fill[white] ([shift={(img0.north west)}] 0.0431,-0.2863) circle (2.2pt); \fill[qualseg] ([shift={(img0.north west)}] 0.0431,-0.2863) circle (1.4pt);
\fill[white] ([shift={(img0.north west)}] 0.2248,-0.1003) circle (2.2pt); \fill[qualseg_base] ([shift={(img0.north west)}] 0.2248,-0.1003) circle (1.4pt);
\node[fit=(bedupper)(ex0seg), inner sep=0] (bedroom) {};
\coordinate (officetop) at ([yshift=-9pt] bedroom.south west);
\node[qualcallout, draw=qualcaption, text width=0.5482\columnwidth, anchor=north west] (ex1caption) at (officetop) {{\bfseries\color[HTML]{3F7FE3}Captioning} {\color{black!60}\textit{Scan2Cap}} \\[1pt]\ourmethod{}: ``this is a black chair. it is to the right of another chair.''\\[1pt]3D-LLaVA: ``this is a black office chair. it is to the left of another chair.''};
\node[qualcallout, draw=qualseg, text width=0.5482\columnwidth, anchor=north west, yshift=-3pt] (ex1seg) at (ex1caption.south west) {{\bfseries\color[HTML]{2BA84A}Segmentation} {\color{black!60}\textit{Multi3DRefer}} \\[1pt]``the black chair with wheels is located beside the desk.''\\[1pt]IoU: \ourmethod{} \textbf{0.89}, 3D-LLaVA \textcolor[HTML]{E8743B}{0.56}};
\node[anchor=north east, inner sep=0] (img1) at ([xshift=-0.6pt]officetop -| 1,0) {\includegraphics[width=0.4143\columnwidth]{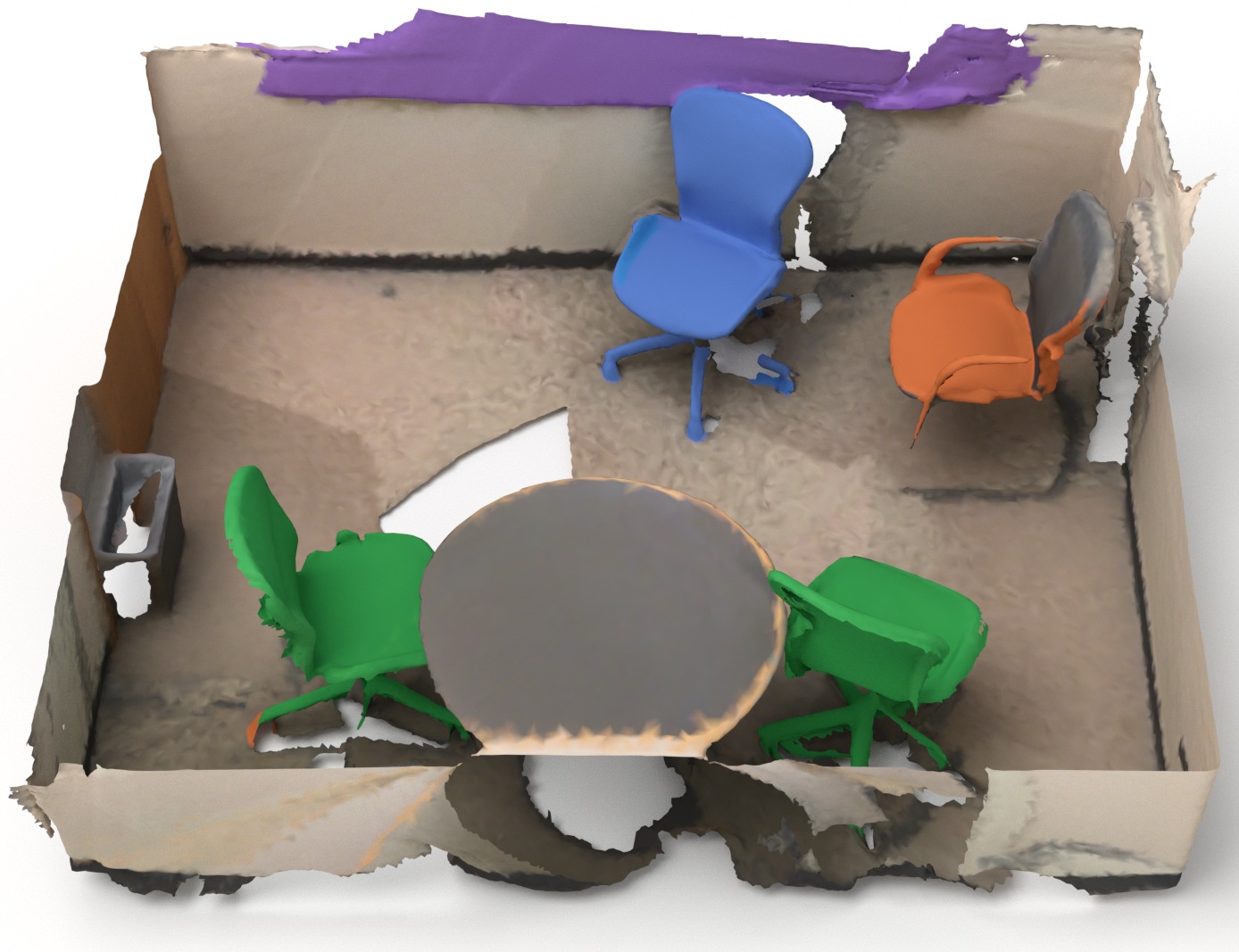}};
\node[fit=(img1)(ex1caption)(ex1seg), inner sep=0] (officeupper) {};
\node[qualcallout, draw=qualqa, text width=0.9750\columnwidth, anchor=north west, yshift=-4pt] (ex1qa) at (officeupper.south west) {{\bfseries\color[HTML]{8E5BC4}QA} {\color{black!60}\textit{SQA3D}} \\[1pt]``My two bosses sit in the two chairs behind me as I stare ahead at the whiteboard in front of me and wonder how I can best present my argument. How many chairs are around the table on the back right?''
\\[1pt]\ourmethod{}: two~\textcolor[HTML]{2BA84A}{$\checkmark$}\enspace 3D-LLaVA: four~\textcolor[HTML]{C0392B}{$\times$}};
\draw[qualline, draw=qualcaption] (ex1caption.east) .. controls +(0.05,0) and +(-0.05,0) .. ([shift={(img1.north west)}] 0.2444,-0.0590);
\fill[white] ([shift={(img1.north west)}] 0.2444,-0.0590) circle (2.2pt); \fill[qualcaption] ([shift={(img1.north west)}] 0.2444,-0.0590) circle (1.4pt);
\draw[qualline, draw=qualseg] (ex1seg.east) .. controls +(0.05,0) and +(-0.05,0) .. ([shift={(img1.north west)}] 0.2829,-0.2098);
\fill[white] ([shift={(img1.north west)}] 0.2829,-0.2098) circle (2.2pt); \fill[qualseg] ([shift={(img1.north west)}] 0.2829,-0.2098) circle (1.4pt);
\draw[qualline, draw=qualseg] (ex1seg.east) .. controls +(0.05,0) and +(-0.05,0) .. ([shift={(img1.north west)}] 0.0926,-0.1900);
\fill[white] ([shift={(img1.north west)}] 0.0926,-0.1900) circle (2.2pt); \fill[qualseg] ([shift={(img1.north west)}] 0.0926,-0.1900) circle (1.4pt);
\fill[white] ([shift={(img1.north west)}] 0.3625,-0.0865) circle (2.2pt); \fill[qualseg_base] ([shift={(img1.north west)}] 0.3625,-0.0865) circle (1.4pt);
\draw[qualline, draw=qualqa] (ex1qa.north east) .. controls +(0,0.2) and +(0.12,0.05) .. ([shift={(img1.north west)}] 0.2083,-0.0147);
\fill[white] ([shift={(img1.north west)}] 0.2083,-0.0147) circle (2.2pt); \fill[qualqa] ([shift={(img1.north west)}] 0.2083,-0.0147) circle (1.4pt);
\end{tikzpicture}
\vspace{-6mm}
\caption{\textit{Qualitative results on six benchmarks.}
Blue dots mark captioning prompts and purple dots QA objects. Masks: green by \ourmethod{}, orange by 3D-LLaVA~\cite{deng20253dllava}.}
\label{fig:qualitative}
\vspace{-6mm}
\end{figure}

\mypara{Qualitative results.}
\Cref{fig:qualitative} shows selected predictions across all six benchmarks with Vicuna.
In the bedroom scene, our caption identifies the chair relative to the door, and the referring mask covers the bin with less spillover than 3D-LLaVA.
In the office scene, our model accurately describes the black chair and its relative position, localizes the referred chairs, and answers the situated counting question correctly, illustrating how object detail and spatial context support diverse outputs from the same scene.

\subsection{Ablation study}
\label{sec:ablation}

\begin{table}[t]
    \centering
    \caption{\textit{Component ablations.}
    w/o allocation: objectness top-$K$ selection with $\mathcal L_{\mathrm{attn}}$. ScanR./M3DR.: ScanRefer/Multi3DRefer. Dark/light purple: best/second best
    per backbone.}
    \vspace{-3mm}
    \label{tab:ablation}
    \tabcolsep 2.5pt
    \scriptsize
    \renewcommand{\arraystretch}{.95}
    \begin{tabular}{lccccccc}
        \toprule
        & \multicolumn{2}{c}{\textcolor{perfqa}{\textbf{ScanQA}}} & \textcolor{perfqa}{\textbf{SQA3D}} & \textcolor{perfseg}{\textbf{ScanR.}} & \textcolor{perfseg}{\textbf{M3DR.}} & \textcolor{perfcap}{\textbf{Scan2Cap}} & \textcolor{perfcap}{\textbf{Nr3D}} \\
        \cmidrule(lr){2-3} \cmidrule(lr){4-4} \cmidrule(lr){5-5} \cmidrule(lr){6-6} \cmidrule(lr){7-7} \cmidrule(l){8-8}
        \textbf{Variant} & CIDEr & EM & EM & \multicolumn{2}{c}{mIoU} & \multicolumn{2}{c}{CIDEr} \\
        \midrule
        \rowcolor{perfgroup}
        \multicolumn{8}{l}{\textit{(a) Vicuna1.5-7B}} \\
        \rowcolor{perfours}
        {\textbf{\ourmethod{}}} & \perfsecondcell{96.5} & \perfbestcell{27.2} & 54.9 & \perfbestcell{48.7} & \perfbestcell{52.7} & \perfbestcell{79.5} & \perfbestcell{74.1} \\
        {w/o allocation} & 96.4 & \perfsecondcell{27.1} & 55.0 & 47.6 & 52.4 & \perfsecondcell{79.0} & \perfsecondcell{72.8} \\
        {w/o $\mathcal L_{\mathrm{grd}}$} & \perfbestcell{97.4} & \perfsecondcell{27.1} & \perfsecondcell{55.1} & 46.7 & 51.6 & 78.8 & 71.1 \\
        {w/o $\mathcal L_{\mathrm{attn}}$} & 95.5 & 27.0 & \perfbestcell{55.3} & \perfsecondcell{47.9} & \perfsecondcell{52.5} & 77.6 & 72.0 \\
        \midrule
        \rowcolor{perfgroup}
        \multicolumn{8}{l}{\textit{(b) Qwen3.5-9B}} \\
        \rowcolor{perfours}
        {\textbf{\ourmethod{}}} & \perfbestcell{99.3} & \perfbestcell{27.4} & \perfbestcell{56.7} & \perfbestcell{49.6} & \perfbestcell{53.4} & \perfbestcell{81.6} & \perfbestcell{81.2} \\
        {w/o allocation} & \perfsecondcell{96.9} & \perfsecondcell{26.6} & \perfsecondcell{55.4} & \perfsecondcell{46.9} & \perfsecondcell{51.4} & \perfsecondcell{80.6} & \perfsecondcell{77.6} \\
        \bottomrule
    \end{tabular}
\end{table}

\begin{table}[t]
    \centering
    \caption{\textit{Top-$K$ versus merging (Vicuna).} All rows use the model from the main experiments. At inference, top-$K$ replaces allocation and merging and keeps one
    token per top-ranked superpoint.}
    \label{tab:topk}
    \vspace{-3mm}
    \scriptsize
    \setlength{\tabcolsep}{5pt}
    \renewcommand{\arraystretch}{.95}
    \begin{tabular}{clcccc}
        \toprule
        & & \multicolumn{2}{c}{\textcolor{perfqa}{\textbf{ScanQA}}} & \textcolor{perfseg}{\textbf{ScanRefer}} & \textcolor{perfseg}{\textbf{Multi3DRefer}} \\
        \cmidrule(lr){3-4} \cmidrule(lr){5-5} \cmidrule(l){6-6}
        \textbf{$\boldsymbol{K}$} & \textbf{Variant} & CIDEr & EM & \multicolumn{2}{c}{mIoU} \\
        \midrule
        \rowcolor{perfours}
        & {\textbf{\ourmethod{}}} & 96.5 & 27.2 & 48.7 & 52.7 \\
        & {Objectness top-$K$} & 94.7 & 26.4 & 47.1 & 50.8 \\
        \multirow{-3}{*}{128} & {Relevance top-$K$} & 95.4 & 26.6 & 48.1 & 51.4 \\
        \midrule
        \rowcolor{perfours}
        & {\textbf{\ourmethod{}}} & 90.9 & 25.2 & 44.6 & 48.3 \\
        & {Objectness top-$K$} & 89.8 & 24.8 & 40.3 & 42.9 \\
        \multirow{-3}{*}{16} & {Relevance top-$K$} & 90.4 & 24.6 & 44.4 & 46.7 \\
        \bottomrule
    \end{tabular}
    \vspace{-4mm}
\end{table}

We retrain variants without allocation or a grounding objective, and vary token construction, budget, and scene complexity at inference.
See \suppmat{} for more ablations.

\mypara{Allocation (\cref{tab:ablation}).}
With Vicuna, removing allocation (w/o allocation) drops $1.1$ mIoU on ScanRefer, $0.3$ mIoU on Multi3DRefer, $0.5$ CIDEr on Scan2Cap, and $1.3$ CIDEr on Nr3D.
With Qwen, omitting allocation lowers every metric: ScanQA by $2.4$ CIDEr and $0.8$ EM, SQA3D by $1.3$ EM, ScanRefer and Multi3DRefer by $2.7$ and $2.0$ mIoU, and Scan2Cap and Nr3D by $1.0$ and $3.6$ CIDEr.

\mypara{Grounding objectives (\cref{tab:ablation}(a)).}
Relevance grounding guides the steering stream to allocate detail.
Supervising the final relevance and earlier stages with
$\mathcal L_{\mathrm{grd}}$ improves ScanRefer and Multi3DRefer
mIoU by 2.0 and 1.1 points.
Attention grounding guides how the LLM uses the allocated tokens:
$\mathcal L_{\mathrm{attn}}$ improves ScanRefer mIoU by 0.8
points and Scan2Cap CIDEr by 1.9 points.
The objectives are complementary: one guides relevance before
merging, while the other links allocated evidence to the LLM.

\providecommand{\instructionbox}[2]{\parbox[c]{#1}{\raggedright\footnotesize #2}}
\begin{figure}[t]
\centering
\setlength{\tabcolsep}{0pt}
\renewcommand{\arraystretch}{1}
\captionsetup[subfigure]{position=top,justification=raggedright,singlelinecheck=false,font=footnotesize,labelfont=bf,textfont=bf}
\begin{subfigure}{\columnwidth}
\centering
\caption{One scene, two descriptions: \ourmethod{} versus 3D-LLaVA.}
\label{fig:grounding_main_ours}
\scriptsize
\setlength{\aboverulesep}{1pt}\setlength{\belowrulesep}{1pt}
\providecommand{\swapnum}[2]{\llap{\raisebox{1.5pt}{\setlength{\fboxsep}{0.6pt}\colorbox{white}{\scriptsize\bfseries\color[HTML]{#1}#2}\hspace{1.5pt}}}}
\begin{tabular}{@{}c@{\hspace{1.5pt}}c@{\hspace{1.5pt}}c@{\hspace{1.5pt}}c@{\hspace{1.5pt}}c@{}}
\multicolumn{3}{c}{\scriptsize\bfseries \ourmethod{}} & \multicolumn{2}{c}{\scriptsize\bfseries 3D-LLaVA} \\[-1pt]
\cmidrule(r){1-3}\cmidrule(l){4-5}
\scriptsize\bfseries\boldmath Relevance $\psi$ & \scriptsize\bfseries Tokens & \scriptsize\bfseries Mask & \scriptsize\bfseries Tokens & \scriptsize\bfseries Mask \\[2pt]
\multicolumn{5}{@{}l@{}}{\parbox{\columnwidth}{\raggedright\scriptsize ``this is a green top \textcolor[HTML]{7B3294}{\textbf{table}}. it has 4 legs and is placed against 2 walls.''}} \\[1pt]
\includegraphics[width=0.1944\columnwidth]{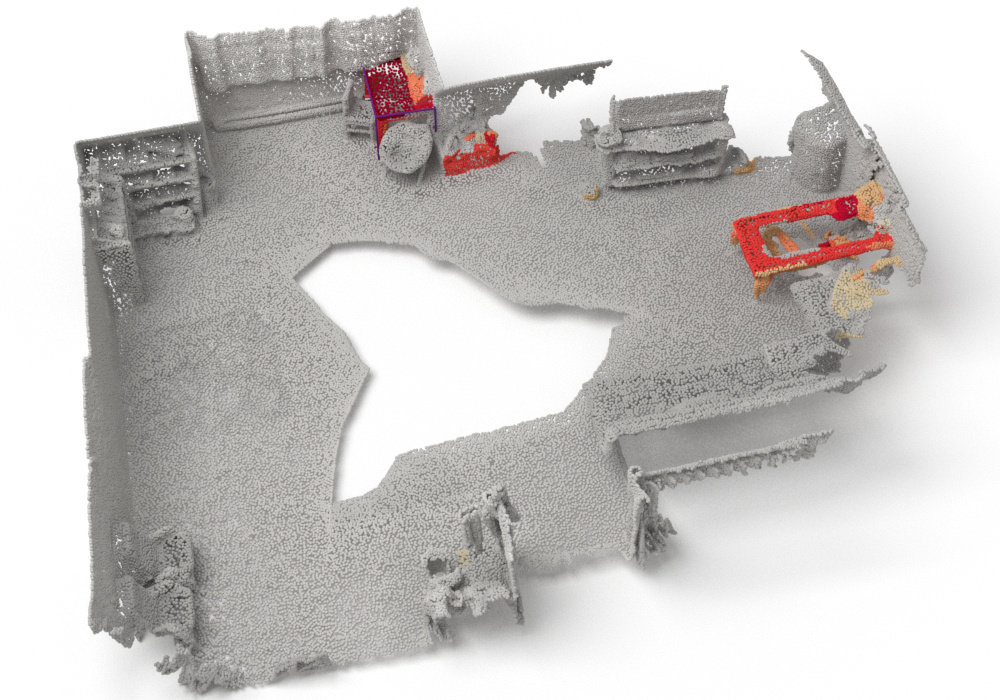}\swapnum{B2182B}{48\%} & \includegraphics[width=0.1944\columnwidth]{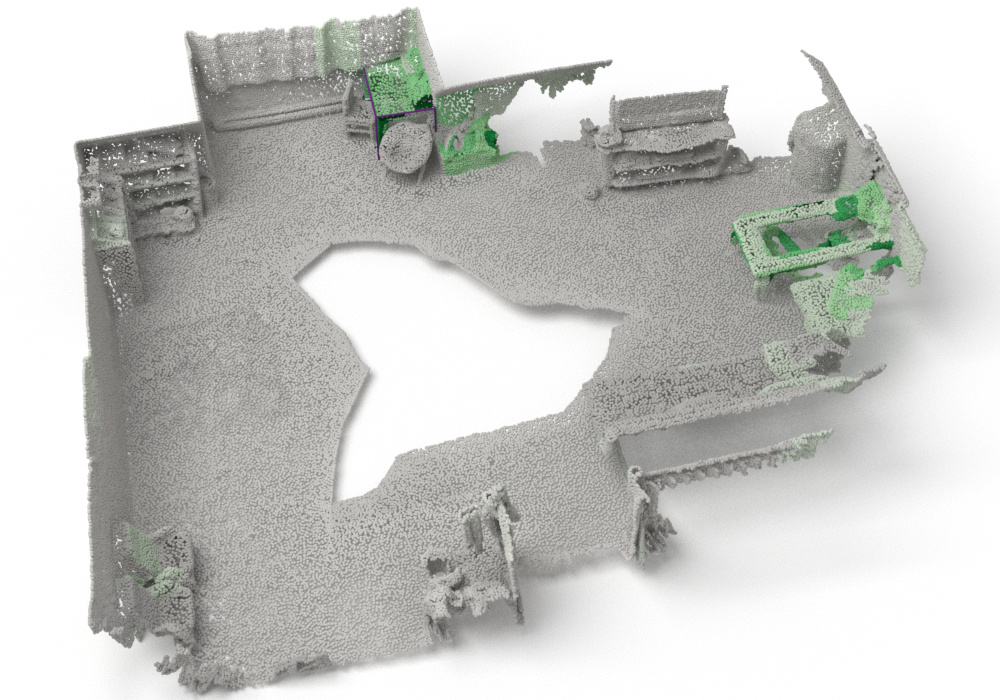}\swapnum{1B7837}{12/128} & \includegraphics[width=0.1944\columnwidth]{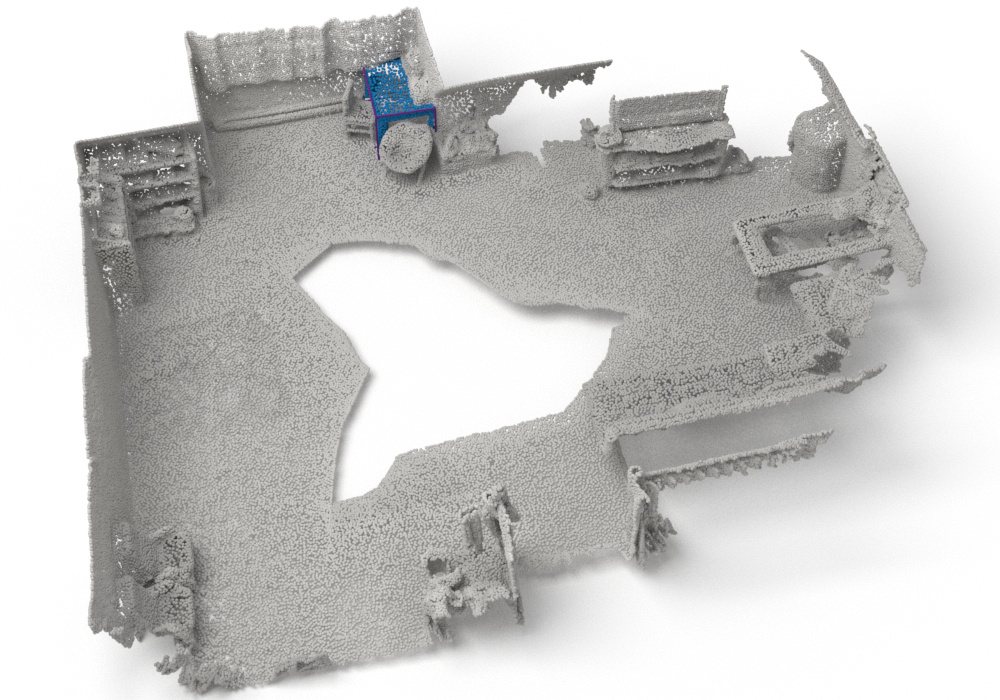}\swapnum{0571B0}{0.91} & \includegraphics[width=0.1944\columnwidth]{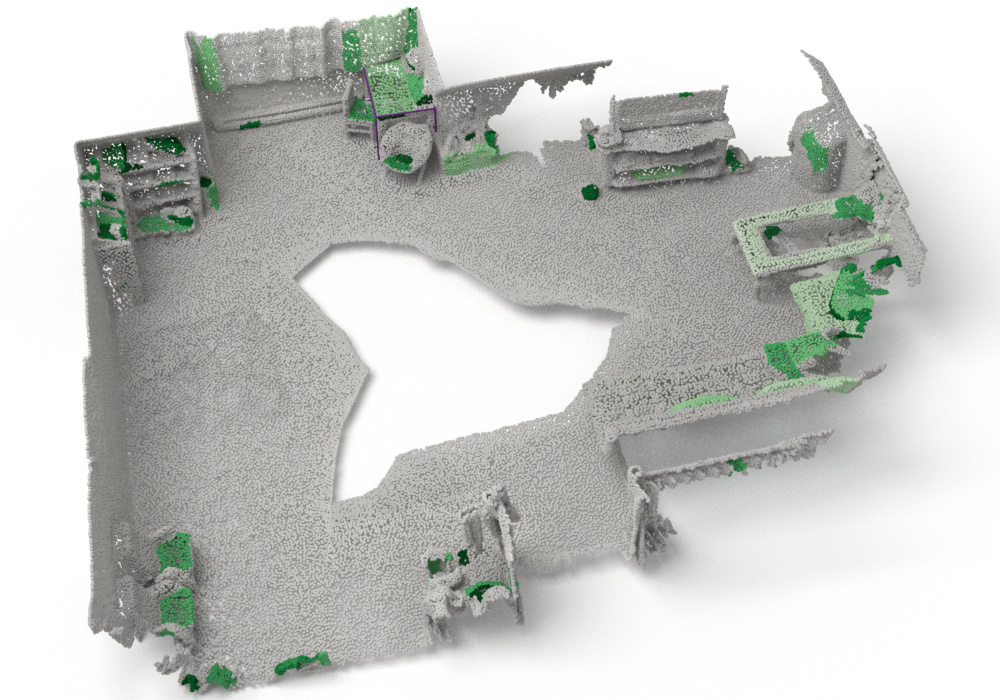}\swapnum{1B7837}{2/128} & \includegraphics[width=0.1944\columnwidth]{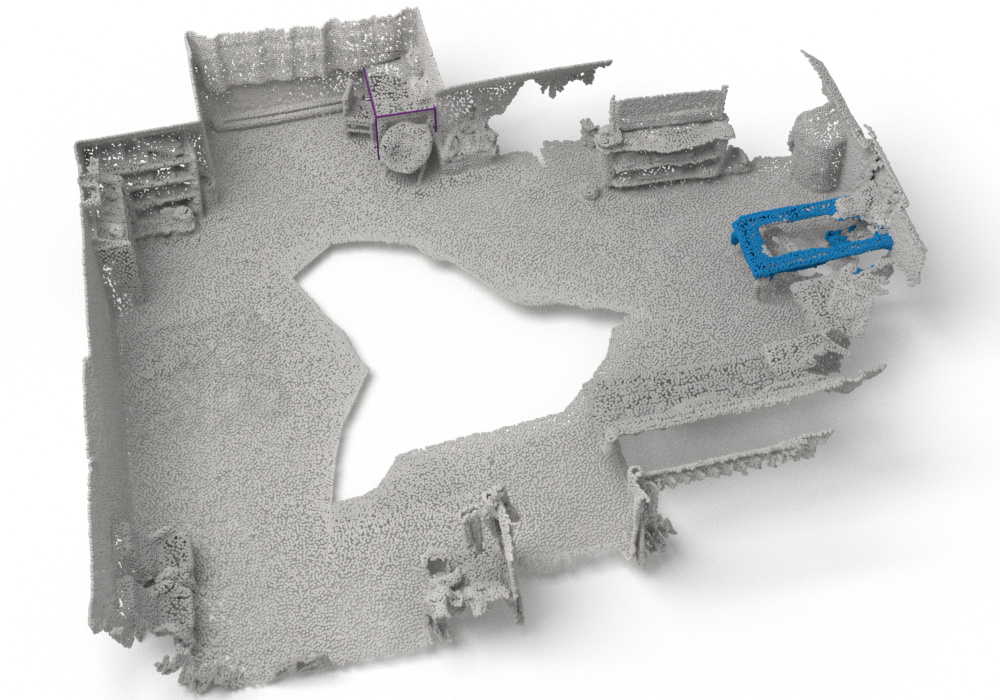}\swapnum{0571B0}{0.00} \\[4.5pt]
\multicolumn{5}{@{}l@{}}{\parbox{\columnwidth}{\raggedright\scriptsize ``this is a blue \textcolor[HTML]{7B3294}{\textbf{chair}}. it is facing a table.''}} \\[1pt]
\includegraphics[width=0.1944\columnwidth]{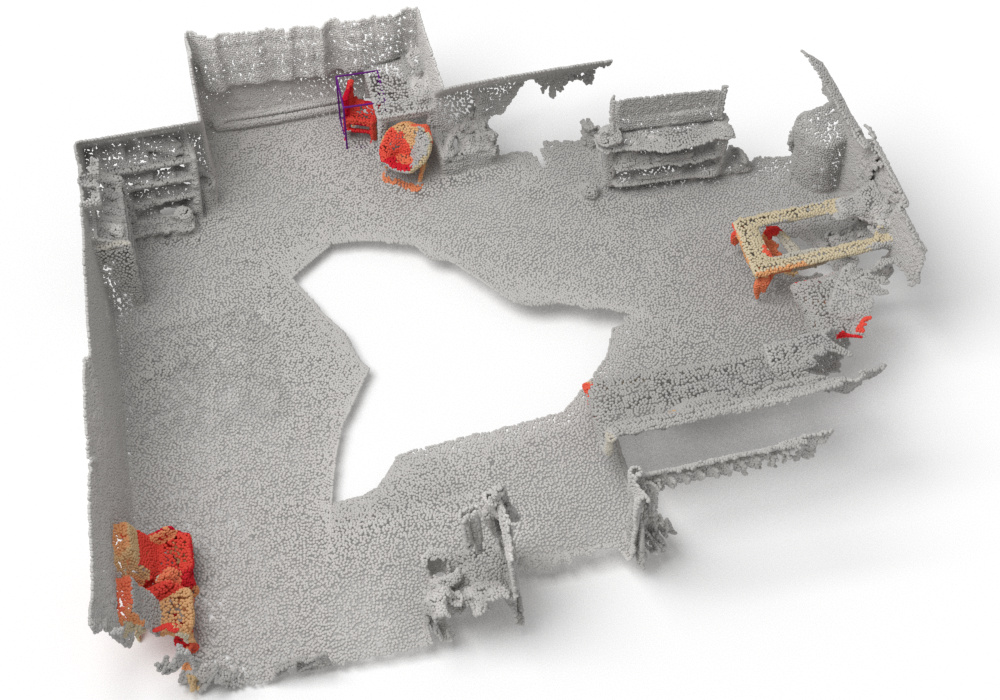}\swapnum{B2182B}{27\%} & \includegraphics[width=0.1944\columnwidth]{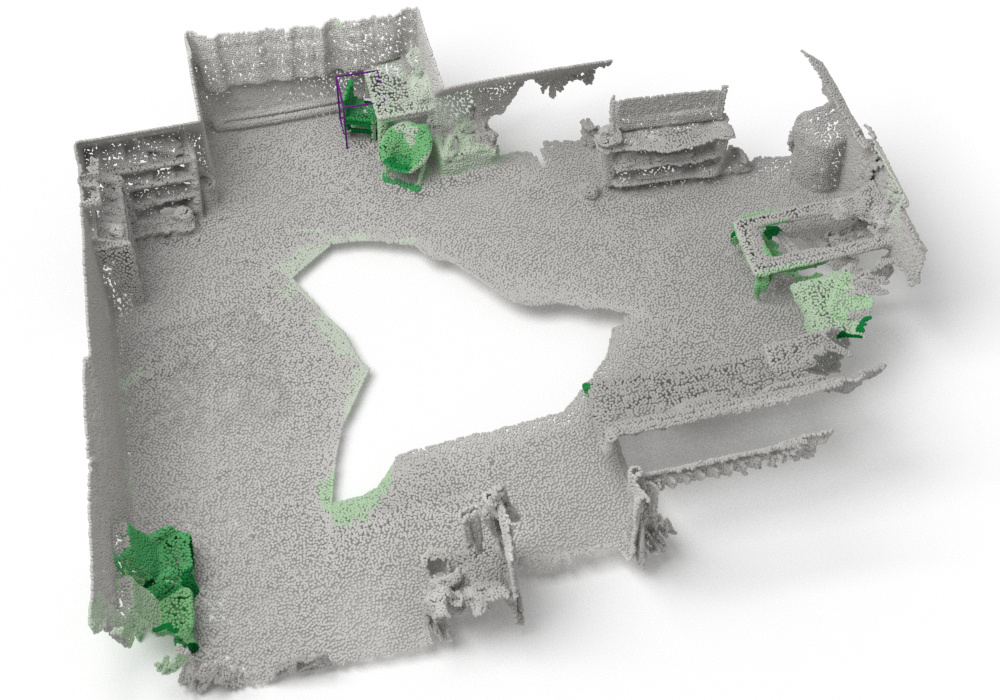}\swapnum{1B7837}{17/128} & \includegraphics[width=0.1944\columnwidth]{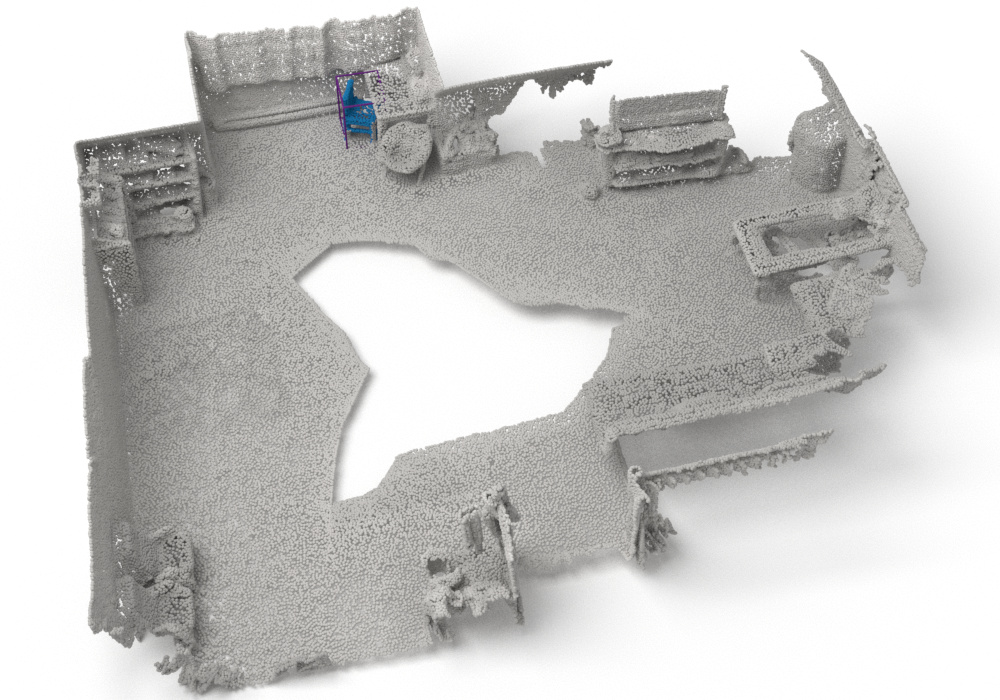}\swapnum{0571B0}{0.94} & \includegraphics[width=0.1944\columnwidth]{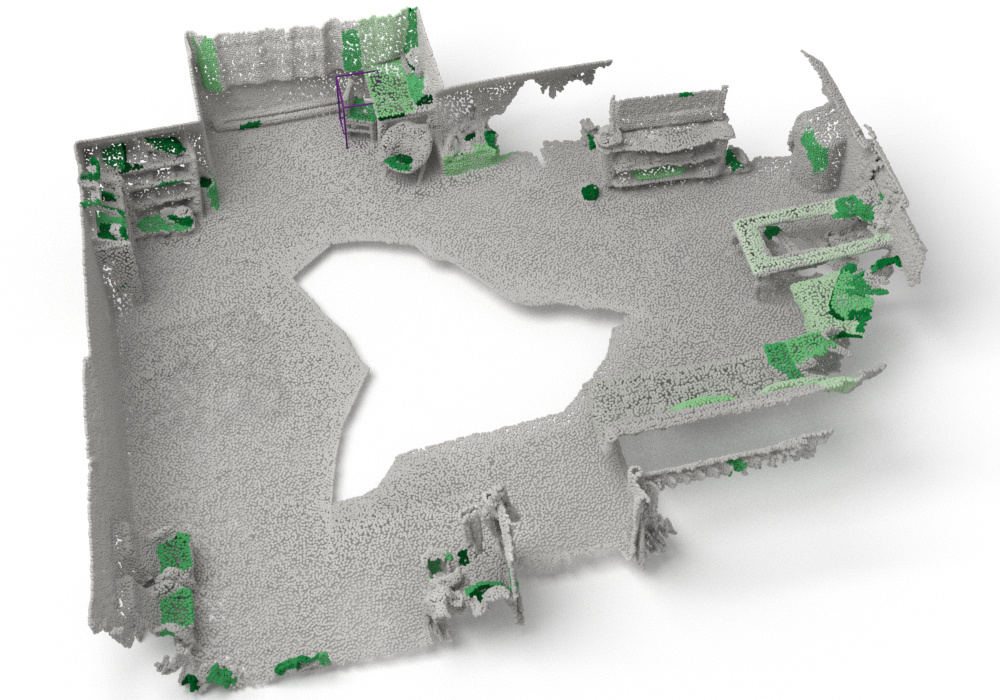}\swapnum{1B7837}{1/128} & \includegraphics[width=0.1944\columnwidth]{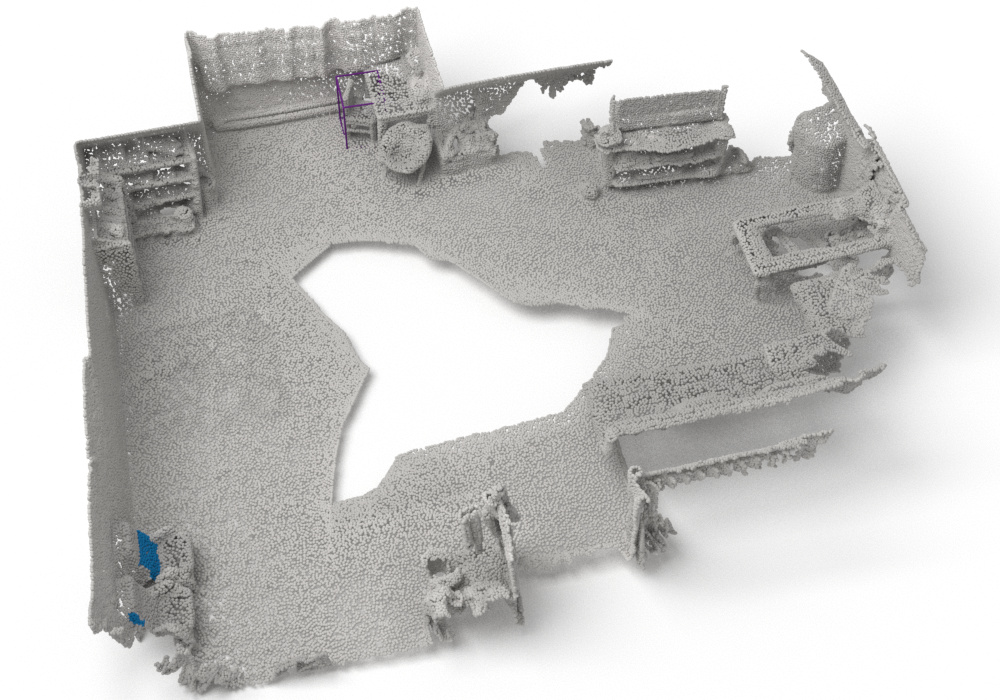}\swapnum{0571B0}{0.00} \\[1pt]
\begin{tabular}{@{}c@{}}\includegraphics[width=0.1844\columnwidth,height=0.5em]{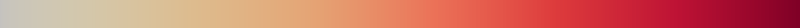}\\[-1pt]\makebox[0.1844\columnwidth]{\scriptsize $1{\times}$\hfill $100{\times}$}\end{tabular} & \begin{tabular}{@{}c@{}}\includegraphics[width=0.1844\columnwidth,height=0.5em]{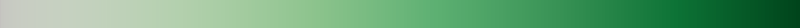}\\[-1pt]\makebox[0.1844\columnwidth]{\scriptsize $1{\times}$\hfill $50{\times}$}\end{tabular} & \multicolumn{3}{c}{\scriptsize \textcolor[HTML]{0571B0}{\rule{0.55em}{0.55em}} predicted mask (IoU)} \\
\end{tabular}
\end{subfigure}

\par\vspace{0pt}
\begin{subfigure}{\columnwidth}
\centering
\caption{Grounding-loss ablations.}
\label{fig:grounding_main_losses}
\scriptsize
\setlength{\aboverulesep}{1pt}\setlength{\belowrulesep}{1pt}
\begin{tabular}{@{}c@{\hspace{1.5pt}}c@{\hspace{1.5pt}}c@{\hspace{1.5pt}}c@{}}
\multicolumn{2}{c}{\scriptsize\bfseries\boldmath Relevance $\psi$ of \ourmethod{}} & \multicolumn{2}{c}{\scriptsize\bfseries\boldmath Attention $r$ on 3D-LLaVA's tokens} \\
\cmidrule(r){1-2}\cmidrule(l){3-4}
\scriptsize w/o $\mathcal{L}_{\mathrm{grd}}$ & \scriptsize w/ $\mathcal{L}_{\mathrm{grd}}$ & \scriptsize w/o $\mathcal{L}_{\mathrm{attn}}$ & \scriptsize w/ $\mathcal{L}_{\mathrm{attn}}$ \\[3pt]
\multicolumn{4}{@{}l@{}}{\parbox{\columnwidth}{\raggedright\scriptsize ``there is a wooden steel \textcolor[HTML]{7B3294}{\textbf{desk}}. placed on the side of the wall.''}} \\[1pt]
\includegraphics[width=0.2450\columnwidth]{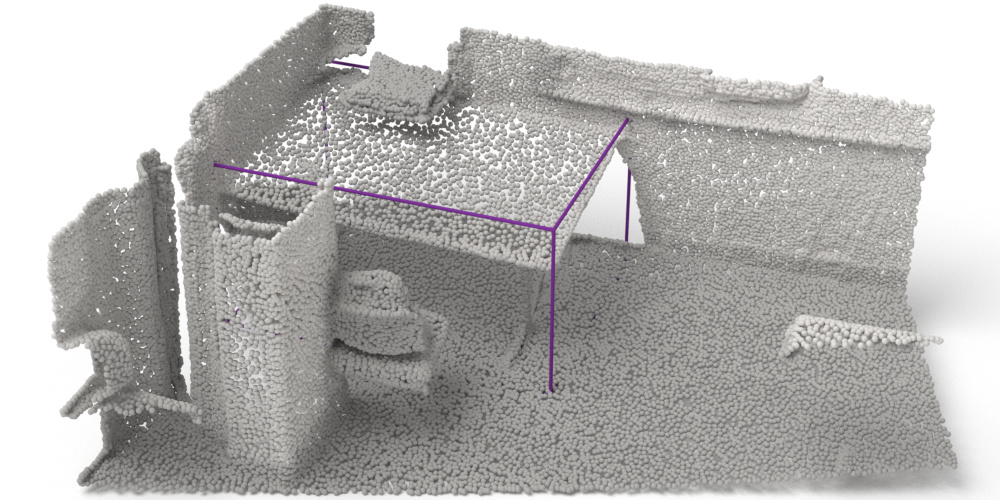}\llap{\raisebox{1.5pt}{\setlength{\fboxsep}{0.6pt}\colorbox{white}{\scriptsize\bfseries\color[HTML]{B2182B}0\%}\hspace{1.5pt}}} & \includegraphics[width=0.2450\columnwidth]{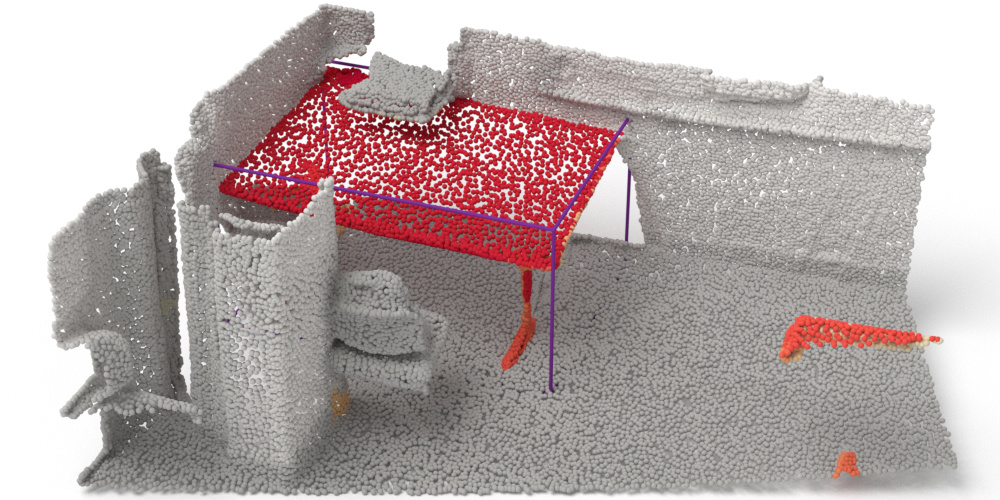}\llap{\raisebox{1.5pt}{\setlength{\fboxsep}{0.6pt}\colorbox{white}{\scriptsize\bfseries\color[HTML]{B2182B}25\%}\hspace{1.5pt}}} & \includegraphics[width=0.2450\columnwidth]{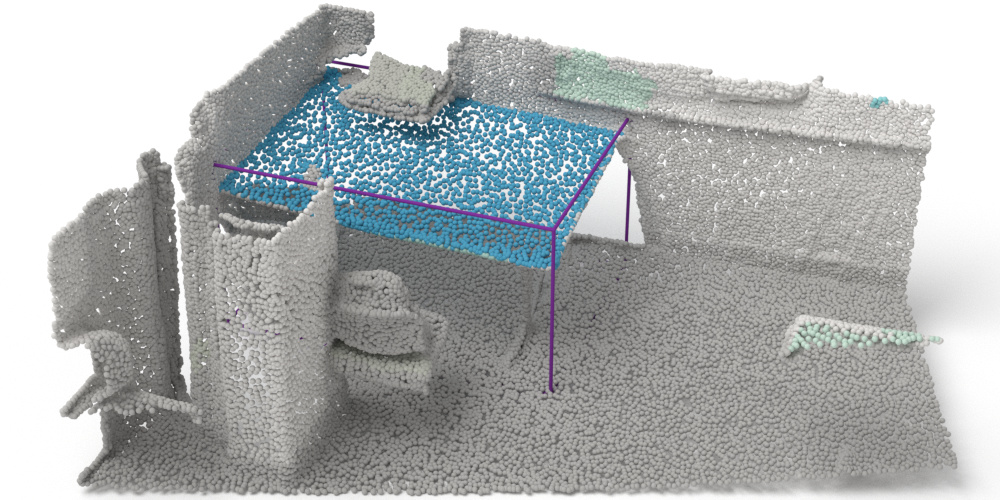}\llap{\raisebox{1.5pt}{\setlength{\fboxsep}{0.6pt}\colorbox{white}{\scriptsize\bfseries\color[HTML]{2166AC}9\%}\hspace{1.5pt}}} & \includegraphics[width=0.2450\columnwidth]{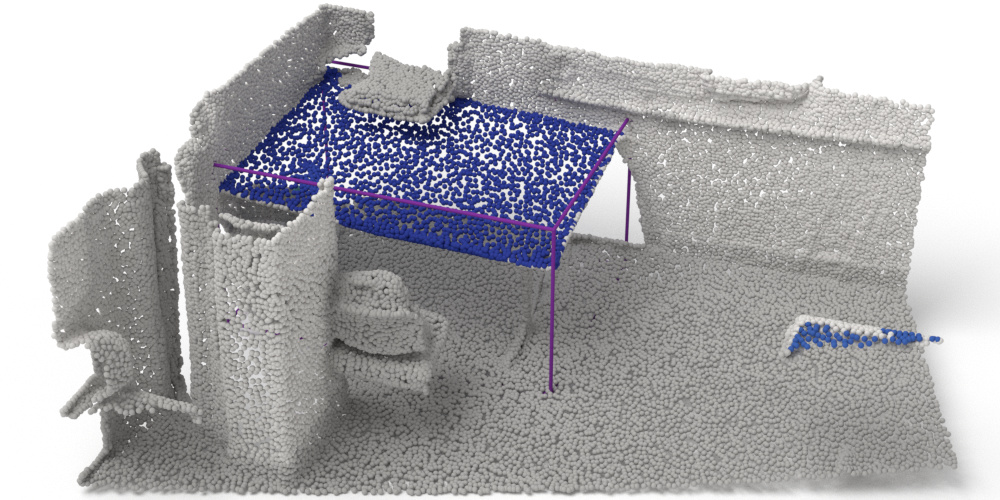}\llap{\raisebox{1.5pt}{\setlength{\fboxsep}{0.6pt}\colorbox{white}{\scriptsize\bfseries\color[HTML]{2166AC}56\%}\hspace{1.5pt}}} \\[4.5pt]
\multicolumn{4}{@{}l@{}}{\parbox{\columnwidth}{\raggedright\scriptsize ``this is a brown \textcolor[HTML]{7B3294}{\textbf{armchair}}. it is in a corner of the room.''}} \\[1pt]
\includegraphics[width=0.2450\columnwidth]{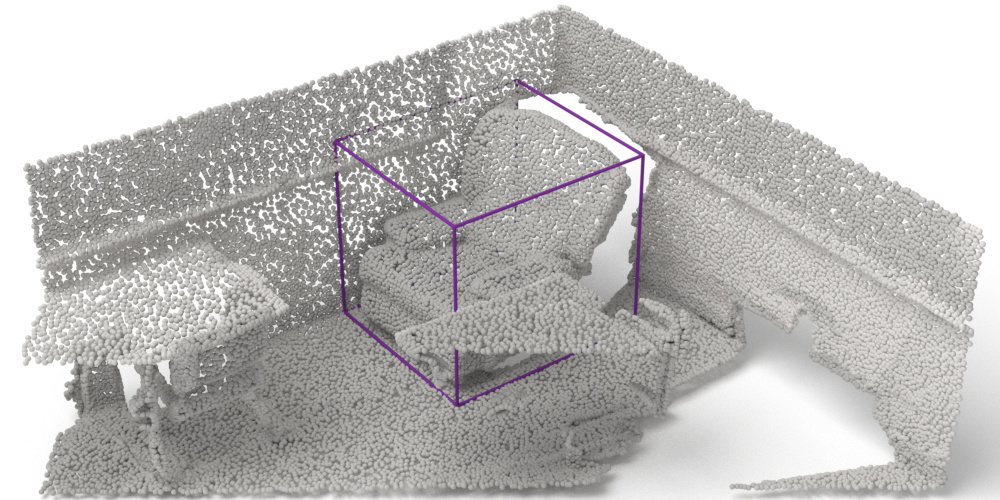}\llap{\raisebox{1.5pt}{\setlength{\fboxsep}{0.6pt}\colorbox{white}{\scriptsize\bfseries\color[HTML]{B2182B}0\%}\hspace{1.5pt}}} & \includegraphics[width=0.2450\columnwidth]{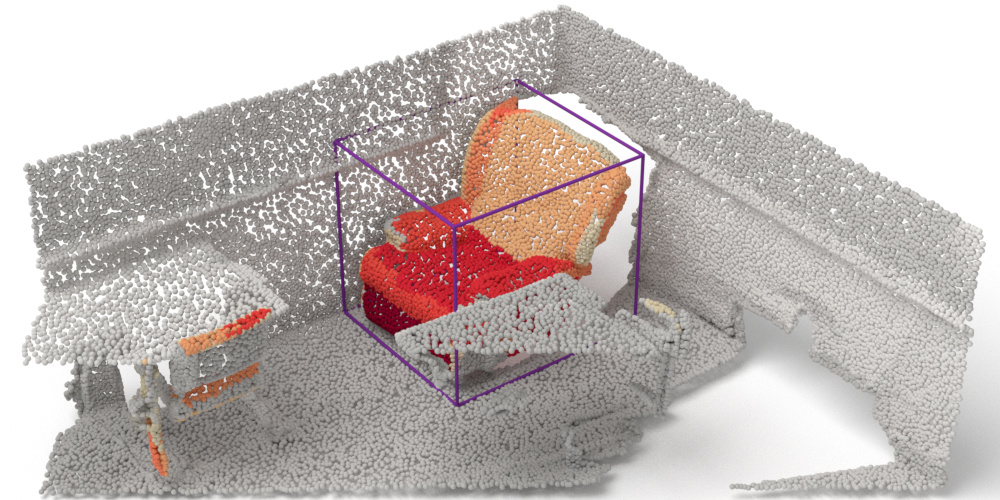}\llap{\raisebox{1.5pt}{\setlength{\fboxsep}{0.6pt}\colorbox{white}{\scriptsize\bfseries\color[HTML]{B2182B}32\%}\hspace{1.5pt}}} & \includegraphics[width=0.2450\columnwidth]{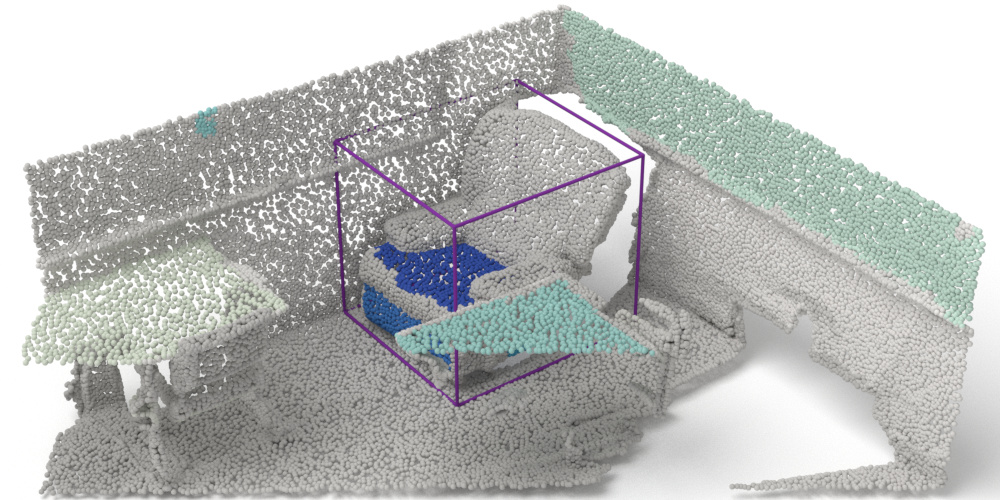}\llap{\raisebox{1.5pt}{\setlength{\fboxsep}{0.6pt}\colorbox{white}{\scriptsize\bfseries\color[HTML]{2166AC}32\%}\hspace{1.5pt}}} & \includegraphics[width=0.2450\columnwidth]{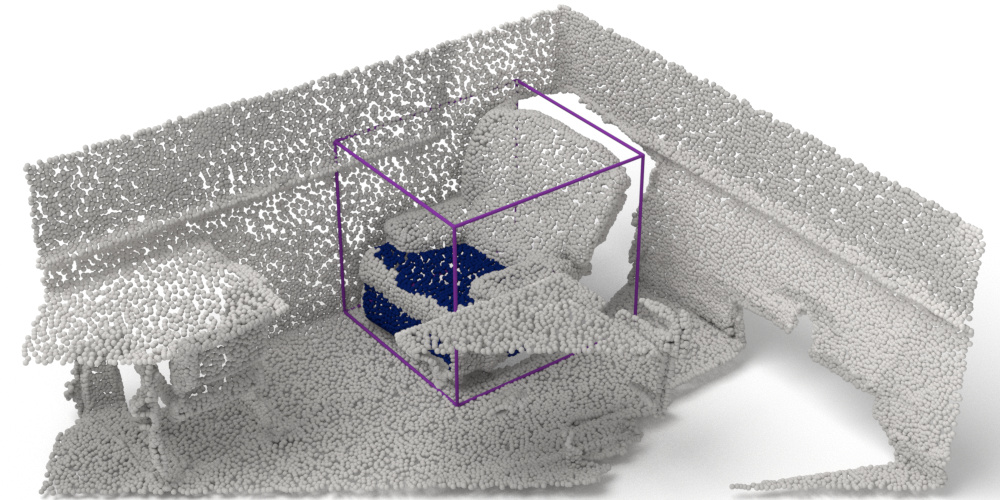}\llap{\raisebox{1.5pt}{\setlength{\fboxsep}{0.6pt}\colorbox{white}{\scriptsize\bfseries\color[HTML]{2166AC}99\%}\hspace{1.5pt}}} \\[1pt]
\multicolumn{2}{c}{\begin{tabular}{@{}c@{}}\includegraphics[width=0.4750\columnwidth,height=0.5em]{figs/grounding_main/bar_relevance.png}\\[-1pt]\makebox[0.4750\columnwidth]{\scriptsize $1{\times}$\hfill $100{\times}$}\end{tabular}} & \multicolumn{2}{c}{\begin{tabular}{@{}c@{}}\includegraphics[width=0.4750\columnwidth,height=0.5em]{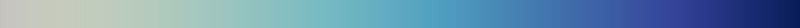}\\[-1pt]\makebox[0.4750\columnwidth]{\scriptsize $1{\times}$\hfill $30{\times}$}\end{tabular}} \\
\end{tabular}
\end{subfigure}

\vspace{-3mm}
\caption{\textit{Instruction-dependent allocation and grounding.}
(a) \ourmethod{} adapts relevance and tokens to each description, segmenting both targets, whereas 3D-LLaVA keeps fixed 128 superpoints and misses both.
(b) Effect of $\mathcal L_{\mathrm{grd}}$ (relevance) and $\mathcal L_{\mathrm{attn}}$ (attention).
Purple boxes: targets. Numbers: target relevance, tokens, attention, and IoU. Colors: log-scaled ratios to uniform distributions or mean token resolution.}
\label{fig:grounding_main}
\vspace{-2mm}
\end{figure}

\mypara{Allocation at inference (\cref{tab:topk}).}
At $K=128$, we compare token construction variants at inference. Replacing allocation and merging with objectness top-$K$ selection lowers ScanRefer/Multi3DRefer mIoU by 1.6/1.9 points and ScanQA EM by 0.8 points. Relevance top-$K$ selection recovers 1.0 (ScanRefer) and 0.6 (Multi3DRefer) mIoU points, with merging supplying the remainder. At 16 tokens, merging leads objectness top-$K$ by 4.3 and 5.4 mIoU points and relevance top-$K$ by 0.2 and 1.6 points.

\mypara{Allocation and grounding (\cref{fig:grounding_main}).}
In \cref{fig:grounding_main}\subref{fig:grounding_main_ours}, two
descriptions of the same scene move relevance and fine tokens to
different targets, and \ourmethod{} segments both, whereas 3D-LLaVA
keeps the same tokens for both and misses both targets.
\Cref{fig:grounding_main}\subref{fig:grounding_main_losses} isolates
each grounding loss. Without $\mathcal L_{\mathrm{grd}}$,
relevance misses both targets. Adding the
loss directs relevance toward them before token construction.
$\mathcal L_{\mathrm{attn}}$ acts after allocation:
on 3D-LLaVA's fixed tokens, it moves the LLM's attention onto the
target (right).

\mypara{Token budgets (\cref{tab:budget}).}
\providecommand{\ns}[1]{\textcolor{black!45}{#1}}
\begin{table}[t]
    \centering
    \caption{\textit{Token budgets (ScanRefer mIoU, Vicuna).}
    Dark/light purple: best/second best per $K$. $^\dag$: reproduced by us.}
    \label{tab:budget}
    \vspace{-3mm}
    \tabcolsep 10.2pt
    \scriptsize
    \renewcommand{\arraystretch}{.95}
    \begin{tabular}{lccccc}
        \toprule
        & \multicolumn{5}{c}{\textcolor{perfseg}{\textbf{ScanRefer}} mIoU at token budget $K$} \\
        \cmidrule(l){2-6}
        \textbf{Variant} & 128 & 100 & 64 & 32 & 16 \\
        \midrule
        {3D-LLaVA}$^\dag$~\cite{deng20253dllava} & 47.0 & 46.9 & 46.6 & 44.6 & \perfsecondcell{40.4} \\
        \midrule
        {w/o allocation} & \perfsecondcell{47.6} & \perfsecondcell{47.5} & \perfsecondcell{47.2} & \perfsecondcell{45.0} & 39.8 \\
        \rowcolor{perfours}
        {\textbf{\ourmethod{}}} & \perfbestcell{48.7} & \perfbestcell{48.4} & \perfbestcell{48.0} & \perfbestcell{46.6} & \perfbestcell{44.6} \\
        \bottomrule
    \end{tabular}
\end{table}

We vary the inference budget from 128 to 16 tokens without retraining.
On ScanRefer, \ourmethod{} outperforms 3D-LLaVA and \agbaseline{} at
every budget. Its advantage over 3D-LLaVA grows from 1.4--2.0 mIoU
points at 32--128 tokens to 4.2 at 16, and over \agbaseline{}, which
shares our attention grounding, from 0.8--1.1 points at 64--128 tokens
to 1.6 at 32 and 4.8 at 16. From 32 to 16 tokens, 3D-LLaVA and
\agbaseline{} lose 4.2 and 5.2 points, while \ourmethod{} loses only 2.0. The gains
are largest at the smallest budgets, where instruction-relevant detail
matters most.

\begin{table}[t]
    \centering
\caption{\textit{Where allocation pays off.} \ourmethod{} gain as median objects per token $N_{\mathrm{obj}}/K$ grows (tiling 4 or 9 rooms, $K{=}128$ or 16). All models are evaluated at the same $K$.}
    \label{tab:gain_budget_scene}
    \vspace{-3mm}
    \scriptsize
    \setlength{\tabcolsep}{3.6pt}
    \renewcommand{\arraystretch}{.95}
    \begin{tabular}{lcccccc}
        \toprule
        & & & \multicolumn{2}{c}{\textcolor{perfseg}{\textbf{ScanRefer}} mIoU}
        & \multicolumn{2}{c}{\textcolor{perfcap}{\textbf{Scan2Cap}} CIDEr} \\
        \cmidrule(lr){4-5} \cmidrule(l){6-7}
        \textbf{Scene} & $K$ & $N_{\mathrm{obj}}/K$ & w/o alloc. & 3D-LLaVA & w/o alloc. & 3D-LLaVA \\
        \midrule
        4 rooms & 128 & 0.7 & +1.1 & +1.4 & +0.9 & +1.5 \\
        9 rooms & 128 & 1.7 & +4.0 & +4.6 & +0.1 & +1.8 \\
        \midrule
        4 rooms & 16 & 5.9 & +12.3 & +11.2 & +0.3 & +2.0 \\
        9 rooms & 16 & 13.6 & +11.6 & +11.2 & +1.4 & +1.7 \\
        \bottomrule
    \end{tabular}
    \vspace{-3mm}
\end{table}

\mypara{Scene complexity (\cref{tab:gain_budget_scene}).}
Once objects outnumber tokens, not every object can keep its own token, so the instruction should decide which ones do.
We raise objects per token $N_{\mathrm{obj}}/K$ by tiling 4 or 9 ScanNet rooms and by reducing $K$ from 128 to 16.
Each validation room is placed in a random cell of a $2\times2$ or $3\times3$ grid with 0.5\,m gaps, and the other cells hold random validation rooms without objects of the referred class, while queries and annotations stay those of the original room (see \suppmat{}).
ScanRefer gains are small below one object per token, reach 4.0--4.6 mIoU over both baselines at 1.7, and exceed 11 mIoU at $K=16$.
From 128 to 16 tokens, \ourmethod{} loses at most 2.1 mIoU, whereas both baselines lose 8.8--12.5.

\section{Conclusion}
\label{sec:conclusion}

We presented \ourmethod{}, an instruction-conditioned tokenizer for budget-constrained scene tokenization in 3D LMMs. Driven by a lightweight steering stream for region relevance prediction and whole-superpoint Hilbert merging, \ourmethod{} preserves task-relevant spatial details alongside broad scene context. Furthermore, joint relevance and attention grounding tightly couples token allocation with downstream evidence utilization by the language model. Extensive evaluations across six benchmarks show superior performance, while ablation studies confirm the effectiveness of conditioned allocation and joint grounding.

\ourmethod{} inherits its finest token granularity from superpoints, and our evaluation covers static scenes. The same principle can extend to dynamic 3D scenes and action-conditioned world models, which must also keep task-relevant spatial and temporal detail under tight budgets.

\recordsubmissionboundary{references_start}

{
    \small
    \bibliographystyle{ieeenat_fullname}
    \bibliography{main}
}

\clearpage
\recordsubmissionboundary{supplement_start}
\clearpage
\renewcommand{\theHequation}{supp.\arabic{equation}}

\maketitlesupplementary

\providecommand{\pend}{\textcolor{red}{?}}
\providecommand{\tbd}{\textcolor{red}{xxx}}
\providecommand{\suppnew}[1]{#1}
\providecommand{\supphundred}[1]{#1}
\DeclareRobustCommand{\supprev}[1]{#1}
\DeclareRobustCommand{\suppfix}[1]{#1}
\pdfstringdefDisableCommands{\def\supprev#1{#1}}
\renewcommand{\thesection}{\Alph{section}}
\renewcommand{\theHsection}{supp.\Alph{section}}
\setcounter{section}{0}
\renewcommand{\thetable}{S\arabic{table}}
\setcounter{table}{0}
\renewcommand{\thefigure}{S\arabic{figure}}
\setcounter{figure}{0}
\renewcommand{\theequation}{S\arabic{equation}}
\setcounter{equation}{0}
\renewcommand{\thealgorithm}{S\arabic{algorithm}}
\setcounter{algorithm}{0}

\edef\supptocdepth{\the\value{tocdepth}}
\addtocontents{toc}{\protect\setcounter{tocdepth}{2}}
\setcounter{tocdepth}{-1}
\tableofcontents
\setcounter{tocdepth}{\supptocdepth}
\medskip

\supprev{Following the notation of the main paper, we provide additional method details, training and evaluation protocols, and quantitative results. We then examine relevance, token allocation, attention, and predicted masks, and close with a discussion of limitations.}

\section{Additional method details}
\label{sec:supp_method}
\providecommand{\notegroup}[1]{\rowcolor{perfgroup}\multicolumn{2}{@{\hspace{3pt}}l}{\textit{#1}} \\}
\begin{table*}[t]
    \centering
    \caption{\textit{Notation and names of the main paper,} grouped by the section that introduces them.}
    \label{tab:supp_notation}
    \vspace{-2mm}
    \footnotesize
    \setlength{\tabcolsep}{3pt}
    \renewcommand{\arraystretch}{1.08}
    \begin{minipage}[t]{.495\textwidth}
    \begin{tabular}[t]{@{\hspace{3pt}}l p{.72\linewidth}}
        \toprule
        \textbf{Symbol} & \textbf{Meaning} \\
        \midrule
        \notegroup{Inputs and scene tokens}
        $N$ & \supprev{number of points in the scene} \\
        $S$, $s$ & number of superpoints, superpoint index \\
        $K$ & scene tokens passed to the LLM (budget, 128 by default) \\
        $\mathbf c_s$, $n_s$ & centroid and point count of superpoint $s$ \\
        $\mathbf h_s$ & OST feature of superpoint $s$ \\
        $o_s$ & objectness of superpoint $s$ \\
        $T$, $V$ & instruction and optional visual prompt \\
        \texttt{[SEG]} & token whose hidden state queries the mask decoder \\
        \notegroup{Instruction-conditioned steering}
        $l$, $D$ & decoder stage, coarse to fine, and number of stages (4) \\
        $q$, $\mathbf c_q$ & query (voxel, or superpoint at the finest stage) and its location \\
        $\mathbf f_q^{(l)}$, $\mathbf z_q^{(l)}$ & frozen feature and inherited steering state of query $q$ \\
        $\mathbf u_q$, $d_z$ & query input $\phi_f(\operatorname{LN}(\mathbf f_q))+\mathbf z_q$, steering width \\
        $\phi_f$, $\operatorname{LN}$ & projection to width $d_z$, layer normalization \\
        $\mathbf T^{(l)}$, $L$ & instruction tokens of stage $l$ and their number \\
        $\mathbf V^{(l)}$, $M$, $\mathbf p_j$ & visual-prompt tokens, their number, centroid of prompt $j$ \\
        $\mathbf J^{(l)}$ & context $[\mathbf V^{(l)};\mathbf T^{(l)}]$, indexed by $j$ \\
        $H_a$, $h$, $d_h$ & steering heads, head index, head width \\
        $e_{qj}^h$ & compatibility of query $q$ with context token $j$ in head $h$ \\
        $\mathbf W_Q^h$, $\mathbf W_K^h$ & query and key projections of head $h$ \\
        $\mathbf W_V^h$, $\mathbf W_O$ & value projection of head $h$, output projection \\
        $\mathbf R(\cdot)$, $\mathbf R_j$ & 3D rotary embedding, key rotation ($\mathbf R(\mathbf p_j)$ for visual keys, identity $\mathbf I$ for text keys) \\
        $\Delta\mathbf z_q$, $\hat{\mathbf z}_q$, $\hat{\mathbf u}_q$ & state update, updated state, updated query input \\
        $g_l=\tanh(\gamma_l)$ & stage gate of the residual update \\
        $\hat e_{sj}^h$ & finest-stage compatibility recomputed from $\hat{\mathbf u}_s$ \\
        $\pi_s$, $\beta$, $\epsilon$ & objectness prior $\propto\max(o_s,\epsilon)^\beta$, its strength, floor \\
        $\eta$ & temperature of the posterior $B_{sj}^h$ \\
        $B_{sj}^h$ & posterior over superpoints for context token $j$ in head $h$ \\
        $\lambda_v$ & total weight of the visual-prompt tokens in $\psi_s$ \\
        $\psi_s$, $\boldsymbol\psi$ & superpoint relevance, summing to one over superpoints \\
        \bottomrule
    \end{tabular}
    \end{minipage}\hfill
    \begin{minipage}[t]{.495\textwidth}
    \begin{tabular}[t]{@{\hspace{3pt}}l p{.72\linewidth}}
        \toprule
        \textbf{Symbol} & \textbf{Meaning} \\
        \midrule
        \notegroup{Fovea token allocation}
        $w_s$, $\lambda_t$ & allocation weight $\propto\pi_s^{1-\lambda_t}(\psi_s+\epsilon)^{\lambda_t}$, warm-up exponent (0 to 1) \\
        $\rho$ & coverage share of the allocation mass (0.5) \\
        $\mu_s$ & allocation mass of superpoint $s$ \\
        $\mathcal C_k$ & group of superpoints forming scene token $k$ \\
        $\Gamma_{ks}$, $\boldsymbol\Gamma$ & pooling weight of superpoint $s$ in token $k$ \\
        $\tilde{\mathbf h}_k$ & pooled feature of token $k$ \\
        $\mathbb I[\cdot]$ & indicator function \\
        \notegroup{Grounding allocation and token use}
        $a$, $\mathcal T_a$ & annotated object, its support (superpoints mostly on it) \\
        $\mathcal T$, $\mathcal A$ & union of the supports, objects with support \\
        $\tau_k$, $\boldsymbol\tau$ & target share of token $k$ \\
        $\nu_s$, $\boldsymbol\nu$ & relevance target, equal mass per object \\
        $\boldsymbol\psi^{(l)}$ & relevance of stage $l<D$, mapped to superpoints \\
        $\mathcal L_{\mathrm{grd}}$ & relevance grounding \\
        $\mathcal Y$, $t$ & positions predicting response tokens, position index \\
        $\alpha_{t,k}^h$, $H$ & LLM attention from $t$ to scene token $k$ in head $h$, LLM heads \\
        $r_k$, $\mathbf r$ & LLM attention over scene tokens, normalized \\
        $\mathcal L_{\mathrm{attn}}$ & attention grounding \\
        $\mathcal L_{\mathrm{text}}$, $\mathcal L_{\mathrm{mask}}$ & response cross-entropy, inherited mask loss \\
        $\delta_m$, $\delta_o$ & per-sample flags for mask and object grounding \\
        $\lambda_g$, $\lambda_a$ & weights of the grounding losses (1, 0.05) \\
        \notegroup{Experiments}
        w/o allocation & \ourmethod{} with objectness top-$K$, as in 3D-LLaVA, and $\mathcal L_{\mathrm{attn}}$ \\
        top-$K$ & the $K$ superpoints with the highest $o_s$ (objectness) or $\psi_s$ (relevance), one token each \\
        $N_{\mathrm{obj}}$ & annotated objects of a scene without walls, floors, ceilings \\
        C, B-4, M, R & CIDEr, BLEU-4, METEOR, ROUGE-L \\
        EM, EM-R & exact match, refined exact match \\
        NDTok3D & NDTokenizer3D~\cite{tang2026scenes} \\
        $^\dagger$ & 3D-LLaVA reproduced by us without retraining \\
        \bottomrule
    \end{tabular}
    \end{minipage}
\end{table*}

\Cref{tab:supp_notation} summarizes the notation used in the main paper.

\subsection{Hierarchical steering}
\label{sec:supp_steering}

\mypara{Superpoints and frozen modules.}
Superpoints are obtained from the graph-based mesh over-segmentation released with ScanNet~\cite{dai2017scannet}, as preprocessed by 3D-LLaVA~\cite{deng20253dllava}. Because they are fixed per scan, every instruction operates on the same $S$ superpoints. The OST feature $\mathbf h_s$  (see 3D-LLaVA~\cite{deng20253dllava}) denotes the final-layer state of superpoint $s$, and its objectness score $o_s$ is the maximum class probability excluding the no-object class (the score used by 3D-LLaVA to rank superpoints). The OST input of a superpoint averages, over its points, their U-Net features plus a two-layer MLP encoding of their coordinates, so $\mathbf h_s$ already encodes position and the scene tokens need no positional encoding. For segmentation, the segmentation-query layer projects the hidden state of the \texttt{[SEG]} token. The frozen mask decoder then uses this projected representation to query all $S$ superpoint features (forming the superpoint memory) and predicts one mask logit per superpoint. Finally, each point inherits the mask prediction of its assigned superpoint. The frozen normalization statistics are the running means and variances of the 3D encoder's batch-normalization layers. Training also uses them instead of statistics of the current batch.

\mypara{Correspondence across spatial scales.}
Each point belongs to one voxel at each decoder stage and to one
superpoint. \suppnew{Each voxel inherits the steering state of its parent voxel, the
voxel of the next coarser stage that contains it.} States at the coarsest stage, or at a voxel
without a corresponding parent, are initialized to zero. At the
finest stage, point-count-weighted pooling turns voxel features and inherited states into superpoint queries. A voxel's
weight within a superpoint is proportional to the number of that
superpoint's points assigned to the voxel. This correspondence lets
coarse steering information reach the superpoint queries that yield
the final relevance.

\mypara{Spatial encoding.}
Both voxel and finest-stage superpoint queries employ the spatial attention of the steering stream. Given head width $d_h$, the 3D rotary embedding allocates the $d_h/2$ pairs of feature dimensions across the three coordinate axes, where pair $m$ uses axis $\kappa(m)=m\bmod 3$ and is rotated by the angle
\begin{equation}
    \theta_m(\mathbf c)=c_{\kappa(m)}\,
    b^{-\lfloor m/3\rfloor/P_{\kappa(m)}},
\end{equation}
where $\mathbf c$ is the location in meters in the scene-centered frame, $b=10^4$,
and $P_\kappa$ is the number of pairs assigned to axis $\kappa$. This
frame places the midpoint of the scene's $x$ and $y$ ranges at the
origin and its lowest point at $z=0$, so $z$ approximates the height
above the floor. With $d_h=32$,
the three axes receive 6, 5, and 5 pairs, respectively.

\mypara{Attention and state update.}
Each head $h$ maps the query input $\mathbf u_q$ with $\mathbf W_Q^h$
and every context token $\mathbf J_j$ with $\mathbf W_K^h$ and
$\mathbf W_V^h$ to width $d_h$. The 3D rotary embedding
$\mathbf R(\cdot)$~\cite{su2021roformer} rotates the query at
$\mathbf c_q$ and each visual-prompt key at its centroid,
$\mathbf R_j=\mathbf R(\mathbf p_j)$. Since
$\mathbf R(\mathbf c_q)^{\!\top}\mathbf R(\mathbf p_j)
=\mathbf R(\mathbf p_j-\mathbf c_q)$, the compatibility
\supprev{$e_{qj}^{h}$ of a visual-prompt key depends on position through the offset
$\mathbf p_j-\mathbf c_q$, in addition to the query and key features.} Text keys remain unrotated,
$\mathbf R_j=\mathbf I$, so the compatibility with the instruction
retains the query's position in the scene-centered frame.
Suppressing stage indices, the attention output and residual updates
are
\begin{equation*}
\begin{aligned}
    \Delta\mathbf z_q
    &=\mathbf W_O\operatorname{Concat}_{h=1}^{H_a}
      \Bigl[\sum_j\operatorname{softmax}_j(e_{qj}^{h})\,\mathbf W_V^h\mathbf J_j\Bigr],\\
    \hat{\mathbf z}_q&=\mathbf z_q+g_l\Delta\mathbf z_q,\qquad
    \hat{\mathbf u}_q=\phi_f(\operatorname{LN}(\mathbf f_q))+\hat{\mathbf z}_q.
\end{aligned}
\end{equation*}
The gate is $g_l=\tanh(\gamma_l)$. We initialize $\mathbf W_O=\mathbf 0$ and
$\gamma_l=\ln 2$, yielding a zero state update at initialization
while allowing the output projection to learn. Updated states pass to finer stages, and updated finest-stage queries supply the superpoint
relevance $\psi_s$. \suppnew{A coarser stage computes $\boldsymbol\psi^{(l)}$ from its updated voxel queries with its own projections and the same $\eta$ and $\lambda_v$.}

\subsection{Token construction}
\label{sec:supp_tokenization}

\mypara{Whole-superpoint Hilbert merging.}
\Cref{alg:merge} gives the full procedure.
\suppnew{Merging works on the Hilbert order, which sorts superpoints by
the Hilbert codes~\cite{wu2024ptv3,mei2026fase3d} of their centroids.
\suppnew{Points are quantized to the 2\,cm voxel grid of the 3D encoder, whose origin is the minimum corner of the scene. A superpoint's centroid is the mean grid coordinate of its points, rounded to the nearest cell, and its code is the position of this cell along a
3D Hilbert curve~\cite{wu2024ptv3,mei2026fase3d} over $2^{16}$ cells per axis}, which passes through
every cell once and moves only between adjacent cells. \suppnew{Superpoints with equal codes keep their index order.} Neighbors in
the Hilbert order are therefore mostly close in space, and merging
joins only groups adjacent in this order.} A priority queue holds the adjacent
pairs, ranked by combined allocation mass. Each merge joins the pair
with the smallest combined mass and adds the pairs that the new group
forms with its two neighbors. \suppnew{With lazy deletion, a pair is
skipped when it reaches the front of the queue if one of its groups
has already been merged.}
For $S\geq K$, sorting and the $S-K$ merges take $O(S\log S)$
time. Since the masses sum to one, the mean group
mass is $1/K$. Merging never splits a superpoint, so a superpoint whose
mass exceeds $1/K$ yields a group heavier than this mean, and group
masses are therefore only roughly equal.

\begin{algorithm}[t]
\caption{Whole-superpoint Hilbert merging}
\label{alg:merge}
\footnotesize
\begin{algorithmic}[1]
\Require superpoints $s=1..S$ with features $\mathbf h_s$, masses $\mu_s$, centroids $\mathbf c_s$, and budget $K$
\State sort superpoints by the Hilbert codes of their centroids $\mathbf c_s$, then initialize one group of mass $\bar\mu_s=\mu_s$ per superpoint
\If{$S\le K$} \Return one token per superpoint, zeros for the remaining $K-S$ slots \EndIf
\State add every adjacent pair $(i,i{+}1)$ to a priority queue, ranked by $\bar\mu_i+\bar\mu_{i+1}$
\While{more than $K$ groups remain}
    \State take the pair with the smallest combined mass, skipping pairs with an already merged group
    \State merge them, $\bar\mu\leftarrow\bar\mu_i+\bar\mu_{i+1}$, and add the new adjacent pairs
\EndWhile
\State \Return $\tilde{\mathbf h}_k=\sum_{s\in\mathcal C_k}\mu_s\mathbf h_s/\sum_{s\in\mathcal C_k}\mu_s$ for each group $\mathcal C_k$
\end{algorithmic}
\end{algorithm}

\mypara{Spatial locality of groups.}
We measure group connectivity of \ourmethod{} on the
first 476 descriptions of the ScanRefer validation split, connecting superpoints
whose points lie in the same or neighboring 5\,cm voxels. On average,
the largest connected part of a multi-superpoint group holds 79\% of
its points (median 84\%), compared with 37\% when the same group sizes
are filled in a random superpoint order. The Hilbert order promotes
locality without requiring each group to be spatially connected.

\mypara{Pooling and gradients.}
\supprev{The partition is treated as constant (stop-gradient), while mass-weighted pooling remains differentiable with respect
to the features and masses within each group. \suppnew{Assigning each point of superpoint $s$ the feature $\mathbf h_s$ and
mass $\mu_s/n_s$ makes point-level pooling equivalent to
the mass-weighted mean over superpoints.}} A singleton group, which
holds one superpoint, has pooling weight 1 whatever its mass, so
task losses reach the steering stream only through larger groups. The pooling weights $\boldsymbol\Gamma$
map annotations to
scene tokens for attention grounding.

\mypara{Scenes smaller than the token budget.}
When $S<K$, each superpoint forms a single token, and the remaining pooled feature slots are zero-padded\supprev{\suppnew{. The two-layer projector maps these zero inputs to the same learned vector, and LLM attention does not mask these slots}}. Across the 1,613 ScanNet scans, only two fall below the default budget of $K=128$, containing 90 and 114 superpoints, respectively.

\subsection{Grounding targets and supervision}
\label{sec:supp_grounding}

An object's support contains superpoints with a majority of points
assigned to its instance label. We discard objects with empty
support, which are rare: all 2,068 objects referred to in the
ScanRefer validation split have at least one supporting superpoint.
Only referred or answer objects have relevance targets. Anchors,
the other objects a description names to locate its target (the
bookshelf in ``the desk next to the bookshelf''), and distractors,
other objects of the target's class, have none.
Relevance grounding gives each supported object equal mass, whereas
attention grounding uses the union $\mathcal T$ of their supports,
weighted by the current pooling weights. The targets pass no gradient
to these weights.

Whole-superpoint Hilbert merging retains every supported superpoint in a token.
Consequently, the attention target $\boldsymbol\tau$ is nonzero whenever
$\mathcal T$ is nonempty. If no annotated object has support, both
grounding losses skip the sample while its applicable response and
mask losses remain active. SQA3D supplies response supervision alone, whereas ScanQA grounding uses the annotated answer objects of each question.

\mypara{LLM attention rows.}
\supprev{Because FlashAttention does not materialize attention weights, we recompute the causal softmax rows of the middle LLM layer in FP32 at positions $t\in\mathcal Y$ that predict response tokens. We use the layer's queries and keys after applying rotary embeddings. Averaging the scene-token entries over heads and response positions, then renormalizing across the $K$ scene tokens, yields $\mathbf r$ for $\mathcal L_{\mathrm{attn}}$. \suppnew{Gradients flow through these rows into the layer's query and key projections and, via the scene tokens' hidden states, into earlier LLM layers, the projector, and the within-group pooling weights. The target $\boldsymbol\tau$ and the discrete partition remain detached.}}

\section{Implementation and evaluation protocol}
\label{sec:supp_impl}

\supprev{This section specifies the architecture, training recipe, and evaluation protocols used in the main comparisons.}

\subsection{Architecture and language backbones}
\label{sec:supp_architecture}

\mypara{Vicuna configuration.}
The steering stream reads the frozen sparse U-Net decoder after the
first residual block at each of its four stages. Queries are voxels
at the coarser stages and pooled superpoints at the finest stage.
\suppnew{The LLM projector, a two-layer GELU MLP as in 3D-LLaVA, starts from the image projector of LLaVA-1.5. All Vicuna models we train, including \agbaseline{}, start from LLaVA-1.5 and the pretrained 3D modules of 3D-LLaVA, never from its finetuned weights. LoRA adapters and the steering stream start from scratch.} A frozen T5-small encoder~\cite{raffel2020t5} processes only the
instruction, truncated to 128 tokens. The instruction includes the
task template, such as \textit{``Answer the question using a single word or
phrase.''} for SQA3D. Each stage uses a two-layer text
connector. The visual prompt uses a linear connector. For a visual
prompt given as a point, the U-Net features of the three nearest
voxels are interpolated by inverse distance. For a region, features
are averaged over its points.
Attention and relevance computations use FP32, and stage attention
is evaluated in chunks of 2,048 queries. \Cref{tab:supp_arch} lists
all dimensions and settings.

\begin{table}[t]
    \centering
    \caption{\textit{Implementation settings with Vicuna1.5-7B.}
    We use zero-based layer indices throughout. LR: learning rate.
    ZeRO-1: DeepSpeed optimizer-state sharding (stage 1).}
    \label{tab:supp_arch}
    \vspace{-2mm}
    \footnotesize
    \setlength{\tabcolsep}{4pt}
    \renewcommand{\arraystretch}{1.08}
    {%
    \begin{tabular}{ll}
        \toprule
        \textbf{Setting} & \textbf{Value} \\
        \midrule
        \rowcolor{perfgroup}
        \multicolumn{2}{l}{\textit{Steering stream}} \\
        Decoder stages read & 4 (16, 8, 4, 2\,cm voxels) \\
        Query units & voxels (coarser), superpoints (finest) \\
        State width $d_z$, heads $H_a$ & 128, 4 \\
        Text encoder & T5-small, frozen, $\leq$128 tokens \\
        3D rotary embedding base & $10^4$ \\
        Gate / output init. & $\gamma_l=\ln 2$ / $\mathbf W_O=\mathbf 0$ \\
        Posterior $\eta$, $\lambda_v$, $\beta$, $\epsilon$ & 1, 0.5, 1, $10^{-6}$ \\
        \rowcolor{perfgroup}
        \multicolumn{2}{l}{\textit{Fovea token allocation}} \\
        Coverage $\rho$ & 0.5 \\
        Scene tokens $K$ & 128 \\
        Hilbert codes & 2\,cm voxel grid, 16 bits per axis \\
        Allocation warm-up ($\lambda_t$: 0 to 1) & first 33\% of steps \\
        \rowcolor{perfgroup}
        \multicolumn{2}{l}{\textit{Grounding}} \\
        Relevance grounding $\lambda_g$ & 1 \\
        Attention grounding $\lambda_a$, layer & 0.05, 16 of 32 \\
        \rowcolor{perfgroup}
        \multicolumn{2}{l}{\textit{Optimization}} \\
        LoRA rank / $\alpha$ & 32 / 64 \\
        Optimizer / weight decay & AdamW / 0 \\
        LR: LoRA and projectors & $2{\times}10^{-4}$ \\
        LR: steering / gates & $10^{-3}$ / $10^{-2}$ \\
        LR schedule & cosine, 3\% warm-up \\
        Batch & 128 (2 per GPU, 8 GPUs, 8 accum.) \\
        Steps & 2,352 (one epoch) \\
        Precision / sharding & bf16 / ZeRO-1 \\
        Gradient clipping & 1.0 \\
        \bottomrule
    \end{tabular}}
\end{table}

\mypara{Qwen configuration.}
\supprev{The matched comparison with 3D-LLaVA uses its language backbone, Vicuna1.5-7B.
The Qwen3.5-9B variant tests the method with a second backbone. It uses\suppnew{ only the language decoder of Qwen3.5-9B} while retaining
the pretrained 3D modules.} Its $1024$-to-$4096$ LLM projector is
randomly initialized and trained jointly, without a separate alignment
stage. Only every fourth decoder layer of Qwen3.5 uses softmax
attention. \supprev{The others are linear-attention layers,
which do not expose the softmax attention rows used by our loss.} Attention grounding
therefore uses layer 15 (zero-based) \suppnew{of its 32 layers}, a softmax-attention layer
near the decoder's middle. All other settings match those of Vicuna.

\subsection{Training mixture and optimization}
\label{sec:supp_optimization}

\mypara{Joint training.}
All models we train use the joint instruction mixture in \cref{tab:supp_data} and a shared optimization schedule based on 3D-LLaVA~\cite{deng20253dllava}.
We train for one epoch on 301,068 examples (with ScanRefer examples repeated three times in the mixture) using a batch size of 128 and rank-32 LoRA~\cite{hu2022lora} \suppnew{adapters on every linear layer of the LLM}, requiring approximately six hours on eight H20 GPUs.
Throughout training, the pretrained 3D encoder (sparse U-Net and OST), mask decoder, and T5-small encoder remain frozen.
Input preprocessing follows the 3D-LLaVA pipeline with a 2\,cm voxel size.
\suppnew{For data augmentation, all tasks drop 20\% of points in half of the samples and apply a rotation about the vertical axis ($\pm180^\circ$ for segmentation, $\pm5^\circ$ otherwise), scaling by 0.8--1.2, and a translation with 0.1\,m standard deviation per axis. Segmentation and captioning additionally flip each horizontal axis with probability 0.5, and segmentation further applies elastic point distortion. The scene-centered frame is set after augmentation.}

\begin{table}[t]
    \centering
    \caption{\textit{Training mixture for one epoch.}}
    \label{tab:supp_data}
    \vspace{-2mm}
    \footnotesize
    \setlength{\tabcolsep}{6pt}
    \begin{tabular}{llr}
        \toprule
        \textbf{Task} & \textbf{Source} & \textbf{Samples} \\
        \midrule
        & Scan2Cap & 36,665 \\
        \multirow{-2}{*}{\textcolor{perfcap}{\textbf{Dense captioning}}} & Nr3D & 28,716 \\
        \midrule
        & ScanQA & 26,515 \\
        \multirow{-2}{*}{\textcolor{perfqa}{\textbf{Question answering}}} & SQA3D (situated) & 26,623 \\
        \midrule
        & ScanRefer ($\times$3) & 109,995 \\
        \textcolor{perfseg}{\textbf{Referring segmentation}} & Multi3DRefer & 43,838 \\
        & Nr3D & 28,716 \\
        \midrule
        \rowcolor{perfgroup}
        \textit{Total} & & 301,068 \\
        \bottomrule
    \end{tabular}
\end{table}

\mypara{Allocation warm-up.}
The exponent $\lambda_t$ of the allocation weights $w_s$ rises
linearly from 0 to 1 over the first third of training and
stays 1 afterwards, including at inference\suppfix{, so the objectness prior then enters the allocation only once, through the relevance $\psi_s$}.

\mypara{Task and grounding objectives.}
The response and grounding losses follow the main paper, with $\lambda_g=1$ and $\lambda_a=0.05$. \suppnew{The mask flag $\delta_m$ is set for referring segmentation, and the object grounding flag $\delta_o$ for samples with annotated objects, \ie, referring segmentation, dense captioning, and ScanQA.} The inherited mask loss $\mathcal L_{\mathrm{mask}}$ retains
3D-LLaVA's binary cross-entropy and Dice terms, \suppnew{each weighted
0.1,} on both final and intermediate predictions. \suppnew{As in 3D-LLaVA's code, its mask-score term is inactive.} All models we train use two
samples per GPU and the same gradient-accumulation setting, since the
inherited Dice loss depends on the number of masks on each GPU.
This keeps the loss comparable across these models.

\mypara{Trained variants.}
\agbaseline{} has no steering stream and hence no relevance grounding.
It keeps the $K$ superpoints with the highest $o_s$, one token each,
ordered by objectness as in 3D-LLaVA. Its attention target is
$\tau_k=1$ for a kept target superpoint and $0$ otherwise, and samples
whose target superpoints are all dropped skip
$\mathcal L_{\mathrm{attn}}$. \suppnew{Ordering these tokens by their Hilbert codes instead, as in \ourmethod{}, changes its ScanRefer mIoU by at most 0.2 points at $K=128$ and $K=16$ on 1,000 descriptions. For \cref{fig:grounding_main}\subref{fig:grounding_main_losses}, \agbaseline{} is also trained without $\mathcal L_{\mathrm{attn}}$.} \ourmethod{} w/o
$\mathcal L_{\mathrm{grd}}$ and w/o $\mathcal L_{\mathrm{attn}}$ set
$\lambda_g=0$ or $\lambda_a=0$ and keep all other settings. Without
$\mathcal L_{\mathrm{grd}}$, the steering stream receives gradients
only through the pooling weights in $\boldsymbol\Gamma$.

\subsection{Task inputs, decoding, and scoring}
\label{sec:supp_evaluation}

\mypara{Inputs and evaluation splits.}
Question answering and referring segmentation receive the scene and
instruction. Dense captioning additionally receives a
Mask3D~\cite{schult2023mask3d} proposal as a visual prompt. Its region
consists of the superpoints with more than 45\% of their points inside
the proposal. The steering stream pools U-Net features over this
region, and the LLM receives the visual-prompt token inherited from 3D-LLaVA, pooled
from the OST features of the same superpoints, in place of a
placeholder in the instruction\suppnew{, after the scene tokens}. \suppnew{In training, the region comes from the annotated object mask instead.}
We evaluate SQA3D on its test split and the other five benchmarks on
their respective validation splits.

\mypara{Decoding.}
Question answering and captioning use five-beam search with at most
64 generated tokens. \suppnew{Referring segmentation uses greedy decoding to produce
the mask query. Captioning and Multi3DRefer also block repeated trigrams.} All evaluated models share these settings.

\mypara{Question answering and segmentation.}
ScanQA predictions are compared with all reference answers using
exact match (EM), refined exact match (EM-R), and caption metrics.
SQA3D reports EM and EM-R. As in LEO~\cite{huang2023leo}, predictions
and references are first normalized (lowercasing, removing punctuation
and articles, spelling out numbers, and fixing common typos). \supprev{EM counts
a prediction as correct when it equals a reference answer. EM-R also accepts a prediction that
contains a reference answer or is contained in one, ignoring spaces.}
For referring segmentation, we report
mean mask intersection over union (mIoU) and Acc@0.25/0.5, the
percentage of descriptions whose mask IoU reaches each
threshold.

\mypara{Dense captioning.}
We report CIDEr (C), BLEU-4 (B-4), METEOR (M), and ROUGE-L (R).
Each annotated object receives its highest-overlap Mask3D proposal as
a visual prompt. Its generated caption is retained only if the
proposal's box IoU reaches the evaluation threshold. Otherwise, or when no proposal is available, the prediction is empty. Main results
use a box IoU threshold of 0.5, and Scan2Cap is also reported at 0.25. As in 3D-LLaVA's scorer, captions and
references are wrapped in start and end tokens (\texttt{sos}, \texttt{eos}). Nr3D uses LL3DA's processed
references~\cite{chen2024ll3da} with 3D-LLaVA's prompt, and references
are truncated to their first 30 tokens.

\mypara{Compared methods.}
In the main tables, NDTok3D abbreviates
NDTokenizer3D~\cite{tang2026scenes}. Task-finetuned rows report
models finetuned for individual tasks, whereas jointly trained rows,
including ours, use one model for all benchmarks. \suppnew{In the main comparison tables, scores of other
methods are taken from their papers except for the reproduced 3D-LLaVA results marked $^\dagger$.}

\mypara{Reproduced 3D-LLaVA.}
3D-LLaVA reports no Nr3D captioning and \supphundred{no results at token budgets other than its own 100}, so we reproduce it with our evaluation code. \suppfix{Its released training data include Nr3D captions.} \suppnew{The main-paper 3D-LLaVA results marked $^\dagger$ come from this reproduction.} \supphundred{With 100 tokens}, the reproduced model reaches 46.9 ScanRefer and 52.0 Multi3DRefer mIoU. The main comparison tables use its reported scores wherever they are available.

\begin{table}[t]
    \centering
    \caption{\textit{Training budget with Vicuna1.5-7B.} A variant of \ourmethod{}, trained and evaluated with either
    \supphundred{100 tokens (T100)} or 128 tokens (T128). $\Delta$: T100 minus T128, with its paired 95\% confidence interval (CI).}
    \label{tab:supp_train_budget}
    \vspace{-2mm}
    \begingroup
    \footnotesize
    \setlength{\tabcolsep}{6pt}
    \renewcommand{\arraystretch}{1.0}
    \begin{tabular}{llrl}
        \toprule
        \textbf{Benchmark} & \textbf{Metric} & \supphundred{\textbf{$\boldsymbol\Delta$ (T100$\,-\,$T128)}} & \textbf{95\% CI} \\
        \midrule
        \textcolor{perfqa}{\textbf{ScanQA}} & CIDEr & $+0.93$ & $[-1.10,+2.97]$ \\
        & EM & $+0.26$ & $[-0.48,+0.99]$ \\
        \textcolor{perfqa}{\textbf{SQA3D}} & EM & $-0.91$ & $[-1.98,+0.16]$ \\
        \textcolor{perfseg}{\textbf{ScanRefer}} & mIoU & $-0.04$ & $[-0.48,+0.40]$ \\
        \textcolor{perfseg}{\textbf{Multi3DRefer}} & mIoU & $+0.19$ & $[-0.22,+0.59]$ \\
        \textcolor{perfcap}{\textbf{Scan2Cap}} & CIDEr & $-0.79$ & $[-2.54,+0.96]$ \\
        \textcolor{perfcap}{\textbf{Nr3D}} & CIDEr & $+0.27$ & $[-2.16,+2.70]$ \\
        \bottomrule
    \end{tabular}
    \endgroup
\end{table}

\mypara{Token budgets.}
Budget sweeps vary only the inference budget, which for objectness-based models sets how many of the most object-like superpoints are kept as tokens.
All models in \cref{tab:ablation}, including the Vicuna and Qwen \agbaseline{}, and the models of the tiled scenes are trained with $K=128$.
\supphundred{The reported 3D-LLaVA scores in the main comparison tables use its 100 tokens.}
Evaluating the reproduced 3D-LLaVA with 128 tokens, which adds its next 28 most object-like superpoints, raises its ScanRefer mIoU by 0.1 and changes its other scores by $+0.2$ ScanQA CIDEr, $+0.2$ ScanQA EM, $+0.1$ SQA3D EM, $+0.1$ Multi3DRefer mIoU, $0.0$ Scan2Cap CIDEr, and $-0.6$ Nr3D CIDEr\suppfix{, before rounding}.
More tokens raise no 3D-LLaVA score by more than 0.2 points, so the budget difference does not explain the comparisons in the main tables.
\supphundred{Conversely, training a variant of \ourmethod{} with 100 instead of 128 tokens changes no metric significantly (\cref{tab:supp_train_budget}).}

\subsection{Paired statistical comparisons}
\label{sec:supp_statistics}

In each paired comparison, both models share the evaluation
code, hardware, Mask3D proposals, and instructions. We compute paired
differences on matched examples: EM per question, IoU per
description, and CIDEr per object with fixed references.
We report the mean difference and a 95\% confidence interval \suppnew{(CI)} of
$\pm1.96$ standard errors. A difference is significant if its
interval excludes zero. \suppnew{Differences are computed before rounding.}

\section{Additional quantitative results}
\label{sec:supp_results}

\subsection{Complete benchmark metrics}
\label{sec:supp_complete_metrics}

\begin{table}[t]
    \centering
    \caption{\textit{Segmentation and captioning metrics of \ourmethod{} with Vicuna1.5-7B at $K=128$.}
    Captioning thresholds are box IoU.}
    \label{tab:supp_seg_cap}
    \vspace{-2mm}
    \begingroup
    \footnotesize
    \setlength{\tabcolsep}{4pt}
    \renewcommand{\arraystretch}{1.0}
    \begin{tabular}{lcccc}
        \toprule
        \rowcolor{perfgroup}
        \multicolumn{5}{l}{\textcolor{perfseg}{\textbf{Referring segmentation}}} \\
        & mIoU & Acc@0.25 & Acc@0.5 & \\
        ScanRefer & 48.7 & 65.4 & 50.2 & \\
        Multi3DRefer & 52.7 & 70.9 & 53.6 & \\
        \midrule
        \rowcolor{perfgroup}
        \multicolumn{5}{l}{\textcolor{perfcap}{\textbf{Dense captioning}}} \\
        & BLEU-4 & METEOR & ROUGE-L & CIDEr \\
        Scan2Cap@0.25 & 40.3 & 28.4 & 60.6 & 84.8 \\
        Scan2Cap@0.5 & 37.9 & 27.4 & 58.1 & 79.5 \\
        Nr3D@0.5 & 35.4 & 29.5 & 62.7 & 74.1 \\
        \bottomrule
    \end{tabular}
    \endgroup
\end{table}

\begin{table}[t]
    \centering
    \caption{\textit{Question answering metrics of \ourmethod{} with Vicuna1.5-7B at $K=128$.}
    B-1: BLEU-1. What to Other: EM for the six question types annotated in SQA3D.}
    \label{tab:supp_qa}
    \vspace{-2mm}
    \begingroup
    \footnotesize
    \setlength{\tabcolsep}{4pt}
    \renewcommand{\arraystretch}{1.0}
    \begin{tabular}{cccccccc}
        \toprule
        \rowcolor{perfgroup}
        \multicolumn{8}{l}{\textcolor{perfqa}{\textbf{ScanQA}}} \\
        EM & EM-R & B-1 & B-4 & M & R & C & \\
        27.2 & 43.3 & 46.2 & 16.2 & 19.1 & 45.3 & 96.5 & \\
        \midrule
        \rowcolor{perfgroup}
        \multicolumn{8}{l}{\textcolor{perfqa}{\textbf{SQA3D}}} \\
        EM & EM-R & What & Is & How & Can & Which & Other \\
        54.9 & 57.5 & 46.6 & 67.3 & 50.5 & 70.4 & 49.9 & 54.8 \\
        \bottomrule
    \end{tabular}
    \endgroup
\end{table}

\supprev{\Cref{tab:supp_seg_cap,tab:supp_qa} give additional metrics for the Vicuna \ourmethod{} model at $K=128$: segmentation accuracy at IoU 0.25 and 0.5, Scan2Cap captioning at box IoU 0.25 and 0.5, Nr3D captioning at box IoU 0.5, and EM accuracy for each of the SQA3D question types.}

\begin{table}[t]
    \centering
    \caption{\suppfix{\textit{\ourmethod{} versus the reproduced 3D-LLaVA.} 3D-LLaVA$^\dagger$: reproduced by us.
    Both use 128 tokens for a fair comparison. $\Delta$: \ourmethod{} minus 3D-LLaVA$^\dagger$, from the shown scores. Captioning: CIDEr at box IoU 0.5.}}
    \label{tab:supp_repro}
    \vspace{-2mm}
    \begingroup
    \footnotesize
    \setlength{\tabcolsep}{1.9pt}
    \renewcommand{\arraystretch}{1.0}
    \begin{tabular}{llccccc}
        \toprule
        & & & \multicolumn{2}{c}{\textbf{Vicuna1.5-7B}} & \multicolumn{2}{c}{\textbf{Qwen3.5-9B}} \\
        \cmidrule(lr){4-5} \cmidrule(l){6-7}
        \textbf{Benchmark} & & \textbf{3D-LLaVA}$^\dagger$ & \textbf{\ourmethod{}} & \textbf{$\boldsymbol\Delta$} & \textbf{\ourmethod{}} & \textbf{$\boldsymbol\Delta$} \\
        \midrule
        \textcolor{perfqa}{\textbf{ScanQA}} & CIDEr & 95.5 & 96.5 & $+1.0$ & 99.3 & $+3.8$ \\
        & EM & 27.0 & 27.2 & $+0.2$ & 27.4 & $+0.4$ \\
        \textcolor{perfqa}{\textbf{SQA3D}} & EM & 55.2 & 54.9 & $-0.3$ & 56.7 & $+1.5$ \\
        \textcolor{perfseg}{\textbf{ScanRefer}} & mIoU & 47.0 & 48.7 & $+1.7$ & 49.6 & $+2.6$ \\
        \textcolor{perfseg}{\textbf{Multi3DRefer}} & mIoU & 52.0 & 52.7 & $+0.7$ & 53.4 & $+1.4$ \\
        \textcolor{perfcap}{\textbf{Scan2Cap}} & CIDEr & 79.2 & 79.5 & $+0.3$ & 81.6 & $+2.4$ \\
        \textcolor{perfcap}{\textbf{Nr3D}} & CIDEr & 69.5 & 74.1 & $+4.6$ & 81.2 & $+11.7$ \\
        \bottomrule
    \end{tabular}
    \endgroup
\end{table}

\suppfix{\Cref{tab:supp_repro} compares \ourmethod{} with the reproduced 3D-LLaVA on all seven metrics with 128 tokens for a fair comparison. Our reproduced model already exceeds the segmentation scores reported by 3D-LLaVA (47.0 vs 43.3 ScanRefer and 52.0 vs 42.7 Multi3DRefer mIoU), and with its own 100 tokens these scores change by at most 0.1. Its Multi3DRefer mIoU also depends on how descriptions without a target are scored, and it falls to 46.4 when every such description receives IoU 0. Against the reproduced model, the Vicuna \ourmethod{} leads on six of the seven metrics and trails by 0.3 SQA3D EM, and the Qwen \ourmethod{} leads on all seven. SQA3D provides no object annotations, so neither grounding objective applies to its questions, which train allocation only through the response loss.}

\subsection{Additional ablations}
\label{sec:supp_design}
\begin{table}[t]
    \centering
    \caption{\textit{Design ablations with Vicuna1.5-7B at $K=128$.}
    ScanR./M3DR.: ScanRefer/Multi3DRefer.}
    \label{tab:supp_design}
    \vspace{-2mm}
    \begingroup
    \footnotesize
    \setlength{\tabcolsep}{2.4pt}
    \renewcommand{\arraystretch}{1.03}
    \begin{tabular}{lcccccc}
        \toprule
        & \multicolumn{2}{c}{\textcolor{perfqa}{\textbf{ScanQA}}} & \textcolor{perfqa}{\textbf{SQA3D}} & \textcolor{perfseg}{\textbf{ScanR.}} & \textcolor{perfseg}{\textbf{M3DR.}} & \textcolor{perfcap}{\textbf{Scan2Cap}} \\
        \cmidrule(lr){2-3} \cmidrule(lr){4-4} \cmidrule(lr){5-5} \cmidrule(lr){6-6} \cmidrule(l){7-7}
        \textbf{Variant} & CIDEr & EM & EM & \multicolumn{2}{c}{mIoU} & CIDEr \\
        \midrule
        \rowcolor{perfours}
        {\textbf{\ourmethod{}}} & 96.5 & 27.2 & 54.9 & 48.7 & 52.7 & 79.5 \\
        \rowcolor{perfgroup}
        \multicolumn{7}{l}{\textit{(a) Superpoint splitting (retrained)}} \\
        {Split superpoints} & 94.6 & 27.1 & 55.2 & 48.1 & 52.3 & 77.1 \\
        \midrule
        \rowcolor{perfgroup}
        \multicolumn{7}{l}{\textit{(b) Allocation at inference (same trained model)}} \\
        {$\rho=0$} & 96.2 & 26.9 & 54.5 & 47.2 & 51.6 & 79.6 \\
        {$\rho=0.25$} & 96.8 & 27.0 & 54.7 & 48.5 & 52.6 & 79.3 \\
        {$\rho=0.75$} & 95.4 & 26.9 & 54.7 & 48.6 & 52.8 & 79.9 \\
        {$\rho=1$} & 92.8 & 26.4 & 54.0 & 45.1 & 48.5 & 80.2 \\
        {$\beta=0$ (no prior)} & 96.3 & 27.1 & 54.8 & 48.2 & 52.6 & 79.5 \\
        \bottomrule
    \end{tabular}
    \endgroup
\end{table}

\supprev{\Cref{tab:supp_design} tests superpoint splitting, the coverage share, and the objectness prior. We also examine top-$K$ selection, instructions from other scenes, and oracle allocation. All use $K=128$ unless stated otherwise.}

\mypara{Whole-superpoint Hilbert merging.}
\supprev{We retrain the model with \suppnew{\textit{superpoint splitting}, which builds tokens from points rather than whole superpoints}. It lists points superpoint by superpoint in the same Hilbert order, then divides the sequence into $K$ segments of equal allocation mass. The $K-1$ boundaries can fall inside superpoints. \suppnew{A point crossed by a boundary contributes to both adjacent tokens in proportion to its mass on either side. Each token pools point features using their mass within the segment, normalized by the token mass $1/K$. These weights vary continuously with the allocation masses, allowing gradients to flow through the boundary positions.}}

\suppnew{Each point carries the 3D encoder feature that the OST averages over its superpoint.} \supprev{To account for partial superpoints, a zero-initialized linear layer projects the difference between each token's \suppnew{weighted mean of point features and the corresponding weighted mean of their superpoint averages, computed before the OST}, and adds this correction to the token. For whole superpoints, these means coincide and the correction vanishes. \suppnew{In \cref{tab:supp_design}(a),} whole-superpoint Hilbert merging}
leads by 0.6 ScanRefer mIoU, 0.4 Multi3DRefer mIoU, and 2.4 Scan2Cap
CIDEr points.

\mypara{Balancing relevance and coverage.}
Setting $\rho=0$ uses relevance alone and lowers
ScanRefer and Multi3DRefer mIoU by 1.5 and 1.1 points. Changing
$\rho$ from its training value of 0.5 to 0.25 or 0.75 changes
segmentation mIoU by at most 0.2 points. Setting $\rho=1$ uses point counts
alone and loses 3.6 and 4.2 points, so both extremes reduce the accuracy of segmentation.

\mypara{Objectness prior.}
The objectness prior contributes 0.5 ScanRefer mIoU points over
relevance without the prior ($\beta=0$\suppnew{, removed at inference}). The variant without the prior
also exceeds \agbaseline{} by 0.6 points, and \ourmethod{}
exceeds objectness top-$K$, which ranks superpoints by the prior
alone, by 1.6 points. The prior thus complements learned relevance
and whole-superpoint Hilbert merging rather than replacing them.

\begin{table}[t]
    \centering
    \caption{\textit{Top-$K$ selection versus merging with Vicuna1.5-7B.}
    Obj./Rel.: objectness/relevance top-$K$, applied at inference to the trained \ourmethod{}.
    $K$: inference tokens. $\Delta$: paired difference, in bold when its 95\% CI excludes zero\suppfix{, computed before rounding}.}
    \label{tab:supp_topk}
    \vspace{-2mm}
    \begingroup
    \footnotesize
    \setlength{\tabcolsep}{8pt}
    \renewcommand{\arraystretch}{1.0}
    \begin{tabular}{clrl}
        \toprule
        \textbf{$\boldsymbol{K}$} & \textbf{Comparison} & \textbf{$\boldsymbol\Delta$} & \textbf{95\% CI} \\
        \midrule
        \rowcolor{perfgroup}
        \multicolumn{4}{l}{\textcolor{perfseg}{\textbf{ScanRefer}} mIoU ($n=9{,}508$)} \\
        & Rel.$\,-\,$Obj. & $\mathbf{+1.0}$ & $[+0.6, +1.5]$ \\
        & \ourmethod{}$\,-\,$Rel. & $\mathbf{+0.6}$ & $[+0.2, +0.9]$ \\
        \multirow{-3}{*}{128} & \ourmethod{}$\,-\,$Obj. & $\mathbf{+1.6}$ & $[+1.2, +2.0]$ \\
        \cmidrule(lr){1-4}
        & Rel.$\,-\,$Obj. & $\mathbf{+4.1}$ & $[+3.5, +4.7]$ \\
        & \ourmethod{}$\,-\,$Rel. & $+0.2$ & $[-0.2, +0.6]$ \\
        \multirow{-3}{*}{16} & \ourmethod{}$\,-\,$Obj. & $\mathbf{+4.3}$ & $[+3.7, +4.9]$ \\
        \midrule
        \rowcolor{perfgroup}
        \multicolumn{4}{l}{\textcolor{perfseg}{\textbf{Multi3DRefer}} mIoU ($n=11{,}120$)} \\
        & Rel.$\,-\,$Obj. & $\mathbf{+0.6}$ & $[+0.2, +1.0]$ \\
        & \ourmethod{}$\,-\,$Rel. & $\mathbf{+1.3}$ & $[+1.1, +1.6]$ \\
        \multirow{-3}{*}{128} & \ourmethod{}$\,-\,$Obj. & $\mathbf{+1.9}$ & $[+1.6, +2.3]$ \\
        \cmidrule(lr){1-4}
        & Rel.$\,-\,$Obj. & $\mathbf{+3.8}$ & $[+3.2, +4.4]$ \\
        & \ourmethod{}$\,-\,$Rel. & $\mathbf{+1.6}$ & $[+1.2, +2.1]$ \\
        \multirow{-3}{*}{16} & \ourmethod{}$\,-\,$Obj. & $\mathbf{+5.4}$ & $[+4.8, +6.0]$ \\
        \midrule
        \rowcolor{perfgroup}
        \multicolumn{4}{l}{\textcolor{perfqa}{\textbf{ScanQA}} EM ($n=4{,}675$)} \\
        & Rel.$\,-\,$Obj. & $+0.2$ & $[-0.4, +0.9]$ \\
        & \ourmethod{}$\,-\,$Rel. & $\mathbf{+0.6}$ & $[+0.1, +1.1]$ \\
        \multirow{-3}{*}{128} & \ourmethod{}$\,-\,$Obj. & $\mathbf{+0.8}$ & $[+0.2, +1.5]$ \\
        \cmidrule(lr){1-4}
        & Rel.$\,-\,$Obj. & $-0.1$ & $[-1.0, +0.8]$ \\
        & \ourmethod{}$\,-\,$Rel. & $+0.6$ & $[-0.2, +1.3]$ \\
        \multirow{-3}{*}{16} & \ourmethod{}$\,-\,$Obj. & $+0.4$ & $[-0.4, +1.3]$ \\
        \bottomrule
    \end{tabular}
    \endgroup
\end{table}

\mypara{Relevance top-$K$ selection.}
\Cref{tab:topk} tests whether ranking superpoints by relevance
suffices without merging. Objectness top-$K$ keeps the $K$
superpoints with the highest $o_s$, and relevance top-$K$ keeps those
with the highest $\psi_s$. Each kept superpoint forms one token with
its feature $\mathbf h_s$, in Hilbert order, and the others are
dropped. Both variants replace allocation and merging at inference,
on models trained with merging. \suppnew{Relevance top-$K$ thus uses the same predicted relevance as \ourmethod{}, so their difference isolates how tokens are formed from this relevance.} \Cref{tab:supp_topk} separates the
gains of relevance and of merging with paired differences. Relevance top-$K$ improves on
objectness top-$K$ in segmentation, and merging improves on relevance
top-$K$ \suppnew{in every comparison, significantly on all three benchmarks at $K=128$ and on Multi3DRefer at $K=16$}. Relevance thus helps select tokens, and merging the rest of
the scene into coarse tokens adds \suppnew{further gains}.

\mypara{Instruction from another scene.}
Each question or description is paired, in a fixed random order,
with the next one from a different scene of the same benchmark. The steering stream reads this instruction, and the LLM reads the original one. Relative to steering with the original instruction, this
reduces ScanRefer and Multi3DRefer mIoU by 5.6 and 6.3 points and
ScanQA EM by 0.9 points. Its ScanQA and SQA3D EM scores are within
0.1 and 0.4 points of $\rho=1$, which uses point counts alone and
ignores the instruction, and its segmentation scores fall below it. \supprev{An
instruction from another scene gives QA performance close to that of $\rho=1$ and is more damaging to segmentation.}

\mypara{Oracle allocation.}
\supprev{We replace the predicted ScanQA relevance with a distribution built from the annotated answer objects, leaving the model weights and LLM instruction unchanged. This oracle is unavailable at test time. Spreading relevance uniformly over the superpoints of the answer objects raises EM by 1.7 (paired 95\% CI 1.1--2.2) and CIDEr by 5.2. Placing the same relevance on another object of similar size lowers EM by 1.6 (paired 95\% CI 0.9--2.2) and CIDEr by 5.0. With the predicted relevance, the scores lie between these two settings, and both changes show that the model's answers depend on the allocation of scene detail.}

\subsection{Results at small token budgets}
\label{sec:supp_budgets}
\begin{table}[t]
    \centering
    \caption{\textit{Small-budget results with Vicuna1.5-7B.}
    w/o alloc.: \ourmethod{} w/o allocation.
    $K$: inference tokens. $\Delta$: \ourmethod{} minus w/o alloc.,
    in bold when its paired 95\% CI excludes zero\suppfix{, computed before rounding}.}
    \label{tab:supp_budget}
    \vspace{-2mm}
    \begingroup
    \footnotesize
    \setlength{\tabcolsep}{8pt}
    \renewcommand{\arraystretch}{1.0}
    \setlength{\aboverulesep}{0pt}\setlength{\belowrulesep}{0pt}\setlength{\extrarowheight}{.45ex}
    \begin{tabular}{cr>{\columncolor{perfours}}rrl}
        \toprule
        \textbf{$\boldsymbol{K}$} & \textbf{w/o alloc.} & \textbf{\ourmethod{}} & \textbf{$\boldsymbol\Delta$} & \textbf{95\% CI} \\
        \midrule
        \rowcolor{perfgroup}
        \multicolumn{5}{l}{\textcolor{perfseg}{\textbf{ScanRefer}} mIoU ($n=9{,}508$)} \\
        64 & 47.2 & 48.0 & \textbf{+0.76} & $[+0.27,+1.25]$ \\
        32 & 45.0 & 46.6 & \textbf{+1.64} & $[+1.10,+2.19]$ \\
        16 & 39.8 & 44.6 & \textbf{+4.86} & $[+4.25,+5.48]$ \\
        \midrule
        \rowcolor{perfgroup}
        \multicolumn{5}{l}{\textcolor{perfseg}{\textbf{Multi3DRefer}} mIoU ($n=11{,}120$)} \\
        64 & 52.0 & 52.2 & +0.16 & $[-0.28,+0.60]$ \\
        32 & 50.0 & 50.8 & \textbf{+0.86} & $[+0.36,+1.35]$ \\
        16 & 43.4 & 48.3 & \textbf{+4.99} & $[+4.40,+5.58]$ \\
        \bottomrule
    \end{tabular}
    \endgroup
\end{table}

\Cref{tab:supp_budget} extends \cref{tab:budget} to Multi3DRefer and adds paired differences and their 95\% confidence intervals at $K=64,32,16$. Each comparison uses \agbaseline{} at the same
inference budget, and all budgets are evaluated without retraining.
\supprev{We also compute scene-clustered intervals to account for correlation among descriptions of the same scene. \suppnew{Their standard error is $\sqrt{G/(G-1)\sum_g s_g^2}/n$, where $s_g$ is the sum of paired differences in scene $g$ after subtracting the overall mean difference from each description. Here $G$ is the number of scenes and $n$ the number of descriptions.}}
With these intervals, the gains at $K=16$ remain significant, with
95\% CIs of 3.6--6.2 mIoU points on ScanRefer and 3.6--6.4 points on Multi3DRefer.
\begin{table}[t]
    \centering
    \caption{\textit{\ourmethod{} versus the reproduced 3D-LLaVA at $K=16$ with Vicuna1.5-7B.} $^\dagger$: reproduced by us.  \suppfix{Captioning uses box IoU 0.5, and $\Delta$ is computed before rounding.}}
    \label{tab:supp_k16}
    \vspace{-2mm}
    \begingroup
    \footnotesize
    \setlength{\tabcolsep}{5pt}
    \renewcommand{\arraystretch}{1.0}
    \begin{tabular}{llccc}
        \toprule
        \textbf{Benchmark} & \textbf{Metric} & \textbf{3D-LLaVA}$^\dagger$ & \textbf{\ourmethod{}} & \textbf{$\boldsymbol\Delta$} \\
        \midrule
        \textcolor{perfseg}{\textbf{ScanRefer}} & mIoU & 40.4 & \textbf{44.6} & $+4.2$ \\
        \textcolor{perfseg}{\textbf{Multi3DRefer}} & mIoU & 44.4 & \textbf{48.3} & $+3.9$ \\
        \midrule
        \textcolor{perfcap}{\textbf{Scan2Cap}} & \suppfix{CIDEr} & \suppfix{78.4} & \textbf{\suppfix{79.8}} & \suppfix{$+1.4$} \\
        & \suppfix{BLEU-4} & \suppfix{37.4} & \textbf{\suppfix{37.6}} & \suppfix{$+0.1$} \\
        \bottomrule
    \end{tabular}
    \endgroup
\end{table}

\Cref{tab:supp_k16} compares the reproduced 3D-LLaVA at $K=16$ with \ourmethod{}. \ourmethod{} exceeds the reproduced 3D-LLaVA by 4.2 ScanRefer and 3.9 Multi3DRefer mIoU, \suppfix{and exceeds it by 1.4 Scan2Cap CIDEr and 0.1 Scan2Cap BLEU-4 points.} \suppfix{For Scan2Cap, \ourmethod{} selects the tokens from the neighborhood of its most relevant superpoints, which leads to these better results.}

\subsection{Tiled scenes}
\label{sec:supp_multiroom}
\begin{table}[t]
    \centering
    \caption{\textit{Tiled scenes with Vicuna1.5-7B.} ScanRefer mIoU and
    Scan2Cap CIDEr at box IoU 0.5. $^\dagger$: reproduced by us.
    Bold marks the best score per $K$.}
    \label{tab:supp_multiroom}
    \vspace{-2mm}
    \begingroup
    \footnotesize
    \setlength{\tabcolsep}{5pt}
    \renewcommand{\arraystretch}{1.0}
    \begin{tabular}{clcccc}
        \toprule
        & & \multicolumn{2}{c}{\textcolor{perfseg}{\textbf{ScanRefer}} mIoU}
        & \multicolumn{2}{c}{\textcolor{perfcap}{\textbf{Scan2Cap}} CIDEr} \\
        \cmidrule(lr){3-4} \cmidrule(l){5-6}
        $\boldsymbol{K}$ & \textbf{Method} & 4 rooms & 9 rooms & 4 rooms & 9 rooms \\
        \midrule
        & 3D-LLaVA$^\dagger$ & 39.0 & 20.9 & 67.8 & 56.4 \\
        & w/o allocation & 39.3 & 21.5 & 68.4 & 58.0 \\
        \rowcolor{perfours}
        \multirow{-3}{*}{128} & \textbf{\ourmethod{}} & \textbf{40.4} & \textbf{25.5} & \textbf{69.3} & \textbf{58.1} \\
        \midrule
        & 3D-LLaVA$^\dagger$ & 27.9 & 12.2 & 64.6 & 55.4 \\
        & w/o allocation & 26.8 & 11.8 & 66.3 & 55.7 \\
        \rowcolor{perfours}
        \multirow{-3}{*}{16} & \textbf{\ourmethod{}} & \textbf{39.1} & \textbf{23.4} & \textbf{66.6} & \textbf{57.1} \\
        \bottomrule
    \end{tabular}
    \endgroup
\end{table}

\Cref{tab:gain_budget_scene} enlarges scenes by tiling ScanNet
validation rooms, at $K=128$ and at $K=16$. Each of the 141
ScanRefer validation rooms serves once as the original room. We draw one referred class among the objects described in this room and keep up to eight of its descriptions
(844 in total, of 245 objects). We then draw eight other rooms from the remaining validation scans, excluding rescans of the original scene and every scan that contains an object of the referred class, judged by its label among
the 20 ScanNet benchmark classes, among the 200 ScanNet200 classes when the referred class is the catch-all class \textit{otherfurniture}, or by its
raw category name. \supprev{\suppnew{This exclusion prevents added rooms from introducing same-class distractors.}}
The 4-room tiling uses the first three of these rooms and the 9-room tiling all eight. Each room is axis-aligned and translated so that its
minimum corner lies at the origin, and the rooms are placed on a
$2\times2$ or $3\times3$ grid with 0.5\,m gaps, the original room in a random cell. Points, colors, and superpoints are concatenated\suppnew{, and the frozen 3D encoder processes the tiled scene as one scene}. The original room keeps its instance annotations and its point order, so its
ground-truth masks and Mask3D proposals carry over unchanged. Dense
captioning queries the 2,007 annotated objects of the original rooms that have a Mask3D proposal, and the referred-class exclusion applies only to the referring descriptions.
A 9-room tiling contains 3.8k--14.6k superpoints and spans 16--29\,m.
As for single rooms, all compared models use the scene-centered frame
of the whole tiled scene.

These runs compare \ourmethod{}, \ourmethod{} w/o allocation, and the reproduced 3D-LLaVA baseline.  $N_{\mathrm{obj}}$ denotes the number of annotated ScanNet instances in a tiled scene, excluding walls, floors, and ceilings. To compute objects per token $N_{\mathrm{obj}}/K$, we use the median of $N_{\mathrm{obj}}$ across all referring descriptions (95 objects for 4-room scenes and 218 for 9-room scenes). \Cref{tab:supp_multiroom} reports the absolute scores, with performance gains computed prior to rounding.

\subsection{Sensitivity to Multi3DRefer scoring}
\label{sec:supp_multirefer}

The 3D-LLaVA evaluation protocol merges all referred-object masks and averages IoU per referring description. Of the 11,120 evaluation descriptions, 906 (8.1\%) contain no target object. Under this protocol, such descriptions receive an IoU of 1 for an empty prediction and 0 otherwise. Consequently, protocols that handle no-target cases differently yield different absolute mIoU values.

As a sensitivity check, we assign an IoU of 0 to every no-target description. Under this stricter scoring, the Vicuna \ourmethod{} model achieves 47.3 mIoU, compared to 52.7 mIoU under the standard 3D-LLaVA protocol used for all our Multi3DRefer results.

\mypara{Descriptions with and without targets.}
Separating the two kinds of descriptions shows where the mIoU
differences arise. On the 10,214 descriptions with targets, the Vicuna
\ourmethod{} reaches 51.4 and 45.9 mIoU at $K=128$ and $K=16$, against
\suppnew{50.6 for the reproduced 3D-LLaVA at $K=128$ and 40.3 for \agbaseline{} at $K=16$}. Because each of the 906 descriptions without a target scores
IoU 1 for an empty prediction and 0 otherwise, their mIoU equals the
share of empty predictions. This share is 67.4\% for \ourmethod{} and
\suppnew{68.7\% for the reproduced 3D-LLaVA} at $K=128$, and 75.4\% and 77.4\% for \ourmethod{} and \agbaseline{} at $K=16$.
Descriptions with targets thus account for the mIoU gains of
\ourmethod{}.

\subsection{Parameters and computational cost}
\label{sec:supp_cost}

\mypara{Parameter counts.}
For the Vicuna variants, trainable components comprise the LoRA adapters (80.0\,M), resized embedding and output layers (262\,M), and projection and segmentation-query layers (26\,M), while the pretrained 3D encoder and mask decoder remain frozen.
\supprev{Steering adds 0.68\,M trainable parameters, a 0.2\% increase.}
Including the 6.7\,B LLM backbone, the frozen 3D encoder and mask decoder (23.3\,M), and the T5-small encoder (35.3\,M), the full model totals approximately 6.9\,B parameters.

\mypara{Measurement protocol.}
\Cref{tab:supp_runtime} reports mean latency on one NVIDIA GB10 GPU
over the first 200 ScanRefer descriptions and ScanQA questions of
the validation sets, CUDA-synchronized and without scan loading.
Scene tokens (ScanRefer) cover the 3D encoder, steering, merging, and projection. The total adds decoding as in evaluation.
The mIoU column repeats \cref{tab:budget}.

\begin{table}[t]
    \centering
    \caption{\textit{Runtime with Vicuna1.5-7B.} Mean
    latency per query in ms for scene tokens (Tokens) and end to end (Total).}
    \label{tab:supp_runtime}
    \vspace{-2mm}
    \begingroup
    \footnotesize
    \setlength{\tabcolsep}{4pt}
    \begin{tabular}{lcccccc}
        \toprule
        & & \multicolumn{3}{c}{\textbf{ScanRefer}} & \multicolumn{2}{c}{\textbf{ScanQA}} \\
        \cmidrule(lr){3-5}\cmidrule(l){6-7}
        \textbf{Model} & \textbf{$\boldsymbol{K}$} & \textbf{Tokens} & \textbf{Total} & \textbf{mIoU} & \textbf{Tokens} & \textbf{Total} \\
        \midrule
        \rowcolor{perfours}
        \textbf{\ourmethod{}} & 128 & 73.6 & 415.5 & 48.7 & 72.3 & 826.7 \\
        w/o allocation & 128 & 49.9 & 392.3 & 47.6 & 49.9 & 819.9 \\
        \midrule
        \rowcolor{perfours}
        \textbf{\ourmethod{}} & 32 & 73.1 & 400.4 & 46.6 & 71.5 & 665.0 \\
        w/o allocation & 32 & 50.7 & 379.7 & 45.0 & 50.1 & 642.5 \\
        \midrule
        \rowcolor{perfours}
        \textbf{\ourmethod{}} & 16 & 77.6 & 399.1 & 44.6 & 71.3 & 651.7 \\
        w/o allocation & 16 & 51.1 & 382.3 & 39.8 & 50.1 & 631.2 \\
        \bottomrule
    \end{tabular}
    \endgroup
\end{table}

\mypara{Runtime analysis.}
\supprev{Steering and merging add 21--27\,ms to scene-token construction across
the measured tasks and budgets.} A profile of 40 descriptions at $K=128$
attributes about two thirds of this overhead to the steering stream's attention,
and the rest to merging, the correspondences across spatial scales, and the T5-small encoder. Decoding (Total minus Tokens) dominates:
322--342\,ms for ScanRefer and 580--770\,ms for ScanQA. \suppnew{The budget $K$ sets the number of scene tokens that the LLM reads, whereas the 3D encoder and the steering stream process all superpoints at every budget.} At equal
budgets, \ourmethod{} adds 17--23\,ms (at most 6\%) to ScanRefer for
1.1--4.8 more mIoU, 7--23\,ms to ScanQA, and 0.3--0.4\,GB of memory.
\supprev{These overheads are measured against \agbaseline{}, which uses 3D-LLaVA's token-selection and decoding path.}

\section{Qualitative analysis}
\label{sec:supp_qualitative}

\supprev{The figures show relevance, token allocation, LLM attention, and predicted masks.}

\subsection{Models and visualization protocol}
\label{sec:supp_visual_protocol}
\supprev{\Cref{fig:grounding_main}\subref{fig:grounding_main_losses} uses two separate model pairs. The relevance maps compare \ourmethod{} trained with and without $\mathcal L_{\mathrm{grd}}$. The attention maps compare \agbaseline{} trained with and without $\mathcal L_{\mathrm{attn}}$. Both models in this second pair use the same objectness top-$K$ tokens.}

\supprev{Purple boxes indicate target objects. We define the resolution of token $k$ as $(N/K)/n_k$, where $n_k$ is its point count. Values above 1 indicate tokens covering fewer points than the average token. Numbers report target relevance $\sum_{s\in\mathcal T}\psi_s$, target tokens, i.e., the number of tokens containing target content ($\tau_k>0$), and target attention $\sum_k r_k\tau_k$. A token containing target content may also contain non-target superpoints. Colors show log-scaled relevance relative to $1/S$, token resolution, and attention relative to $1/K$. Predicted masks are shown separately with their IoUs.}

\subsection{Instruction-dependent allocation}
\label{sec:supp_visual_allocation}

\begin{figure}[t]
\centering
\setlength{\tabcolsep}{3pt}
\renewcommand{\arraystretch}{1}
\footnotesize
\newlength{\backbonepanelwidth}
\setlength{\backbonepanelwidth}{\dimexpr(\linewidth-41pt)/4\relax}
\newcommand{\backbonepair}[2]{\begin{tabular}[c]{@{}c@{}}#1\\[1pt]#2\end{tabular}}
\newcommand{\backbonename}[1]{\parbox[c][.90\backbonepanelwidth][c]{29pt}{\centering\footnotesize #1}}

\centering
\begin{tabular}{@{}c@{\hspace{3pt}}c@{\hspace{3pt}}c@{\hspace{3pt}}c@{\hspace{3pt}}c@{}}
\parbox{\backbonepanelwidth}{\centering\footnotesize\bfseries\boldmath Scan + target} & \makebox[29pt]{} & \parbox{\backbonepanelwidth}{\centering\footnotesize\bfseries\boldmath Relevance $\psi$} & \parbox{\backbonepanelwidth}{\centering\footnotesize\bfseries\boldmath Token resolution} & \parbox{\backbonepanelwidth}{\centering\footnotesize\bfseries\boldmath LLM attention $r$} \\[2pt]
\end{tabular}\par\vspace{3pt}
\parbox{\linewidth}{\centering\footnotesize ``a light brown \textcolor[HTML]{7B3294}{\textbf{door}} beside a tall shelf. a black couch is to the right~of~it.''}
\par\vspace{1pt}
\begin{tabular}{@{}c@{\hspace{3pt}}c@{\hspace{3pt}}c@{\hspace{3pt}}c@{\hspace{3pt}}c@{}}
\begin{tabular}[c]{@{}c@{}}\includegraphics[width=\backbonepanelwidth]{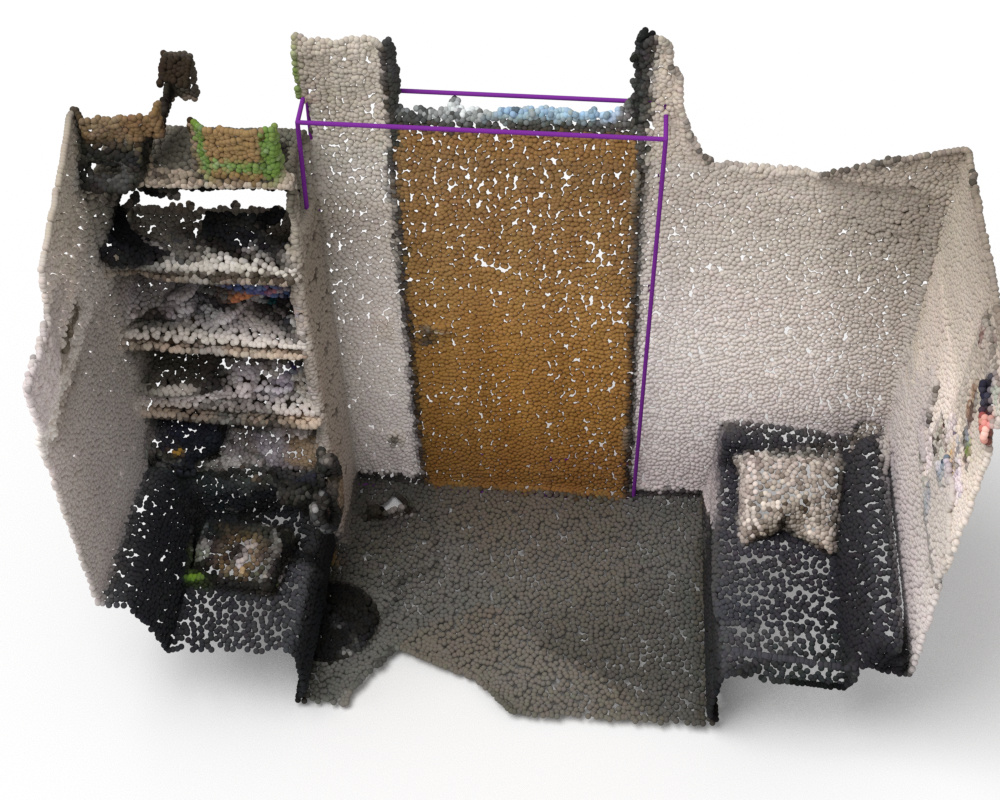}\end{tabular} & \backbonepair{\backbonename{Vicuna}}{\backbonename{Qwen}} & \backbonepair{\includegraphics[width=\backbonepanelwidth]{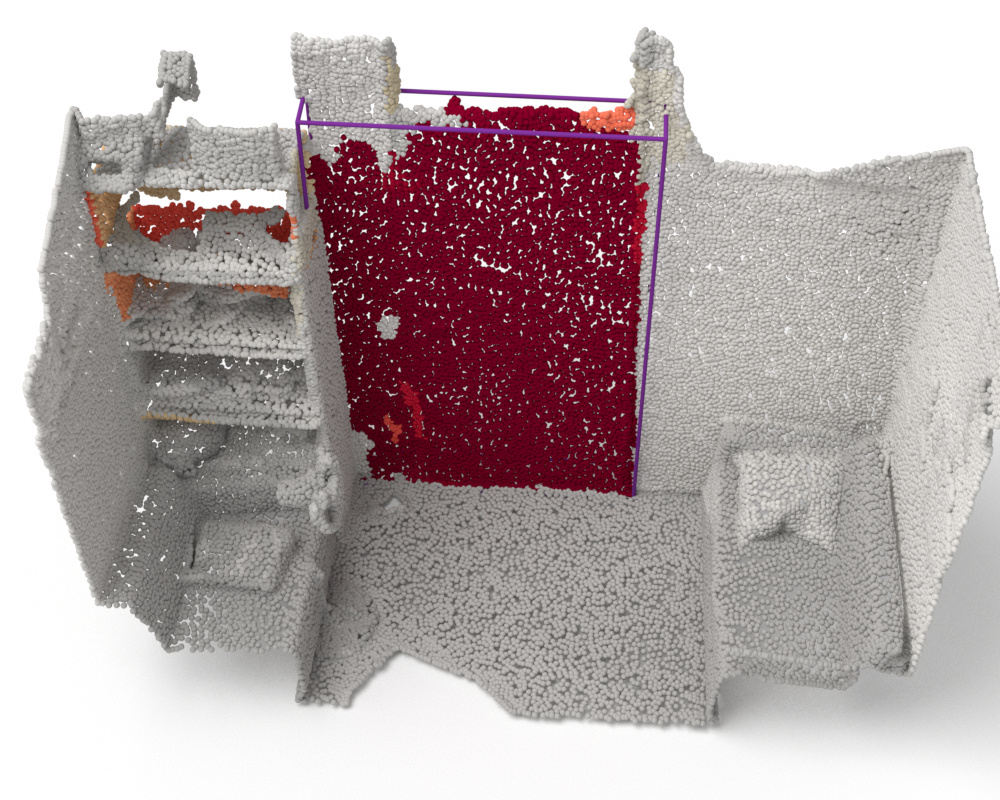}\llap{\raisebox{1.5pt}{\setlength{\fboxsep}{0.8pt}\colorbox{white}{\scriptsize\bfseries\color[HTML]{B2182B}79\%}\hspace{1.5pt}}}}{\includegraphics[width=\backbonepanelwidth]{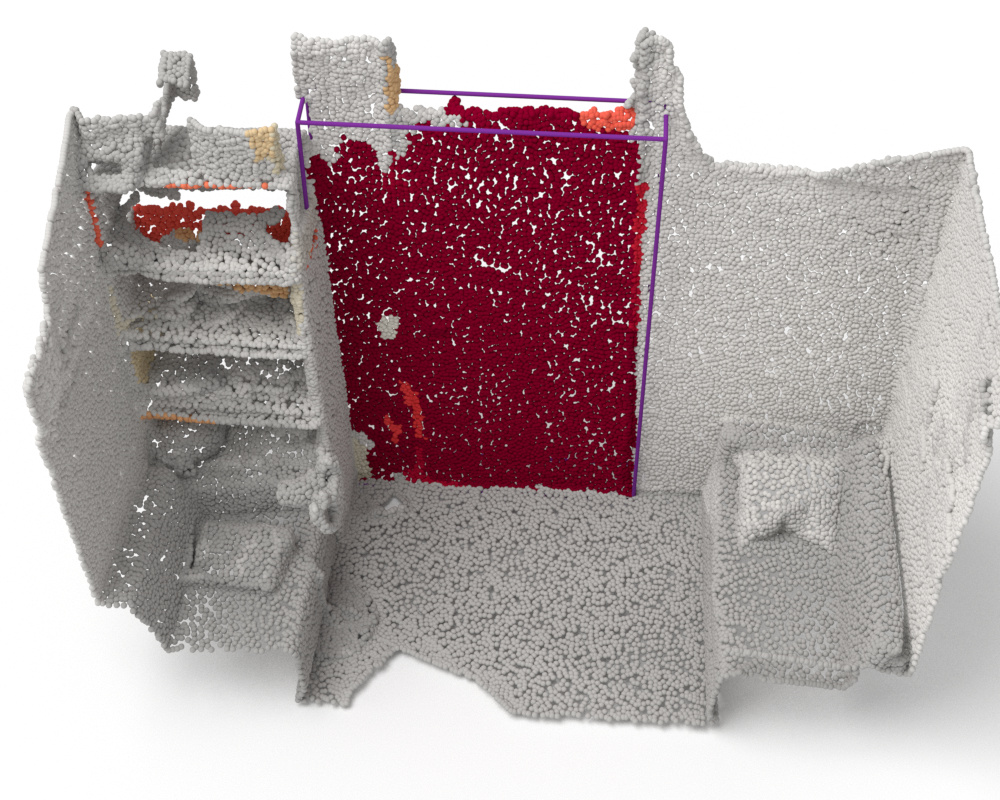}\llap{\raisebox{1.5pt}{\setlength{\fboxsep}{0.8pt}\colorbox{white}{\scriptsize\bfseries\color[HTML]{B2182B}74\%}\hspace{1.5pt}}}} & \backbonepair{\includegraphics[width=\backbonepanelwidth]{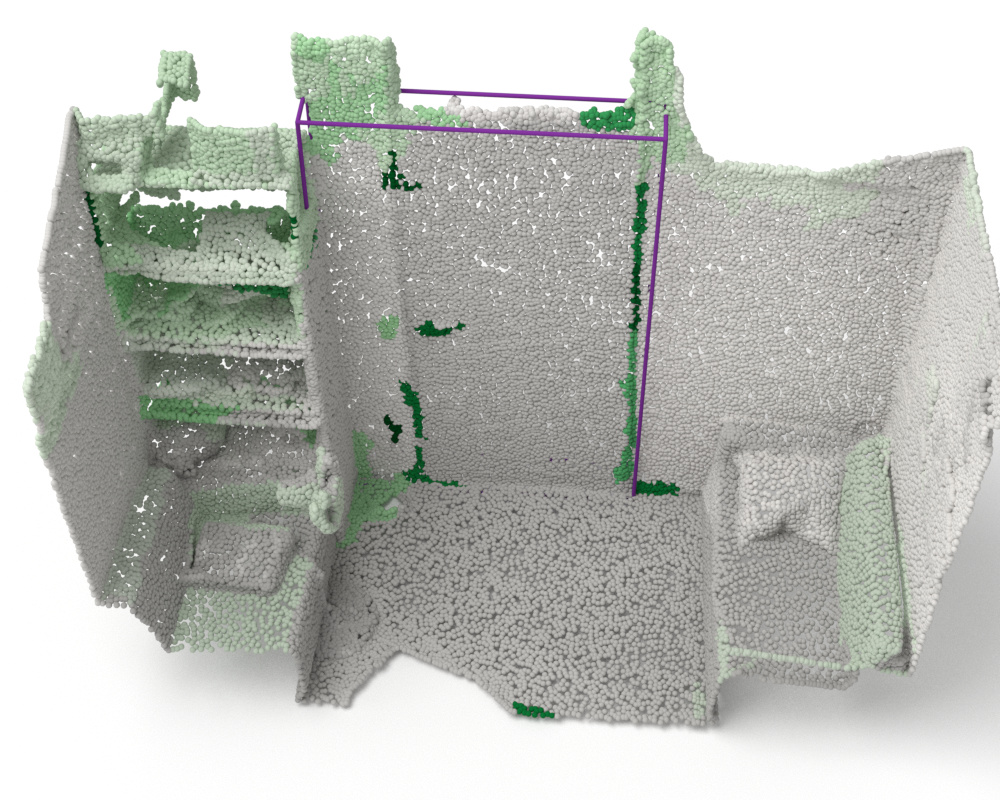}\llap{\raisebox{1.5pt}{\setlength{\fboxsep}{0.8pt}\colorbox{white}{\scriptsize\bfseries\color[HTML]{1B7837}11/128}\hspace{1.5pt}}}}{\includegraphics[width=\backbonepanelwidth]{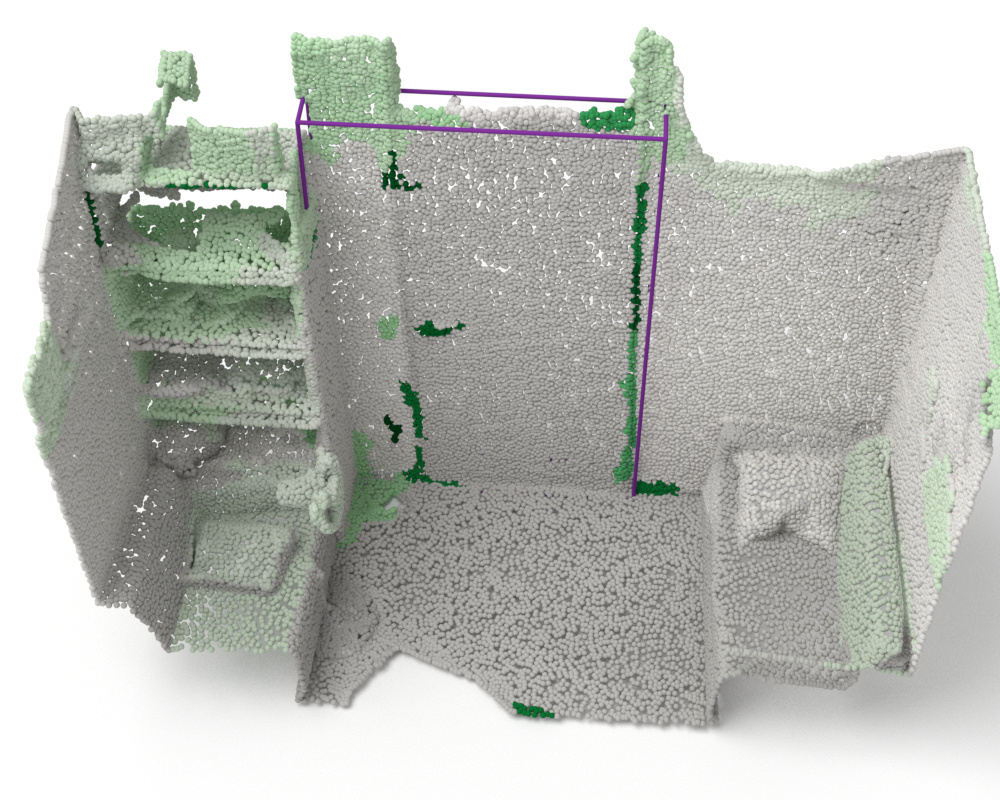}\llap{\raisebox{1.5pt}{\setlength{\fboxsep}{0.8pt}\colorbox{white}{\scriptsize\bfseries\color[HTML]{1B7837}11/128}\hspace{1.5pt}}}} & \backbonepair{\includegraphics[width=\backbonepanelwidth]{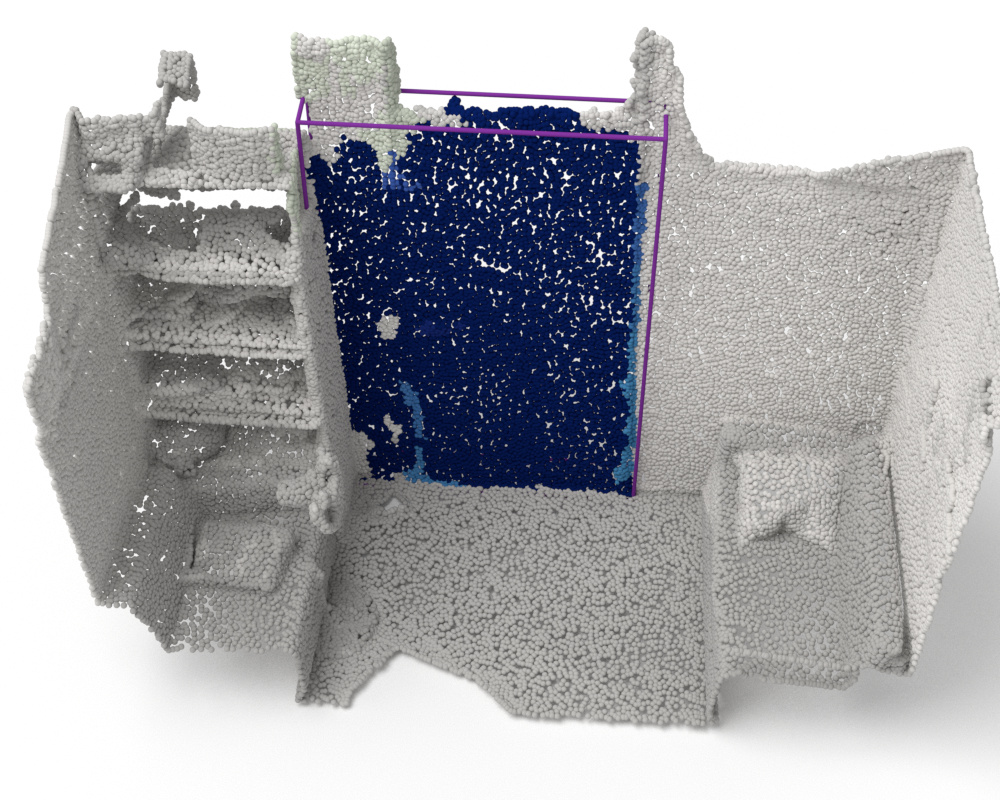}\llap{\raisebox{1.5pt}{\setlength{\fboxsep}{0.8pt}\colorbox{white}{\scriptsize\bfseries\color[HTML]{2166AC}96\%}\hspace{1.5pt}}}}{\includegraphics[width=\backbonepanelwidth]{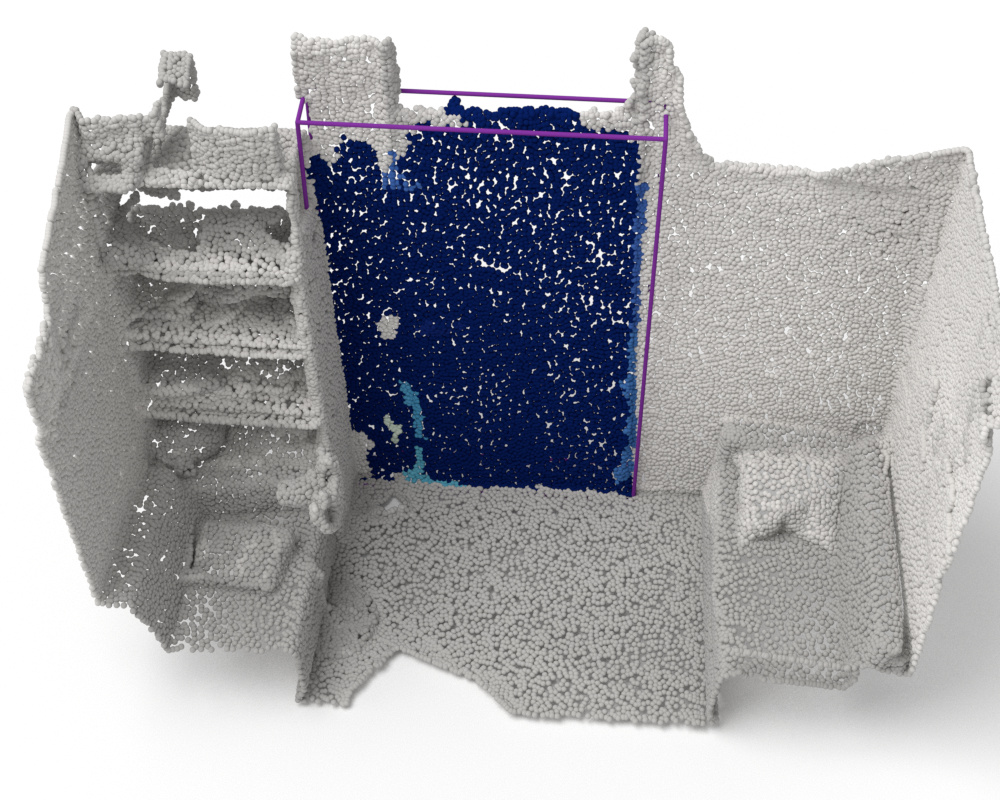}\llap{\raisebox{1.5pt}{\setlength{\fboxsep}{0.8pt}\colorbox{white}{\scriptsize\bfseries\color[HTML]{2166AC}94\%}\hspace{1.5pt}}}}
\end{tabular}\par\vspace{3pt}
\parbox{\linewidth}{\centering\footnotesize ``this is a \textcolor[HTML]{7B3294}{\textbf{tv}}, it hanging in the corner between the cabinets and the wall. it is above~the~bed.''}
\par\vspace{1pt}
\begin{tabular}{@{}c@{\hspace{3pt}}c@{\hspace{3pt}}c@{\hspace{3pt}}c@{\hspace{3pt}}c@{}}
\begin{tabular}[c]{@{}c@{}}\includegraphics[width=\backbonepanelwidth]{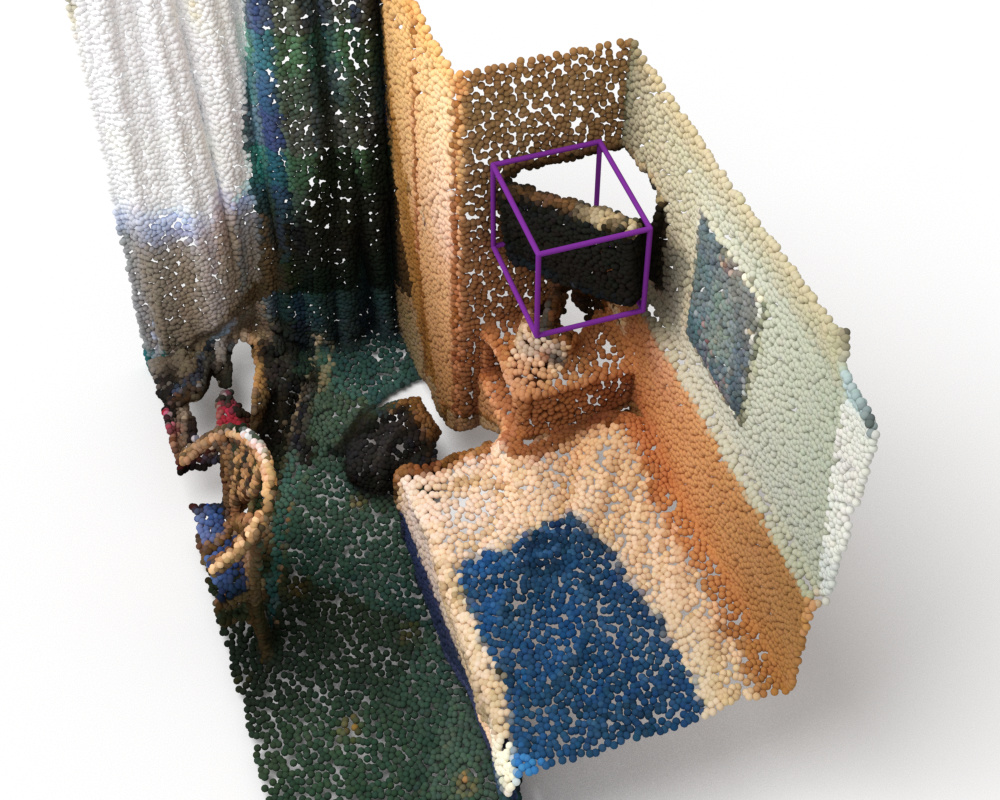}\end{tabular} & \backbonepair{\backbonename{Vicuna}}{\backbonename{Qwen}} & \backbonepair{\includegraphics[width=\backbonepanelwidth]{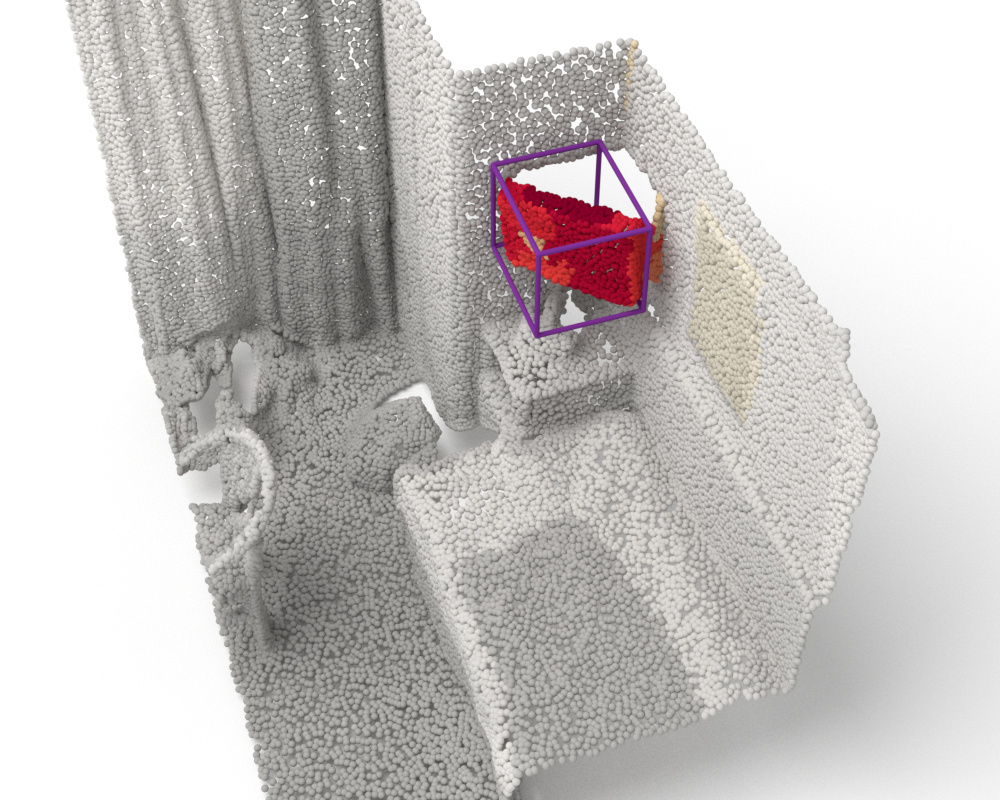}\llap{\raisebox{1.5pt}{\setlength{\fboxsep}{0.8pt}\colorbox{white}{\scriptsize\bfseries\color[HTML]{B2182B}50\%}\hspace{1.5pt}}}}{\includegraphics[width=\backbonepanelwidth]{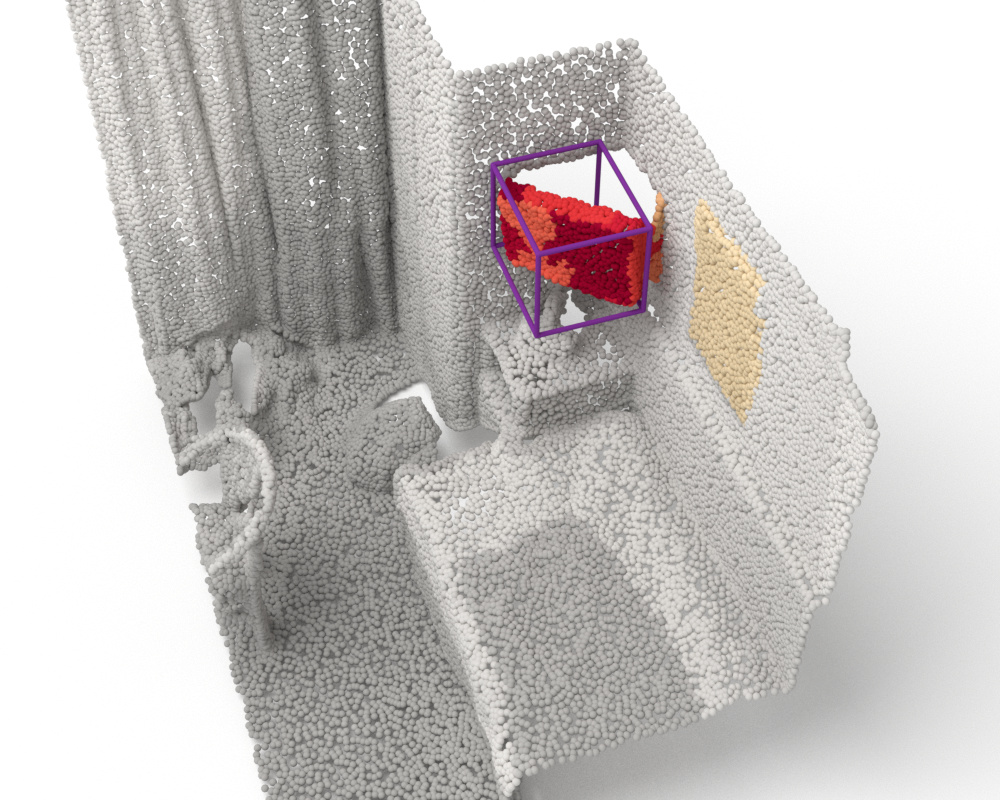}\llap{\raisebox{1.5pt}{\setlength{\fboxsep}{0.8pt}\colorbox{white}{\scriptsize\bfseries\color[HTML]{B2182B}46\%}\hspace{1.5pt}}}} & \backbonepair{\includegraphics[width=\backbonepanelwidth]{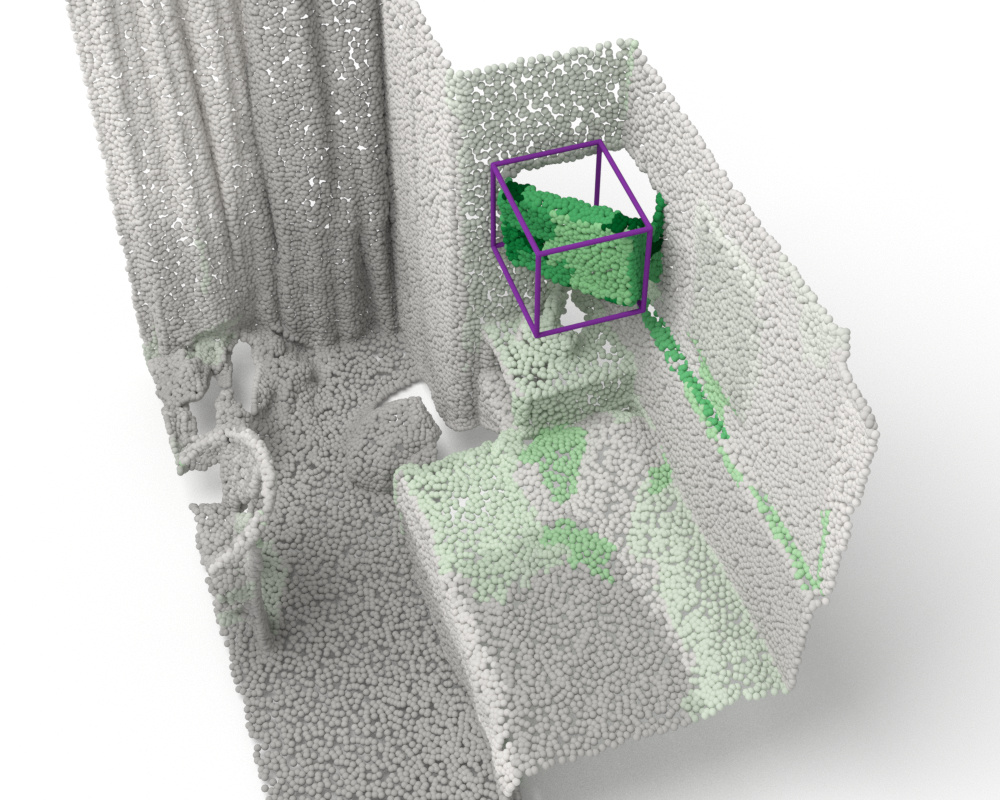}\llap{\raisebox{1.5pt}{\setlength{\fboxsep}{0.8pt}\colorbox{white}{\scriptsize\bfseries\color[HTML]{1B7837}11/128}\hspace{1.5pt}}}}{\includegraphics[width=\backbonepanelwidth]{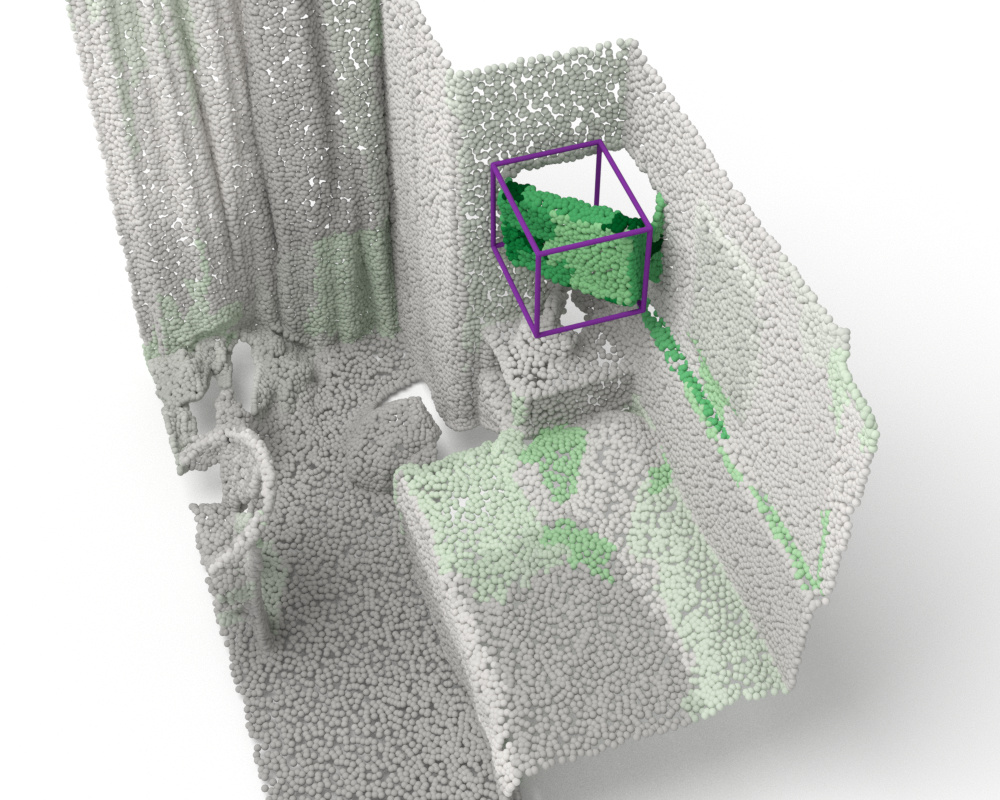}\llap{\raisebox{1.5pt}{\setlength{\fboxsep}{0.8pt}\colorbox{white}{\scriptsize\bfseries\color[HTML]{1B7837}11/128}\hspace{1.5pt}}}} & \backbonepair{\includegraphics[width=\backbonepanelwidth]{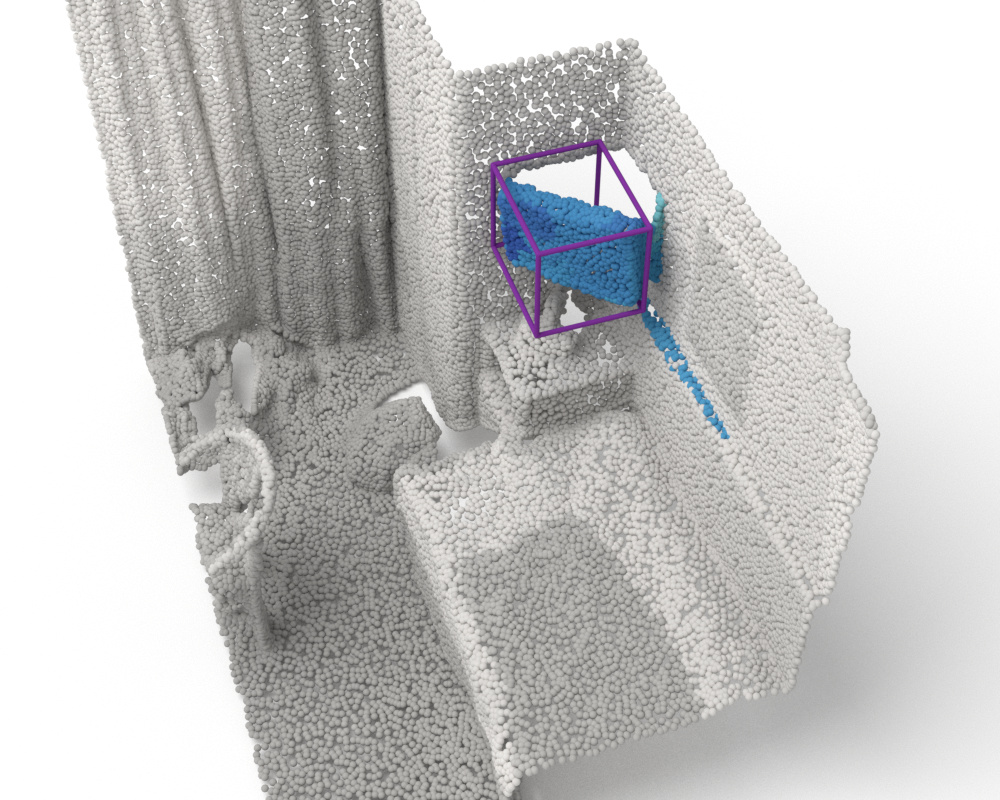}\llap{\raisebox{1.5pt}{\setlength{\fboxsep}{0.8pt}\colorbox{white}{\scriptsize\bfseries\color[HTML]{2166AC}78\%}\hspace{1.5pt}}}}{\includegraphics[width=\backbonepanelwidth]{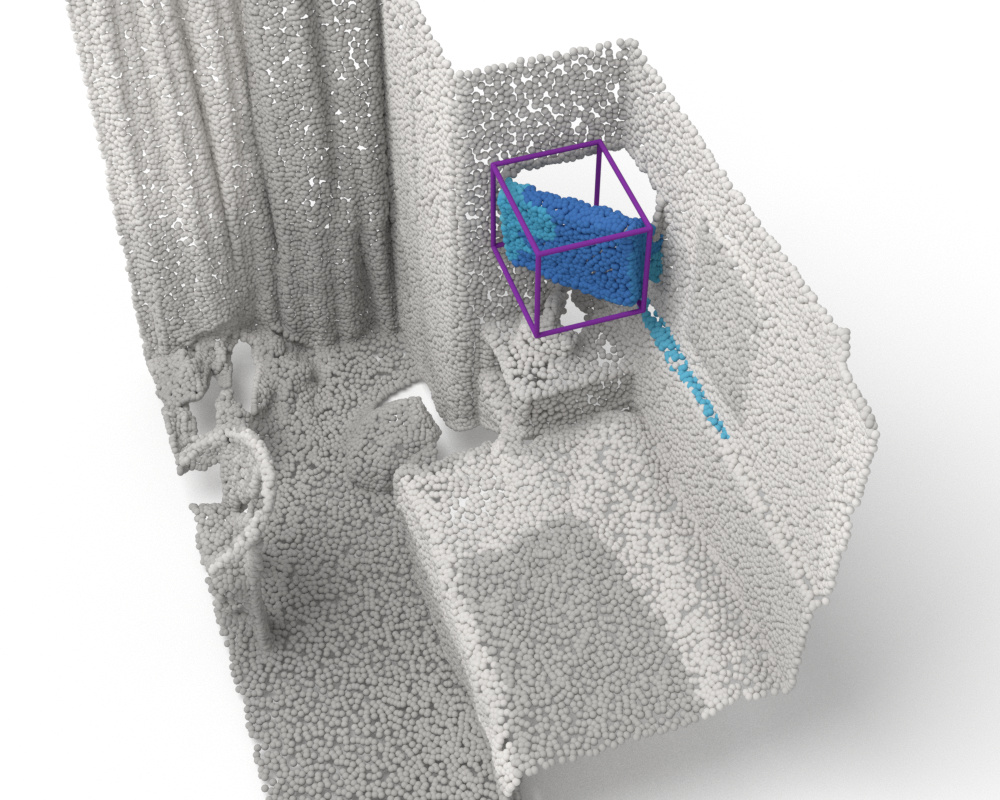}\llap{\raisebox{1.5pt}{\setlength{\fboxsep}{0.8pt}\colorbox{white}{\scriptsize\bfseries\color[HTML]{2166AC}77\%}\hspace{1.5pt}}}}
\end{tabular}\par\vspace{3pt}
\parbox{\linewidth}{\centering\footnotesize ``this is arm \textcolor[HTML]{7B3294}{\textbf{chair}} with four legs. the is placed in front of~the~laptop.''}
\par\vspace{1pt}
\begin{tabular}{@{}c@{\hspace{3pt}}c@{\hspace{3pt}}c@{\hspace{3pt}}c@{\hspace{3pt}}c@{}}
\begin{tabular}[c]{@{}c@{}}\includegraphics[width=\backbonepanelwidth]{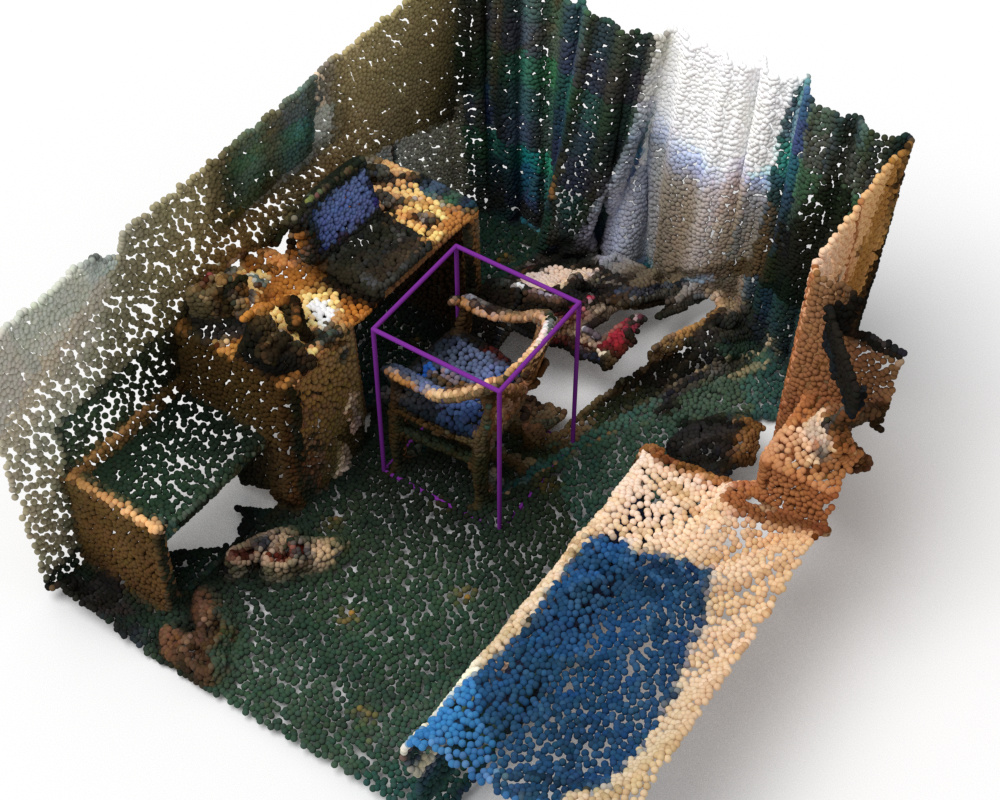}\end{tabular} & \backbonepair{\backbonename{Vicuna}}{\backbonename{Qwen}} & \backbonepair{\includegraphics[width=\backbonepanelwidth]{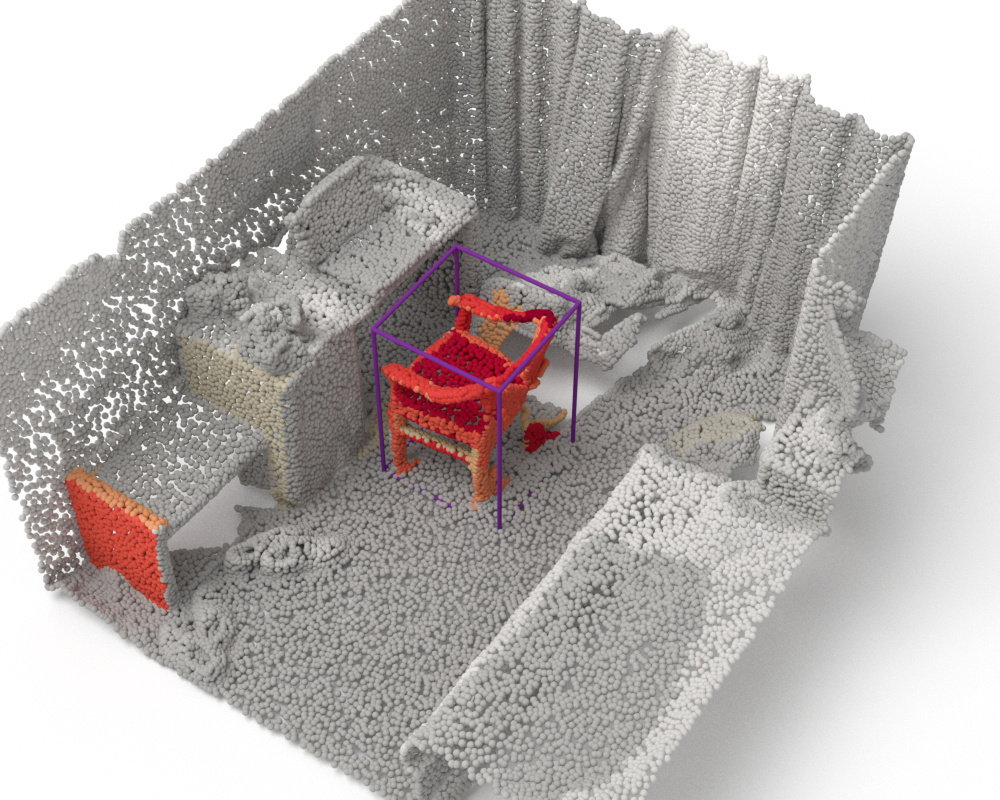}\llap{\raisebox{1.5pt}{\setlength{\fboxsep}{0.8pt}\colorbox{white}{\scriptsize\bfseries\color[HTML]{B2182B}81\%}\hspace{1.5pt}}}}{\includegraphics[width=\backbonepanelwidth]{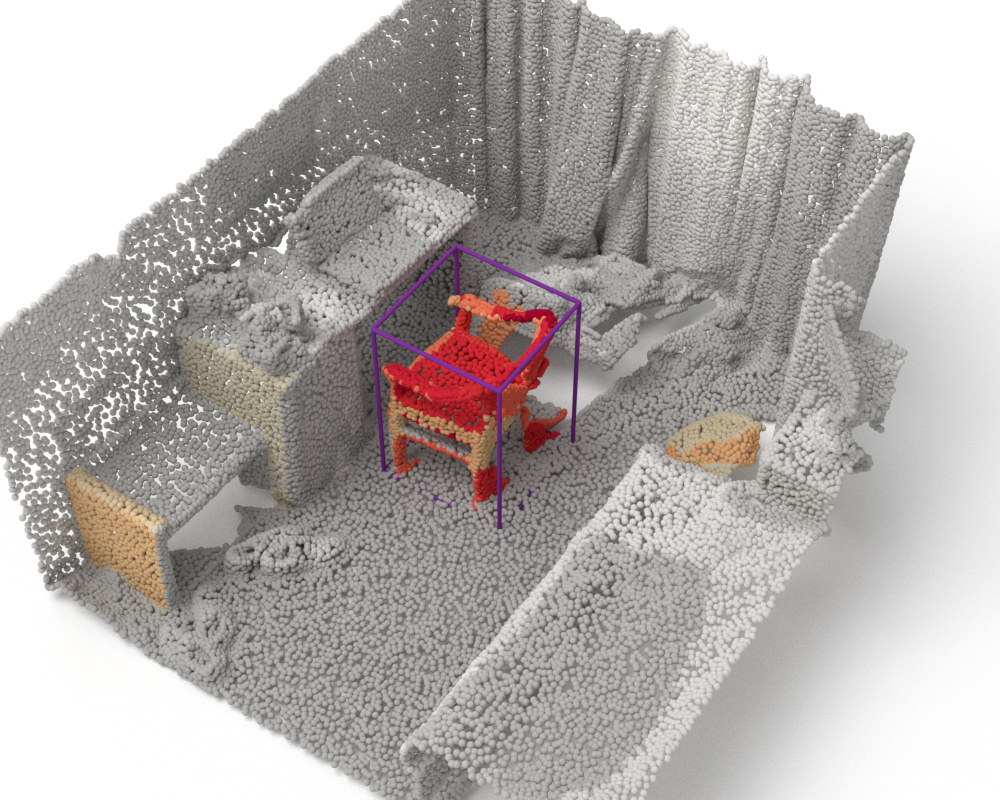}\llap{\raisebox{1.5pt}{\setlength{\fboxsep}{0.8pt}\colorbox{white}{\scriptsize\bfseries\color[HTML]{B2182B}79\%}\hspace{1.5pt}}}} & \backbonepair{\includegraphics[width=\backbonepanelwidth]{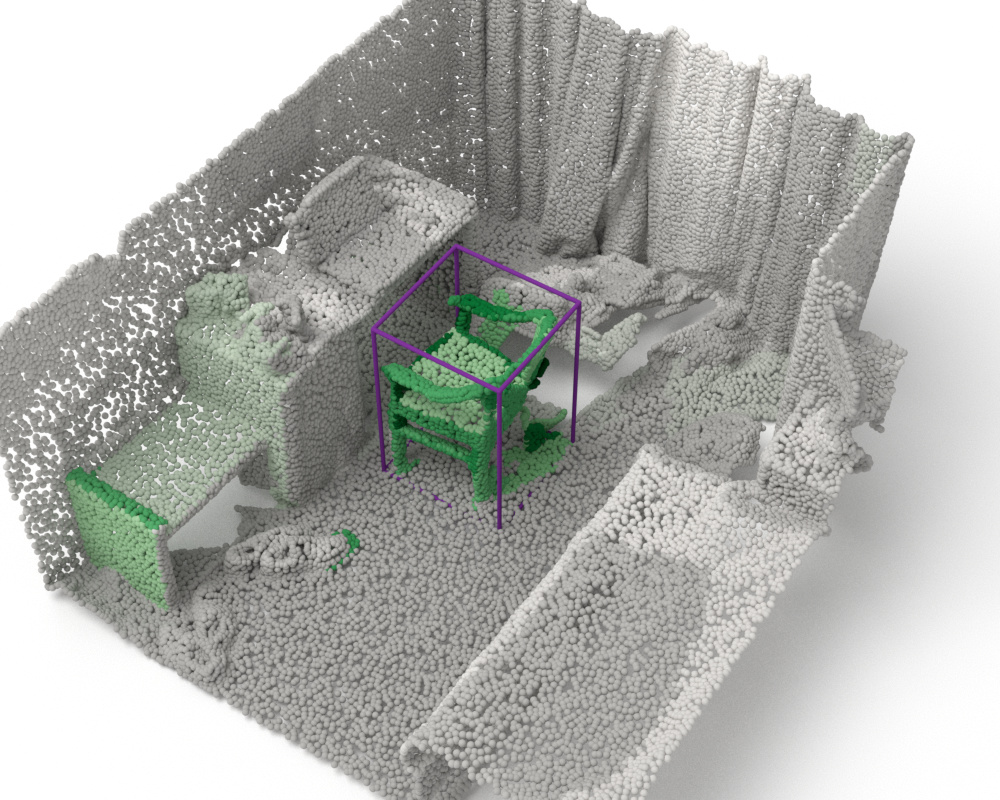}\llap{\raisebox{1.5pt}{\setlength{\fboxsep}{0.8pt}\colorbox{white}{\scriptsize\bfseries\color[HTML]{1B7837}40/128}\hspace{1.5pt}}}}{\includegraphics[width=\backbonepanelwidth]{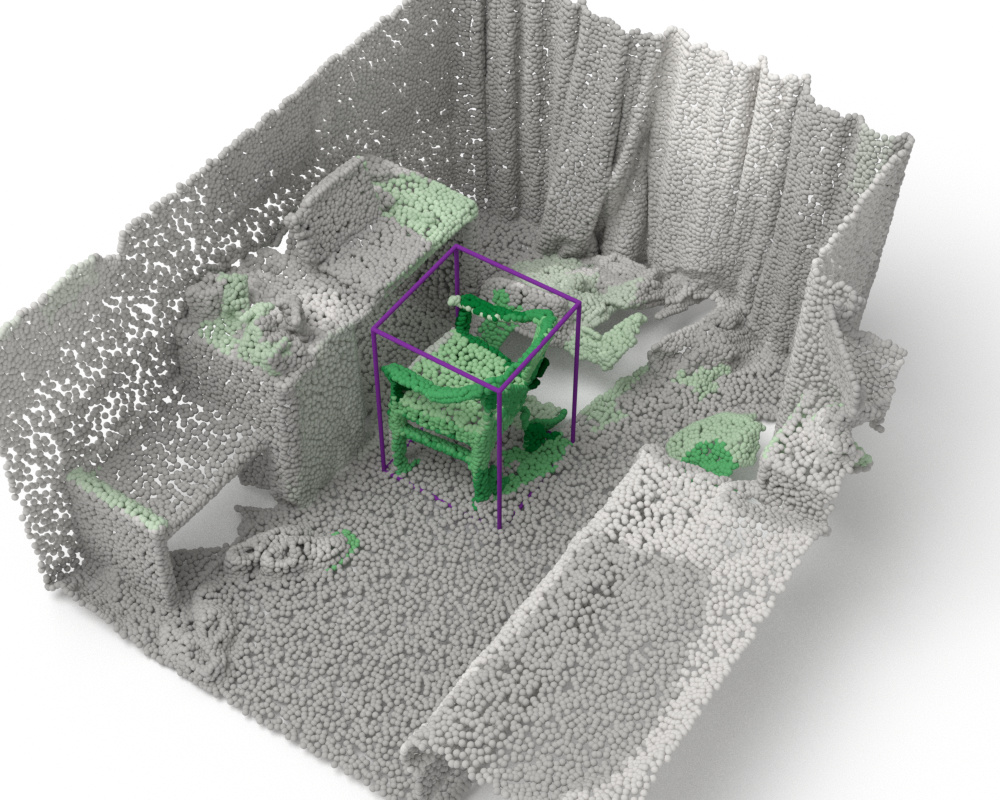}\llap{\raisebox{1.5pt}{\setlength{\fboxsep}{0.8pt}\colorbox{white}{\scriptsize\bfseries\color[HTML]{1B7837}38/128}\hspace{1.5pt}}}} & \backbonepair{\includegraphics[width=\backbonepanelwidth]{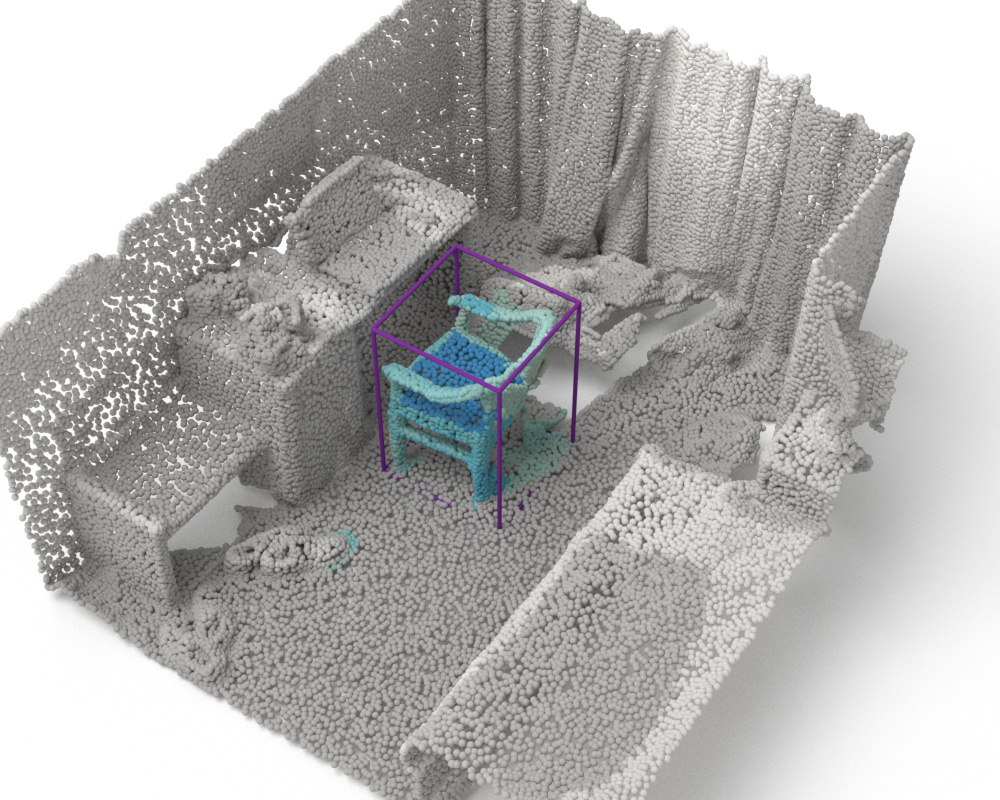}\llap{\raisebox{1.5pt}{\setlength{\fboxsep}{0.8pt}\colorbox{white}{\scriptsize\bfseries\color[HTML]{2166AC}94\%}\hspace{1.5pt}}}}{\includegraphics[width=\backbonepanelwidth]{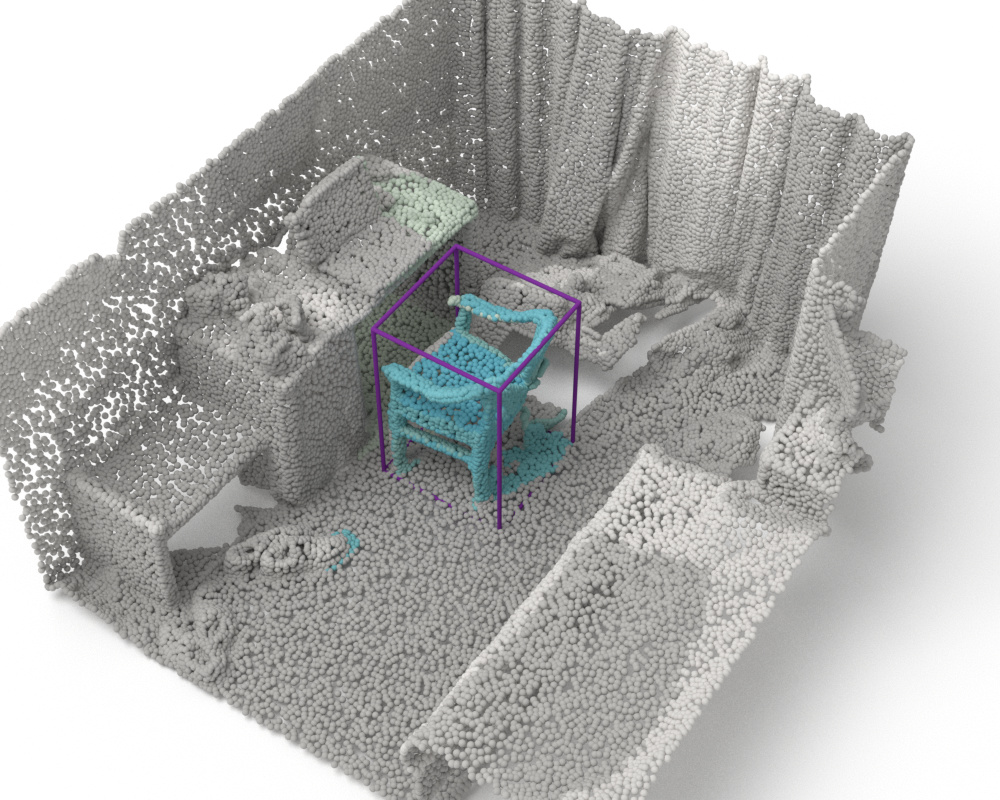}\llap{\raisebox{1.5pt}{\setlength{\fboxsep}{0.8pt}\colorbox{white}{\scriptsize\bfseries\color[HTML]{2166AC}95\%}\hspace{1.5pt}}}}
\end{tabular}\par\vspace{3pt}

\par\vspace{2pt}\begin{tabular}{@{}c@{\hspace{10pt}}c@{\hspace{10pt}}c@{}}
\begin{tabular}{@{}c@{}}\includegraphics[width=.29\linewidth,height=.55em]{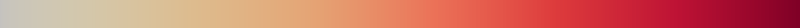}\\[-.5pt]\makebox[.29\linewidth]{\scriptsize $1{\times}$\hfill $\psi_s$/unif.\hfill $100{\times}$}\end{tabular} & \begin{tabular}{@{}c@{}}\includegraphics[width=.29\linewidth,height=.55em]{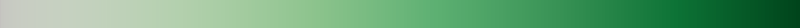}\\[-.5pt]\makebox[.29\linewidth]{\scriptsize $1{\times}$\hfill resolution\hfill $50{\times}$}\end{tabular} & \begin{tabular}{@{}c@{}}\includegraphics[width=.29\linewidth,height=.55em]{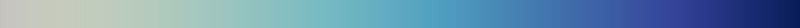}\\[-.5pt]\makebox[.29\linewidth]{\scriptsize $1{\times}$\hfill $r_k$/unif.\hfill $30{\times}$}\end{tabular}
\end{tabular}\par
\vspace{-2mm}
\caption{\textit{Instruction-dependent allocation with both language backbones.} Three descriptions from two additional ScanRefer scenes, Vicuna above Qwen. Purple boxes: targets. Numbers: target relevance, tokens, and attention. Colors: log-scaled ratios to uniform distributions or mean token resolution.}
\label{fig:grounding_backbones}
\end{figure}

\mypara{Allocation across language backbones.}
\supprev{\Cref{fig:grounding_backbones} compares the two language backbones on three descriptions from two additional ScanRefer scenes, using matched views and color scales. Target content appears in 11--40 of the 128 tokens with Vicuna and 11--38 with Qwen. Both backbones allocate finer tokens to the targets and coarser tokens to the rest of the scene.}

\begin{figure}[t]
\centering
\scriptsize
\setlength{\aboverulesep}{1pt}\setlength{\belowrulesep}{1pt}
\begin{tabular}{@{}c@{\hspace{1.5pt}}c@{\hspace{1.5pt}}c@{\hspace{1.5pt}}c@{}}
\scriptsize\bfseries\boldmath\begin{tabular}[b]{@{}c@{}}Scan\\+ target\end{tabular} & \scriptsize\bfseries\boldmath\begin{tabular}[b]{@{}c@{}}Relevance $\psi$\\($\mathcal{L}_{\mathrm{grd}}$)\end{tabular} & \scriptsize\bfseries\boldmath\begin{tabular}[b]{@{}c@{}}Token\\resolution\end{tabular} & \scriptsize\bfseries\boldmath\begin{tabular}[b]{@{}c@{}}LLM attention\\$r$ ($\mathcal{L}_{\mathrm{attn}}$)\end{tabular} \\[3pt]
\multicolumn{4}{@{}l@{}}{\parbox{\columnwidth}{\raggedright\scriptsize ``this is a black \textcolor[HTML]{7B3294}{\textbf{couch}} designed for one person. it is facing the wall and between other furniture facing the wall.''}} \\[1pt]
\includegraphics[width=0.2450\columnwidth]{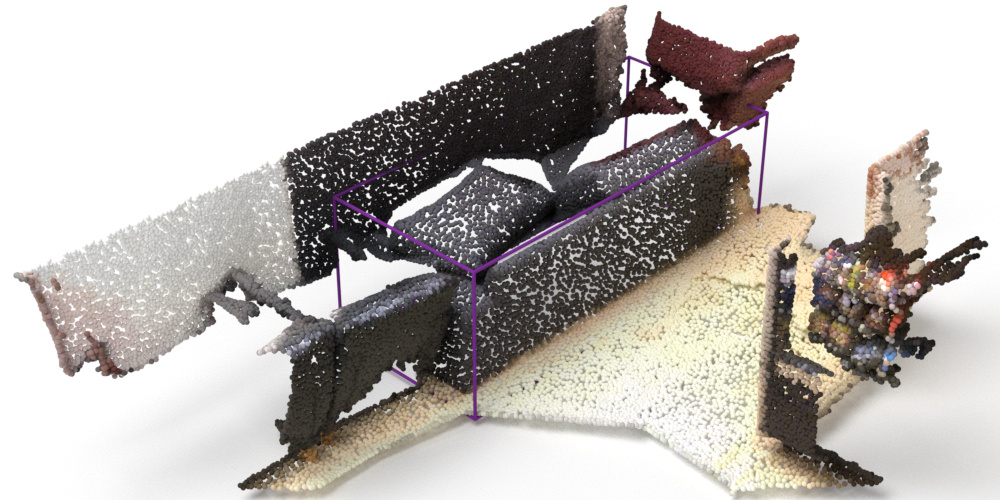} & \includegraphics[width=0.2450\columnwidth]{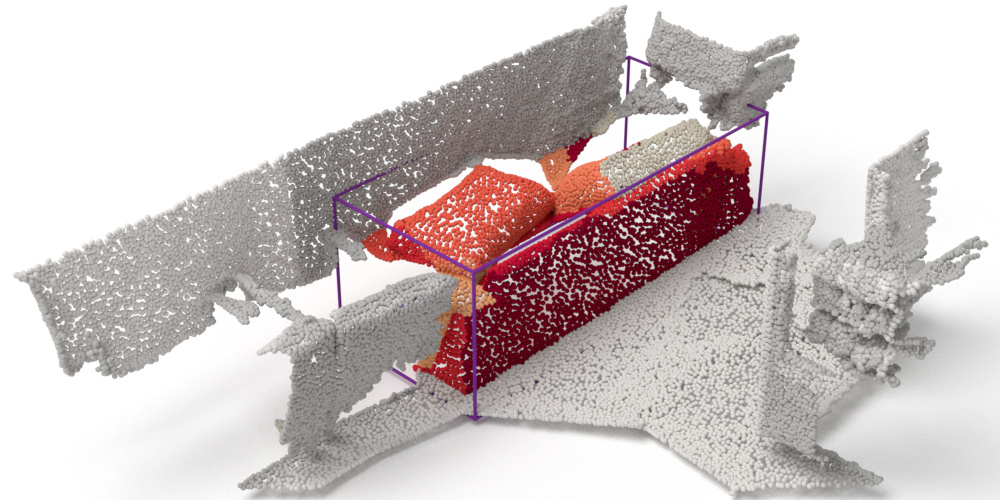}\llap{\raisebox{1.5pt}{\setlength{\fboxsep}{0.6pt}\colorbox{white}{\scriptsize\bfseries\color[HTML]{B2182B}93\%}\hspace{1.5pt}}} & \includegraphics[width=0.2450\columnwidth]{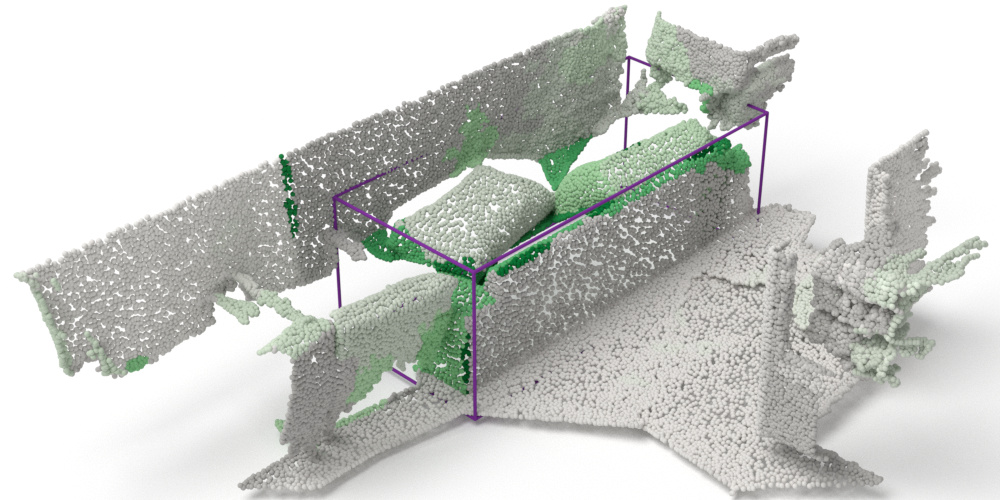}\llap{\raisebox{1.5pt}{\setlength{\fboxsep}{0.6pt}\colorbox{white}{\scriptsize\bfseries\color[HTML]{1B7837}32/128}\hspace{1.5pt}}} & \includegraphics[width=0.2450\columnwidth]{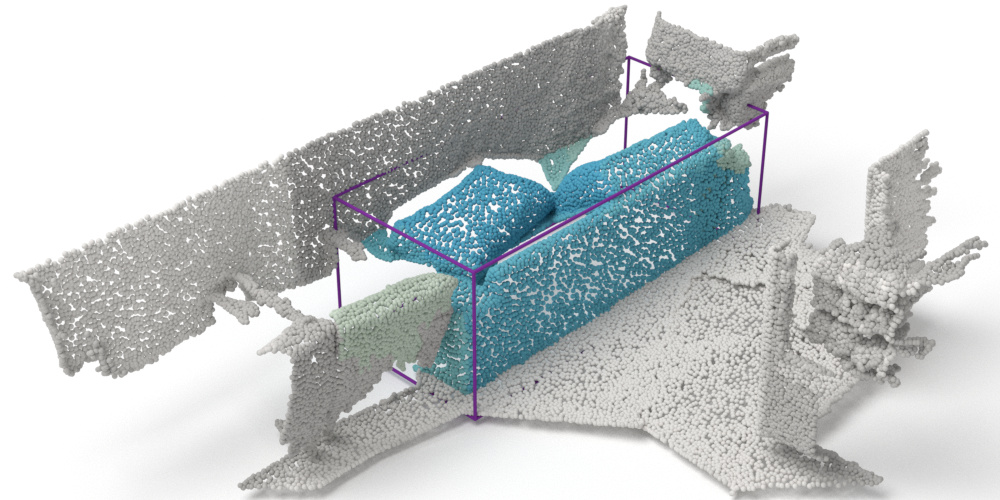}\llap{\raisebox{1.5pt}{\setlength{\fboxsep}{0.6pt}\colorbox{white}{\scriptsize\bfseries\color[HTML]{2166AC}92\%}\hspace{1.5pt}}} \\[4.5pt]
\multicolumn{4}{@{}l@{}}{\parbox{\columnwidth}{\raggedright\scriptsize ``the \textcolor[HTML]{7B3294}{\textbf{vending}} \textcolor[HTML]{7B3294}{\textbf{machine}} is full of snacks. it is in the back right of the room to the left of a lamp.''}} \\[1pt]
\includegraphics[width=0.2450\columnwidth]{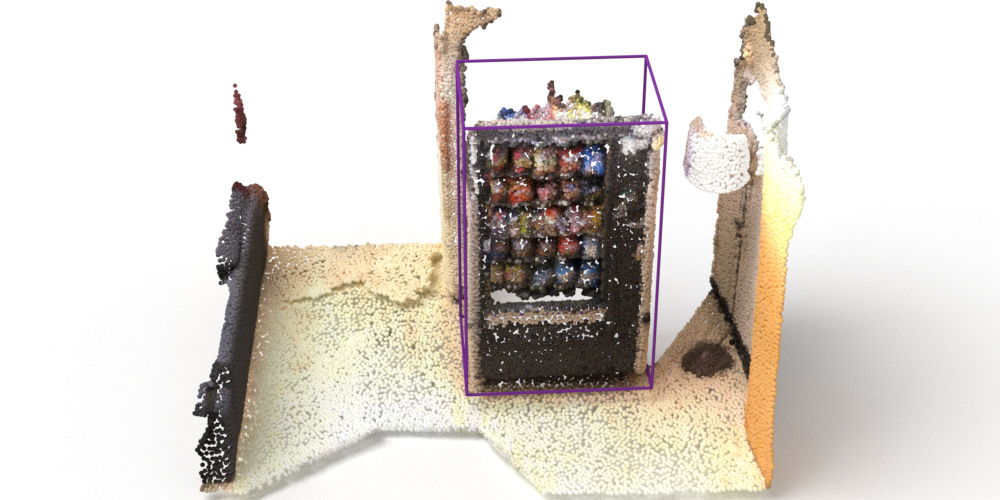} & \includegraphics[width=0.2450\columnwidth]{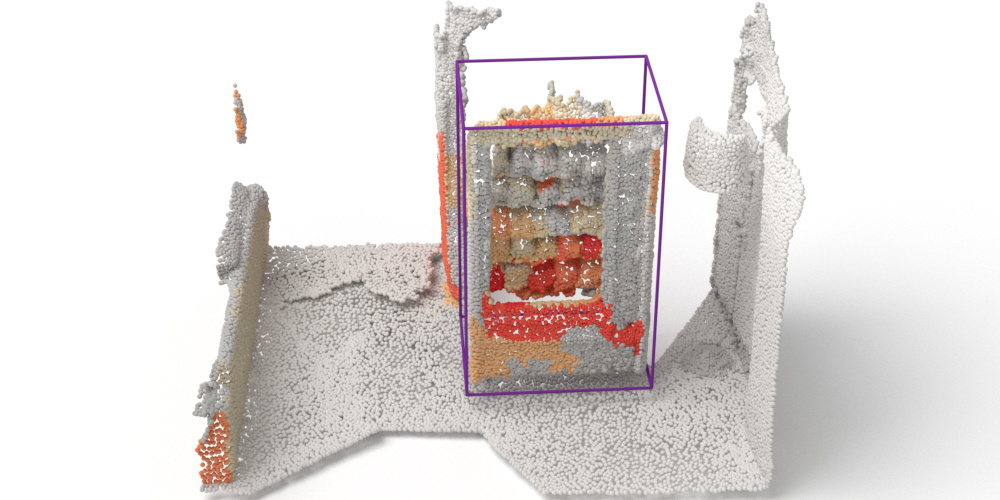}\llap{\raisebox{1.5pt}{\setlength{\fboxsep}{0.6pt}\colorbox{white}{\scriptsize\bfseries\color[HTML]{B2182B}54\%}\hspace{1.5pt}}} & \includegraphics[width=0.2450\columnwidth]{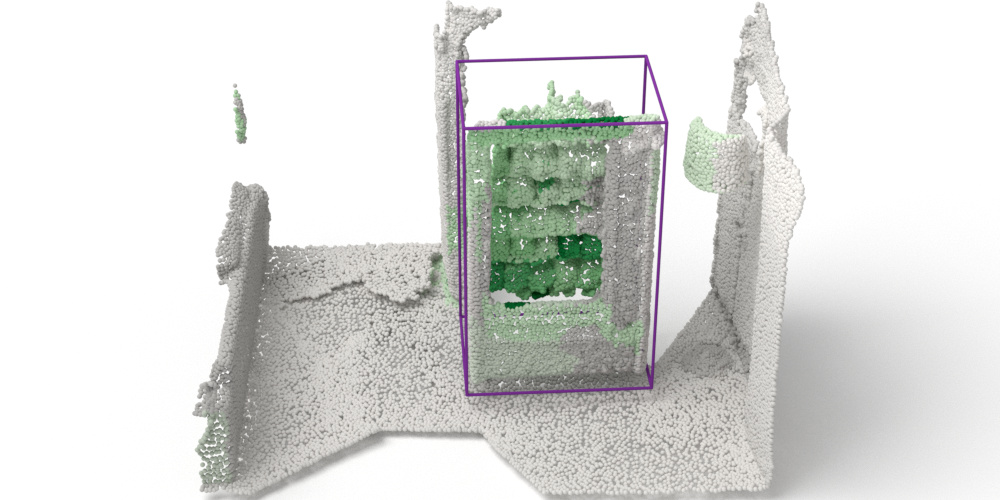}\llap{\raisebox{1.5pt}{\setlength{\fboxsep}{0.6pt}\colorbox{white}{\scriptsize\bfseries\color[HTML]{1B7837}42/128}\hspace{1.5pt}}} & \includegraphics[width=0.2450\columnwidth]{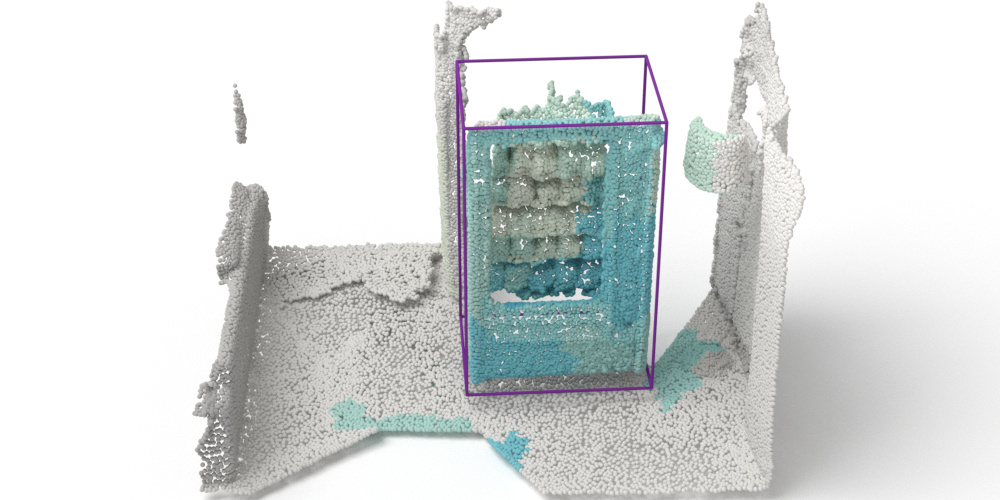}\llap{\raisebox{1.5pt}{\setlength{\fboxsep}{0.6pt}\colorbox{white}{\scriptsize\bfseries\color[HTML]{2166AC}87\%}\hspace{1.5pt}}} \\[1pt]
 & \begin{tabular}{@{}c@{}}\includegraphics[width=0.2300\columnwidth,height=0.5em]{figs/grounding_main/bar_relevance.png}\\[-1pt]\makebox[0.2300\columnwidth]{\scriptsize $1{\times}$\hfill $100{\times}$}\end{tabular} & \begin{tabular}{@{}c@{}}\includegraphics[width=0.2300\columnwidth,height=0.5em]{figs/grounding_main/bar_tokens.png}\\[-1pt]\makebox[0.2300\columnwidth]{\scriptsize $1{\times}$\hfill $50{\times}$}\end{tabular} & \begin{tabular}{@{}c@{}}\includegraphics[width=0.2300\columnwidth,height=0.5em]{figs/grounding_main/bar_attention.png}\\[-1pt]\makebox[0.2300\columnwidth]{\scriptsize $1{\times}$\hfill $30{\times}$}\end{tabular} \\
\end{tabular}
\vspace{-2mm}
\caption{\textit{Instruction-dependent allocation in one scene with Vicuna1.5-7B.} Two descriptions of one scene shift relevance $\psi$, token resolution, and LLM attention $r$. Purple boxes: targets. Numbers: target relevance, tokens, and attention. Colors: log-scaled ratios to uniform distributions or mean token resolution.}
\label{fig:supp_allocation_scene}
\end{figure}

\begin{figure}[t]
\centering
\setlength{\tabcolsep}{0pt}
\renewcommand{\arraystretch}{1}
\footnotesize
\begin{tabular}{@{}c@{\hspace{2pt}}c@{\hspace{2pt}}c@{\hspace{2pt}}c@{}}
\parbox{.242\linewidth}{\centering\bfseries Scan + target} & \parbox{.242\linewidth}{\centering\bfseries\boldmath Relevance $\psi$} & \parbox{.242\linewidth}{\centering\bfseries Resolution} & \parbox{.242\linewidth}{\centering\bfseries\boldmath Attention $r$} \\[2pt]
\end{tabular}\par
\parbox{\linewidth}{\centering\footnotesize ``wooden \textcolor[HTML]{7B3294}{\textbf{door}} that is in the open position. the \textcolor[HTML]{7B3294}{\textbf{door}} is pushed against the wall and next to a~waste~basket.''}
\par\vspace{1pt}
\begin{tabular}{@{}c@{\hspace{2pt}}c@{\hspace{2pt}}c@{\hspace{2pt}}c@{}}
\includegraphics[width=.242\linewidth]{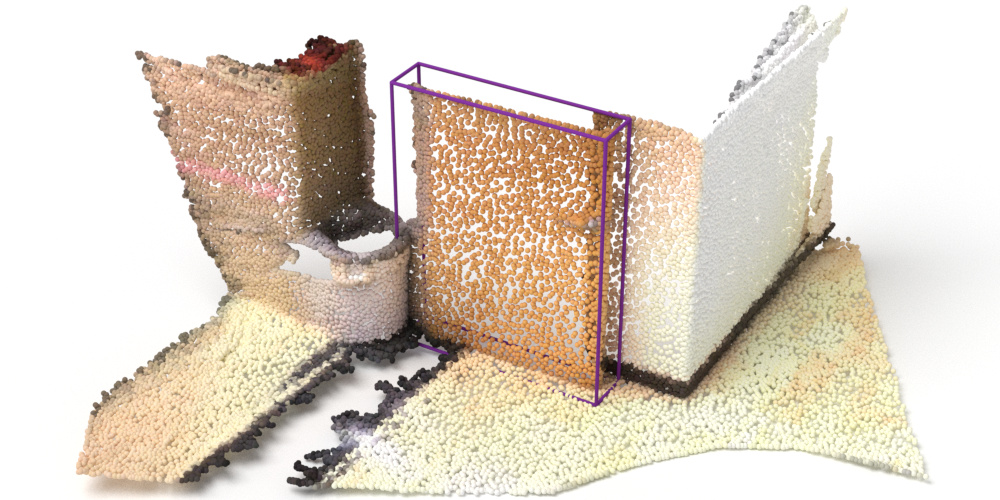} & \includegraphics[width=.242\linewidth]{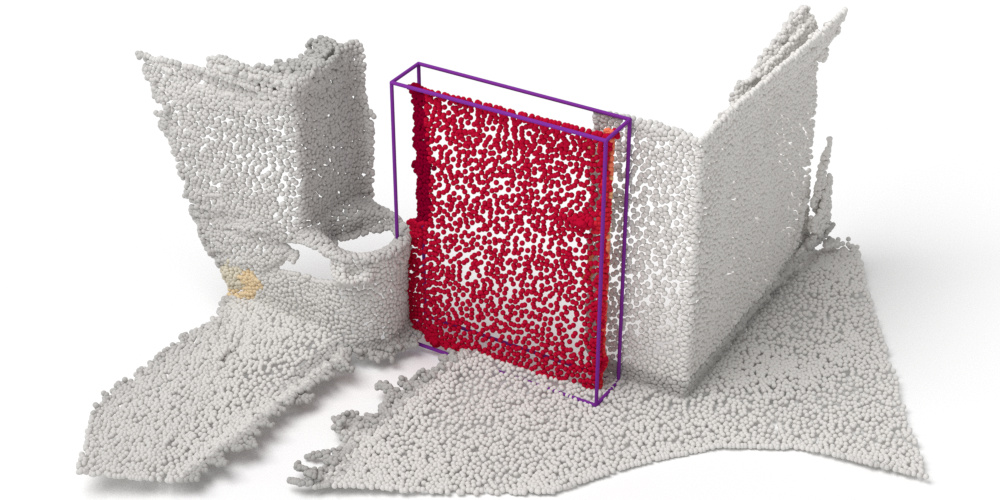}\llap{\raisebox{1.5pt}{\setlength{\fboxsep}{0.8pt}\colorbox{white}{\scriptsize\bfseries\color[HTML]{B2182B}38\%}\hspace{1.5pt}}} & \includegraphics[width=.242\linewidth]{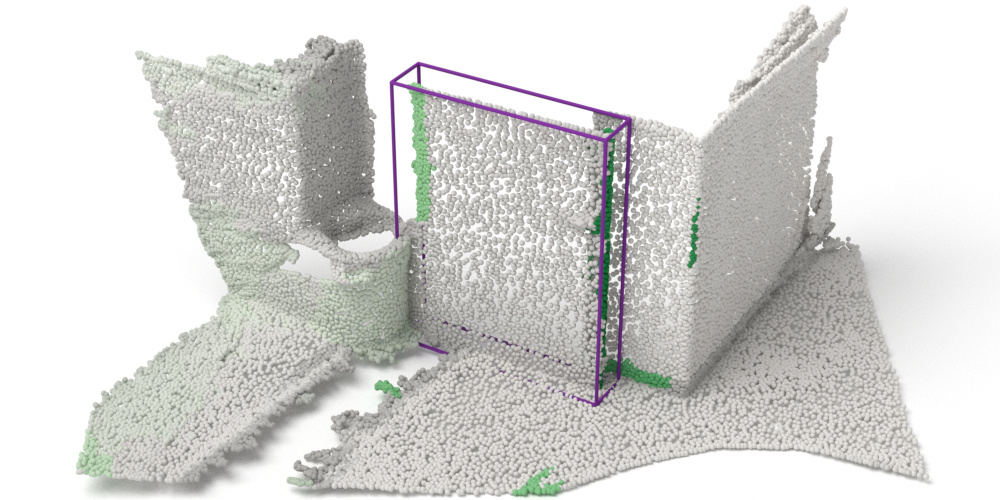}\llap{\raisebox{1.5pt}{\setlength{\fboxsep}{0.8pt}\colorbox{white}{\scriptsize\bfseries\color[HTML]{1B7837}12/128}\hspace{1.5pt}}} & \includegraphics[width=.242\linewidth]{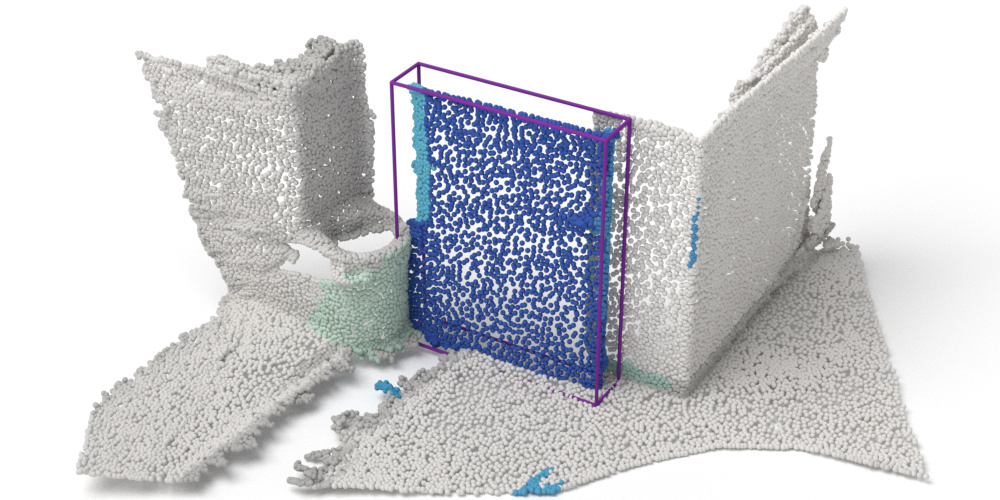}\llap{\raisebox{1.5pt}{\setlength{\fboxsep}{0.8pt}\colorbox{white}{\scriptsize\bfseries\color[HTML]{2166AC}88\%}\hspace{1.5pt}}}
\end{tabular}\par\vspace{3pt}
\parbox{\linewidth}{\centering\footnotesize ``it is a tall floor \textcolor[HTML]{7B3294}{\textbf{lamp}} with a white shade. it is next to the snack machine. it is behind the doorway. it is also next to the white wall and it is in~the~corner.''}
\par\vspace{1pt}
\begin{tabular}{@{}c@{\hspace{2pt}}c@{\hspace{2pt}}c@{\hspace{2pt}}c@{}}
\includegraphics[width=.242\linewidth]{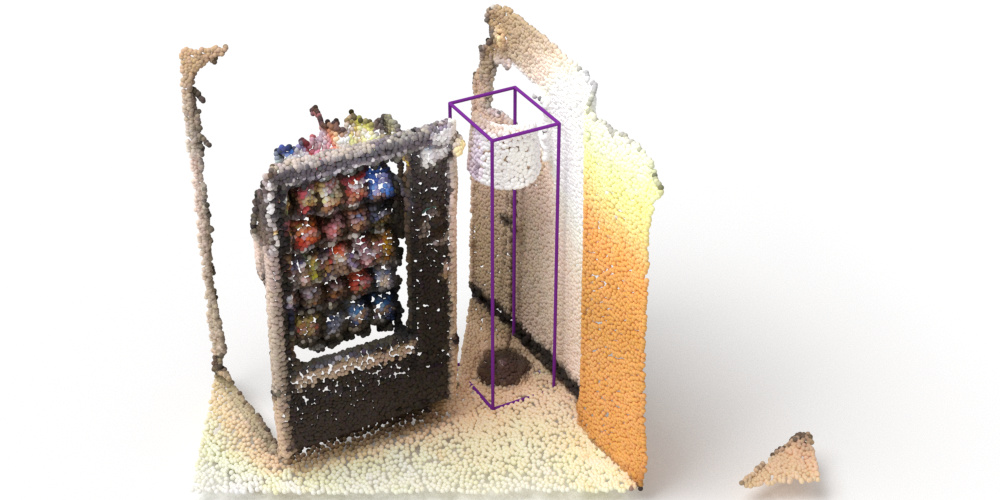} & \includegraphics[width=.242\linewidth]{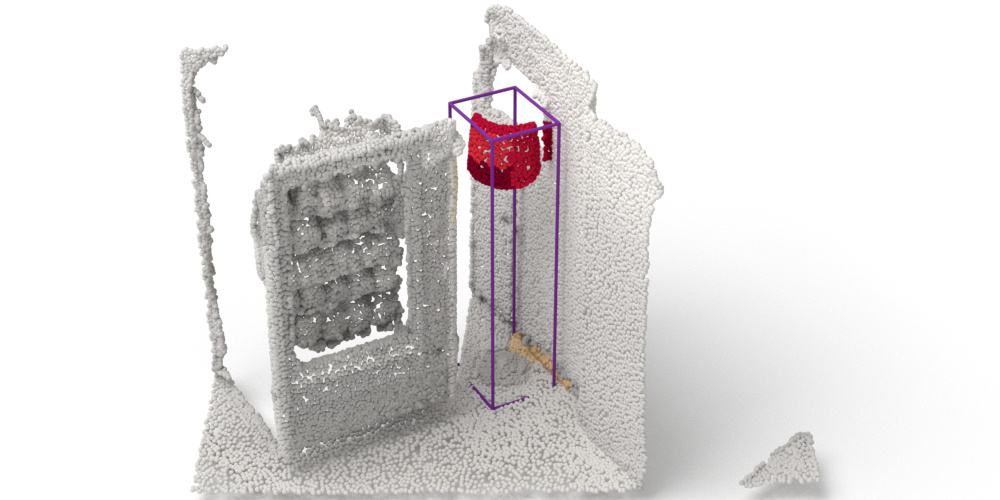}\llap{\raisebox{1.5pt}{\setlength{\fboxsep}{0.8pt}\colorbox{white}{\scriptsize\bfseries\color[HTML]{B2182B}31\%}\hspace{1.5pt}}} & \includegraphics[width=.242\linewidth]{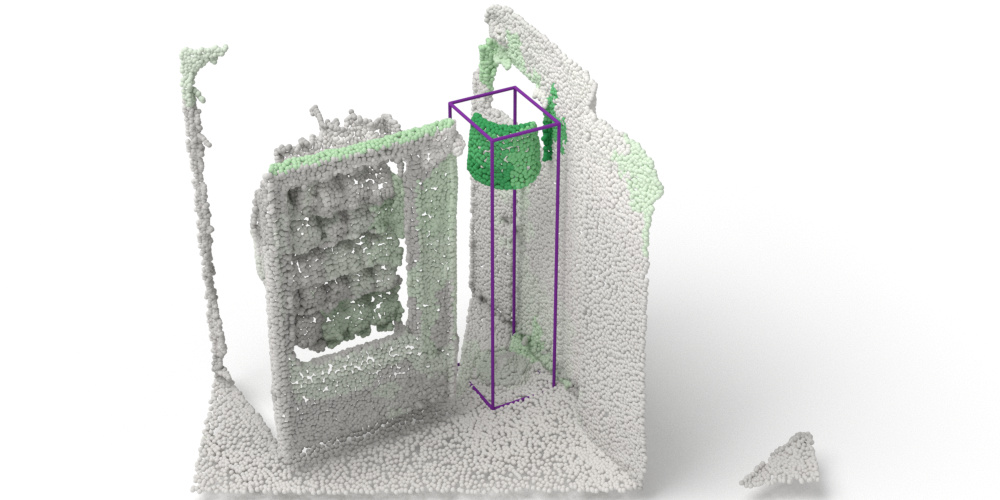}\llap{\raisebox{1.5pt}{\setlength{\fboxsep}{0.8pt}\colorbox{white}{\scriptsize\bfseries\color[HTML]{1B7837}7/128}\hspace{1.5pt}}} & \includegraphics[width=.242\linewidth]{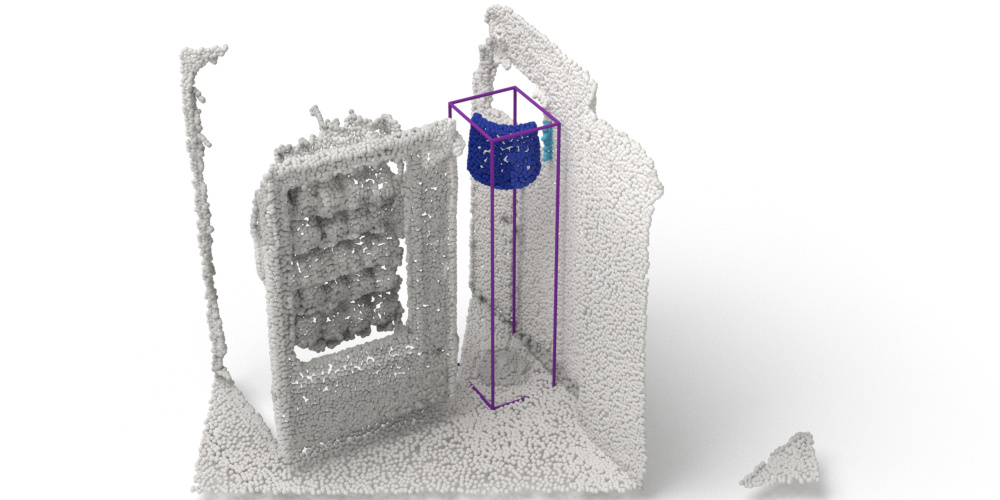}\llap{\raisebox{1.5pt}{\setlength{\fboxsep}{0.8pt}\colorbox{white}{\scriptsize\bfseries\color[HTML]{2166AC}63\%}\hspace{1.5pt}}}
\end{tabular}\par\vspace{3pt}
\begin{tabular}{@{}c@{\hspace{2pt}}c@{\hspace{2pt}}c@{\hspace{2pt}}c@{}}
\makebox[.242\linewidth]{} & \makebox[.242\linewidth]{\begin{tabular}{@{}c@{}}\includegraphics[width=.222\linewidth,height=.55em]{figs/grounding_diverse/bar_relevance.png}\\[-.5pt]\makebox[.222\linewidth]{\footnotesize $1{\times}$\hfill $100{\times}$}\end{tabular}} & \makebox[.242\linewidth]{\begin{tabular}{@{}c@{}}\includegraphics[width=.222\linewidth,height=.55em]{figs/grounding_diverse/bar_tokens.png}\\[-.5pt]\makebox[.222\linewidth]{\footnotesize $1{\times}$\hfill $50{\times}$}\end{tabular}} & \makebox[.242\linewidth]{\begin{tabular}{@{}c@{}}\includegraphics[width=.222\linewidth,height=.55em]{figs/grounding_diverse/bar_attention.png}\\[-.5pt]\makebox[.222\linewidth]{\footnotesize $1{\times}$\hfill $30{\times}$}\end{tabular}}
\end{tabular}
\vspace{-2mm}
\caption{\textit{Additional allocation examples with Vicuna1.5-7B.} Door and lamp descriptions of one scene.}
\label{fig:grounding_backbones_extra}
\end{figure}

\mypara{Allocation within one scene.}
\Cref{fig:supp_allocation_scene} shows two descriptions of one scene,
and \cref{fig:grounding_backbones_extra} adds door and lamp
descriptions of the same scene. In each case, relevance, fine tokens,
and LLM attention move to the described object.

\begin{figure}[t]
\centering
\scriptsize
\setlength{\aboverulesep}{1pt}\setlength{\belowrulesep}{1pt}
\begin{tabular}{@{}c@{\hspace{1.5pt}}c@{\hspace{1.5pt}}c@{\hspace{1.5pt}}c@{}}
\scriptsize\bfseries\boldmath\begin{tabular}[b]{@{}c@{}}Scan\\+ target\end{tabular} & \scriptsize\bfseries\boldmath\begin{tabular}[b]{@{}c@{}}Relevance $\psi$\\($\mathcal{L}_{\mathrm{grd}}$)\end{tabular} & \scriptsize\bfseries\boldmath\begin{tabular}[b]{@{}c@{}}Token\\resolution\end{tabular} & \scriptsize\bfseries\boldmath\begin{tabular}[b]{@{}c@{}}LLM attention\\$r$ ($\mathcal{L}_{\mathrm{attn}}$)\end{tabular} \\[2pt]
\multicolumn{4}{@{}l@{}}{\parbox{\columnwidth}{\raggedright\scriptsize {\color{black!55}\scshape ScanRefer}\enspace``the round \textcolor[HTML]{7B3294}{\textbf{table}} with the black top is in the corner of the room. two black office chairs around the \textcolor[HTML]{7B3294}{\textbf{table}}.''}} \\[1pt]
\includegraphics[width=0.2450\columnwidth]{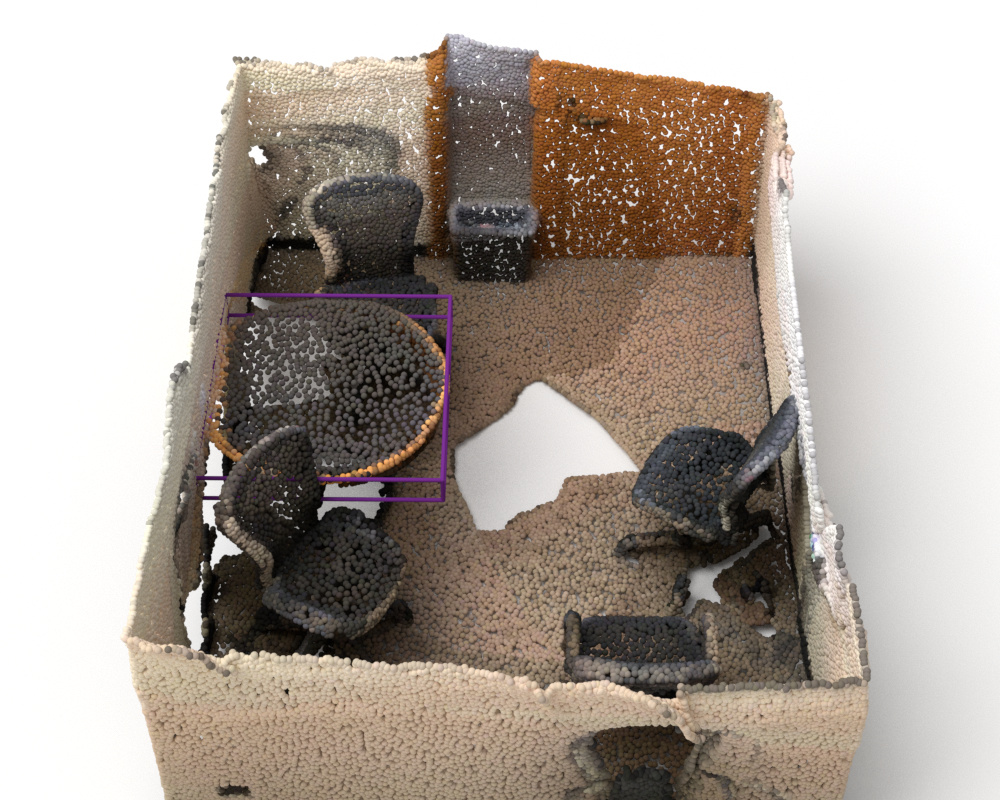} & \includegraphics[width=0.2450\columnwidth]{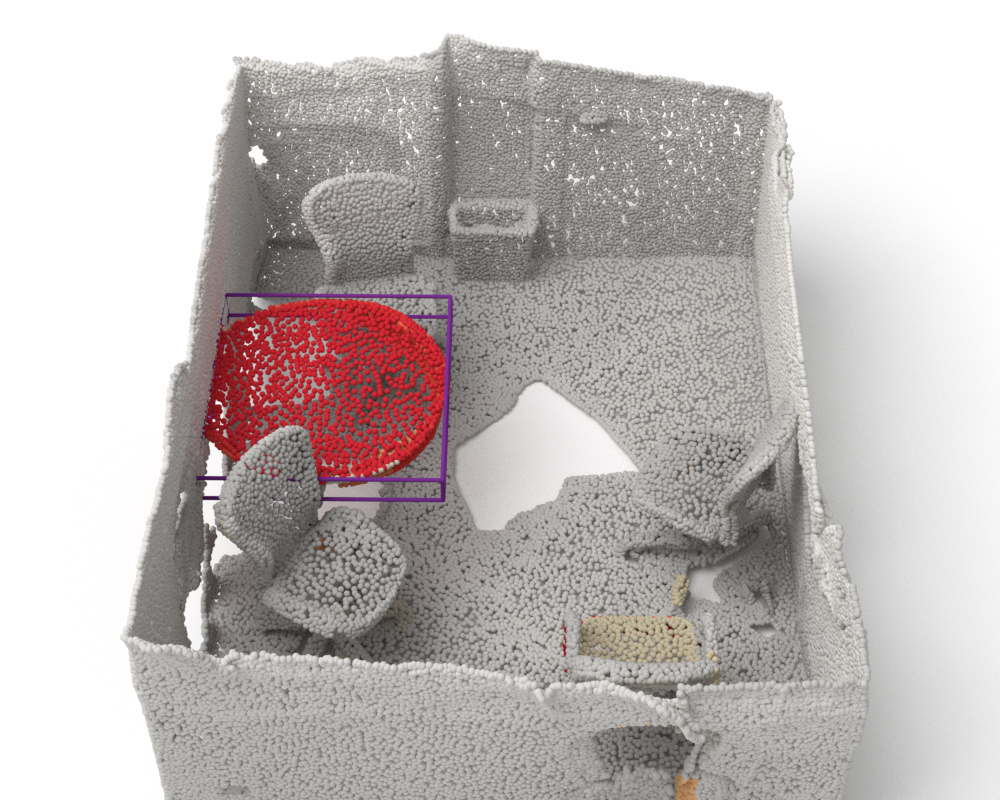}\llap{\raisebox{1.5pt}{\setlength{\fboxsep}{0.6pt}\colorbox{white}{\scriptsize\bfseries\color[HTML]{B2182B}68\%}\hspace{1.5pt}}} & \includegraphics[width=0.2450\columnwidth]{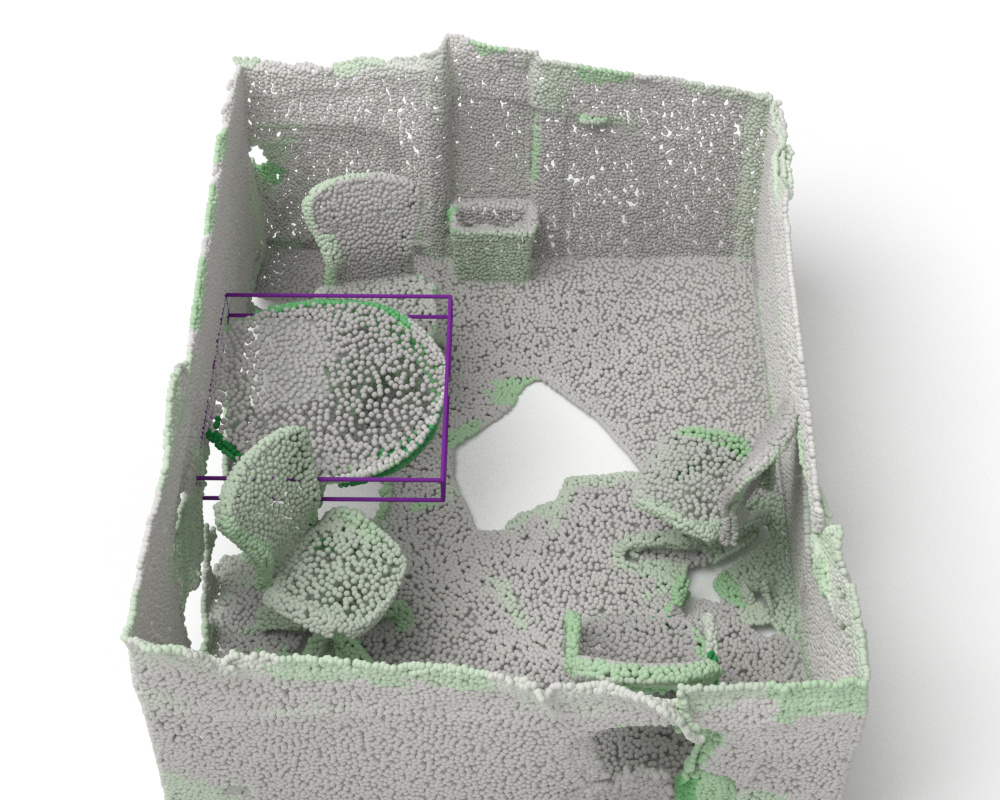}\llap{\raisebox{1.5pt}{\setlength{\fboxsep}{0.6pt}\colorbox{white}{\scriptsize\bfseries\color[HTML]{1B7837}16/128}\hspace{1.5pt}}} & \includegraphics[width=0.2450\columnwidth]{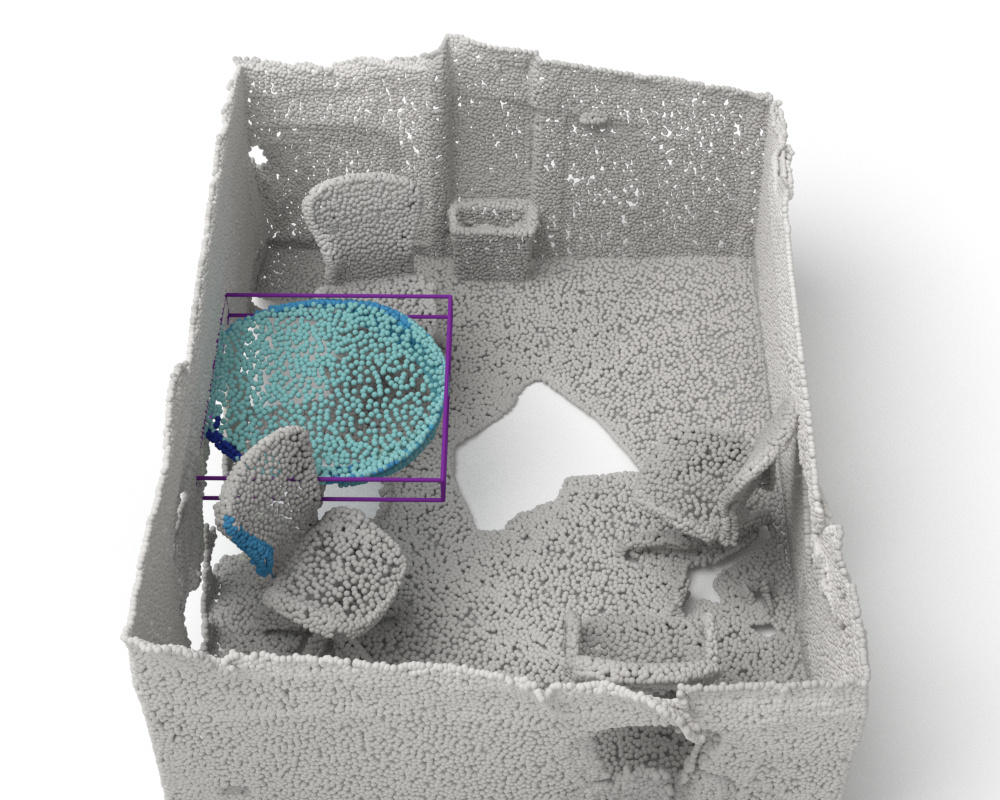}\llap{\raisebox{1.5pt}{\setlength{\fboxsep}{0.6pt}\colorbox{white}{\scriptsize\bfseries\color[HTML]{2166AC}83\%}\hspace{1.5pt}}} \\[1pt]
\multicolumn{4}{@{}l@{}}{\parbox{\columnwidth}{\raggedright\scriptsize {\color{black!55}\scshape ScanQA}\enspace``What type of \textcolor[HTML]{7B3294}{\textbf{chair}} is in front of a \textcolor[HTML]{7B3294}{\textbf{whiteboard}}?''}} \\[1pt]
\includegraphics[width=0.2450\columnwidth]{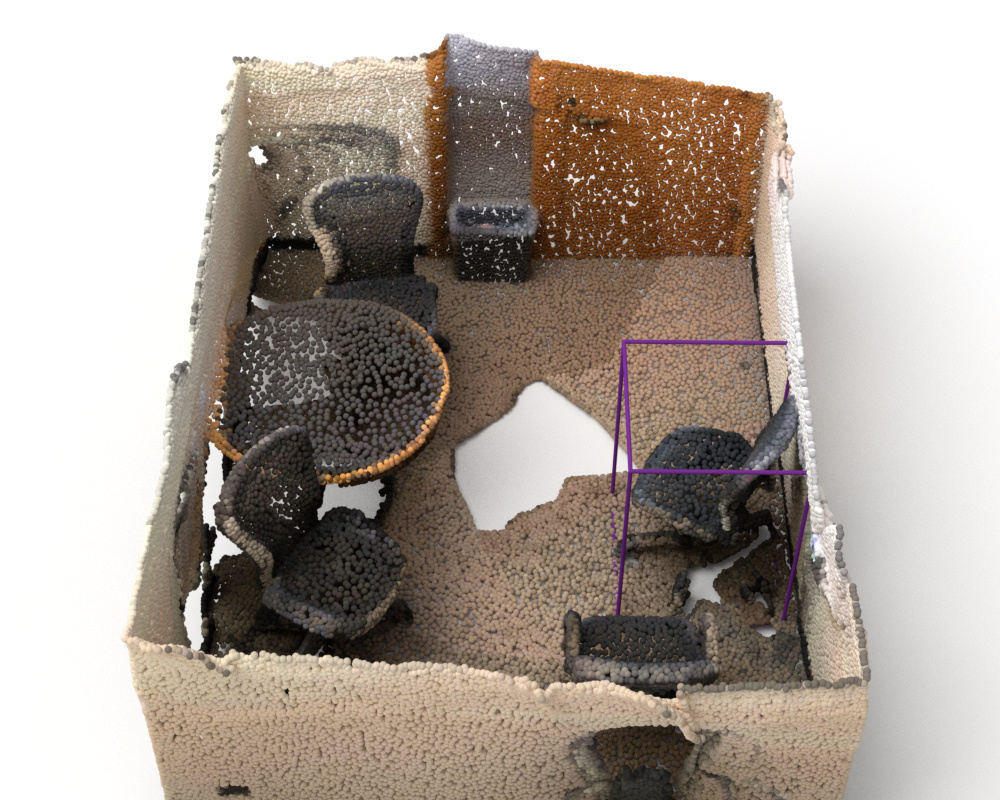} & \includegraphics[width=0.2450\columnwidth]{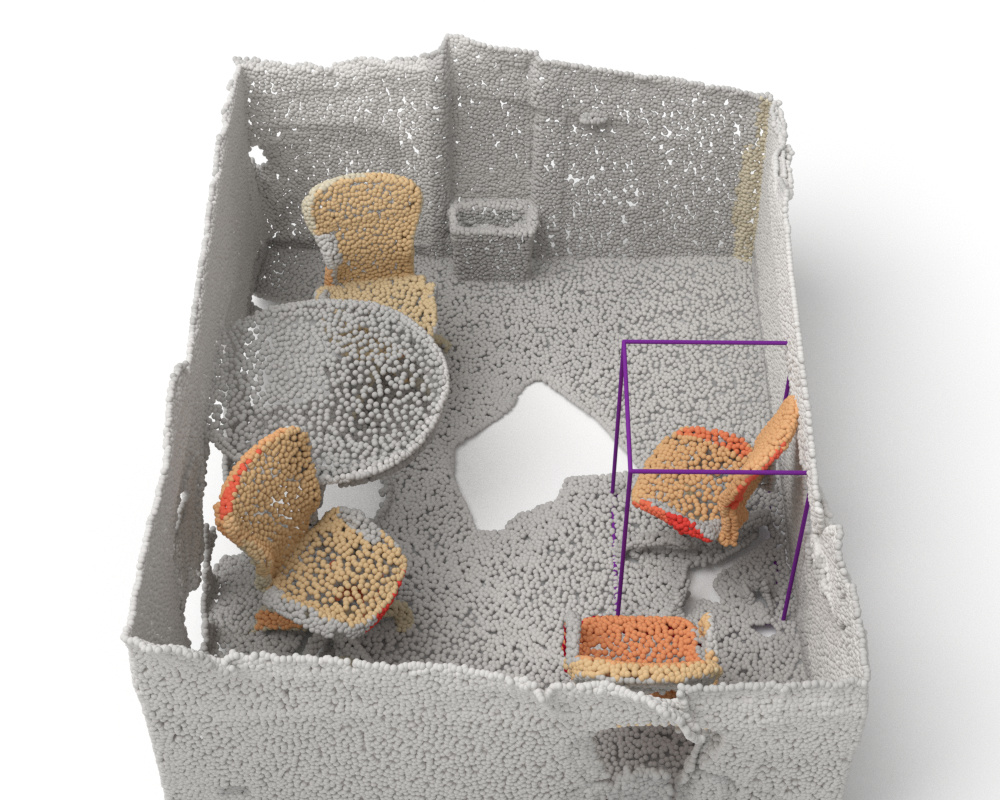}\llap{\raisebox{1.5pt}{\setlength{\fboxsep}{0.6pt}\colorbox{white}{\scriptsize\bfseries\color[HTML]{B2182B}21\%}\hspace{1.5pt}}} & \includegraphics[width=0.2450\columnwidth]{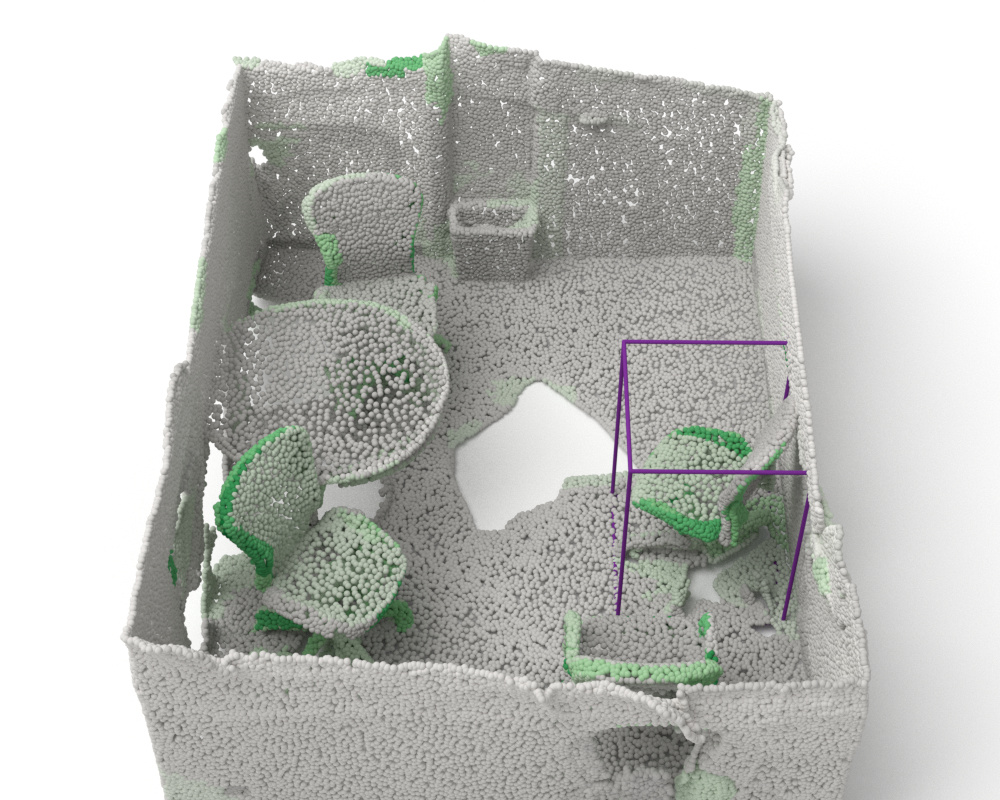}\llap{\raisebox{1.5pt}{\setlength{\fboxsep}{0.6pt}\colorbox{white}{\scriptsize\bfseries\color[HTML]{1B7837}28/128}\hspace{1.5pt}}} & \includegraphics[width=0.2450\columnwidth]{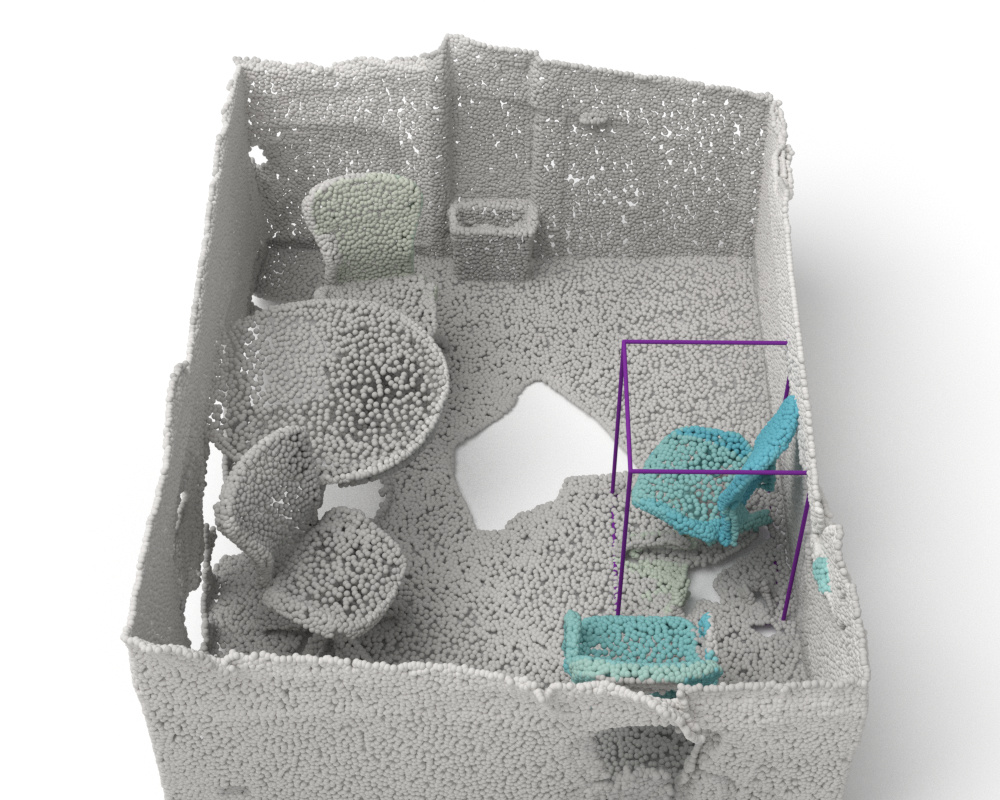}\llap{\raisebox{1.5pt}{\setlength{\fboxsep}{0.6pt}\colorbox{white}{\scriptsize\bfseries\color[HTML]{2166AC}42\%}\hspace{1.5pt}}} \\[1pt]
\multicolumn{4}{@{}l@{}}{\parbox{\columnwidth}{\raggedright\scriptsize {\color{black!55}\scshape Scan2Cap}\enspace``Describe this object \textcolor[HTML]{7B3294}{\textbf{$\langle$visual prompt$\rangle$}} in the given 3D scene.''}} \\[1pt]
\includegraphics[width=0.2450\columnwidth]{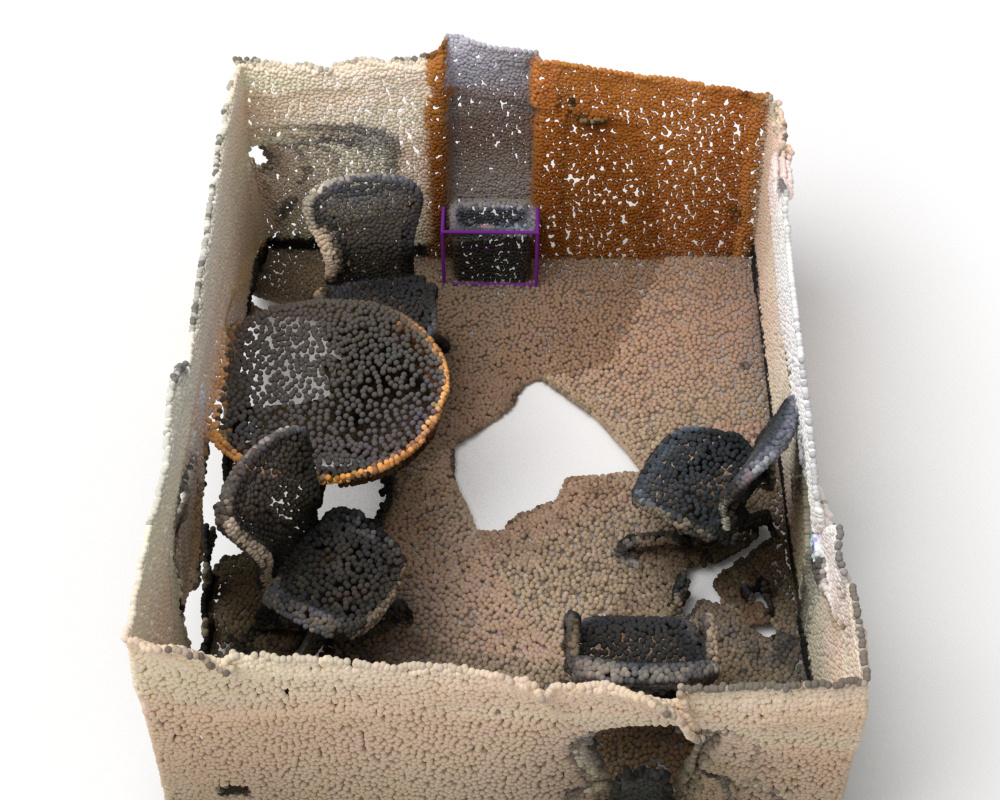} & \includegraphics[width=0.2450\columnwidth]{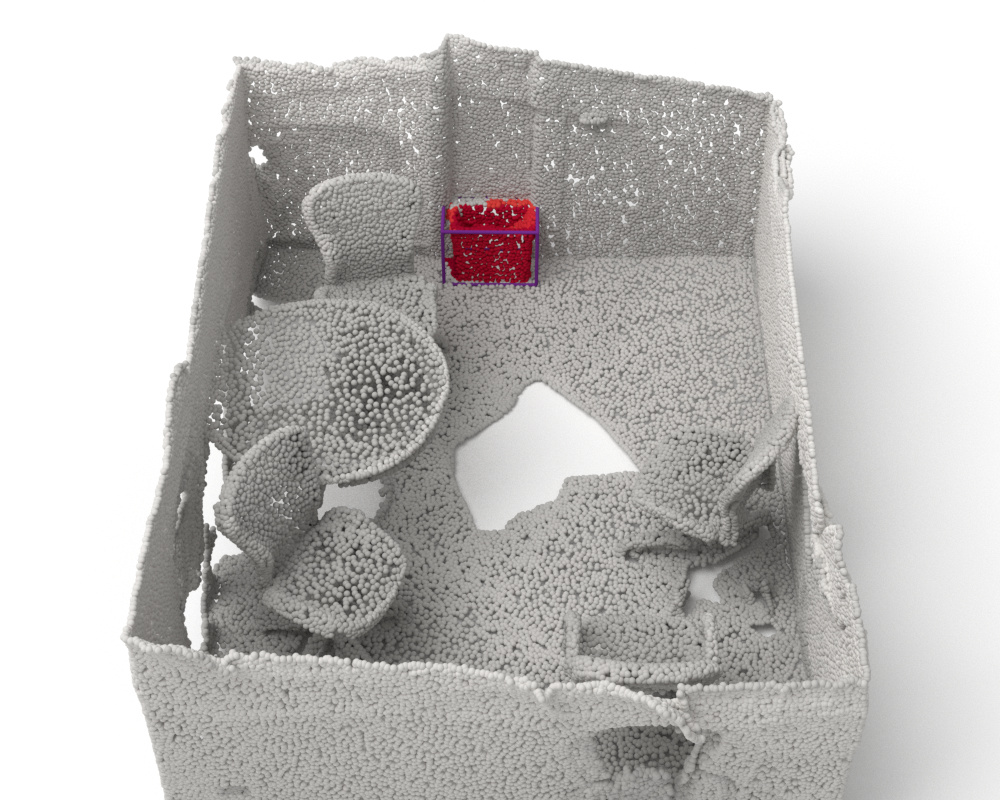}\llap{\raisebox{1.5pt}{\setlength{\fboxsep}{0.6pt}\colorbox{white}{\scriptsize\bfseries\color[HTML]{B2182B}100\%}\hspace{1.5pt}}} & \includegraphics[width=0.2450\columnwidth]{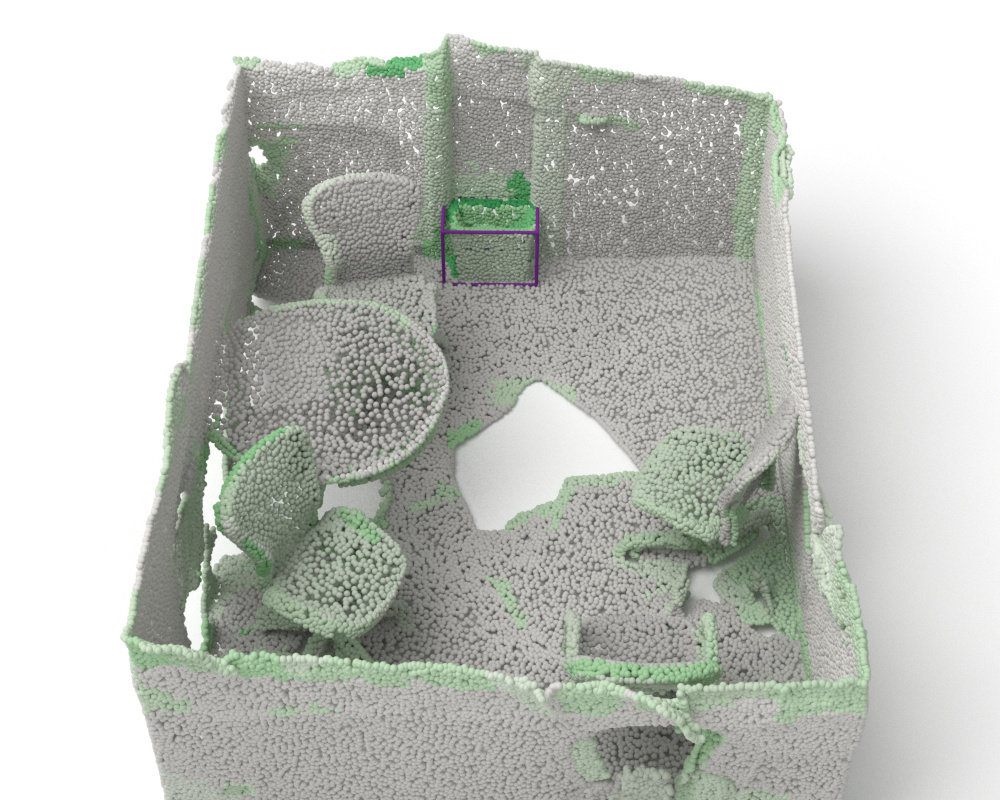}\llap{\raisebox{1.5pt}{\setlength{\fboxsep}{0.6pt}\colorbox{white}{\scriptsize\bfseries\color[HTML]{1B7837}9/128}\hspace{1.5pt}}} & \includegraphics[width=0.2450\columnwidth]{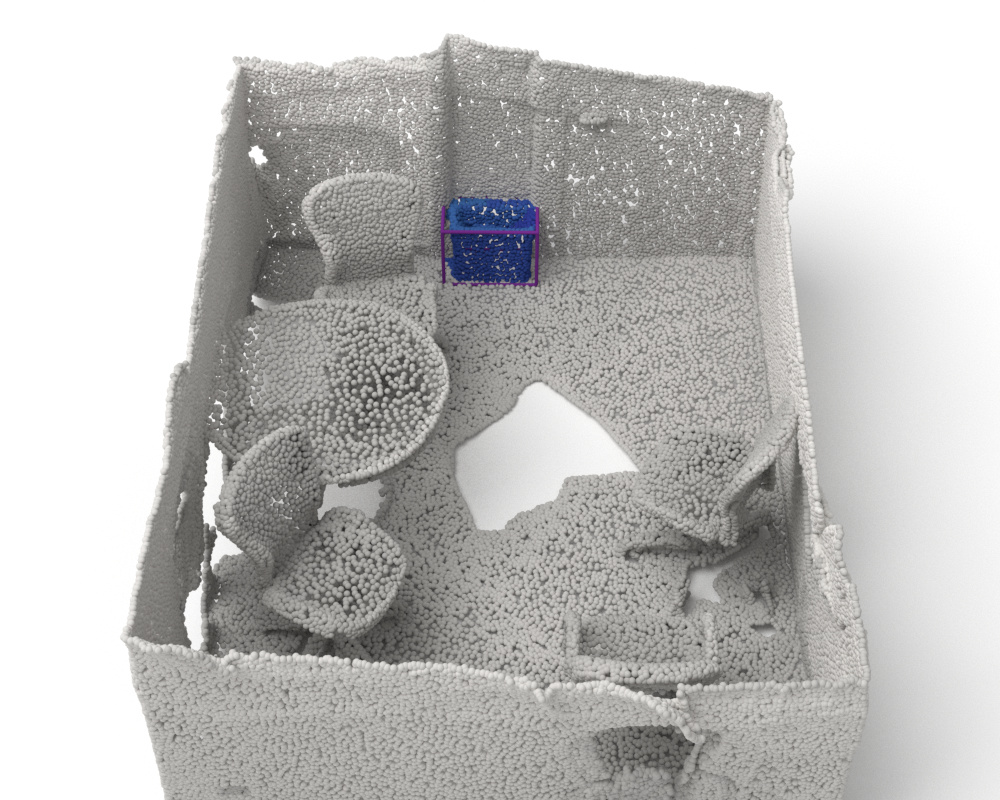}\llap{\raisebox{1.5pt}{\setlength{\fboxsep}{0.6pt}\colorbox{white}{\scriptsize\bfseries\color[HTML]{2166AC}99\%}\hspace{1.5pt}}} \\[1pt]
 & \begin{tabular}{@{}c@{}}\includegraphics[width=0.2300\columnwidth,height=0.5em]{figs/grounding_main/bar_relevance.png}\\[-1pt]\makebox[0.2300\columnwidth]{\scriptsize $1{\times}$\hfill $100{\times}$}\end{tabular} & \begin{tabular}{@{}c@{}}\includegraphics[width=0.2300\columnwidth,height=0.5em]{figs/grounding_main/bar_tokens.png}\\[-1pt]\makebox[0.2300\columnwidth]{\scriptsize $1{\times}$\hfill $50{\times}$}\end{tabular} & \begin{tabular}{@{}c@{}}\includegraphics[width=0.2300\columnwidth,height=0.5em]{figs/grounding_main/bar_attention.png}\\[-1pt]\makebox[0.2300\columnwidth]{\scriptsize $1{\times}$\hfill $30{\times}$}\end{tabular} \\
\end{tabular}
\vspace{-2mm}
\caption{\textit{Instruction-dependent allocation across tasks with Vicuna1.5-7B.} A description, a question, and a captioning visual prompt in one scene, shown from the same view. Purple boxes: targets, for the question an annotated answer object. Numbers: target relevance, tokens, and attention.}
\label{fig:supp_tasks}
\end{figure}

\mypara{Allocation across tasks.}
\supprev{\Cref{fig:supp_tasks} shows a referring description, a question, and a captioning visual prompt in one office scene, all rendered from the same view. Relevance, fine tokens, and LLM attention shift toward the described table, the chair queried relative to the whiteboard, and the prompted trash can.}

\subsection{Comparison with 3D-LLaVA}
\label{sec:supp_visual_compare}

\begin{figure}[t]
\centering
\scriptsize
\setlength{\aboverulesep}{1pt}\setlength{\belowrulesep}{1pt}
\providecommand{\swapnum}[2]{\llap{\raisebox{1.5pt}{\setlength{\fboxsep}{0.6pt}\colorbox{white}{\scriptsize\bfseries\color[HTML]{#1}#2}\hspace{1.5pt}}}}
\begin{tabular}{@{}c@{\hspace{1.5pt}}c@{\hspace{1.5pt}}c@{\hspace{1.5pt}}c@{\hspace{1.5pt}}c@{}}
\multicolumn{3}{c}{\scriptsize\bfseries \ourmethod{}} & \multicolumn{2}{c}{\scriptsize\bfseries 3D-LLaVA} \\[-1pt]
\cmidrule(r){1-3}\cmidrule(l){4-5}
\scriptsize\bfseries\boldmath Relevance $\psi$ & \scriptsize\bfseries Tokens & \scriptsize\bfseries Mask & \scriptsize\bfseries Tokens & \scriptsize\bfseries Mask \\[2pt]
\multicolumn{5}{@{}l@{}}{\parbox{\columnwidth}{\raggedright\scriptsize ``the \textcolor[HTML]{7B3294}{\textbf{coffee}} \textcolor[HTML]{7B3294}{\textbf{table}} is just to the left of center of the back wall of the room. the coffee table is directly in front of a chair with circular black workspace arm and to the right of a red seat.''}} \\[1pt]
\includegraphics[width=0.1944\columnwidth]{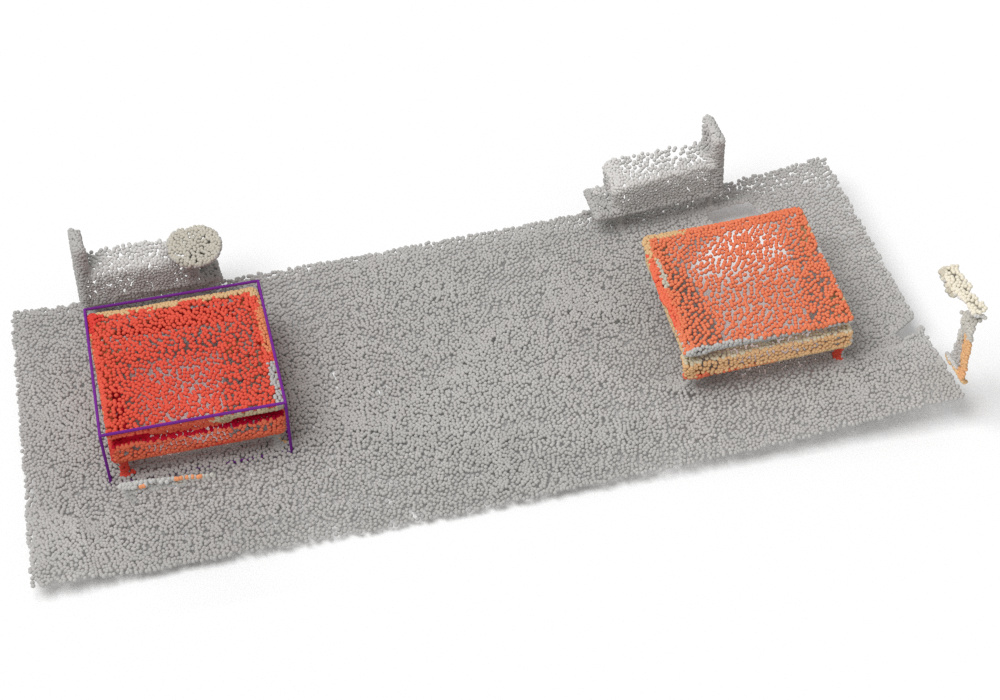}\swapnum{B2182B}{60\%} & \includegraphics[width=0.1944\columnwidth]{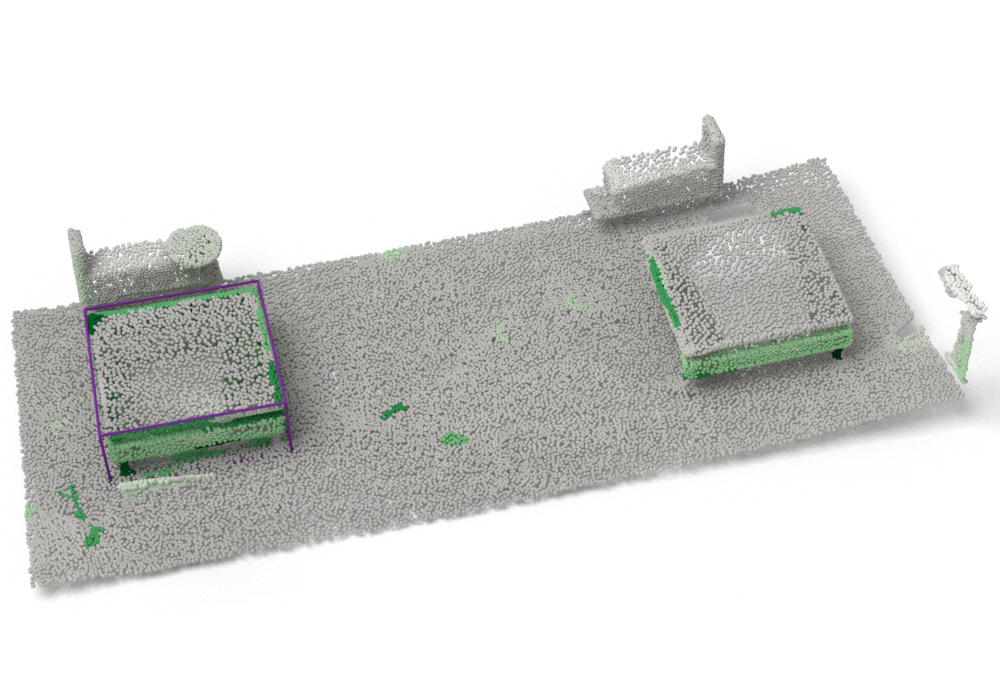}\swapnum{1B7837}{40/128} & \includegraphics[width=0.1944\columnwidth]{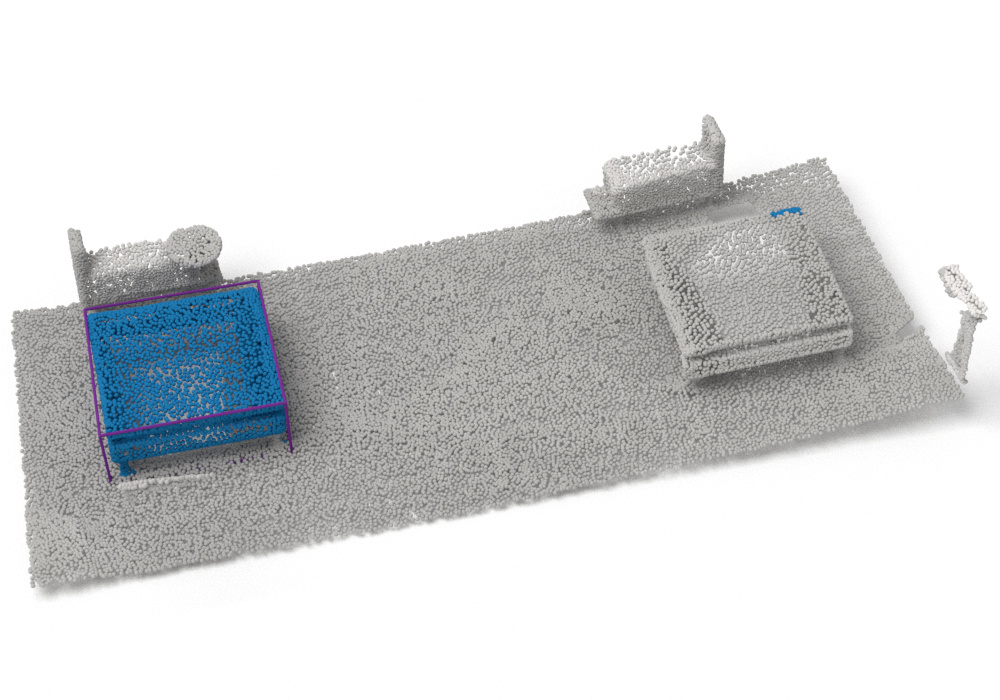}\swapnum{0571B0}{0.99} & \includegraphics[width=0.1944\columnwidth]{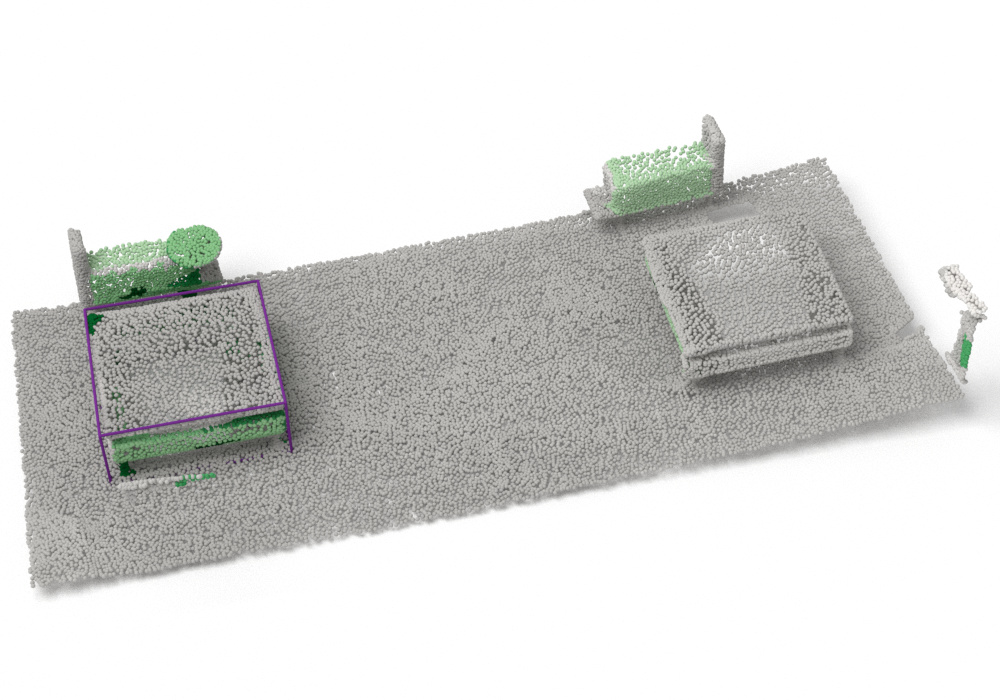}\swapnum{1B7837}{19/128} & \includegraphics[width=0.1944\columnwidth]{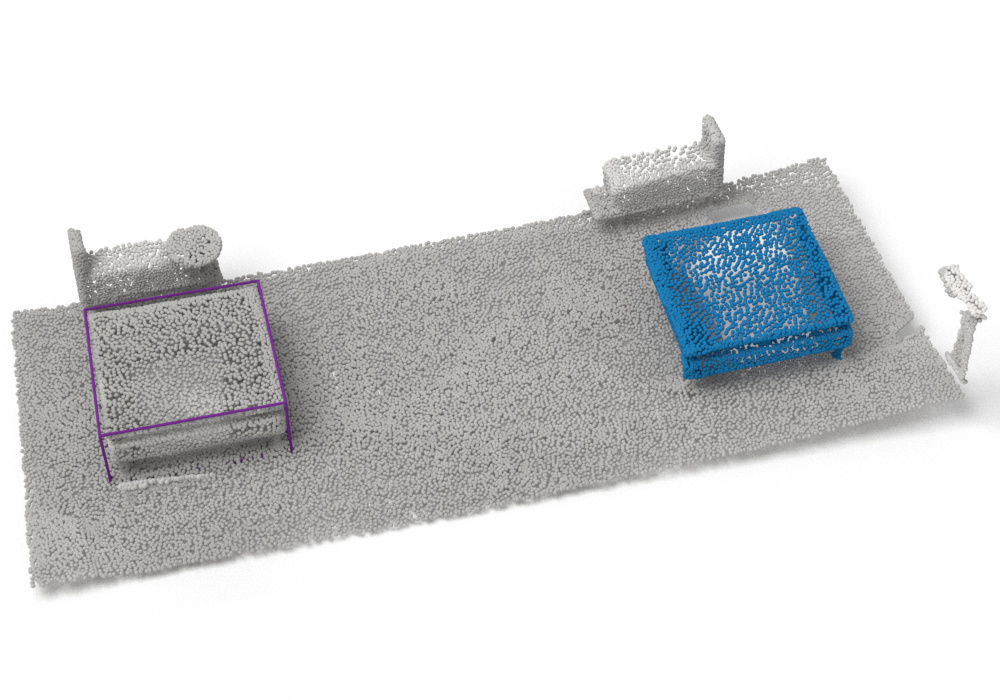}\swapnum{0571B0}{0.00} \\[4.5pt]
\multicolumn{5}{@{}l@{}}{\parbox{\columnwidth}{\raggedright\scriptsize ``the small \textcolor[HTML]{7B3294}{\textbf{kitchen}} \textcolor[HTML]{7B3294}{\textbf{cabinet}}. the cabinet is left of the stove.''}} \\[1pt]
\includegraphics[width=0.1944\columnwidth]{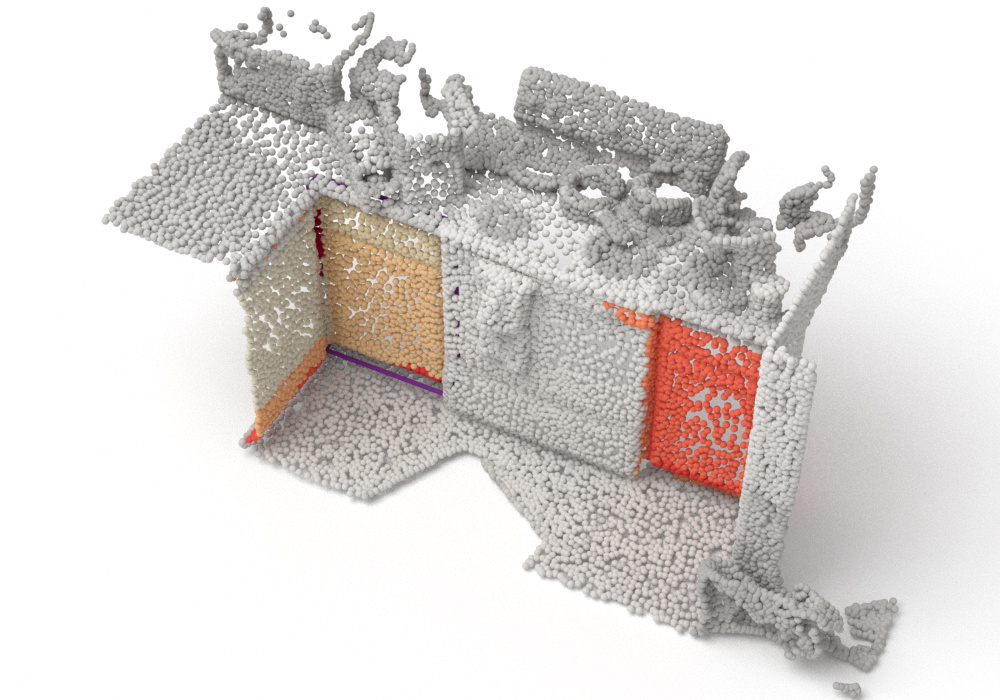}\swapnum{B2182B}{5\%} & \includegraphics[width=0.1944\columnwidth]{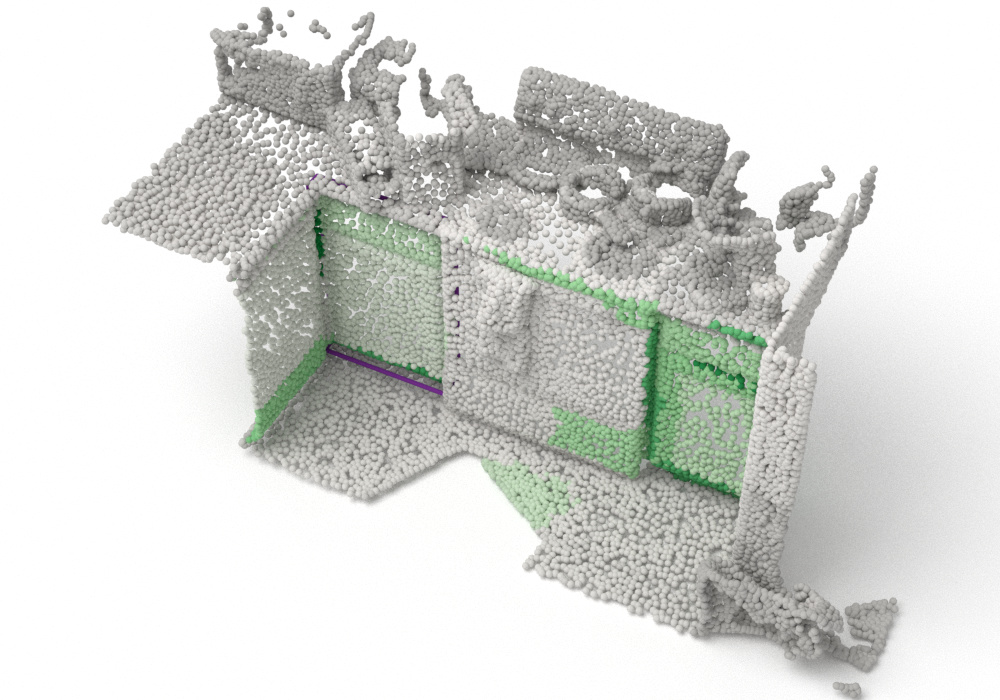}\swapnum{1B7837}{4/128} & \includegraphics[width=0.1944\columnwidth]{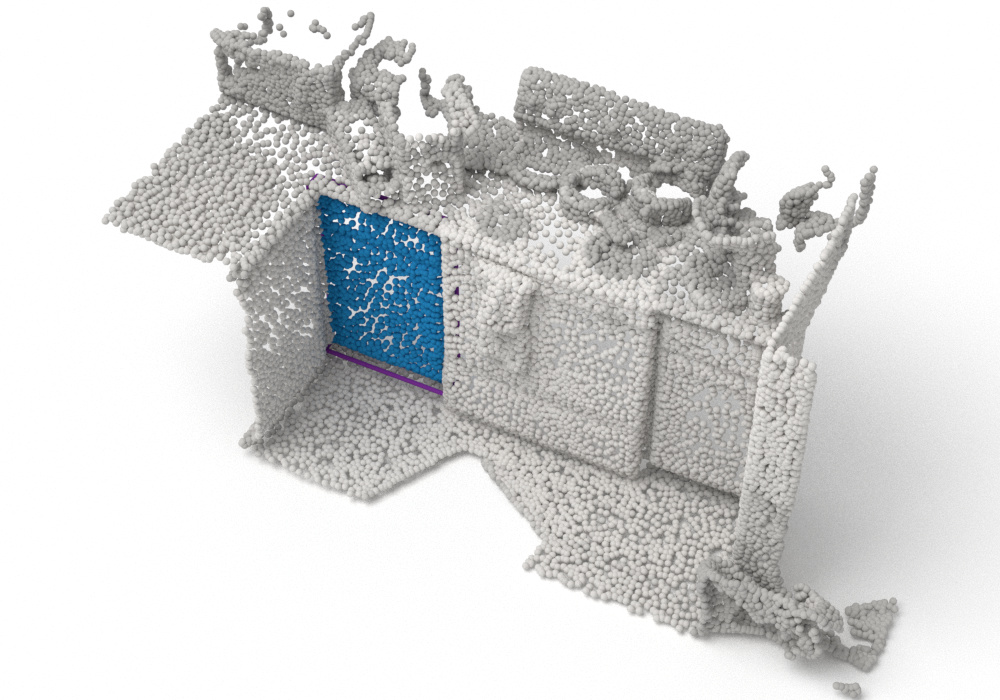}\swapnum{0571B0}{1.00} & \includegraphics[width=0.1944\columnwidth]{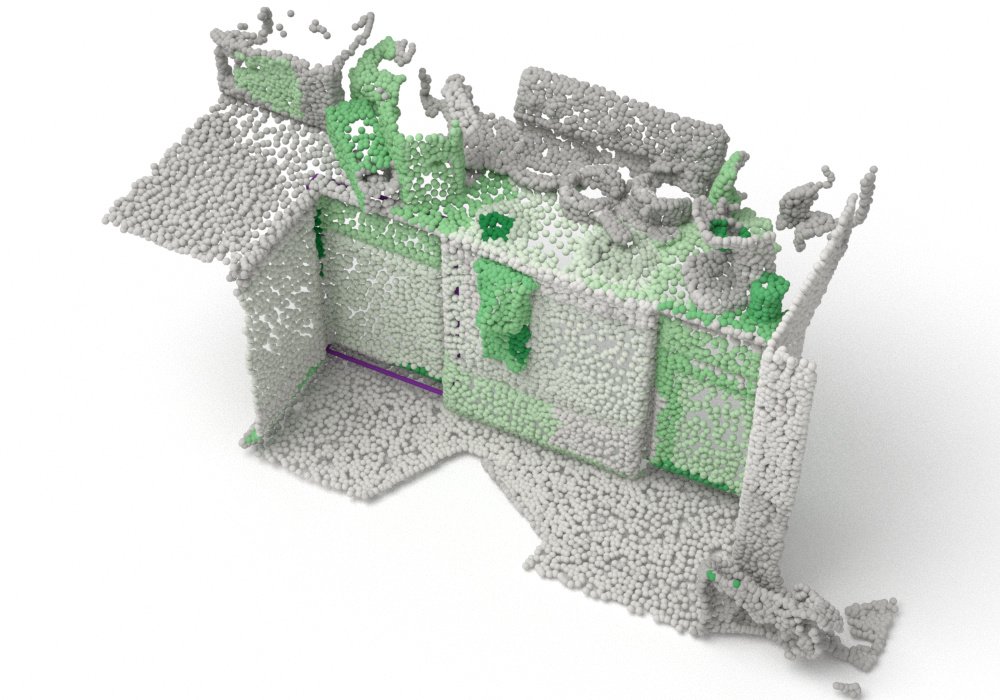}\swapnum{1B7837}{3/128} & \includegraphics[width=0.1944\columnwidth]{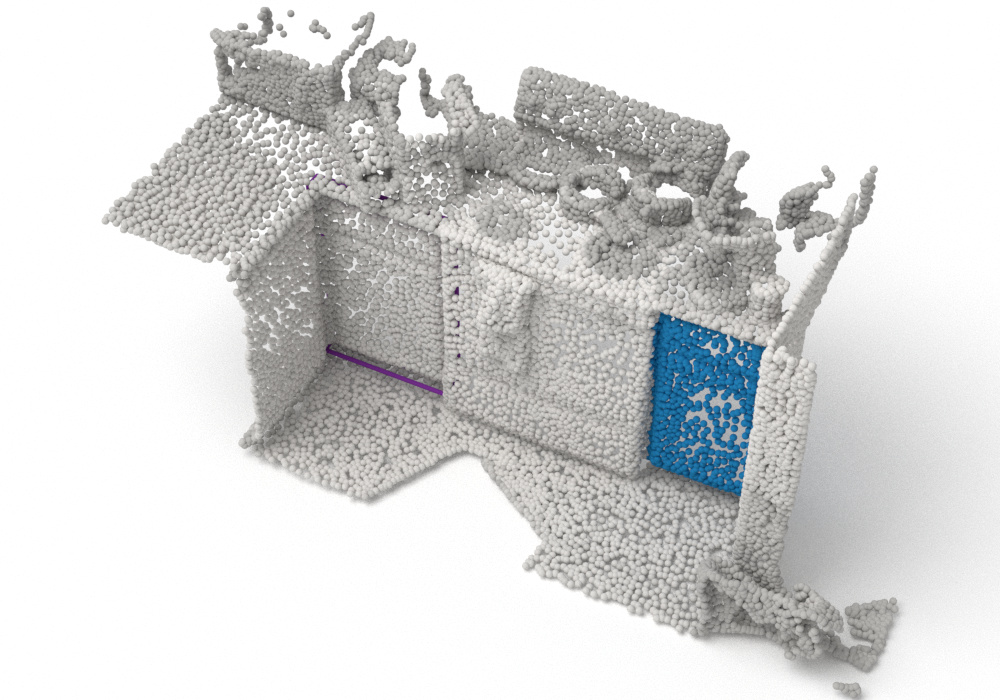}\swapnum{0571B0}{0.00} \\[4.5pt]
\multicolumn{5}{@{}l@{}}{\parbox{\columnwidth}{\raggedright\scriptsize ``\textcolor[HTML]{7B3294}{\textbf{file}} \textcolor[HTML]{7B3294}{\textbf{cabinet}} next to the window. it is at the bottom left of the room behind a desk.''}} \\[1pt]
\includegraphics[width=0.1944\columnwidth]{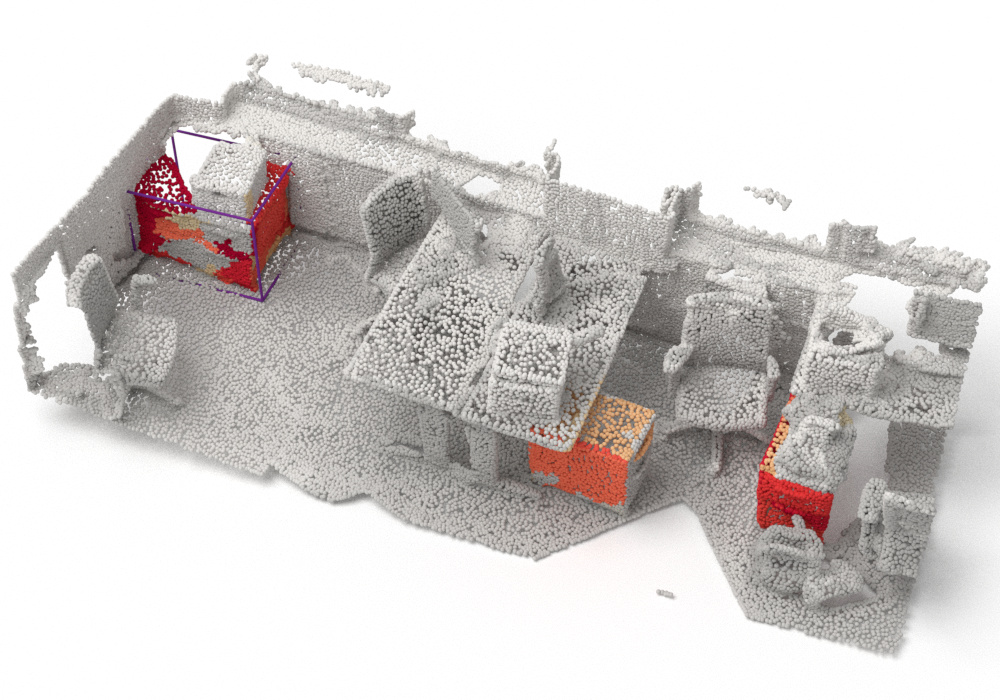}\swapnum{B2182B}{29\%} & \includegraphics[width=0.1944\columnwidth]{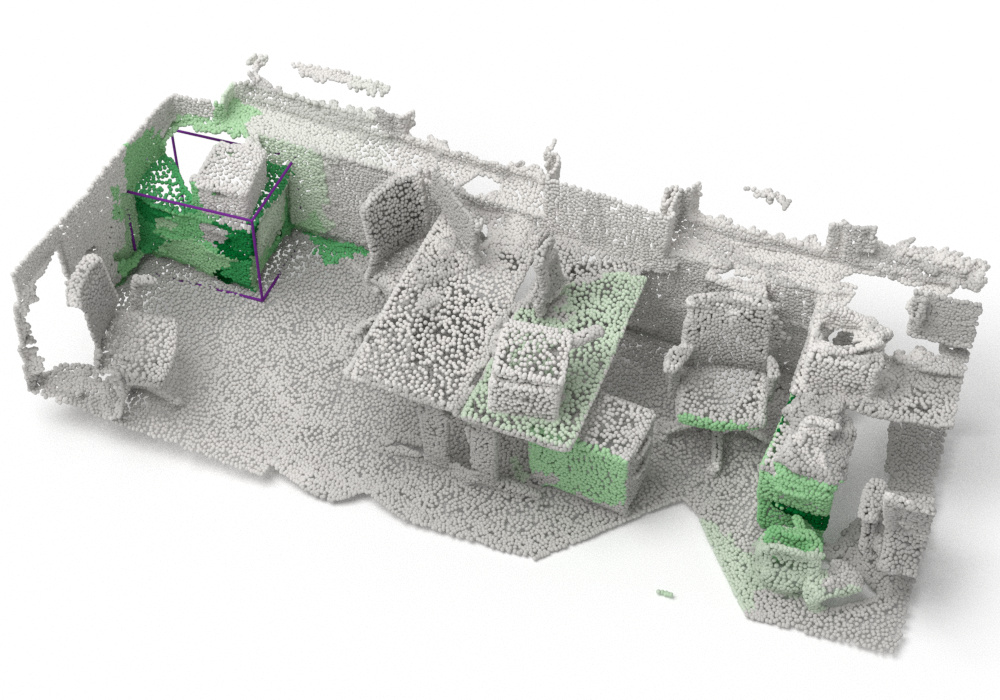}\swapnum{1B7837}{19/128} & \includegraphics[width=0.1944\columnwidth]{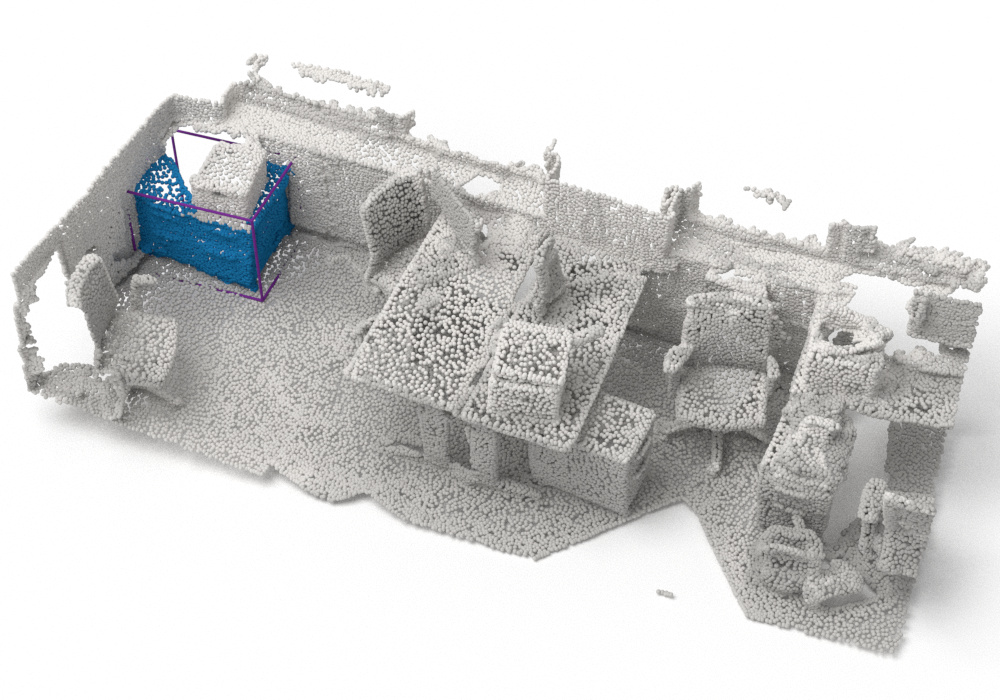}\swapnum{0571B0}{0.98} & \includegraphics[width=0.1944\columnwidth]{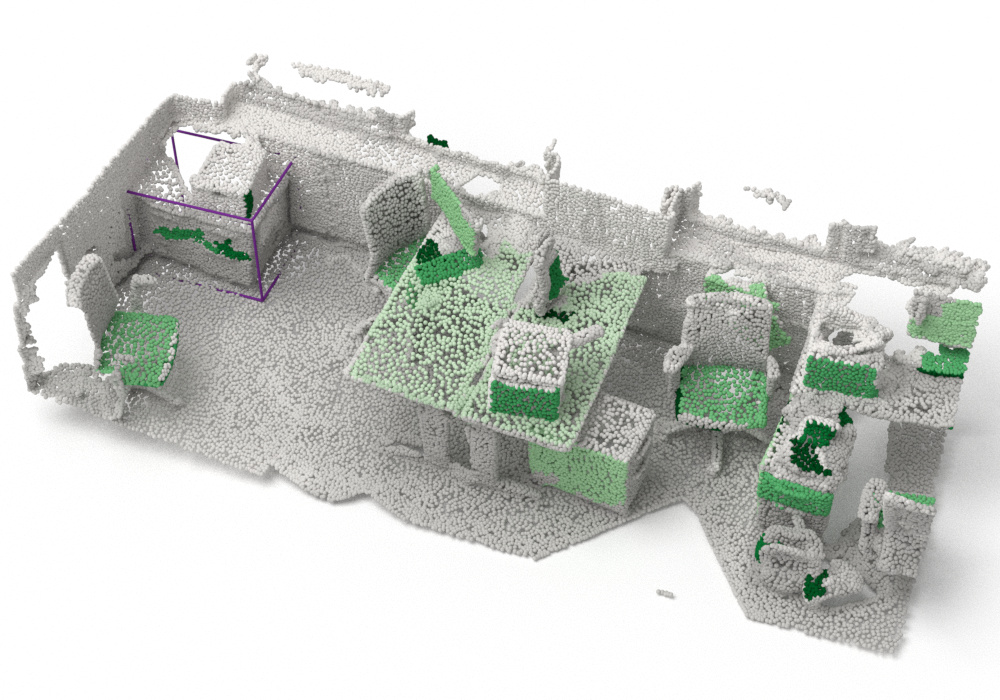}\swapnum{1B7837}{2/128} & \includegraphics[width=0.1944\columnwidth]{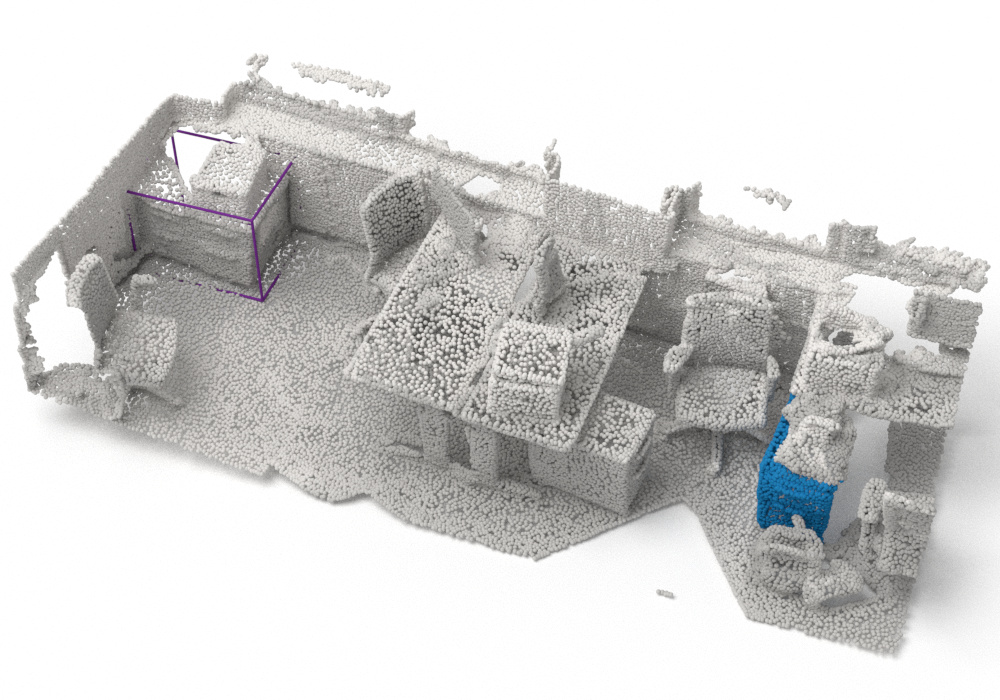}\swapnum{0571B0}{0.00} \\[4.5pt]
\multicolumn{5}{@{}l@{}}{\parbox{\columnwidth}{\raggedright\scriptsize ``a wood \textcolor[HTML]{7B3294}{\textbf{cabinet}} that is up against the wall. a kleenex box is sitting on top of it and it is below a wall ac unit.''}} \\[1pt]
\includegraphics[width=0.1944\columnwidth]{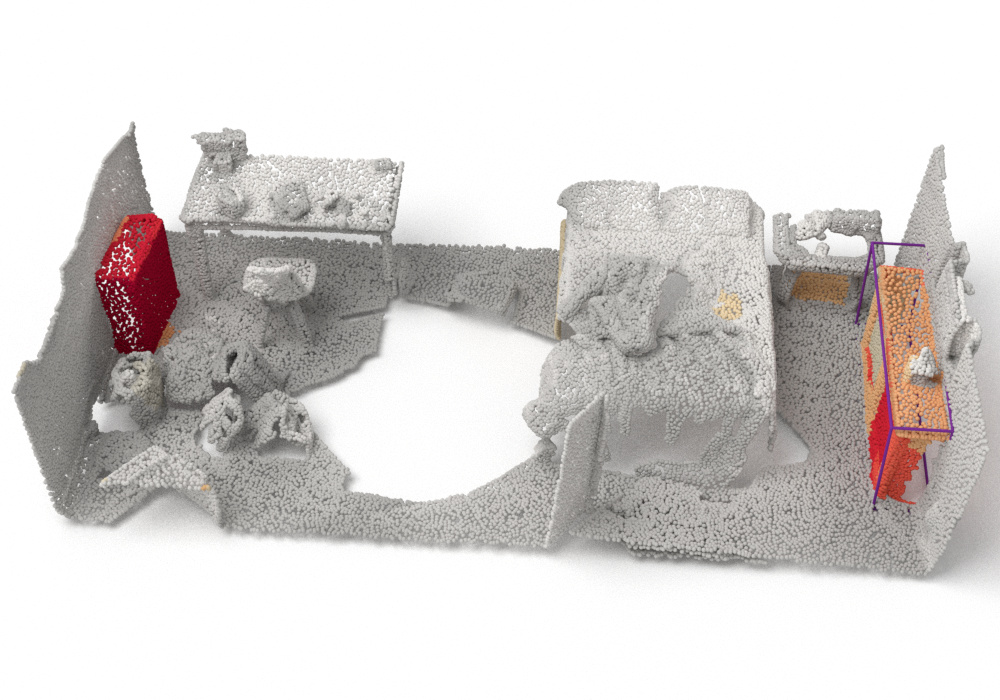}\swapnum{B2182B}{35\%} & \includegraphics[width=0.1944\columnwidth]{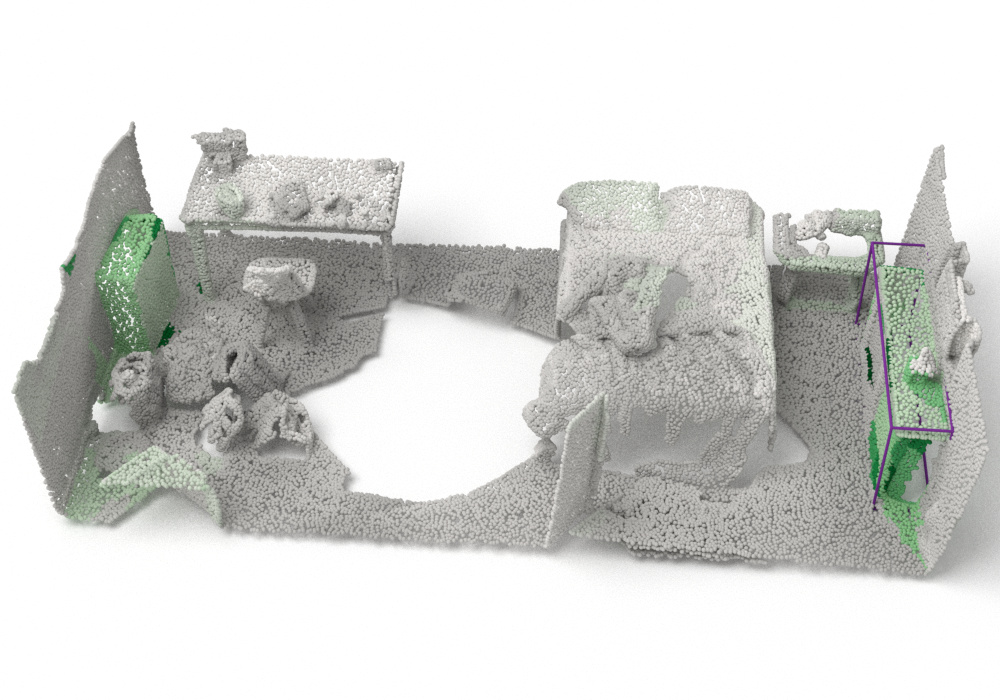}\swapnum{1B7837}{24/128} & \includegraphics[width=0.1944\columnwidth]{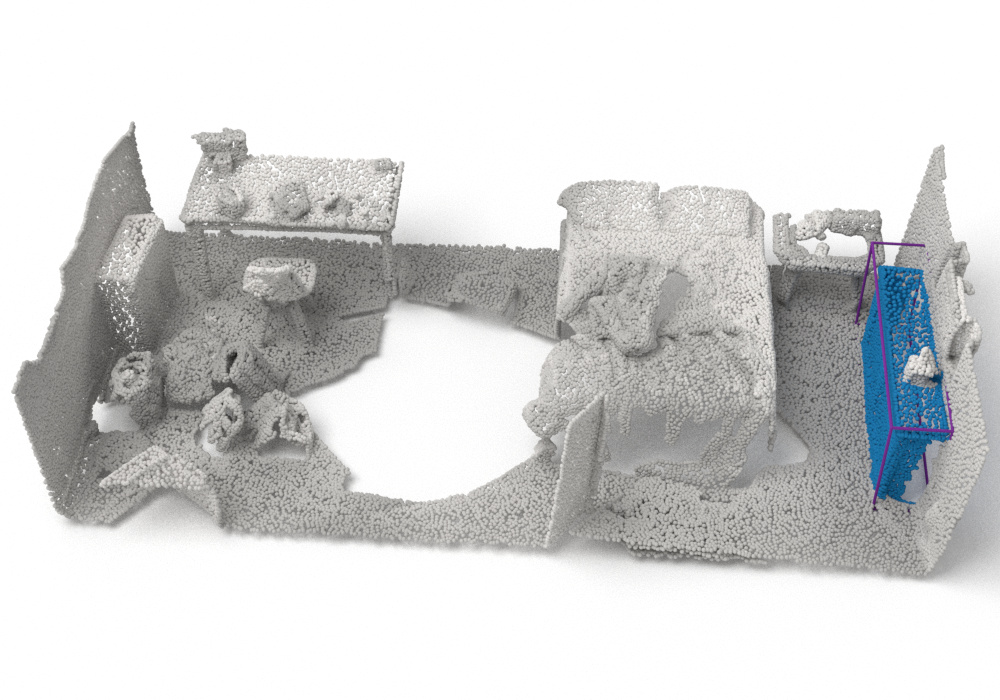}\swapnum{0571B0}{0.99} & \includegraphics[width=0.1944\columnwidth]{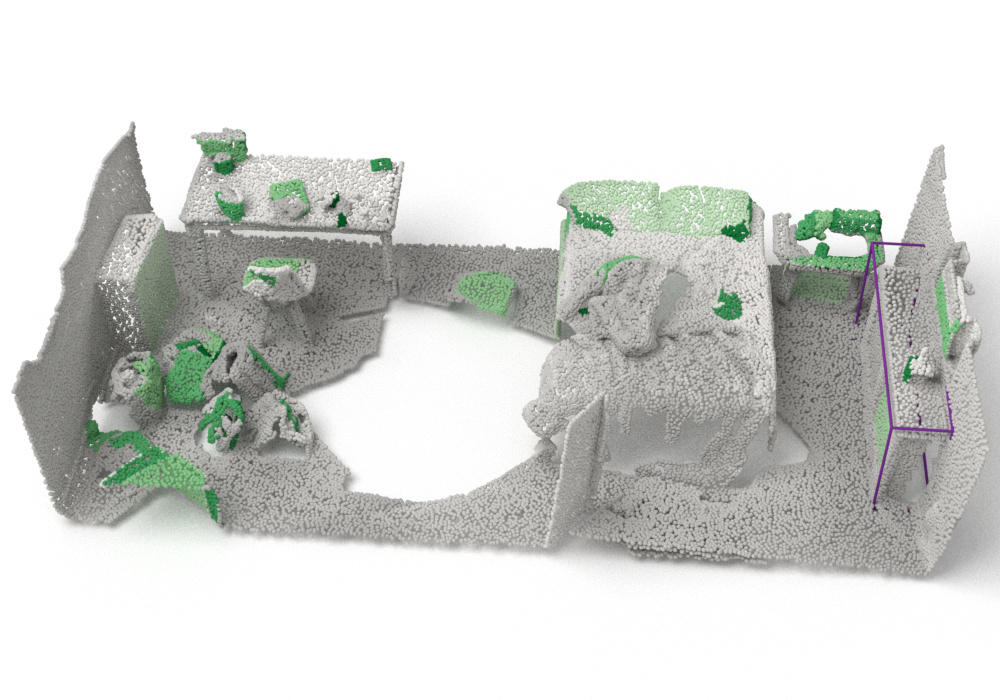}\swapnum{1B7837}{1/128} & \includegraphics[width=0.1944\columnwidth]{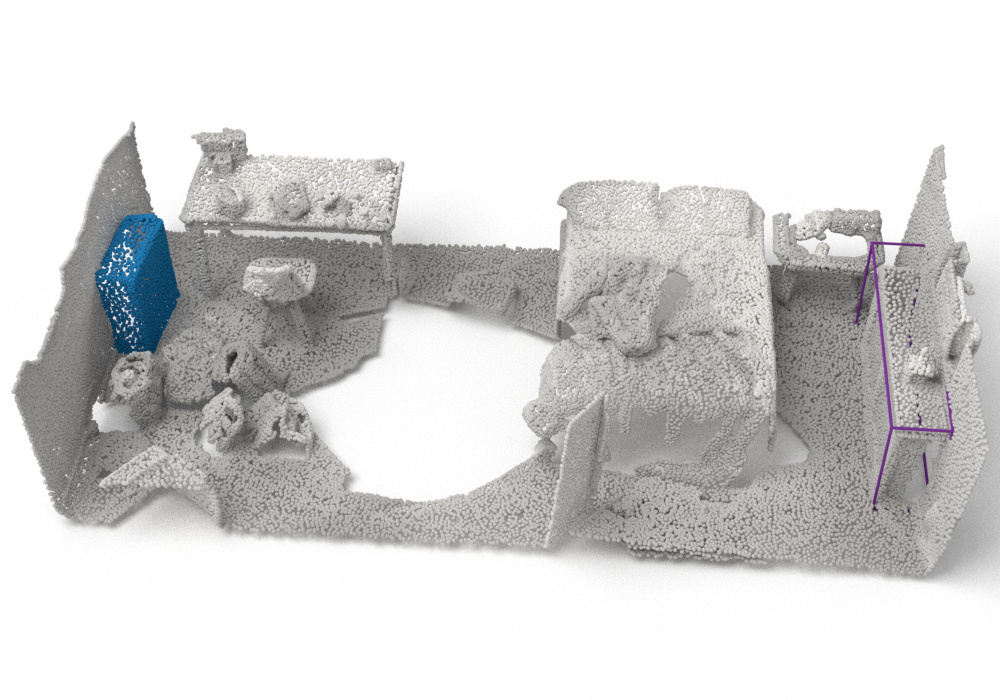}\swapnum{0571B0}{0.00} \\[1pt]
\begin{tabular}{@{}c@{}}\includegraphics[width=0.1844\columnwidth,height=0.5em]{figs/grounding_main/bar_relevance.png}\\[-1pt]\makebox[0.1844\columnwidth]{\scriptsize $1{\times}$\hfill $100{\times}$}\end{tabular} & \begin{tabular}{@{}c@{}}\includegraphics[width=0.1844\columnwidth,height=0.5em]{figs/grounding_main/bar_tokens.png}\\[-1pt]\makebox[0.1844\columnwidth]{\scriptsize $1{\times}$\hfill $50{\times}$}\end{tabular} & \multicolumn{3}{c}{\scriptsize \textcolor[HTML]{0571B0}{\rule{0.55em}{0.55em}} predicted mask (IoU)} \\
\end{tabular}
\vspace{-2mm}
\caption{\textit{\ourmethod{} versus 3D-LLaVA with Vicuna1.5-7B.} Each row shows a description from a distinct scan. \ourmethod{} allocates fine tokens to the target and predicts an accurate mask. 3D-LLaVA selects 128 superpoints by objectness, independently of the description, and its predictions are empty or miss the target. Purple boxes: targets. Numbers: target relevance, tokens, and IoU.}
\label{fig:supp_compare}
\end{figure}

\mypara{Tokens and masks.}
\supprev{\Cref{fig:supp_compare} shows four descriptions from distinct scans. \ourmethod{} allocates fine tokens to each target and predicts its mask accurately, whereas the reproduced 3D-LLaVA misses these targets.}

\begin{figure}[!hbt]
\centering
\setlength{\tabcolsep}{0pt}
\renewcommand{\arraystretch}{1}
\footnotesize
\begin{tabular}{@{}c@{\hspace{1.5pt}}c@{\hspace{1.5pt}}c@{\hspace{1.5pt}}c@{}}
\parbox[c][2\baselineskip][c]{.244\columnwidth}{\centering\footnotesize\bfseries Ground truth} & \parbox[c][2\baselineskip][c]{.244\columnwidth}{\centering\footnotesize\bfseries 3D-LLaVA} & \parbox[c][2\baselineskip][c]{.244\columnwidth}{\centering\footnotesize\bfseries \ourmethod{}-Vicuna} & \parbox[c][2\baselineskip][c]{.244\columnwidth}{\centering\footnotesize\bfseries \ourmethod{}-Qwen} \\[5pt]
\multicolumn{4}{@{}c@{}}{\parbox{\columnwidth}{\centering\footnotesize {\color{black!55}\scshape ScanRefer}\quad ``the black file \textcolor[HTML]{7B3294}{\textbf{cabinet}} is against the wall with a tan colored shelf to the right of it. the black cabinet has four drawers and a chair in front~of~it.''}} \\[10pt]
\includegraphics[width=.2440\columnwidth]{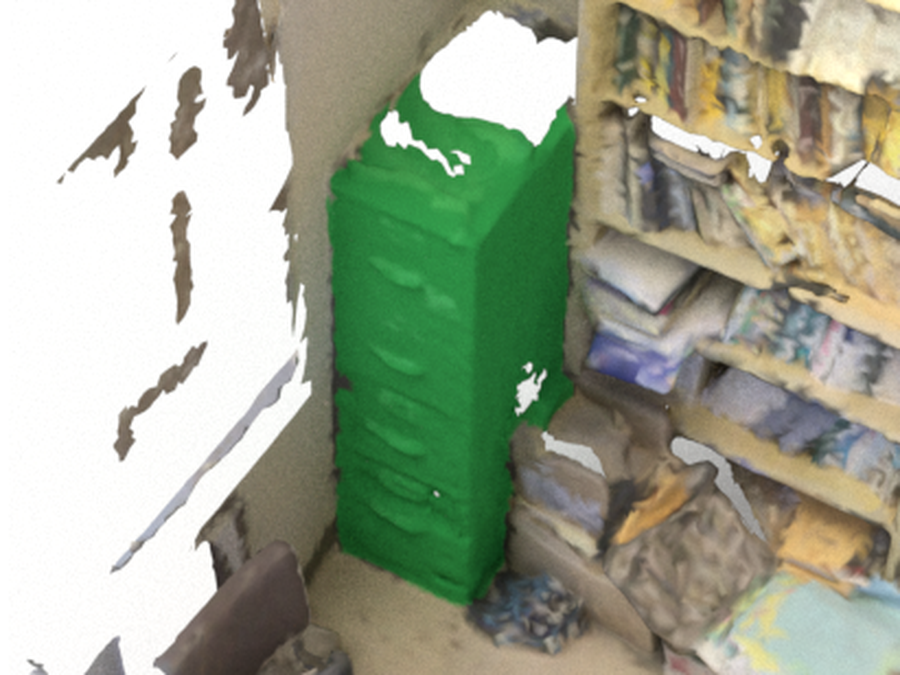} & \includegraphics[width=.2440\columnwidth]{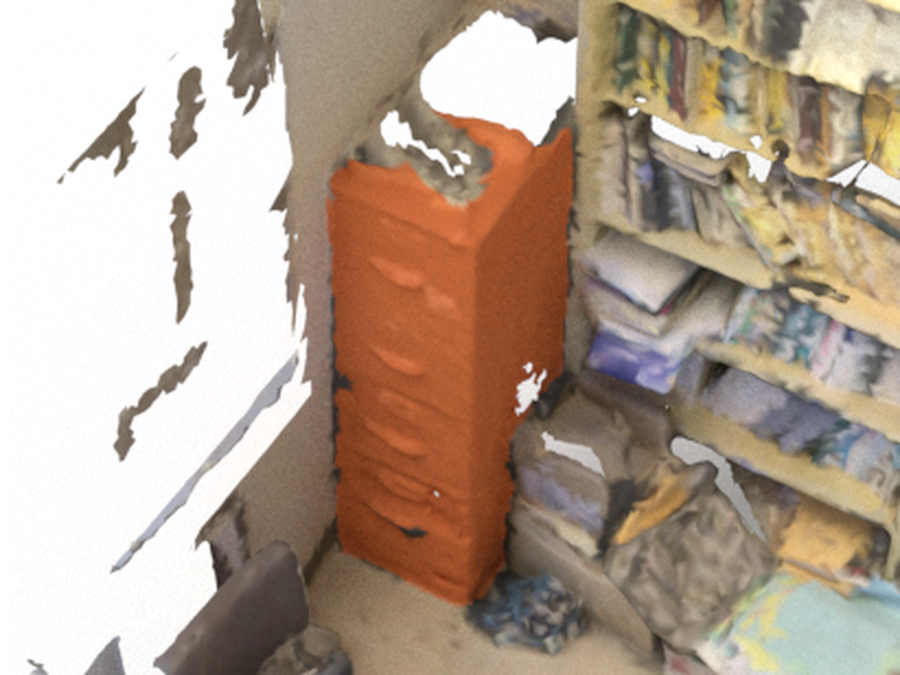}\llap{\raisebox{1.5pt}{\setlength{\fboxsep}{0.8pt}\colorbox{white}{\scriptsize\bfseries\color[HTML]{B35806}0.92}\hspace{1.5pt}}} & \includegraphics[width=.2440\columnwidth]{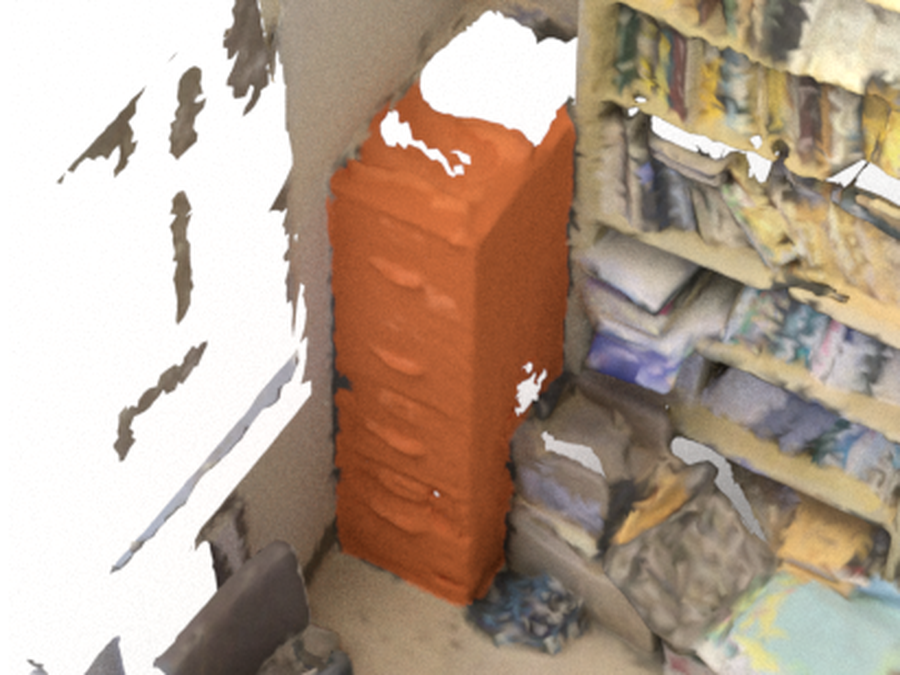}\llap{\raisebox{1.5pt}{\setlength{\fboxsep}{0.8pt}\colorbox{white}{\scriptsize\bfseries\color[HTML]{B35806}0.98}\hspace{1.5pt}}} & \includegraphics[width=.2440\columnwidth]{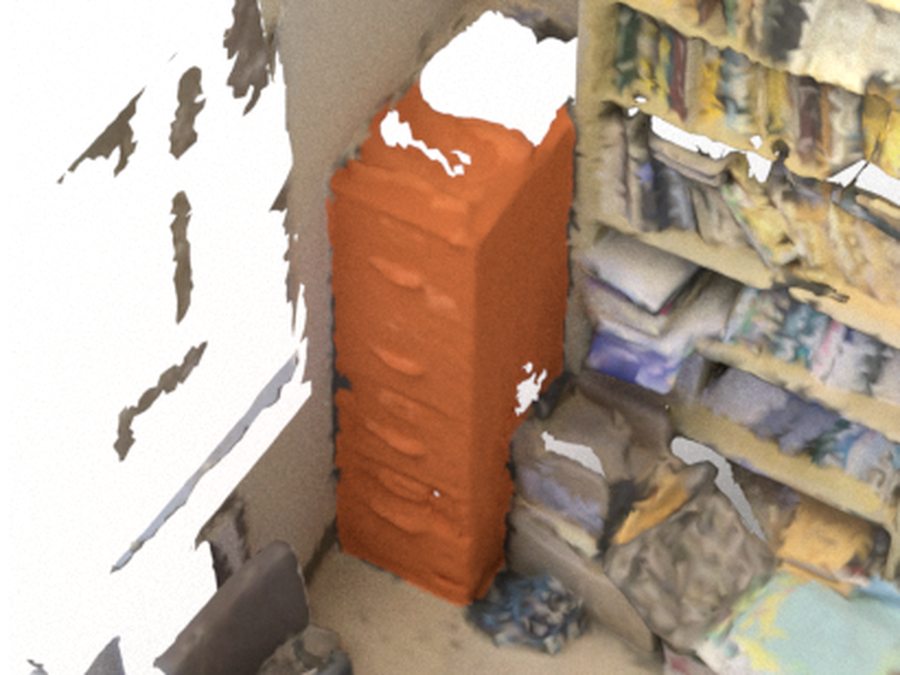}\llap{\raisebox{1.5pt}{\setlength{\fboxsep}{0.8pt}\colorbox{white}{\scriptsize\bfseries\color[HTML]{B35806}0.98}\hspace{1.5pt}}} \\[4.5pt]
\multicolumn{4}{@{}c@{}}{\parbox{\columnwidth}{\centering\footnotesize {\color{black!55}\scshape ScanRefer}\quad ``this is a \textcolor[HTML]{7B3294}{\textbf{bin}} in contact with a wall surface behind it, and near the corner of a room. it is beside a box and is hollow~or~solid.''}} \\[5pt]
\includegraphics[width=.2440\columnwidth]{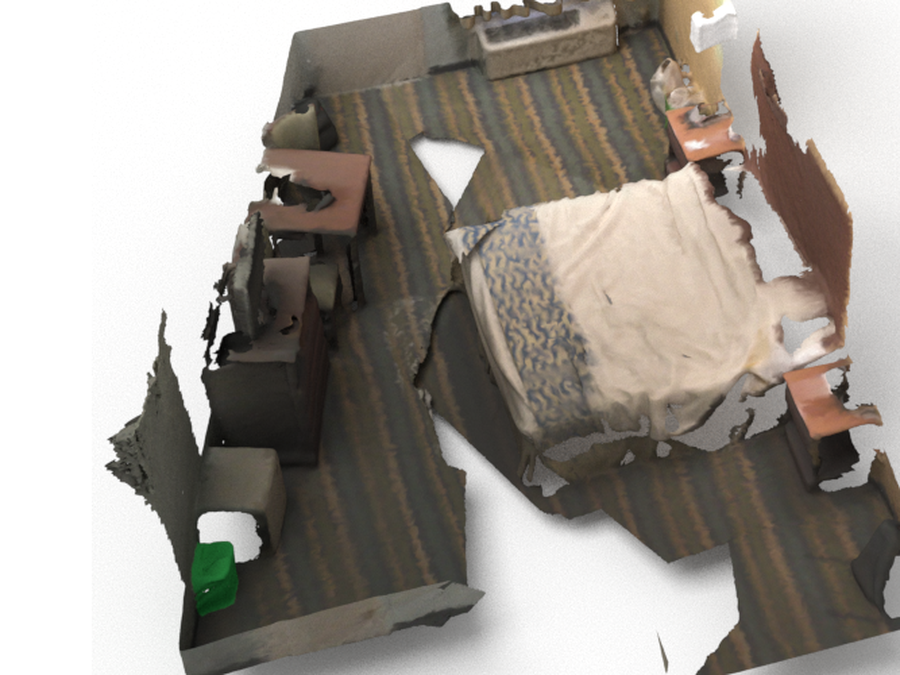} & \includegraphics[width=.2440\columnwidth]{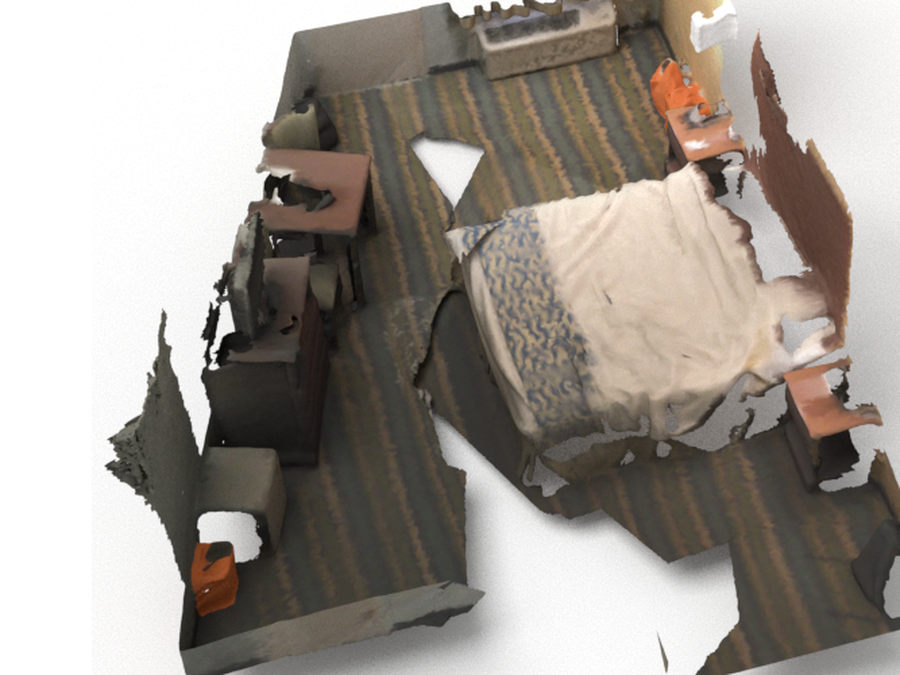}\llap{\raisebox{1.5pt}{\setlength{\fboxsep}{0.8pt}\colorbox{white}{\scriptsize\bfseries\color[HTML]{B35806}0.30}\hspace{1.5pt}}} & \includegraphics[width=.2440\columnwidth]{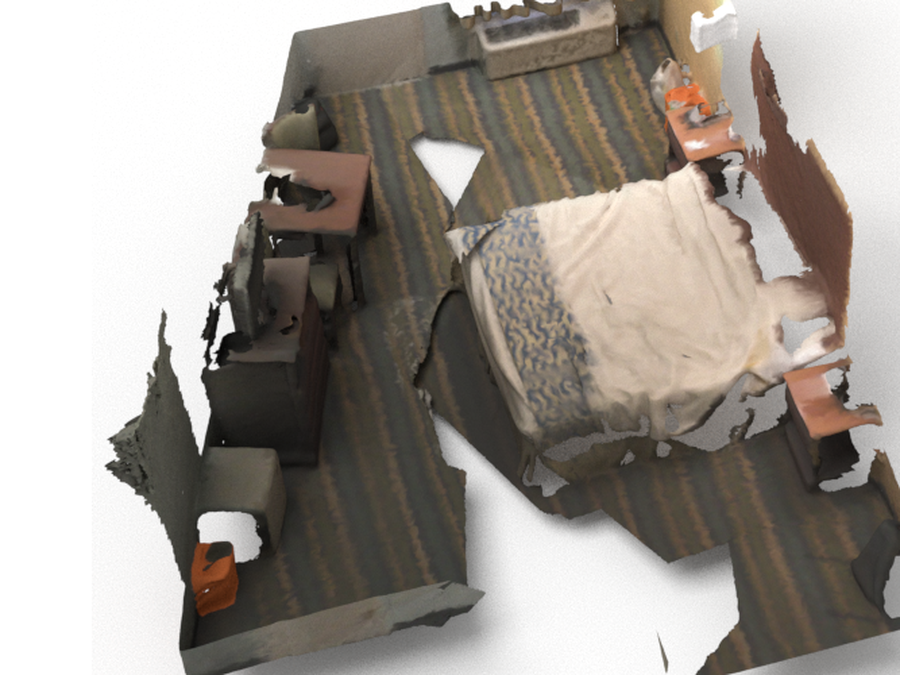}\llap{\raisebox{1.5pt}{\setlength{\fboxsep}{0.8pt}\colorbox{white}{\scriptsize\bfseries\color[HTML]{B35806}0.44}\hspace{1.5pt}}} & \includegraphics[width=.2440\columnwidth]{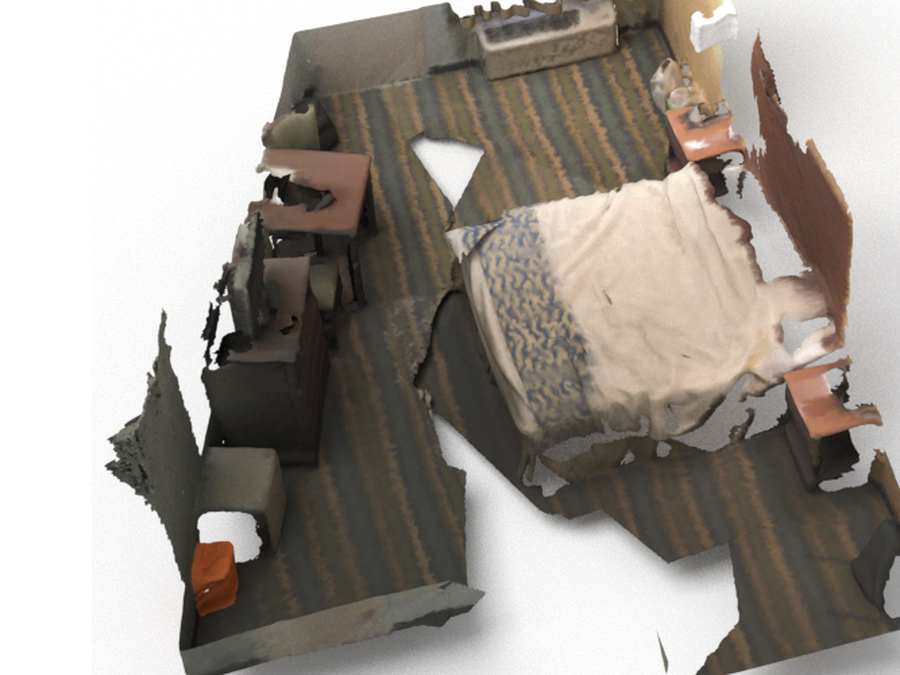}\llap{\raisebox{1.5pt}{\setlength{\fboxsep}{0.8pt}\colorbox{white}{\scriptsize\bfseries\color[HTML]{B35806}1.00}\hspace{1.5pt}}} \\[4.5pt]
\multicolumn{4}{@{}c@{}}{\parbox{\columnwidth}{\centering\footnotesize {\color{black!55}\scshape Multi3DRefer}\quad ``a tan \textcolor[HTML]{7B3294}{\textbf{chair}} is~present.''}} \\[1pt]
\includegraphics[width=.2440\columnwidth]{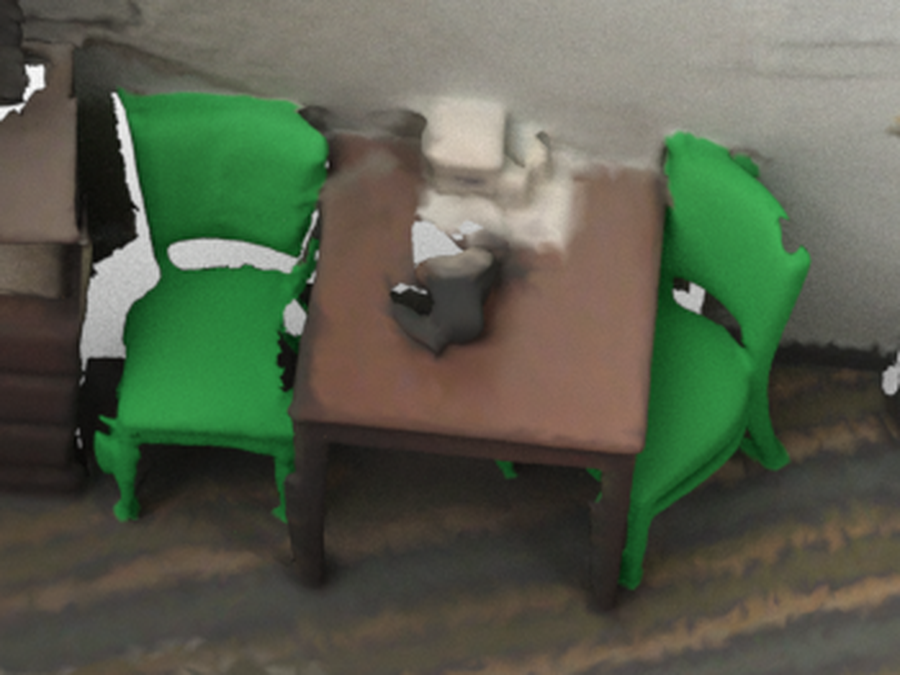} & \includegraphics[width=.2440\columnwidth]{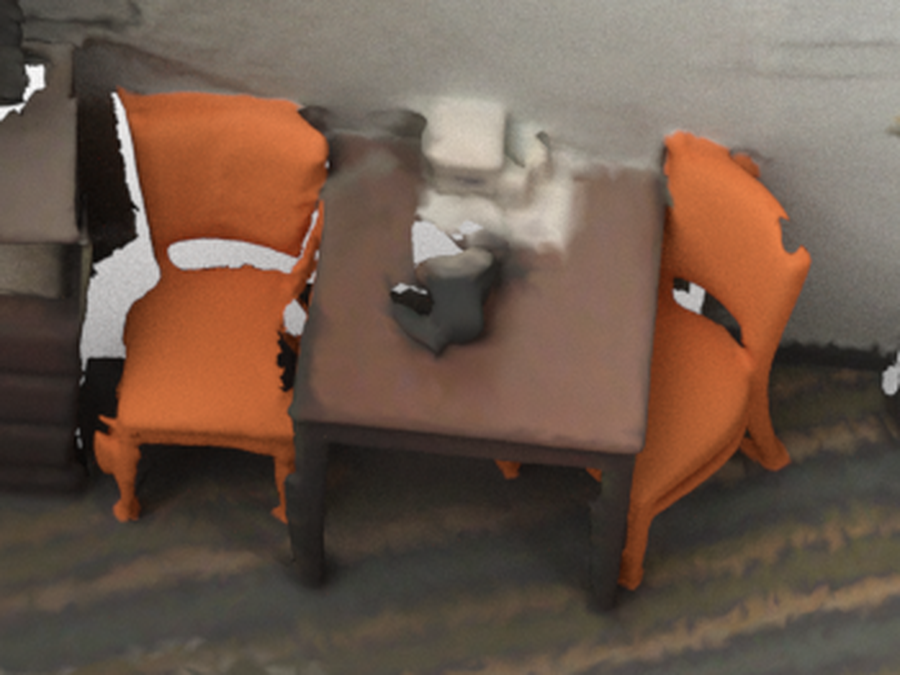}\llap{\raisebox{1.5pt}{\setlength{\fboxsep}{0.8pt}\colorbox{white}{\scriptsize\bfseries\color[HTML]{B35806}0.90}\hspace{1.5pt}}} & \includegraphics[width=.2440\columnwidth]{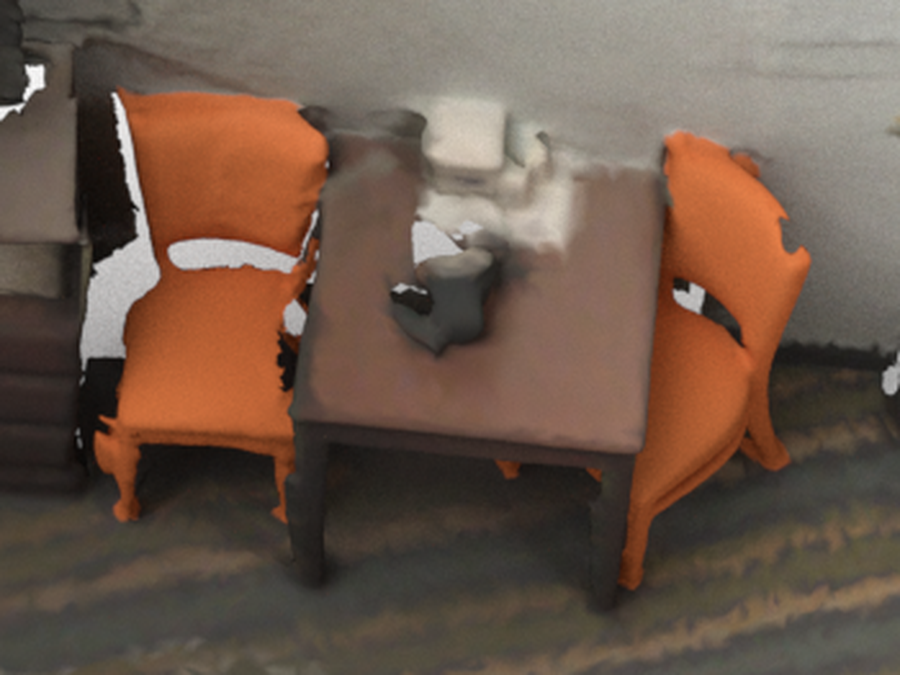}\llap{\raisebox{1.5pt}{\setlength{\fboxsep}{0.8pt}\colorbox{white}{\scriptsize\bfseries\color[HTML]{B35806}0.94}\hspace{1.5pt}}} & \includegraphics[width=.2440\columnwidth]{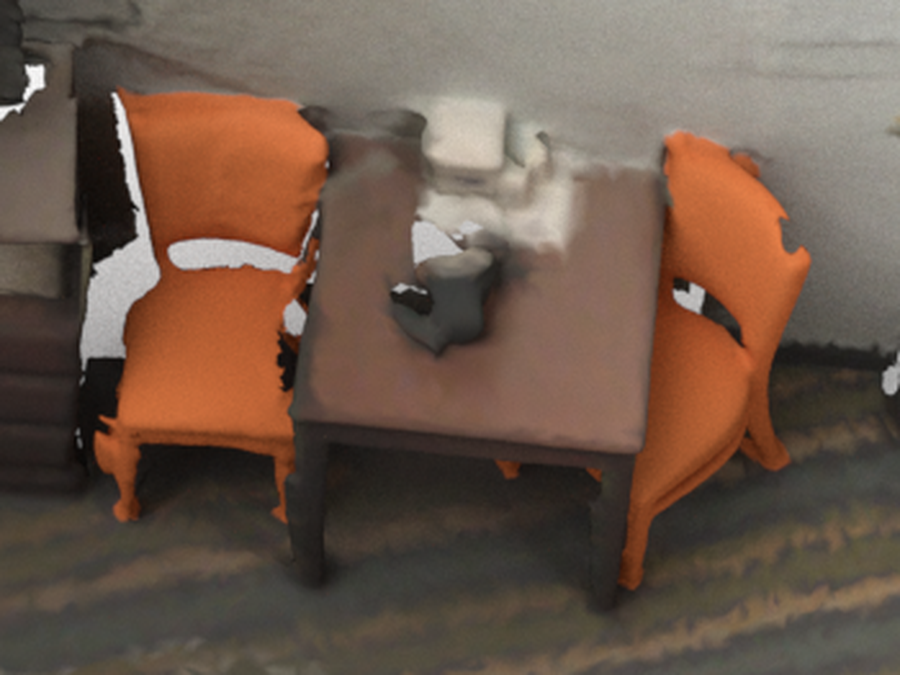}\llap{\raisebox{1.5pt}{\setlength{\fboxsep}{0.8pt}\colorbox{white}{\scriptsize\bfseries\color[HTML]{B35806}0.94}\hspace{1.5pt}}} \\[4.5pt]
\multicolumn{4}{@{}c@{}}{\parbox{\columnwidth}{\centering\footnotesize {\color{black!55}\scshape Multi3DRefer}\quad ``the black \textcolor[HTML]{7B3294}{\textbf{chair}} with wheels is located beside~the~desk.''}} \\[1pt]
\includegraphics[width=.2440\columnwidth]{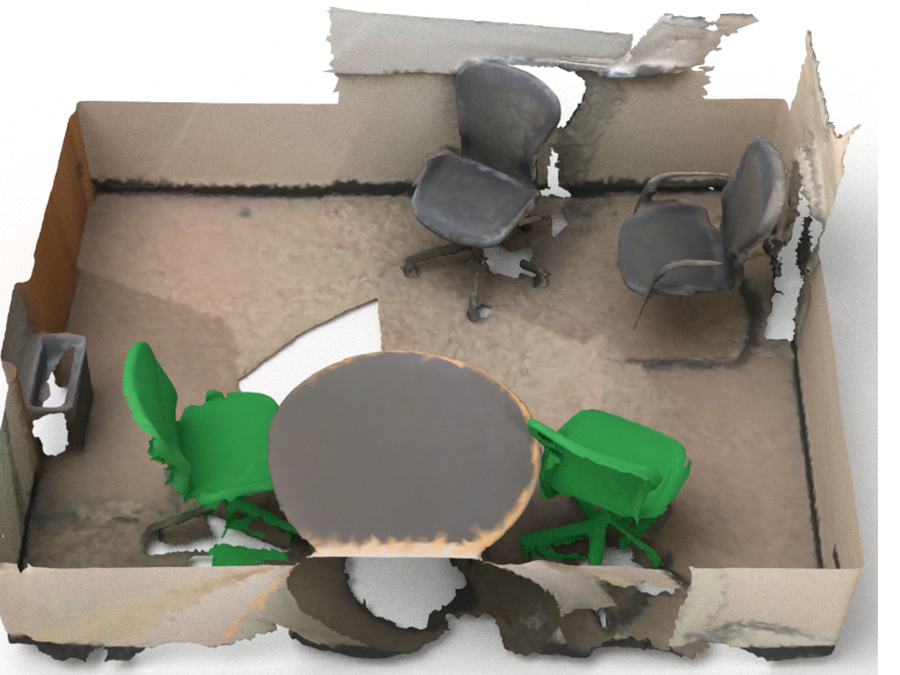} & \includegraphics[width=.2440\columnwidth]{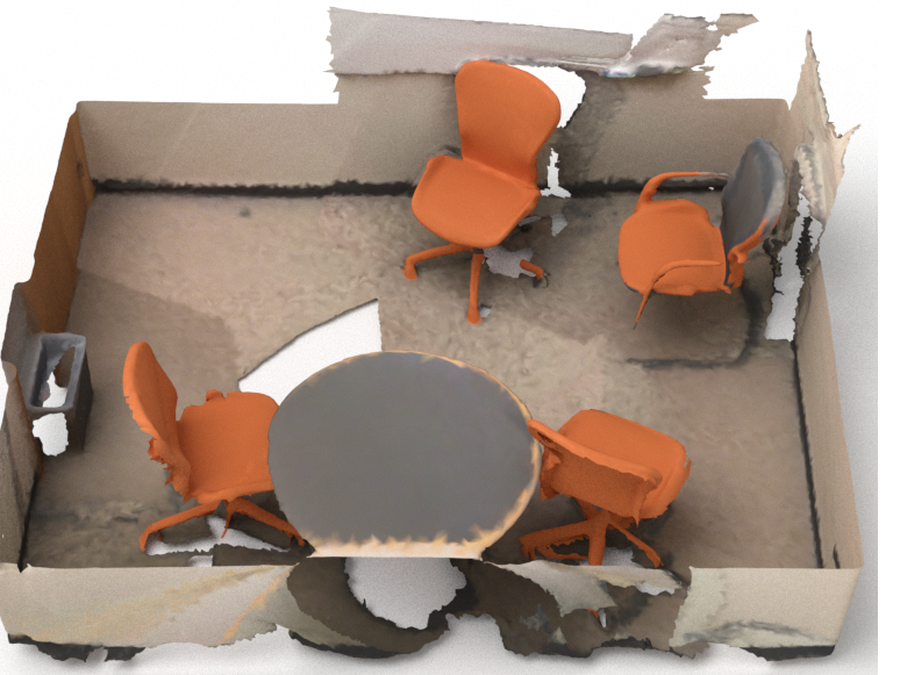}\llap{\raisebox{1.5pt}{\setlength{\fboxsep}{0.8pt}\colorbox{white}{\scriptsize\bfseries\color[HTML]{B35806}0.56}\hspace{1.5pt}}} & \includegraphics[width=.2440\columnwidth]{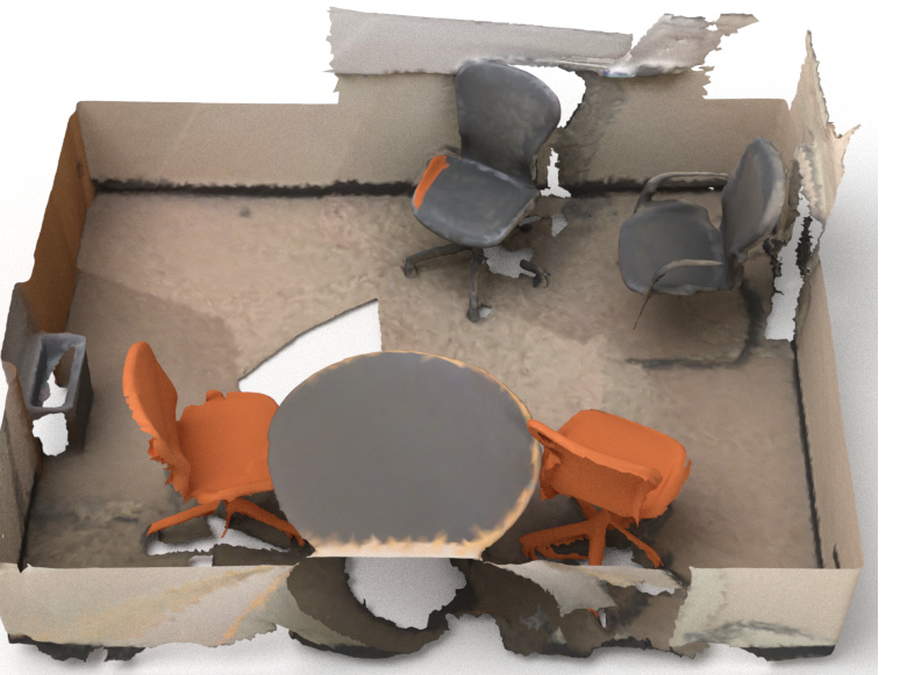}\llap{\raisebox{1.5pt}{\setlength{\fboxsep}{0.8pt}\colorbox{white}{\scriptsize\bfseries\color[HTML]{B35806}0.89}\hspace{1.5pt}}} & \includegraphics[width=.2440\columnwidth]{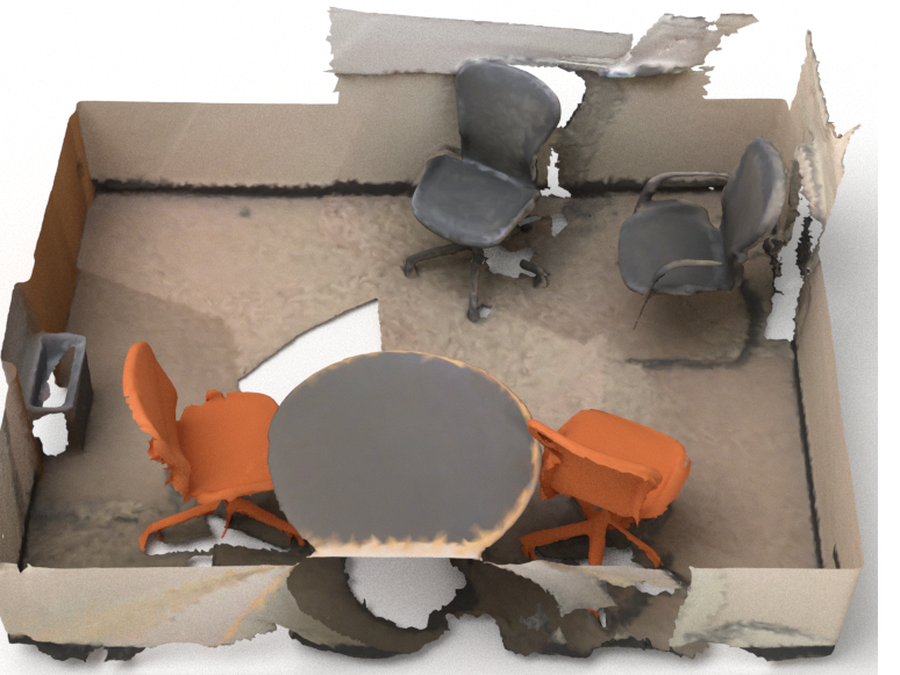}\llap{\raisebox{1.5pt}{\setlength{\fboxsep}{0.8pt}\colorbox{white}{\scriptsize\bfseries\color[HTML]{B35806}0.89}\hspace{1.5pt}}} \\[2pt]
\end{tabular}
\vspace{-2mm}
\caption{\textit{Predicted masks with both language backbones.} Two selected ScanRefer descriptions (top rows) and two Multi3DRefer descriptions (bottom rows). With either backbone, \ourmethod{} segments every target more accurately than 3D-LLaVA. Green: ground truth. Orange: predictions. Numbers: IoU.}
\label{fig:grounding_masks}
\end{figure}

\mypara{Masks with both language backbones.}
\supprev{\Cref{fig:grounding_masks} compares the predicted masks from \ourmethod{} across both language backbones against the reproduced 3D-LLaVA baseline. With the Qwen backbone, \ourmethod{} segments the entire bin (1.00 mask IoU, compared to 0.44 with Vicuna as shown in \cref{fig:qualitative}), whereas the reproduced 3D-LLaVA baseline achieves 0.30 mask IoU.}

\subsection{Effects of the grounding objectives}
\label{sec:supp_grounding_diagnostics}

\begin{figure}[!hbt]
\centering
\setlength{\tabcolsep}{0pt}
\renewcommand{\arraystretch}{1}
\footnotesize
\newlength{\groundinglosspanelwidth}
\setlength{\groundinglosspanelwidth}{\dimexpr(\linewidth-9pt)/4\relax}
\begin{tabular}{@{}c@{\hspace{3pt}}c@{\hspace{3pt}}c@{\hspace{3pt}}c@{}}
\multicolumn{2}{c}{\parbox[c][2\baselineskip][c]{\dimexpr2\groundinglosspanelwidth+3pt\relax}{\centering\footnotesize\bfseries\boldmath Relevance $\psi$ of \ourmethod{}}} & \multicolumn{2}{c}{\parbox[c][2\baselineskip][c]{\dimexpr2\groundinglosspanelwidth+3pt\relax}{\centering\footnotesize\bfseries\boldmath Attention $r$ on  tokens}} \\
\cmidrule(r){1-2}\cmidrule(l){3-4}
\footnotesize w/o $\mathcal{L}_{\mathrm{grd}}$ & \footnotesize w/ $\mathcal{L}_{\mathrm{grd}}$ & \footnotesize w/o $\mathcal{L}_{\mathrm{attn}}$ & \footnotesize w/ $\mathcal{L}_{\mathrm{attn}}$ \\[4pt]
\multicolumn{4}{@{}c@{}}{\parbox{\linewidth}{\centering\footnotesize ``a light brown \textcolor[HTML]{7B3294}{\textbf{door}} beside a tall shelf. a black couch is to the right~of~it.''}} \\[1pt]
\includegraphics[width=\groundinglosspanelwidth]{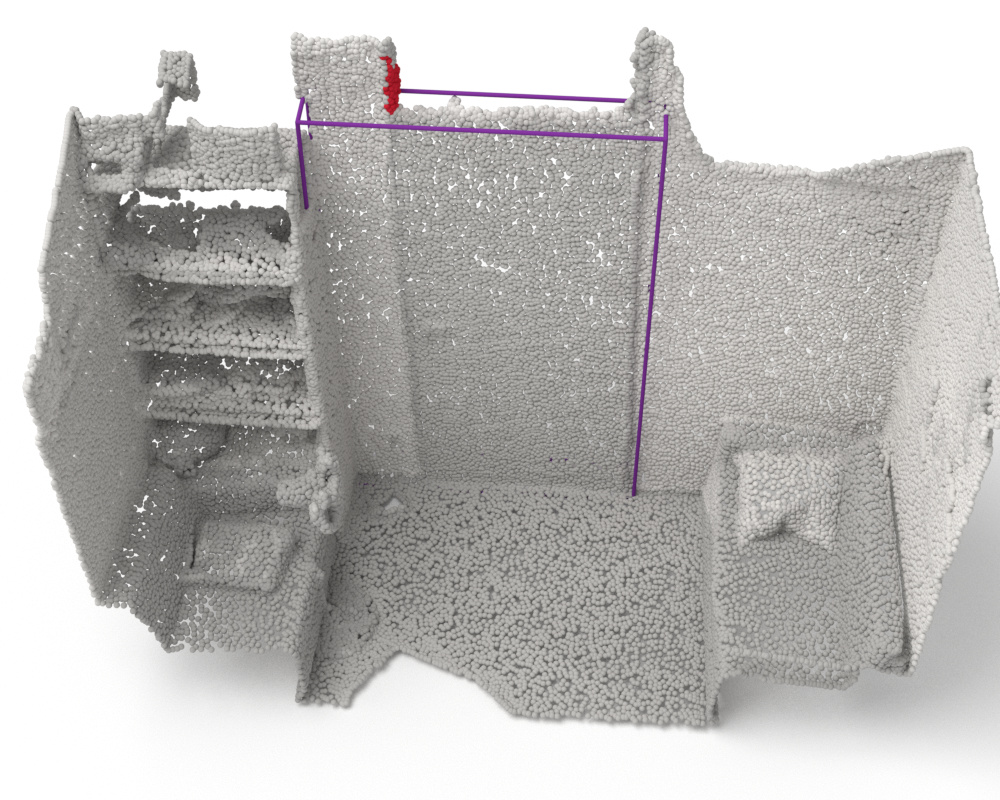}\llap{\raisebox{1.5pt}{\setlength{\fboxsep}{0.8pt}\colorbox{white}{\scriptsize\bfseries\color[HTML]{B2182B}0\%}\hspace{1.5pt}}} & \includegraphics[width=\groundinglosspanelwidth]{figs/grounding_diverse/00225_grd_on.jpg}\llap{\raisebox{1.5pt}{\setlength{\fboxsep}{0.8pt}\colorbox{white}{\scriptsize\bfseries\color[HTML]{B2182B}79\%}\hspace{1.5pt}}} & \includegraphics[width=\groundinglosspanelwidth]{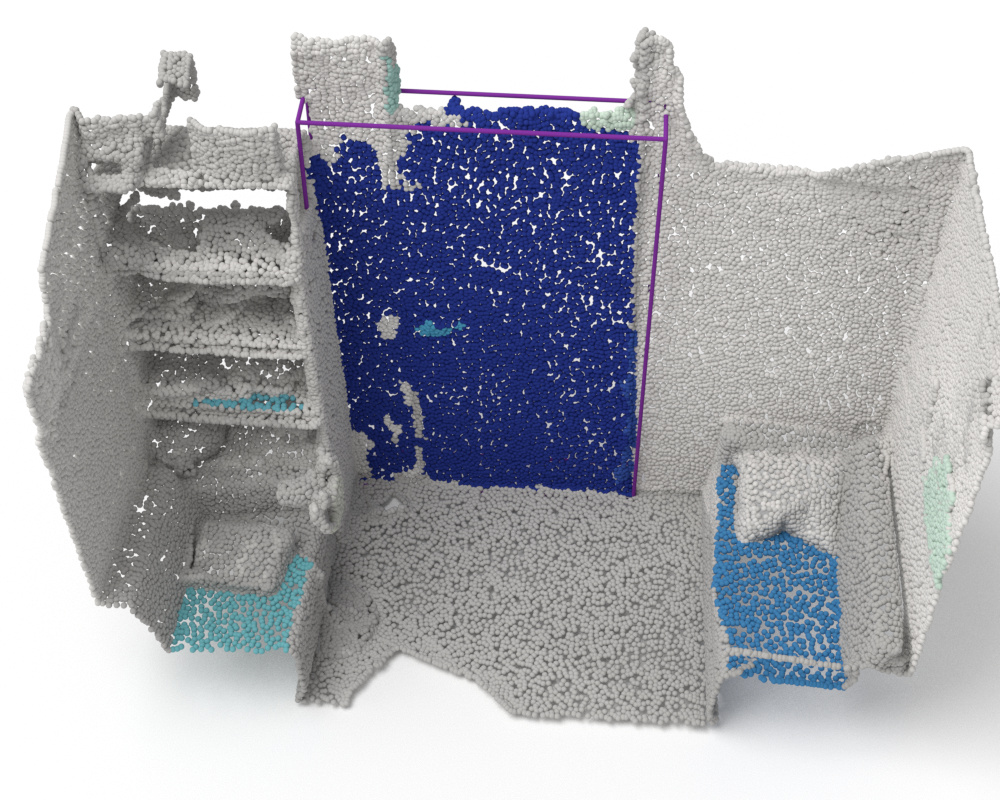}\llap{\raisebox{1.5pt}{\setlength{\fboxsep}{0.8pt}\colorbox{white}{\scriptsize\bfseries\color[HTML]{2166AC}44\%}\hspace{1.5pt}}} & \includegraphics[width=\groundinglosspanelwidth]{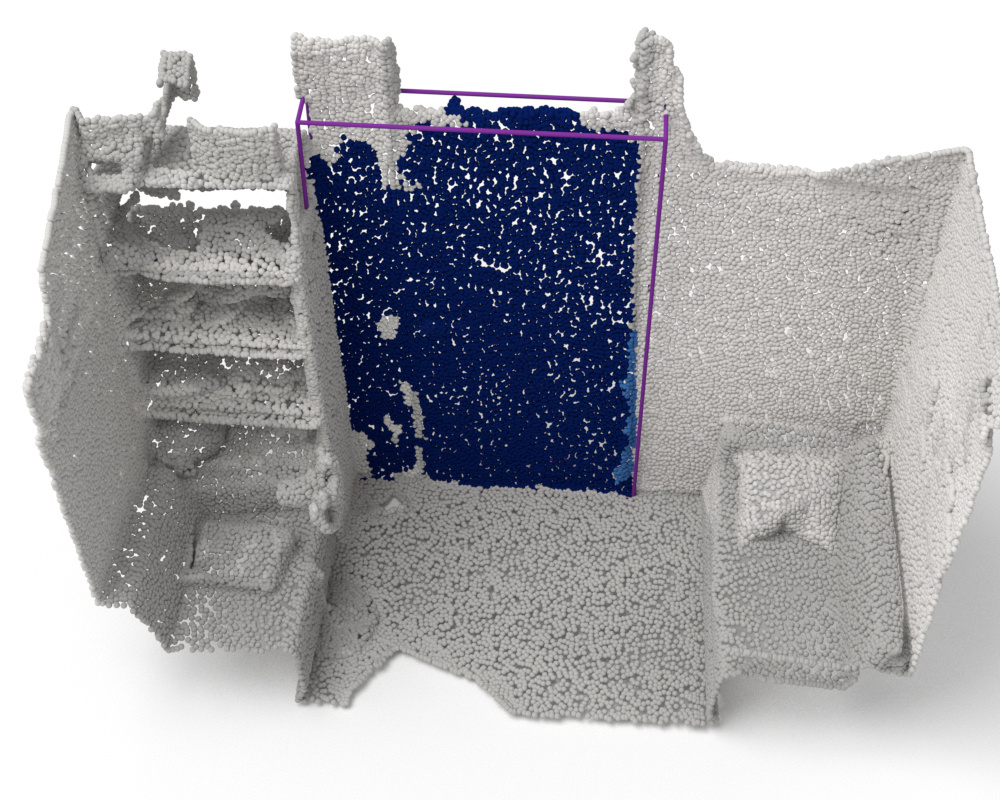}\llap{\raisebox{1.5pt}{\setlength{\fboxsep}{0.8pt}\colorbox{white}{\scriptsize\bfseries\color[HTML]{2166AC}99\%}\hspace{1.5pt}}} \\[4.5pt]
\multicolumn{4}{@{}c@{}}{\parbox{\linewidth}{\centering\footnotesize ``this is a \textcolor[HTML]{7B3294}{\textbf{tv}}, it hanging in the corner between the cabinets and the wall. it is above~the~bed.''}} \\[1pt]
\includegraphics[width=\groundinglosspanelwidth]{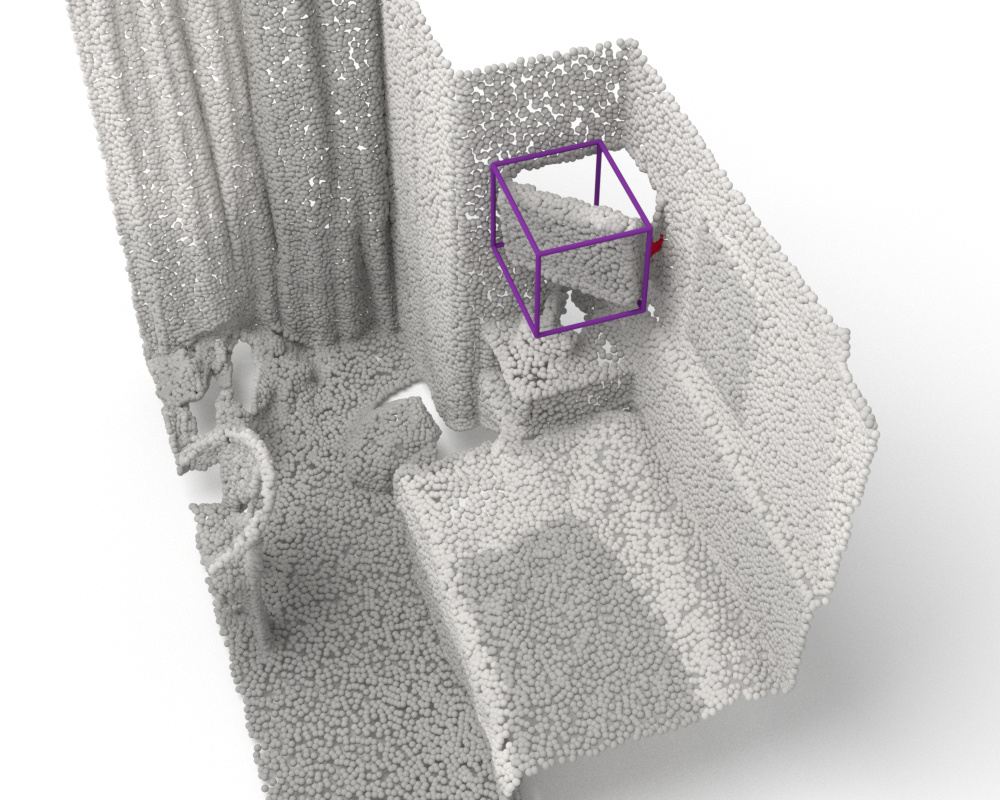}\llap{\raisebox{1.5pt}{\setlength{\fboxsep}{0.8pt}\colorbox{white}{\scriptsize\bfseries\color[HTML]{B2182B}0\%}\hspace{1.5pt}}} & \includegraphics[width=\groundinglosspanelwidth]{figs/grounding_diverse/00380_grd_on.jpg}\llap{\raisebox{1.5pt}{\setlength{\fboxsep}{0.8pt}\colorbox{white}{\scriptsize\bfseries\color[HTML]{B2182B}50\%}\hspace{1.5pt}}} & \includegraphics[width=\groundinglosspanelwidth]{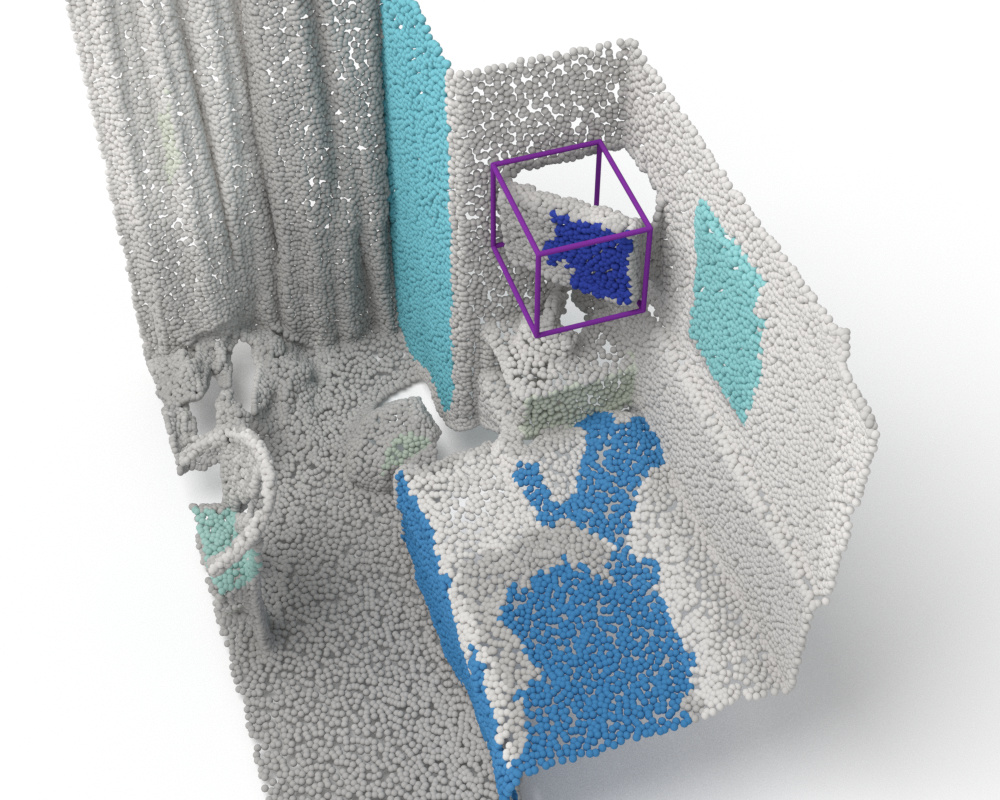}\llap{\raisebox{1.5pt}{\setlength{\fboxsep}{0.8pt}\colorbox{white}{\scriptsize\bfseries\color[HTML]{2166AC}17\%}\hspace{1.5pt}}} & \includegraphics[width=\groundinglosspanelwidth]{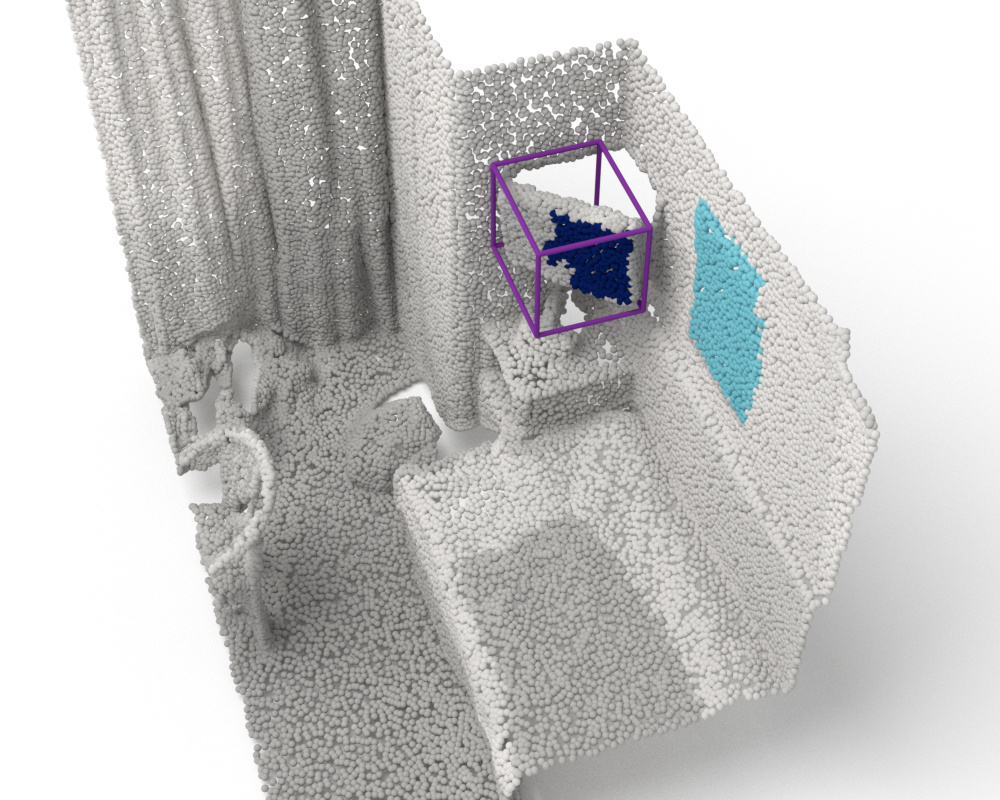}\llap{\raisebox{1.5pt}{\setlength{\fboxsep}{0.8pt}\colorbox{white}{\scriptsize\bfseries\color[HTML]{2166AC}92\%}\hspace{1.5pt}}} \\[4.5pt]
\multicolumn{4}{@{}c@{}}{\parbox{\linewidth}{\centering\footnotesize ``this is arm \textcolor[HTML]{7B3294}{\textbf{chair}} with four legs. the is placed in front of~the~laptop.''}} \\[1pt]
\includegraphics[width=\groundinglosspanelwidth]{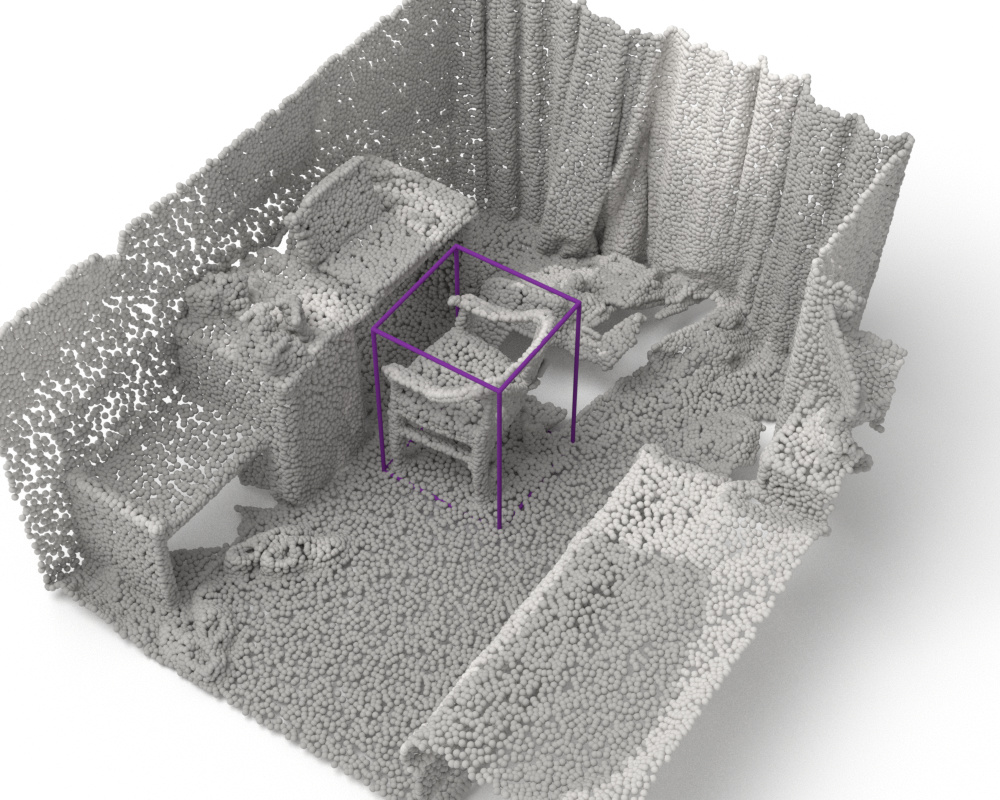}\llap{\raisebox{1.5pt}{\setlength{\fboxsep}{0.8pt}\colorbox{white}{\scriptsize\bfseries\color[HTML]{B2182B}0\%}\hspace{1.5pt}}} & \includegraphics[width=\groundinglosspanelwidth]{figs/grounding_diverse/00416_grd_on.jpg}\llap{\raisebox{1.5pt}{\setlength{\fboxsep}{0.8pt}\colorbox{white}{\scriptsize\bfseries\color[HTML]{B2182B}81\%}\hspace{1.5pt}}} & \includegraphics[width=\groundinglosspanelwidth]{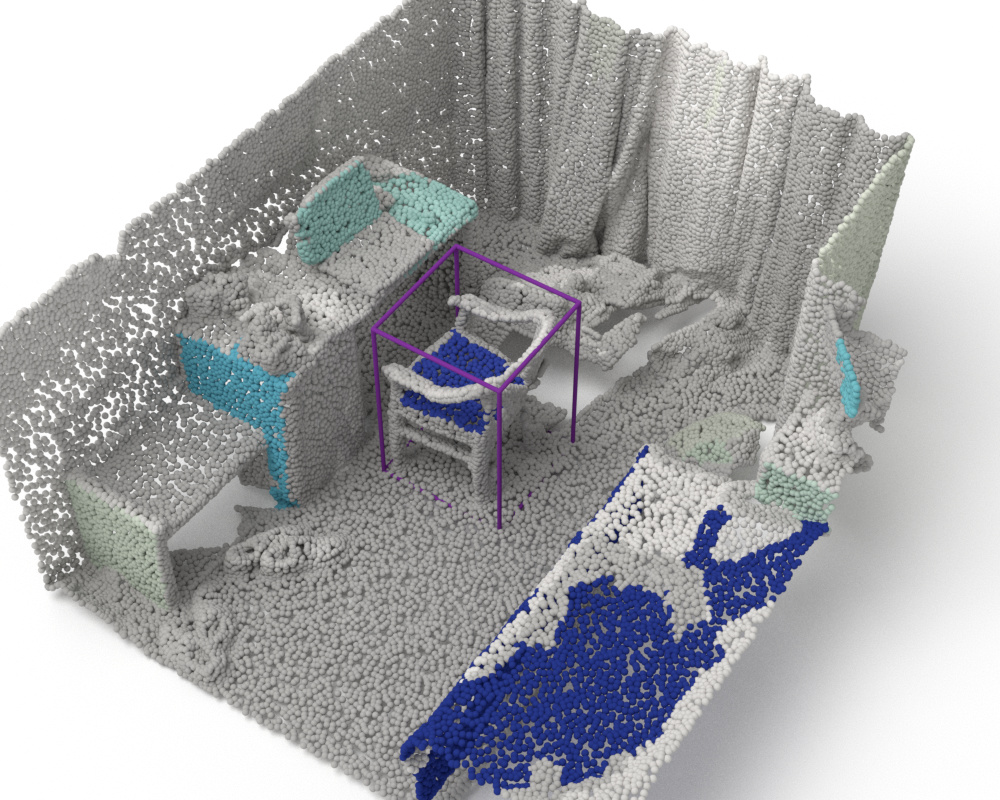}\llap{\raisebox{1.5pt}{\setlength{\fboxsep}{0.8pt}\colorbox{white}{\scriptsize\bfseries\color[HTML]{2166AC}17\%}\hspace{1.5pt}}} & \includegraphics[width=\groundinglosspanelwidth]{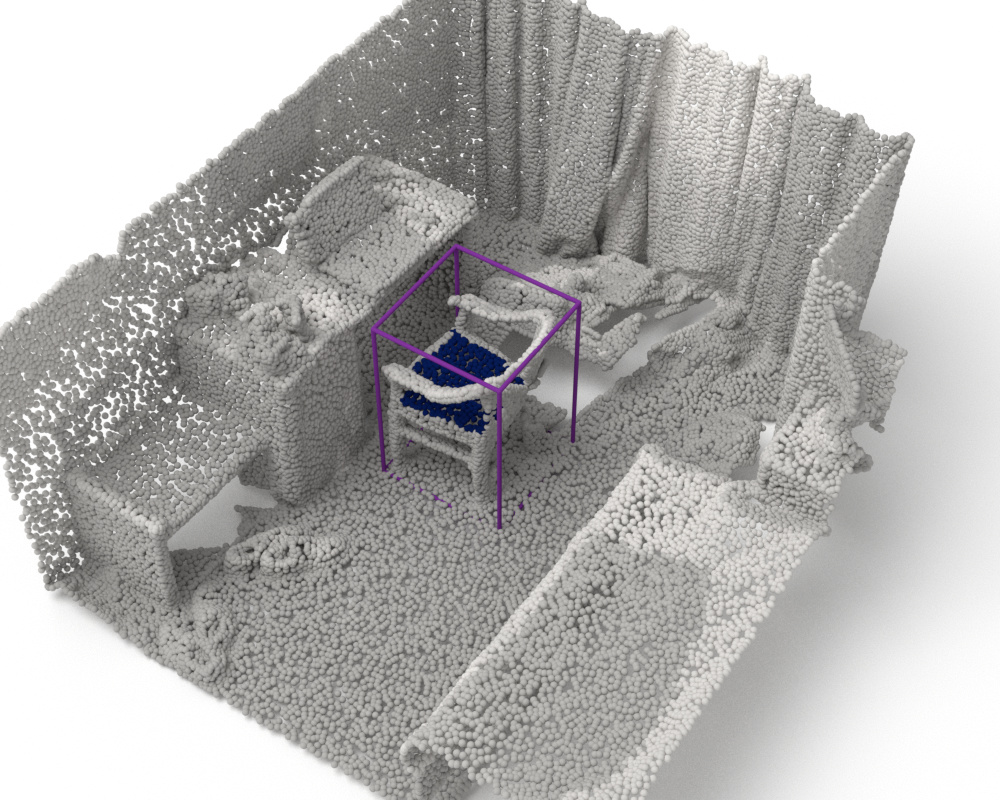}\llap{\raisebox{1.5pt}{\setlength{\fboxsep}{0.8pt}\colorbox{white}{\scriptsize\bfseries\color[HTML]{2166AC}98\%}\hspace{1.5pt}}} \\[4.5pt]
\multicolumn{4}{@{}c@{}}{\parbox{\linewidth}{\centering\footnotesize ``there's a brown \textcolor[HTML]{7B3294}{\textbf{printer}} sitting on the right side of a desk. the \textcolor[HTML]{7B3294}{\textbf{printer}} is nearest to the door on~the~left.''}} \\[1pt]
\includegraphics[width=\groundinglosspanelwidth]{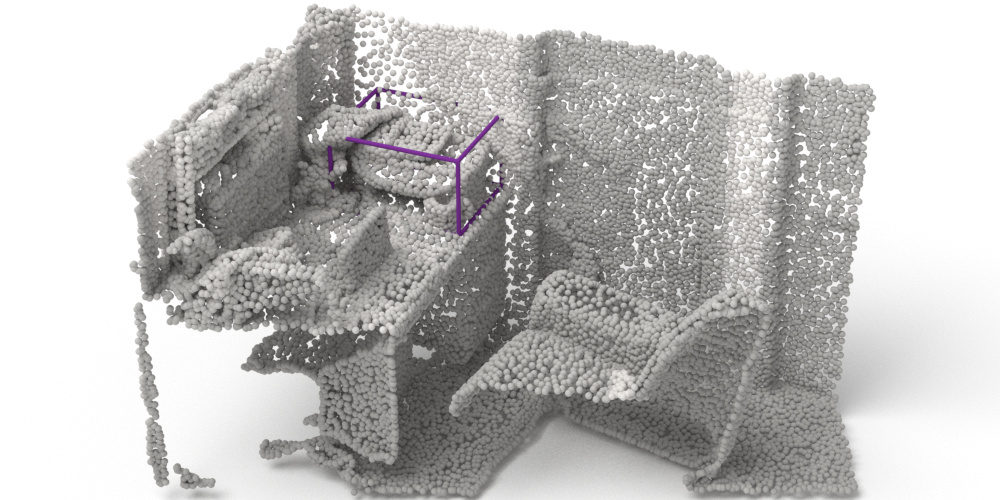}\llap{\raisebox{1.5pt}{\setlength{\fboxsep}{0.8pt}\colorbox{white}{\scriptsize\bfseries\color[HTML]{B2182B}0\%}\hspace{1.5pt}}} & \includegraphics[width=\groundinglosspanelwidth]{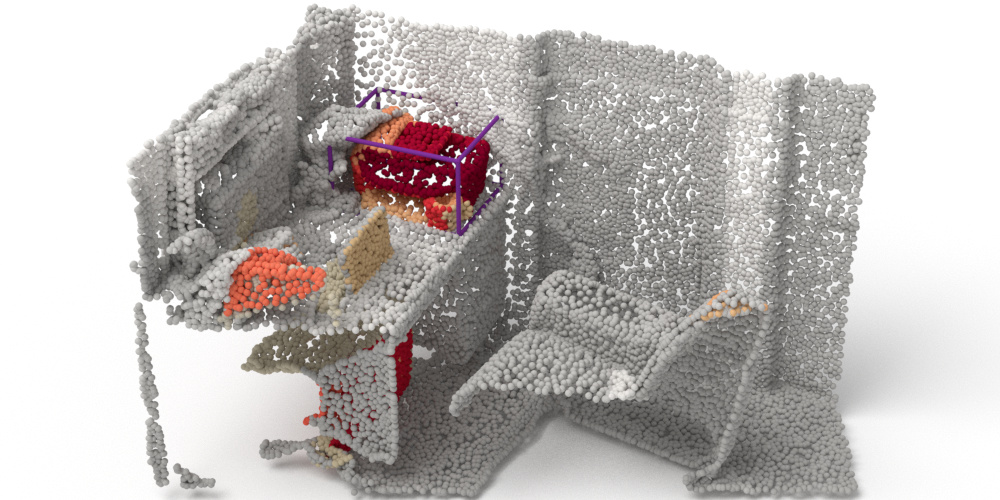}\llap{\raisebox{1.5pt}{\setlength{\fboxsep}{0.8pt}\colorbox{white}{\scriptsize\bfseries\color[HTML]{B2182B}50\%}\hspace{1.5pt}}} & \includegraphics[width=\groundinglosspanelwidth]{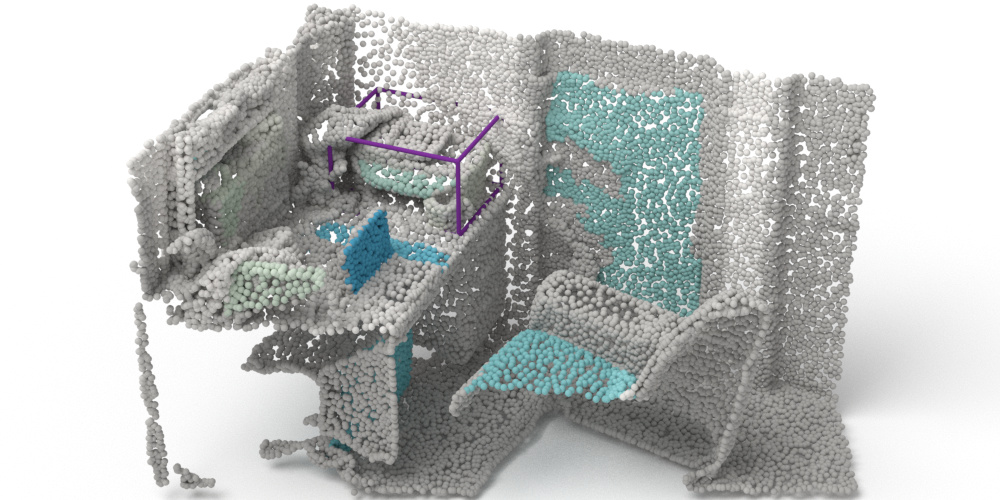}\llap{\raisebox{1.5pt}{\setlength{\fboxsep}{0.8pt}\colorbox{white}{\scriptsize\bfseries\color[HTML]{2166AC}6\%}\hspace{1.5pt}}} & \includegraphics[width=\groundinglosspanelwidth]{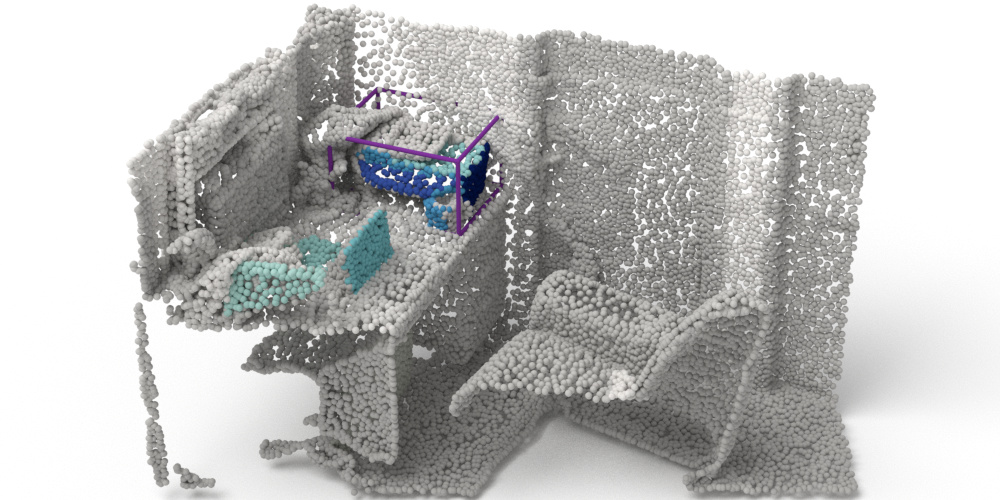}\llap{\raisebox{1.5pt}{\setlength{\fboxsep}{0.8pt}\colorbox{white}{\scriptsize\bfseries\color[HTML]{2166AC}72\%}\hspace{1.5pt}}} \\[4.5pt]
\multicolumn{4}{@{}c@{}}{\parbox{\linewidth}{\centering\footnotesize ``this is a \textcolor[HTML]{7B3294}{\textbf{piano}} \textcolor[HTML]{7B3294}{\textbf{bench}}. the \textcolor[HTML]{7B3294}{\textbf{piano}} \textcolor[HTML]{7B3294}{\textbf{bench}} is in front of the piano. it is wooden~and~brown.''}} \\[1pt]
\includegraphics[width=\groundinglosspanelwidth]{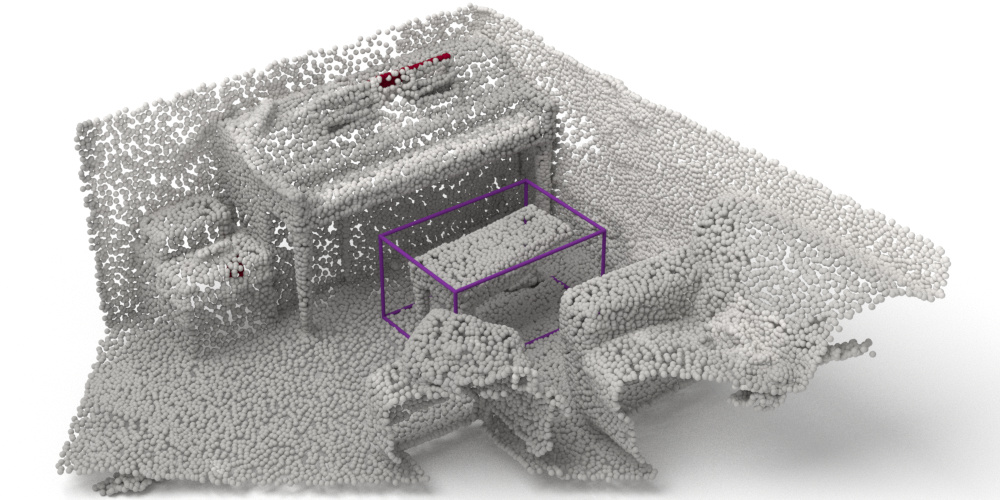}\llap{\raisebox{1.5pt}{\setlength{\fboxsep}{0.8pt}\colorbox{white}{\scriptsize\bfseries\color[HTML]{B2182B}0\%}\hspace{1.5pt}}} & \includegraphics[width=\groundinglosspanelwidth]{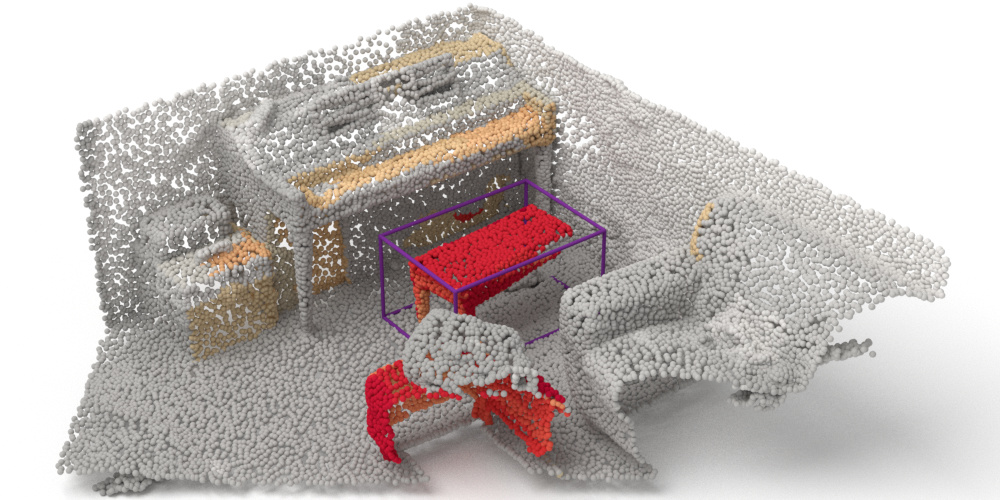}\llap{\raisebox{1.5pt}{\setlength{\fboxsep}{0.8pt}\colorbox{white}{\scriptsize\bfseries\color[HTML]{B2182B}21\%}\hspace{1.5pt}}} & \includegraphics[width=\groundinglosspanelwidth]{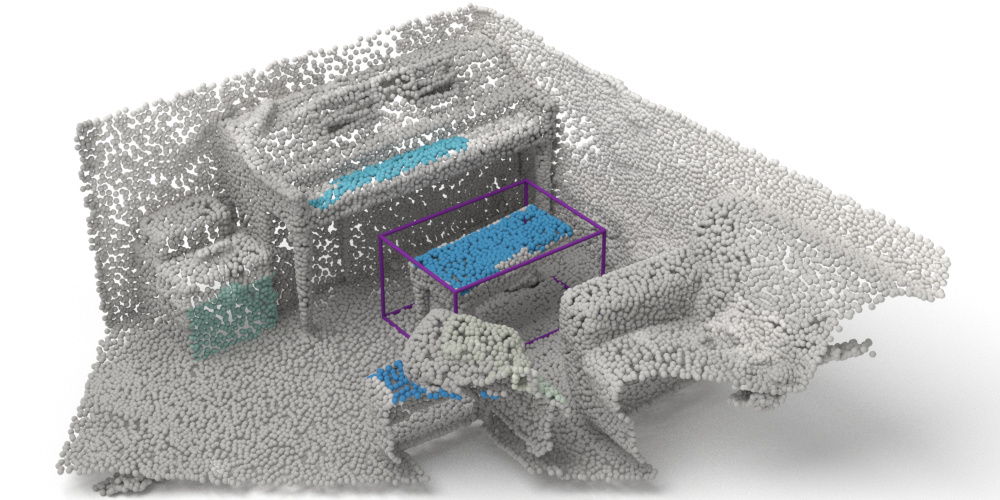}\llap{\raisebox{1.5pt}{\setlength{\fboxsep}{0.8pt}\colorbox{white}{\scriptsize\bfseries\color[HTML]{2166AC}7\%}\hspace{1.5pt}}} & \includegraphics[width=\groundinglosspanelwidth]{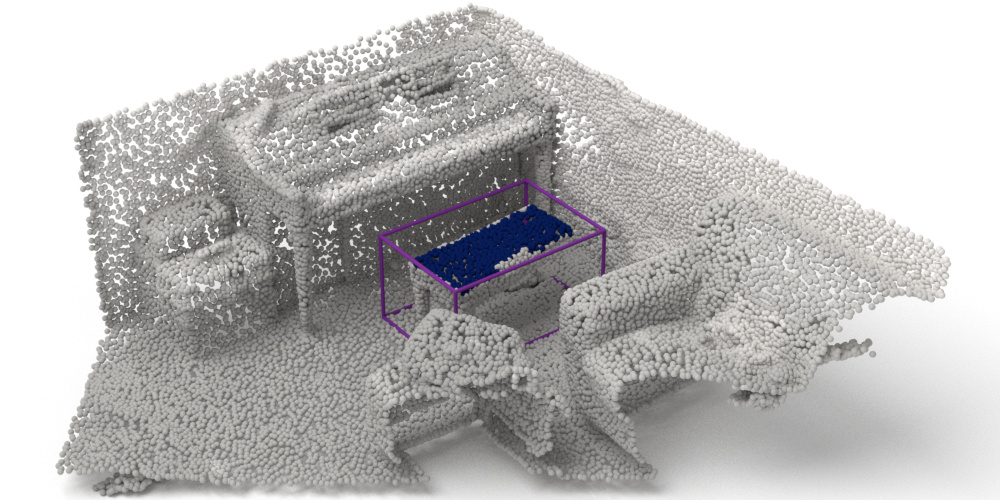}\llap{\raisebox{1.5pt}{\setlength{\fboxsep}{0.8pt}\colorbox{white}{\scriptsize\bfseries\color[HTML]{2166AC}98\%}\hspace{1.5pt}}} \\[2pt]
\multicolumn{2}{c}{\begin{tabular}{@{}c@{}}\includegraphics[width=.4800\linewidth,height=0.55em]{figs/grounding_diverse/bar_relevance.png}\\[-0.5pt]\makebox[.4800\linewidth]{\footnotesize $1{\times}$\hfill $\psi_s$/unif.\hfill $100{\times}$}\end{tabular}} & \multicolumn{2}{c}{\begin{tabular}{@{}c@{}}\includegraphics[width=.4800\linewidth,height=0.55em]{figs/grounding_diverse/bar_attention.png}\\[-0.5pt]\makebox[.4800\linewidth]{\footnotesize $1{\times}$\hfill $r_k$/unif.\hfill $30{\times}$}\end{tabular}} \\
\end{tabular}
\vspace{-2mm}
\caption{\textit{The two grounding objectives with Vicuna1.5-7B.} Left: relevance without/with $\mathcal L_{\mathrm{grd}}$. Right: LLM attention without/with $\mathcal L_{\mathrm{attn}}$. Numbers: target relevance (left) and attention (right).}
\label{fig:grounding_diverse_losses}
\end{figure}

\mypara{Relevance and attention maps.}
\supprev{\Cref{fig:grounding_diverse_losses} compares the two grounding objectives using the model pairs of \cref{fig:grounding_main}\subref{fig:grounding_main_losses}. The first three rows use the descriptions in \cref{fig:grounding_backbones}.}
Relevance grounding changes the regions emphasized by
the steering stream. Attention grounding redirects the LLM
attention while the selected superpoints remain identical.
The final two rows add a printer and a piano bench.

\mypara{Description-dependent relevance.}
\supprev{We evaluate \ourmethod{} and \ourmethod{} w/o $\mathcal L_{\mathrm{grd}}$ at $K=128$ on the first 476 ScanRefer validation descriptions, spanning seven scenes. For each pair of distinct descriptions within a scene, we measure the overlap between their five most relevant superpoints, divided by five. Averaged over all such pairs, this overlap drops from 89\% without $\mathcal L_{\mathrm{grd}}$ to 11\% with it. Mean target relevance rises from 0.4\% to 25.4\%, whereas the normalized objectness prior assigns 2.9\% to the target.}

\mypara{Retrieval of target superpoints.}
On the same descriptions, the relevance of \ourmethod{} ranks
a target superpoint among its top 32 for 91\% of descriptions,
compared with 78\% when ranked by objectness alone.

\mypara{Attention to target content.}
For the Vicuna \ourmethod{} and \ourmethod{} w/o
$\mathcal L_{\mathrm{grd}}$, averaged over the
last 200 logged training steps, target attention
$\sum_k r_k\tau_k$ increases from 40\% to 56\% with relevance
grounding, with attention grounding present in both models. Since
$\tau_k$ is the target share of token $k$, this
sum measures how much of the attended token content lies on the
target.

\subsection{Allocation and mask diagnostics}
\label{sec:supp_failures}

\begin{figure*}[t]
\centering
\setlength{\tabcolsep}{0pt}
\renewcommand{\arraystretch}{1}
\footnotesize
\captionsetup[subfigure]{position=top,justification=centering,font=footnotesize,labelfont=bf,textfont=bf,skip=3pt}
\newlength{\diagnosticpanelwidth}
\setlength{\diagnosticpanelwidth}{.1160\textwidth}
\begin{subfigure}[t]{.49\textwidth}\centering
\caption{Selected improvements over \agbaseline{}}
\label{fig:grounding_qual_compare}
\begin{tabular}{@{}c@{\hspace{3pt}}c@{\hspace{3pt}}c@{\hspace{3pt}}c@{}}
\parbox[c][2\baselineskip][c]{\diagnosticpanelwidth}{\centering\footnotesize\bfseries\boldmath Scan + target} & \parbox[c][2\baselineskip][c]{\diagnosticpanelwidth}{\centering\footnotesize\bfseries\boldmath \ourmethod{} tokens} & \parbox[c][2\baselineskip][c]{\diagnosticpanelwidth}{\centering\footnotesize\bfseries\boldmath \ourmethod{} $r$} & \parbox[c][2\baselineskip][c]{\diagnosticpanelwidth}{\centering\footnotesize\bfseries\boldmath w/o allocation $r$} \\[2pt]
\end{tabular}\par
\parbox[c][3\baselineskip][c]{\linewidth}{\centering\footnotesize ``this is a white \textcolor[HTML]{7B3294}{\textbf{keyboard}}. it is located on the desk in front of a~computer~monitor.''}
\par\vspace{1pt}
\begin{tabular}{@{}c@{\hspace{3pt}}c@{\hspace{3pt}}c@{\hspace{3pt}}c@{}}
\includegraphics[width=\diagnosticpanelwidth]{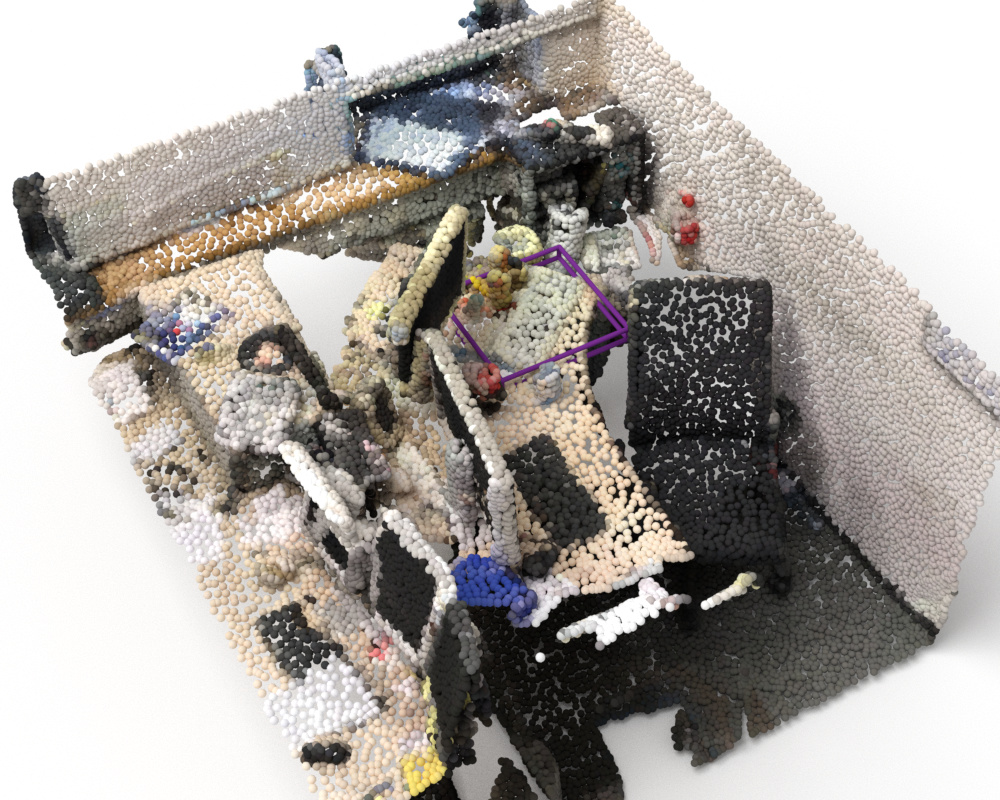} & \includegraphics[width=\diagnosticpanelwidth]{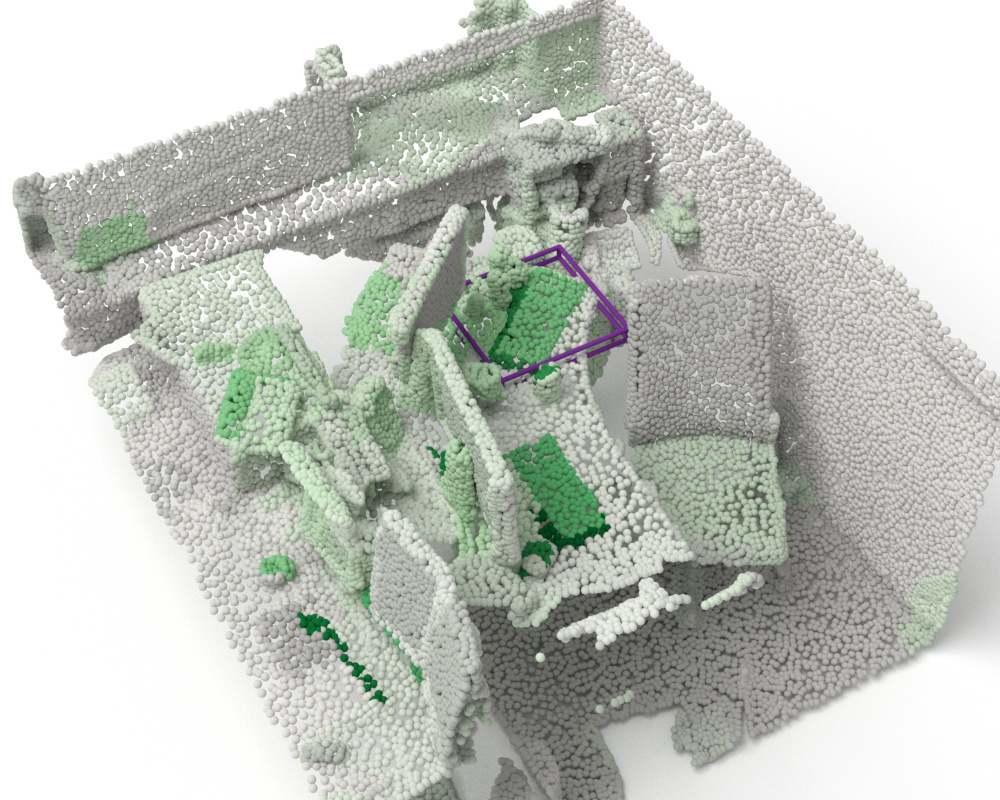}\llap{\raisebox{1.5pt}{\setlength{\fboxsep}{0.8pt}\colorbox{white}{\scriptsize\bfseries\color[HTML]{1B7837}4/128}\hspace{1.5pt}}} & \includegraphics[width=\diagnosticpanelwidth]{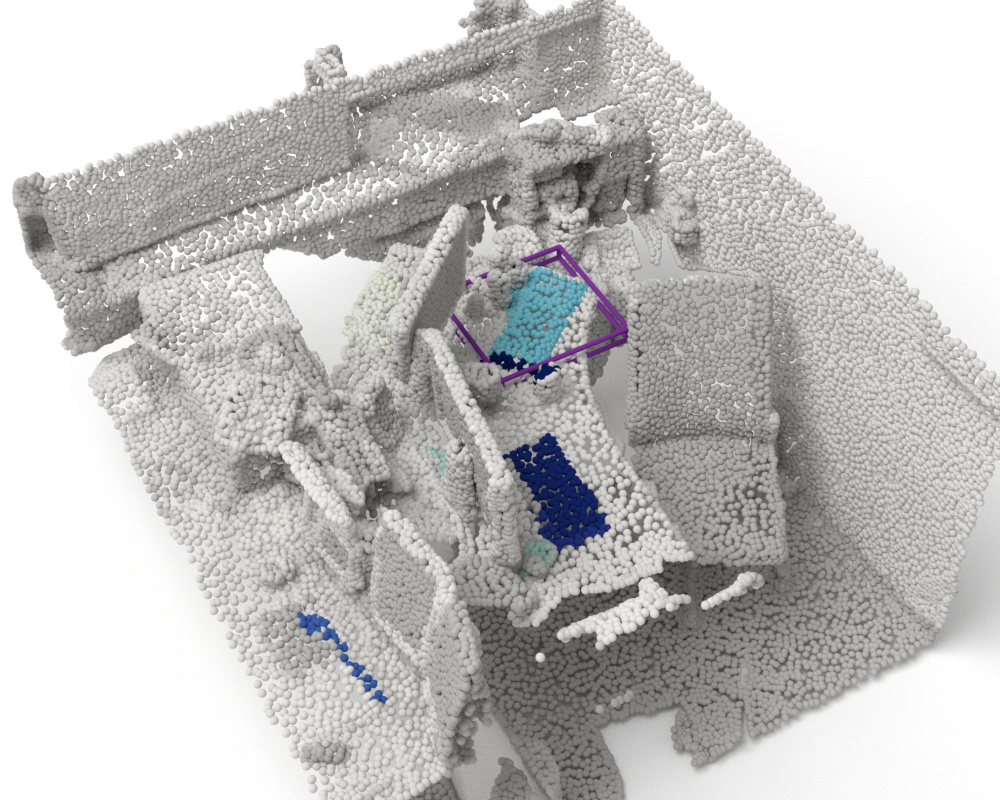}\llap{\raisebox{1.5pt}{\setlength{\fboxsep}{0.8pt}\colorbox{white}{\scriptsize\bfseries\color[HTML]{2166AC}42\%}\hspace{1.5pt}}} & \includegraphics[width=\diagnosticpanelwidth]{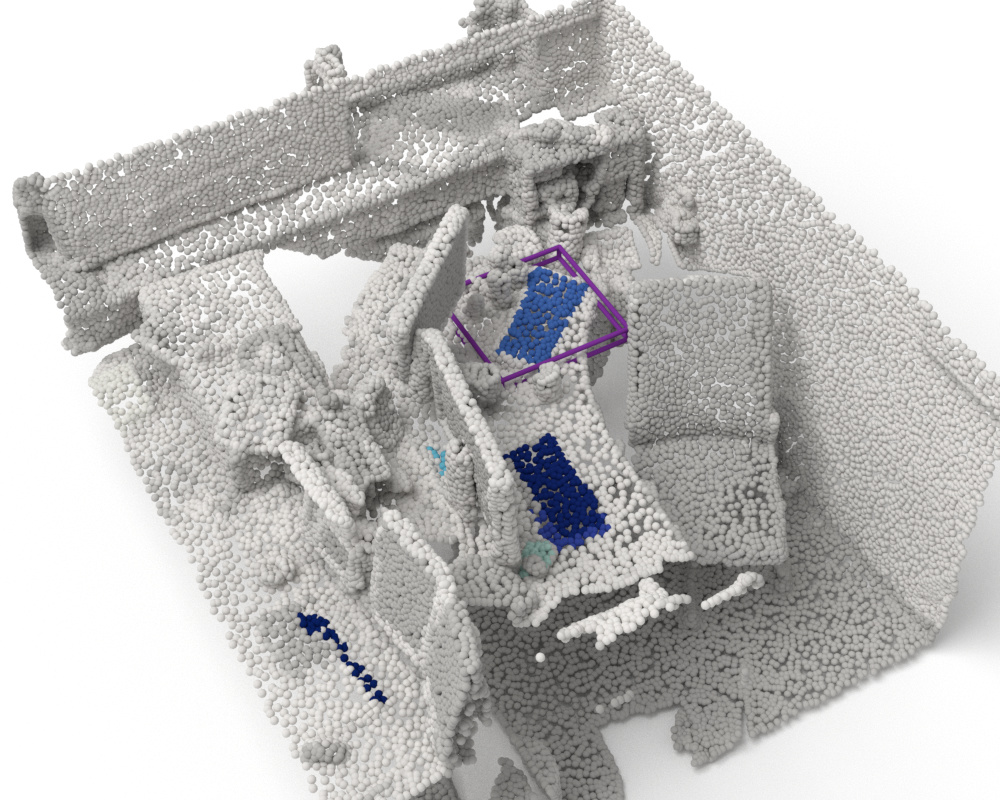}\llap{\raisebox{1.5pt}{\setlength{\fboxsep}{0.8pt}\colorbox{white}{\scriptsize\bfseries\color[HTML]{2166AC}13\%}\hspace{1.5pt}}}
\end{tabular}\par\vspace{2pt}
\parbox[c][3\baselineskip][c]{\linewidth}{\centering\footnotesize ``this is white \textcolor[HTML]{7B3294}{\textbf{sink}}. the \textcolor[HTML]{7B3294}{\textbf{sink}} is near the~shower~curtain.''}
\par\vspace{1pt}
\begin{tabular}{@{}c@{\hspace{3pt}}c@{\hspace{3pt}}c@{\hspace{3pt}}c@{}}
\includegraphics[width=\diagnosticpanelwidth]{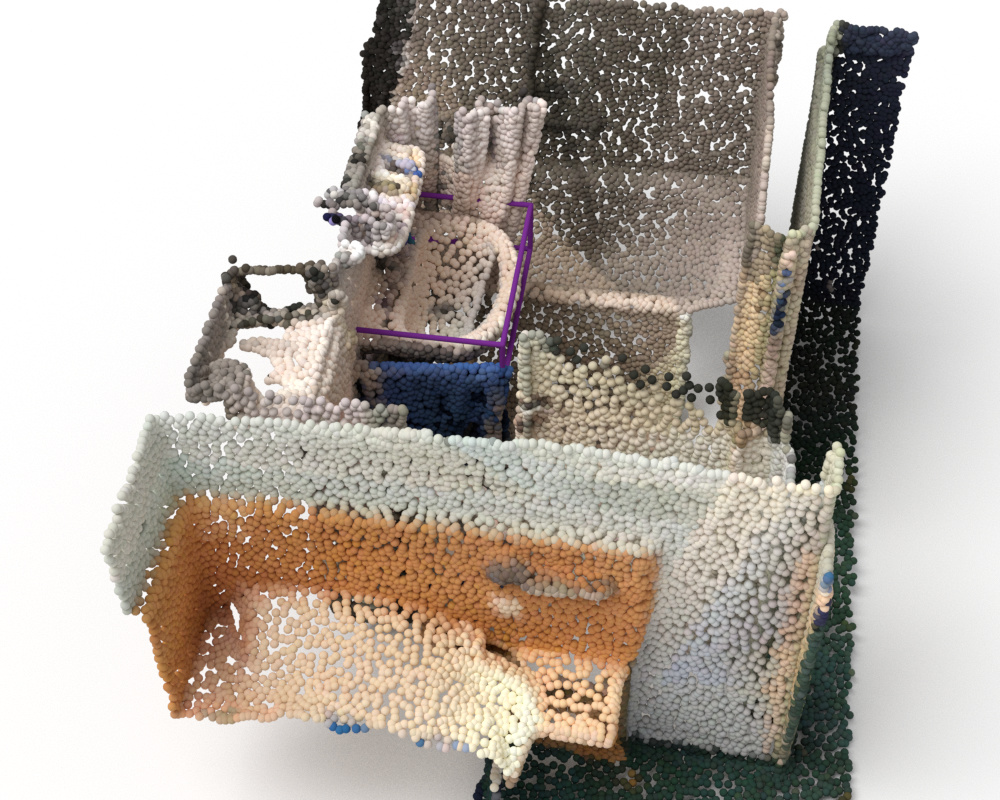} & \includegraphics[width=\diagnosticpanelwidth]{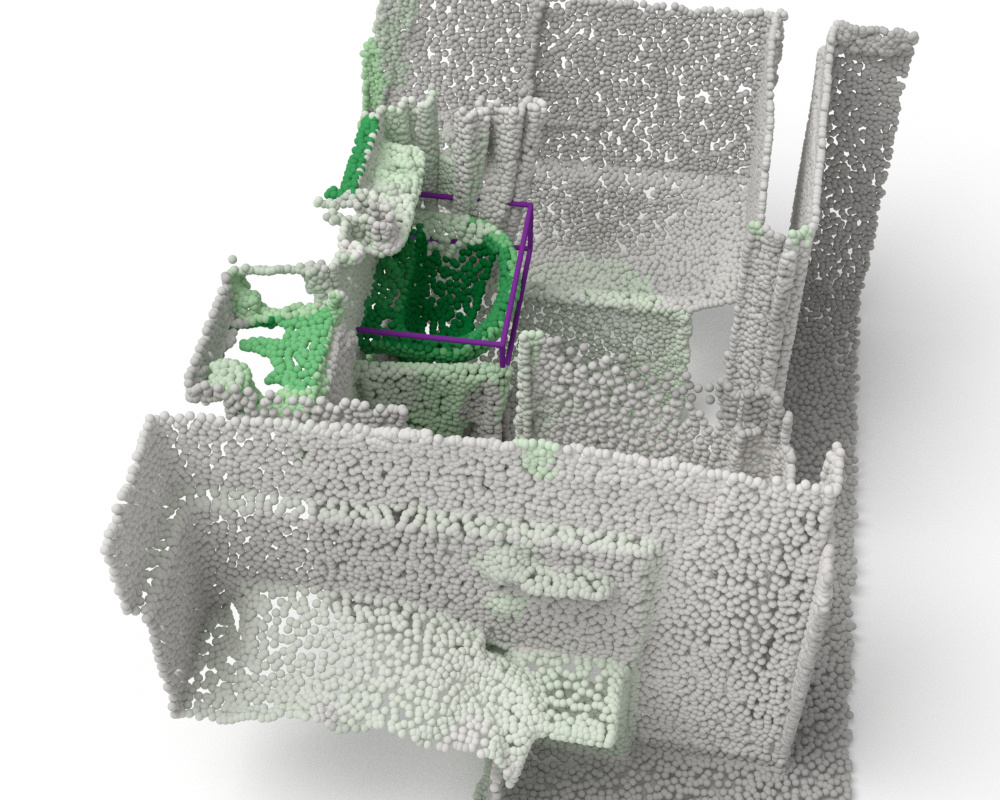}\llap{\raisebox{1.5pt}{\setlength{\fboxsep}{0.8pt}\colorbox{white}{\scriptsize\bfseries\color[HTML]{1B7837}14/128}\hspace{1.5pt}}} & \includegraphics[width=\diagnosticpanelwidth]{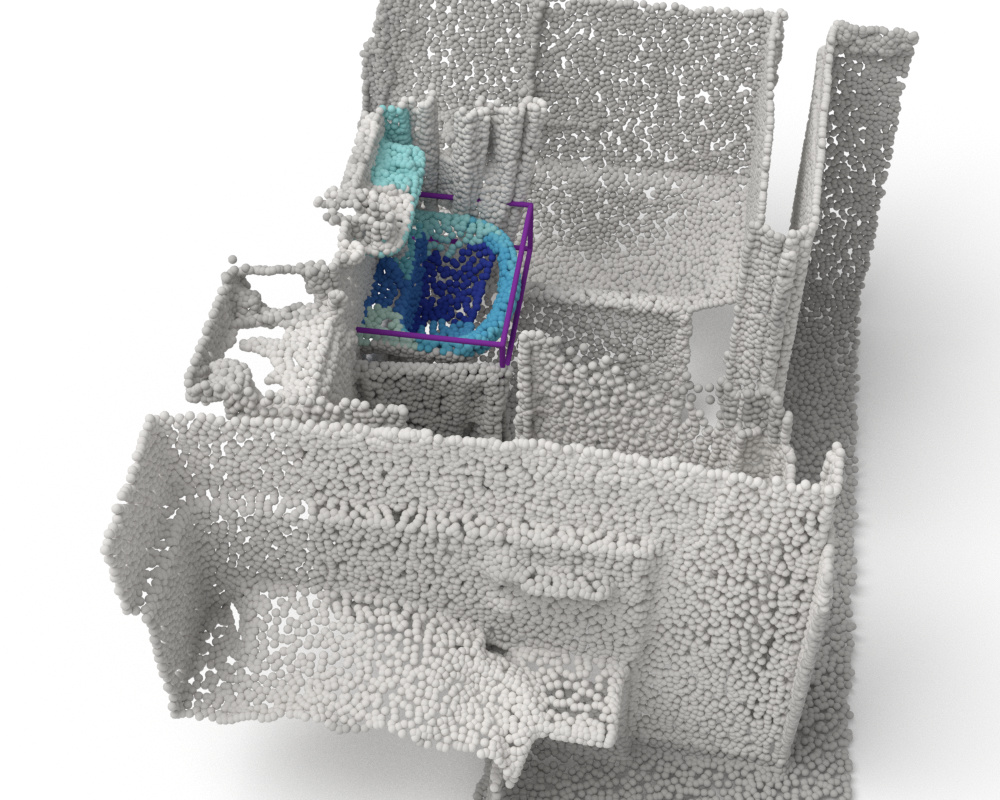}\llap{\raisebox{1.5pt}{\setlength{\fboxsep}{0.8pt}\colorbox{white}{\scriptsize\bfseries\color[HTML]{2166AC}96\%}\hspace{1.5pt}}} & \includegraphics[width=\diagnosticpanelwidth]{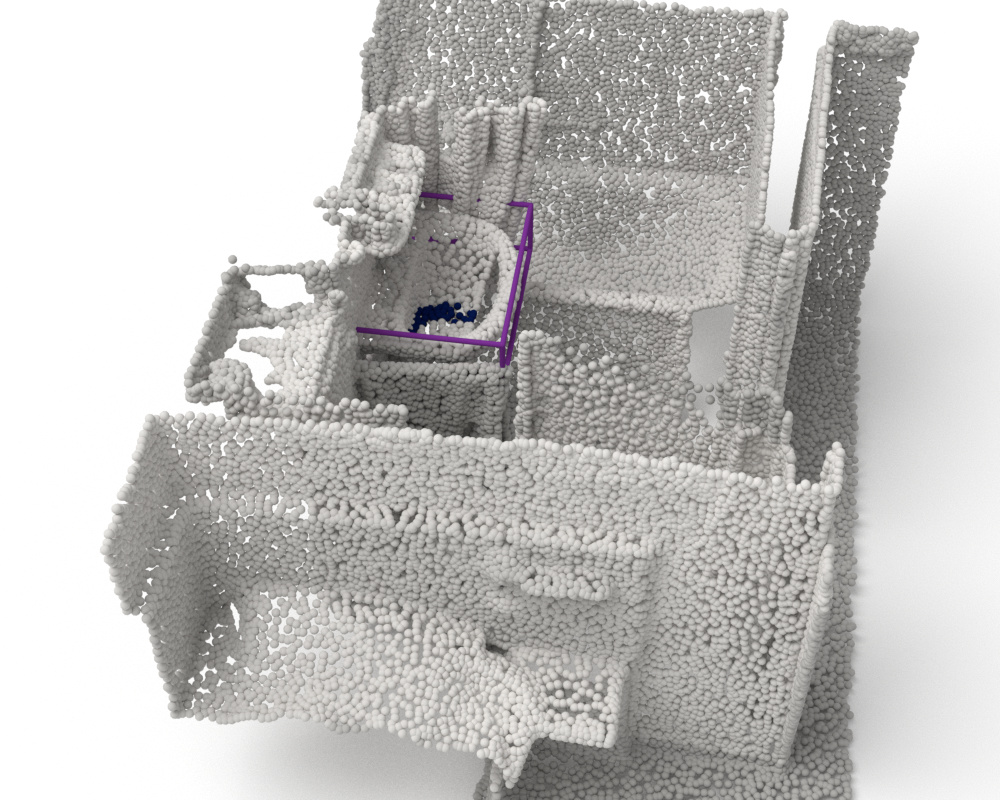}\llap{\raisebox{1.5pt}{\setlength{\fboxsep}{0.8pt}\colorbox{white}{\scriptsize\bfseries\color[HTML]{2166AC}99\%}\hspace{1.5pt}}}
\end{tabular}\par\vspace{2pt}
\parbox[c][3\baselineskip][c]{\linewidth}{\centering\footnotesize ``this is a tall brown wooden cabinet. it is called a \textcolor[HTML]{7B3294}{\textbf{wardrobe}}. it is directly to the right of the window with the~green~curtains.''}
\par\vspace{1pt}
\begin{tabular}{@{}c@{\hspace{3pt}}c@{\hspace{3pt}}c@{\hspace{3pt}}c@{}}
\includegraphics[width=\diagnosticpanelwidth]{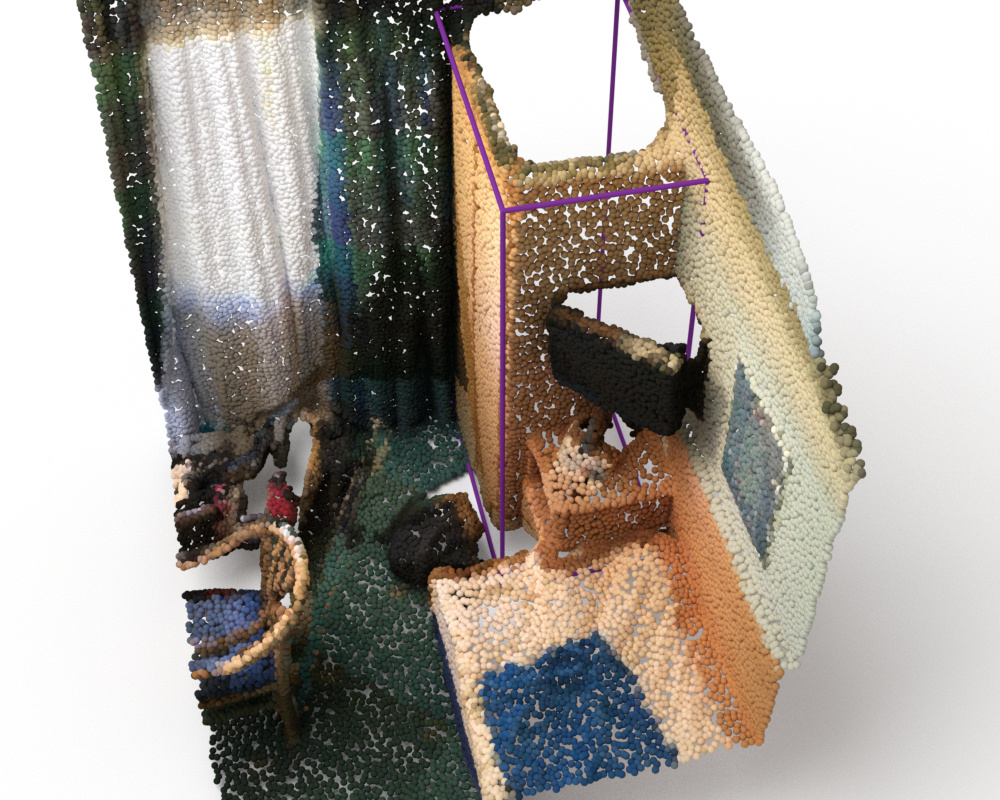} & \includegraphics[width=\diagnosticpanelwidth]{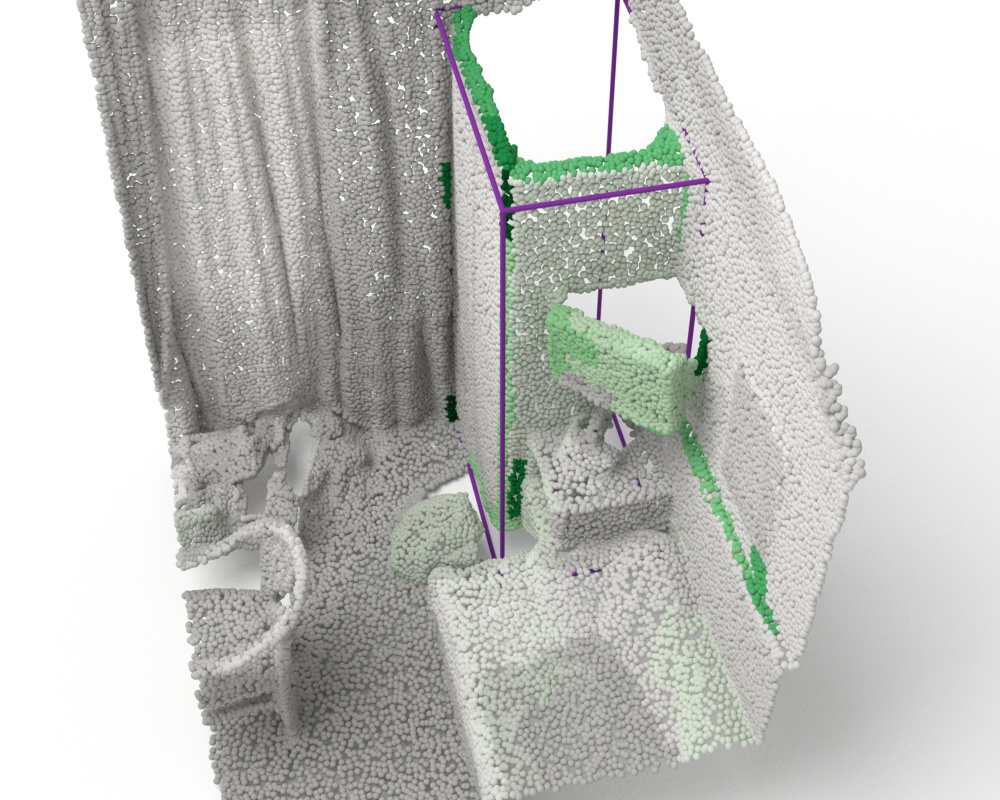}\llap{\raisebox{1.5pt}{\setlength{\fboxsep}{0.8pt}\colorbox{white}{\scriptsize\bfseries\color[HTML]{1B7837}9/128}\hspace{1.5pt}}} & \includegraphics[width=\diagnosticpanelwidth]{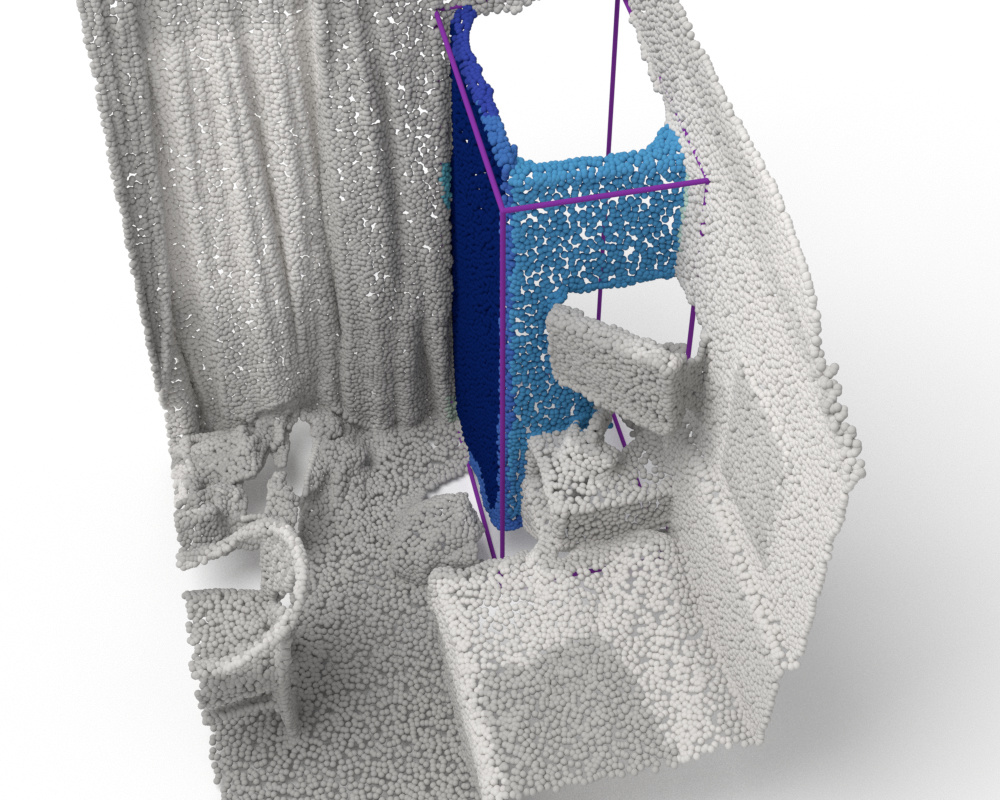}\llap{\raisebox{1.5pt}{\setlength{\fboxsep}{0.8pt}\colorbox{white}{\scriptsize\bfseries\color[HTML]{2166AC}87\%}\hspace{1.5pt}}} & \includegraphics[width=\diagnosticpanelwidth]{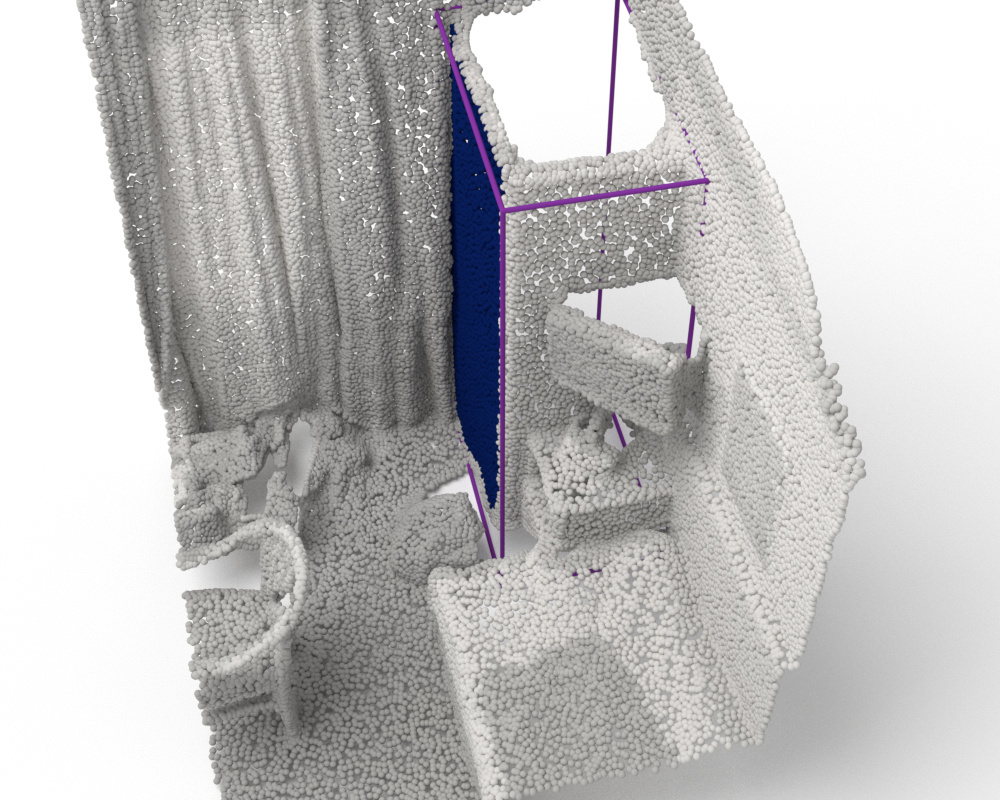}\llap{\raisebox{1.5pt}{\setlength{\fboxsep}{0.8pt}\colorbox{white}{\scriptsize\bfseries\color[HTML]{2166AC}96\%}\hspace{1.5pt}}}
\end{tabular}\par\vspace{2pt}
\parbox[c][3\baselineskip][c]{\linewidth}{\centering\footnotesize ``it is a dark colored two seater \textcolor[HTML]{7B3294}{\textbf{futon}} located by the door. it is located underneath~a~whiteboard.''}
\par\vspace{1pt}
\begin{tabular}{@{}c@{\hspace{3pt}}c@{\hspace{3pt}}c@{\hspace{3pt}}c@{}}
\includegraphics[width=\diagnosticpanelwidth]{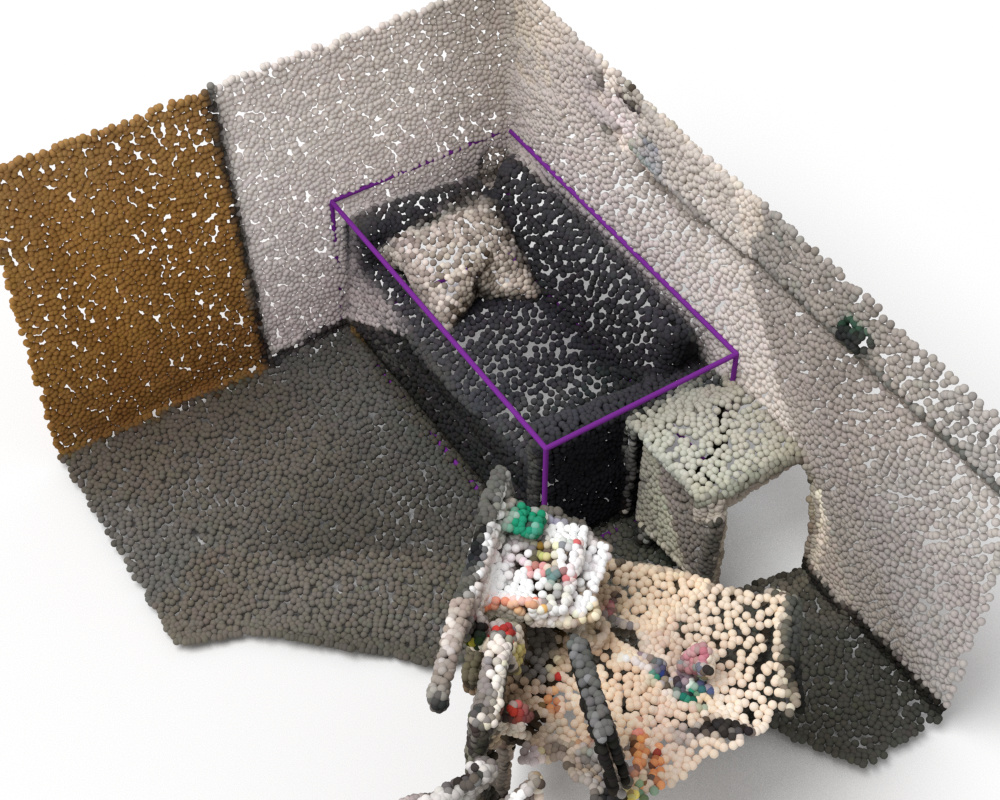} & \includegraphics[width=\diagnosticpanelwidth]{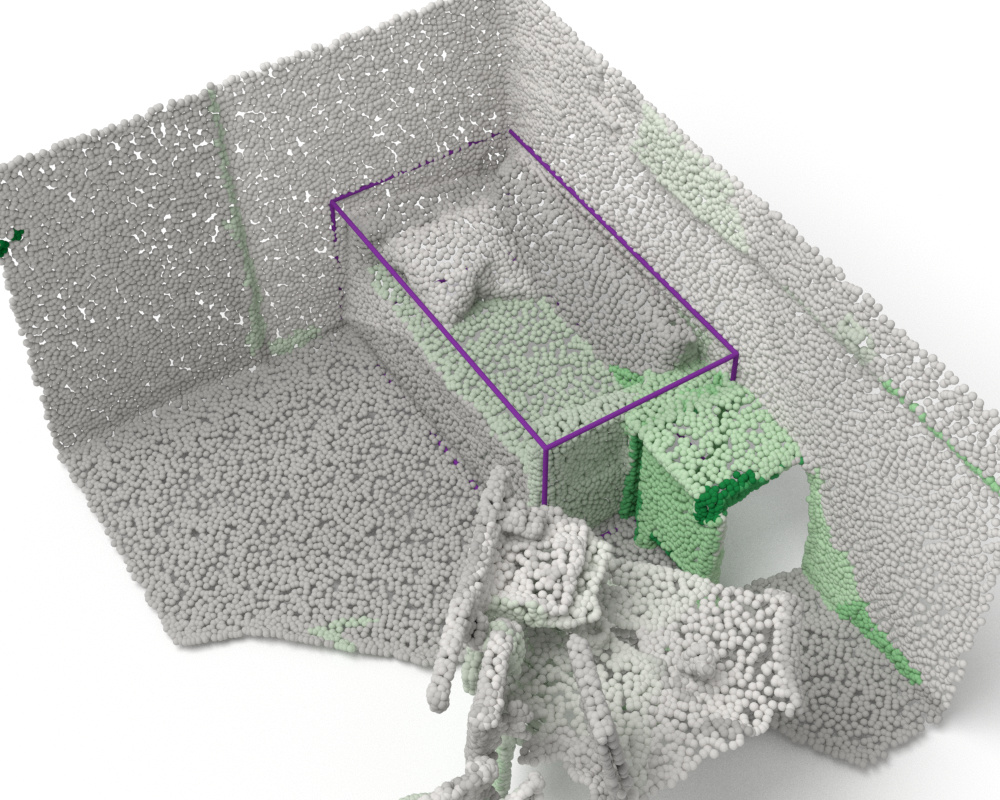}\llap{\raisebox{1.5pt}{\setlength{\fboxsep}{0.8pt}\colorbox{white}{\scriptsize\bfseries\color[HTML]{1B7837}8/128}\hspace{1.5pt}}} & \includegraphics[width=\diagnosticpanelwidth]{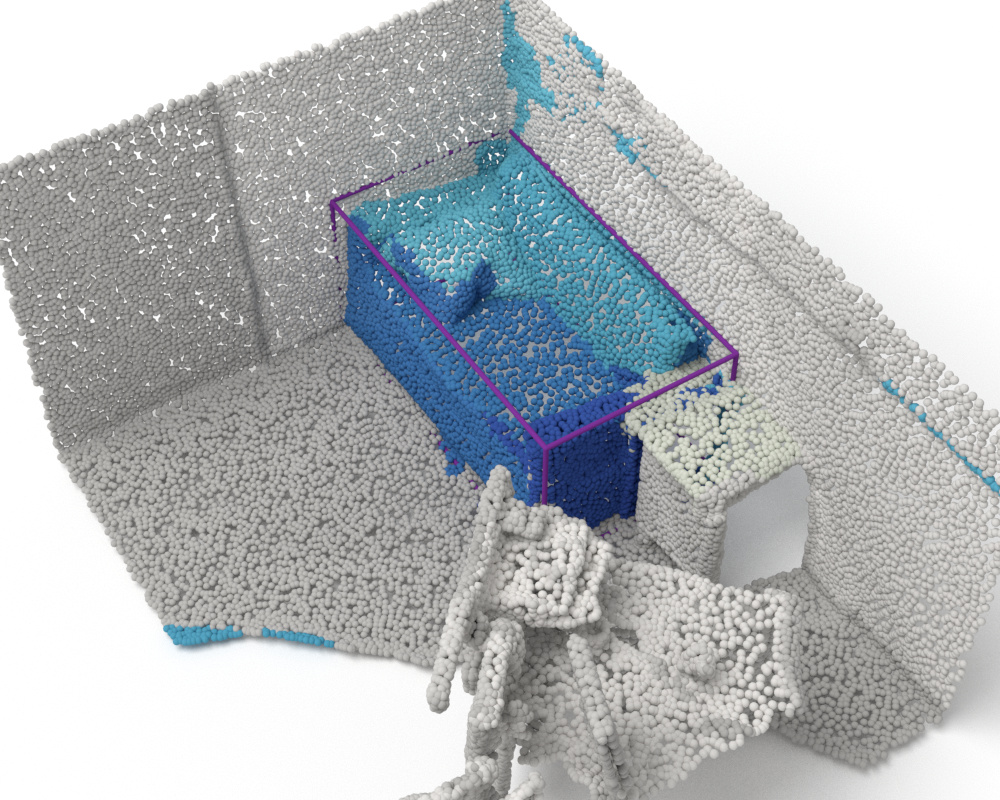}\llap{\raisebox{1.5pt}{\setlength{\fboxsep}{0.8pt}\colorbox{white}{\scriptsize\bfseries\color[HTML]{2166AC}37\%}\hspace{1.5pt}}} & \includegraphics[width=\diagnosticpanelwidth]{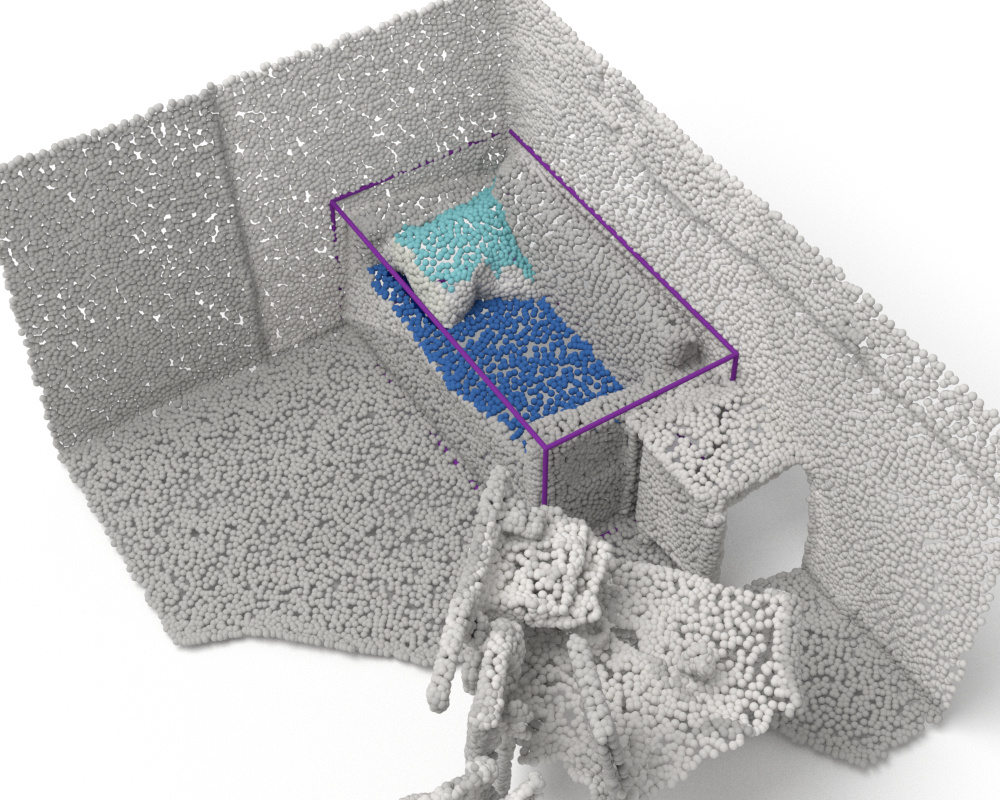}\llap{\raisebox{1.5pt}{\setlength{\fboxsep}{0.8pt}\colorbox{white}{\scriptsize\bfseries\color[HTML]{2166AC}50\%}\hspace{1.5pt}}}
\end{tabular}\par\vspace{2pt}
\end{subfigure}%
\hfill
\begin{subfigure}[t]{.49\textwidth}\centering
\caption{Failure cases of \ourmethod{}}
\label{fig:grounding_qual_failures}
\begin{tabular}{@{}c@{\hspace{3pt}}c@{\hspace{3pt}}c@{\hspace{3pt}}c@{}}
\parbox[c][2\baselineskip][c]{\diagnosticpanelwidth}{\centering\footnotesize\bfseries\boldmath Scan + target} & \parbox[c][2\baselineskip][c]{\diagnosticpanelwidth}{\centering\footnotesize\bfseries\boldmath Relevance $\psi$} & \parbox[c][2\baselineskip][c]{\diagnosticpanelwidth}{\centering\footnotesize\bfseries\boldmath Resolution} & \parbox[c][2\baselineskip][c]{\diagnosticpanelwidth}{\centering\footnotesize\bfseries\boldmath Attention $r$} \\[2pt]
\end{tabular}\par
\parbox[c][3\baselineskip][c]{\linewidth}{\centering\footnotesize ``a black desk \textcolor[HTML]{7B3294}{\textbf{chair}} is sitting near a key pad. there is two empty bottles of coke~behind~it.''}
\par\vspace{1pt}
\begin{tabular}{@{}c@{\hspace{3pt}}c@{\hspace{3pt}}c@{\hspace{3pt}}c@{}}
\includegraphics[width=\diagnosticpanelwidth]{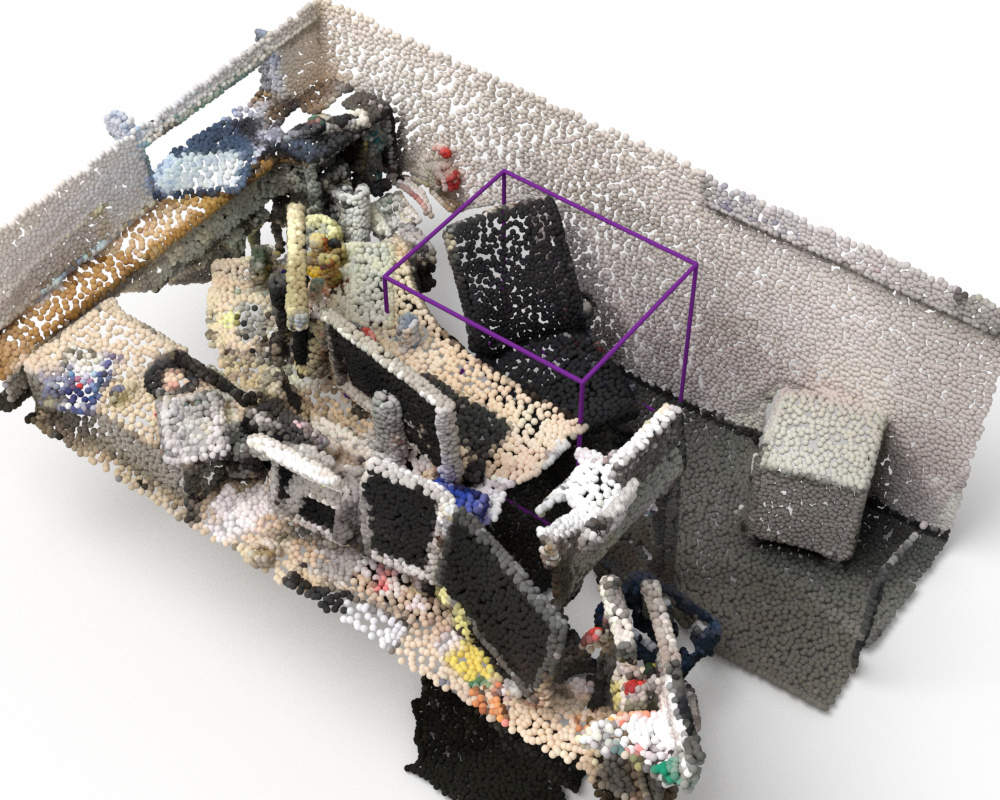} & \includegraphics[width=\diagnosticpanelwidth]{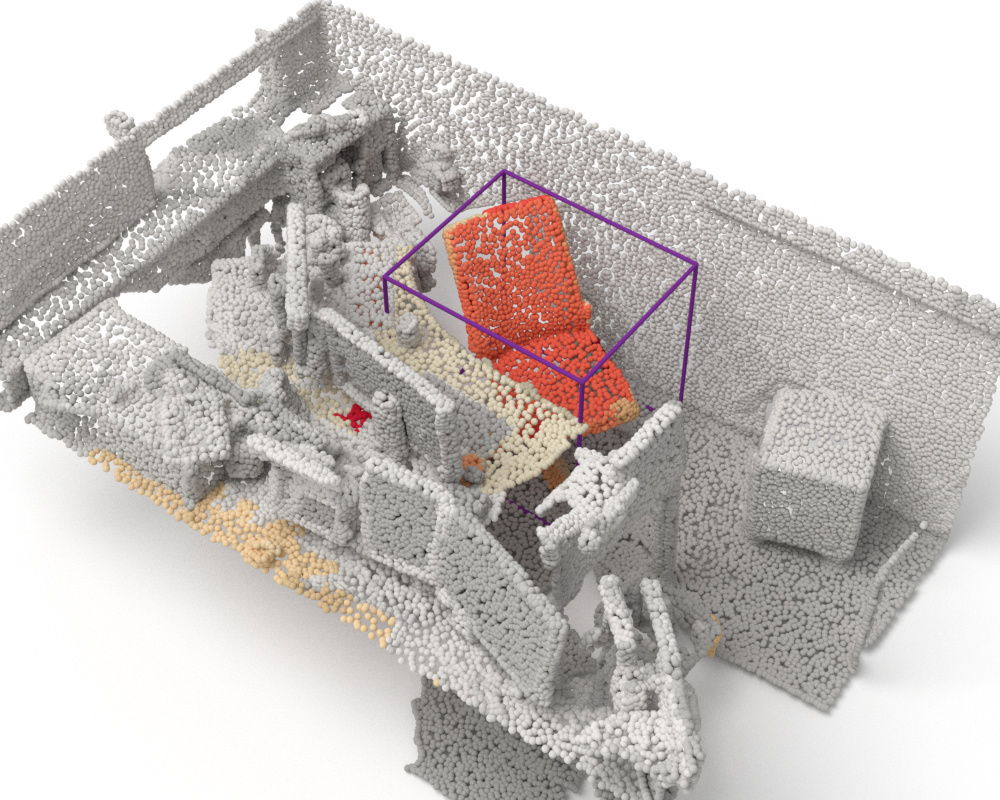}\llap{\raisebox{1.5pt}{\setlength{\fboxsep}{0.8pt}\colorbox{white}{\scriptsize\bfseries\color[HTML]{B2182B}24\%}\hspace{1.5pt}}} & \includegraphics[width=\diagnosticpanelwidth]{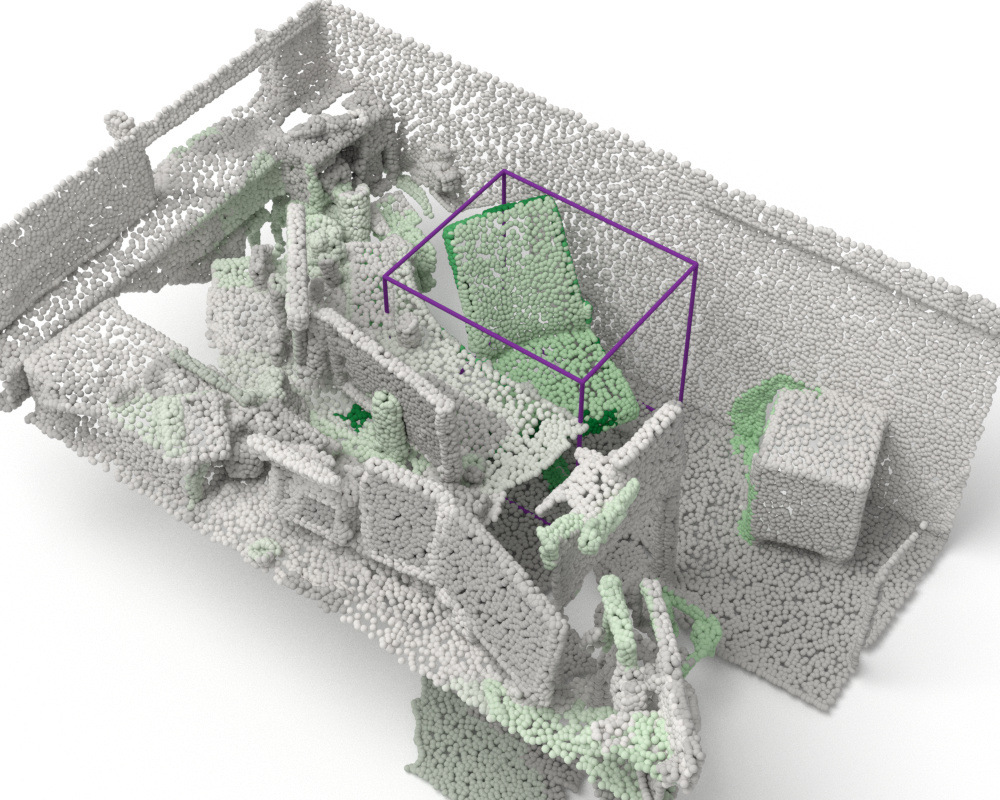}\llap{\raisebox{1.5pt}{\setlength{\fboxsep}{0.8pt}\colorbox{white}{\scriptsize\bfseries\color[HTML]{1B7837}14/128}\hspace{1.5pt}}} & \includegraphics[width=\diagnosticpanelwidth]{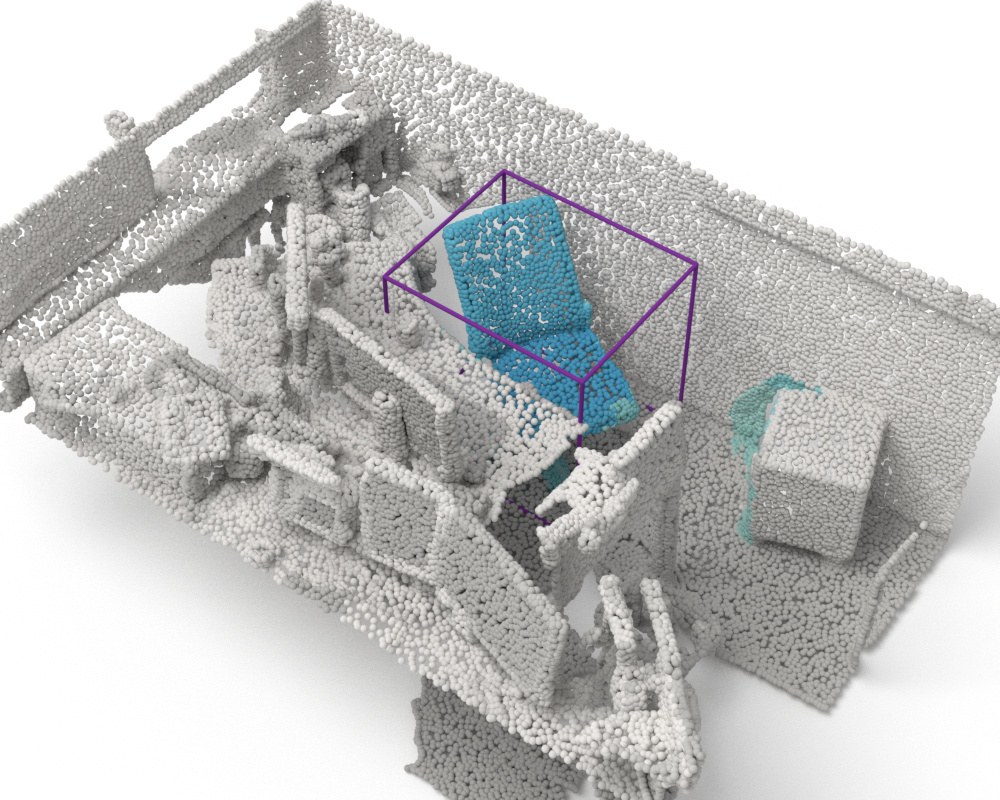}\llap{\raisebox{1.5pt}{\setlength{\fboxsep}{0.8pt}\colorbox{white}{\scriptsize\bfseries\color[HTML]{2166AC}47\%}\hspace{1.5pt}}}
\end{tabular}\par\vspace{2pt}
\parbox[c][3\baselineskip][c]{\linewidth}{\centering\footnotesize ``this is a white \textcolor[HTML]{7B3294}{\textbf{door}}. the \textcolor[HTML]{7B3294}{\textbf{door}} has been swung into~the~bathroom.''}
\par\vspace{1pt}
\begin{tabular}{@{}c@{\hspace{3pt}}c@{\hspace{3pt}}c@{\hspace{3pt}}c@{}}
\includegraphics[width=\diagnosticpanelwidth]{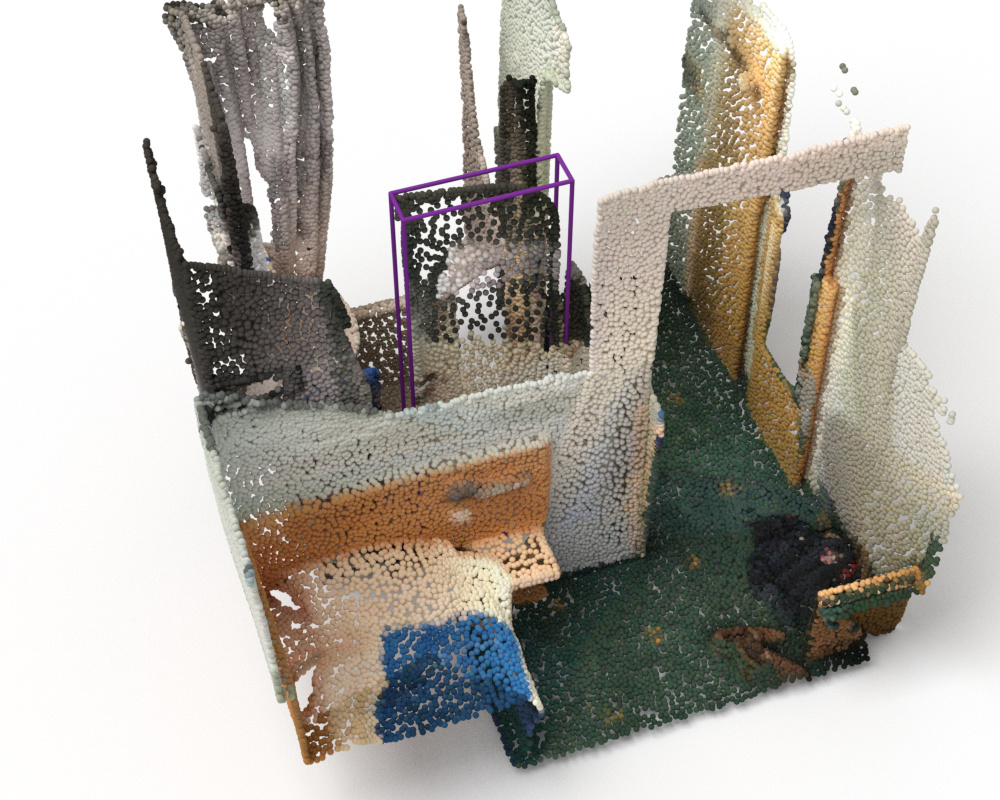} & \includegraphics[width=\diagnosticpanelwidth]{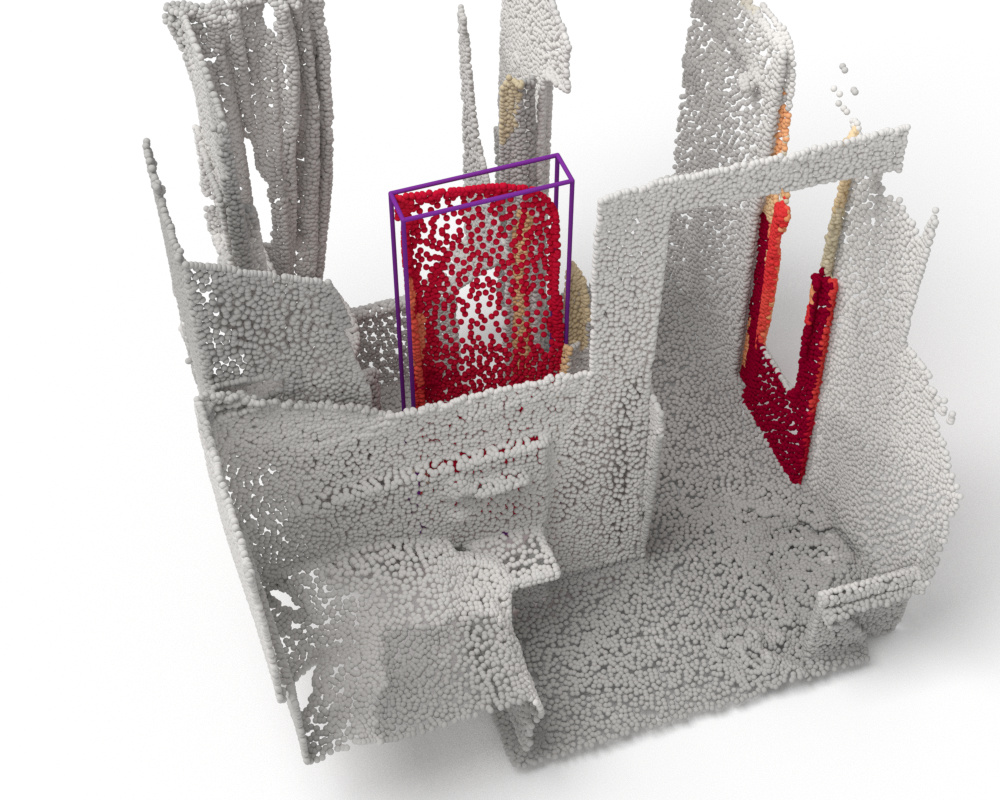}\llap{\raisebox{1.5pt}{\setlength{\fboxsep}{0.8pt}\colorbox{white}{\scriptsize\bfseries\color[HTML]{B2182B}16\%}\hspace{1.5pt}}} & \includegraphics[width=\diagnosticpanelwidth]{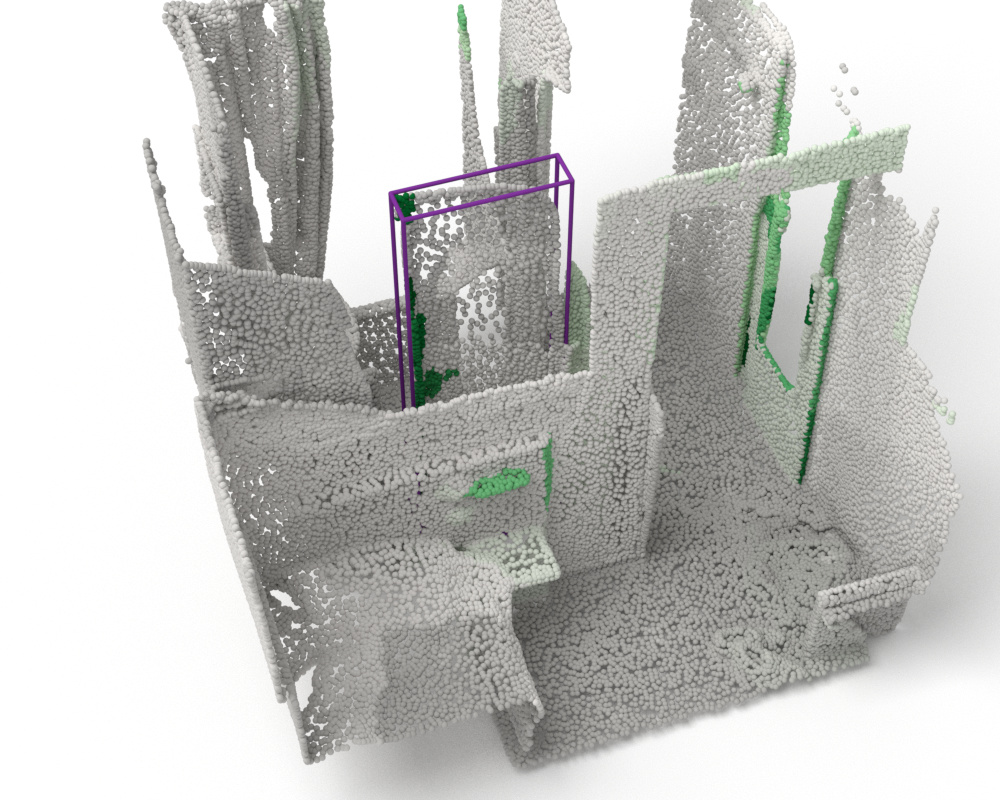}\llap{\raisebox{1.5pt}{\setlength{\fboxsep}{0.8pt}\colorbox{white}{\scriptsize\bfseries\color[HTML]{1B7837}8/128}\hspace{1.5pt}}} & \includegraphics[width=\diagnosticpanelwidth]{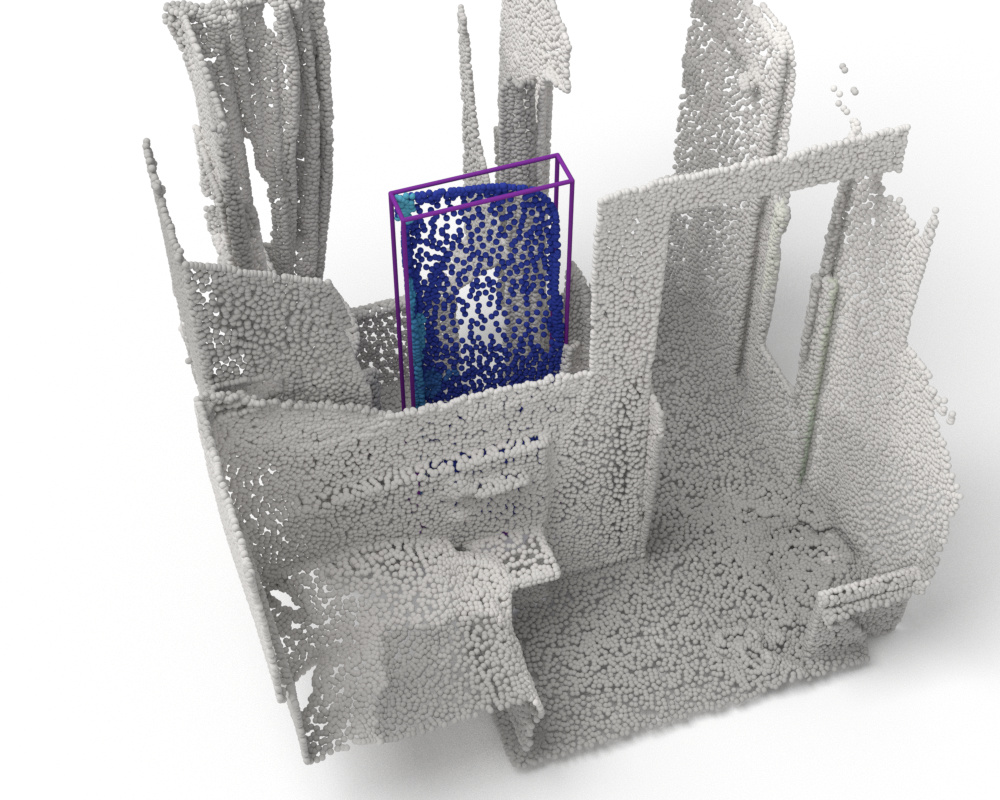}\llap{\raisebox{1.5pt}{\setlength{\fboxsep}{0.8pt}\colorbox{white}{\scriptsize\bfseries\color[HTML]{2166AC}52\%}\hspace{1.5pt}}}
\end{tabular}\par\vspace{2pt}
\parbox[c][3\baselineskip][c]{\linewidth}{\centering\footnotesize ``this is a rectangular \textcolor[HTML]{7B3294}{\textbf{tv}}. it is above a small~thin~table.''}
\par\vspace{1pt}
\begin{tabular}{@{}c@{\hspace{3pt}}c@{\hspace{3pt}}c@{\hspace{3pt}}c@{}}
\includegraphics[width=\diagnosticpanelwidth]{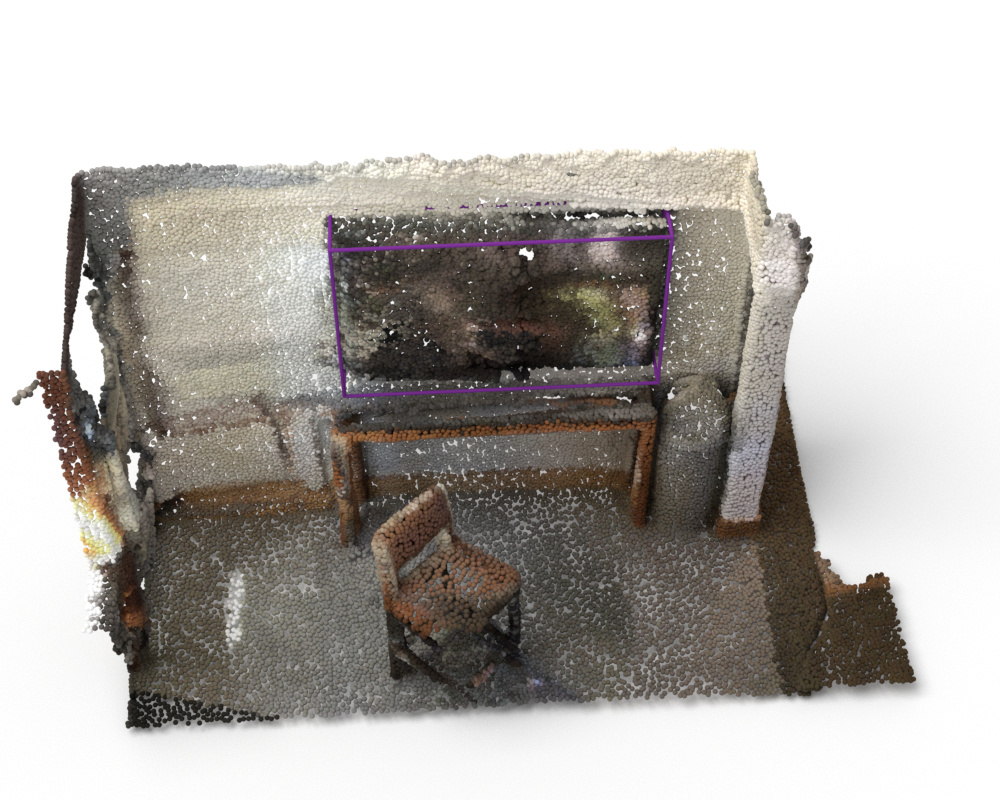} & \includegraphics[width=\diagnosticpanelwidth]{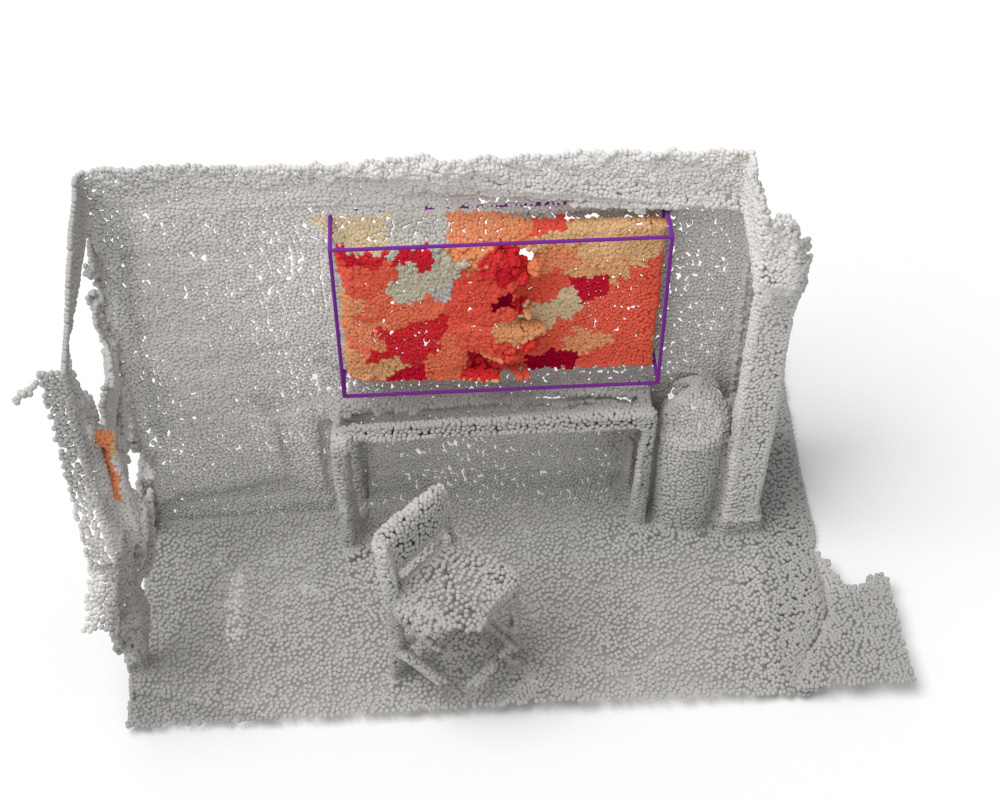}\llap{\raisebox{1.5pt}{\setlength{\fboxsep}{0.8pt}\colorbox{white}{\scriptsize\bfseries\color[HTML]{B2182B}72\%}\hspace{1.5pt}}} & \includegraphics[width=\diagnosticpanelwidth]{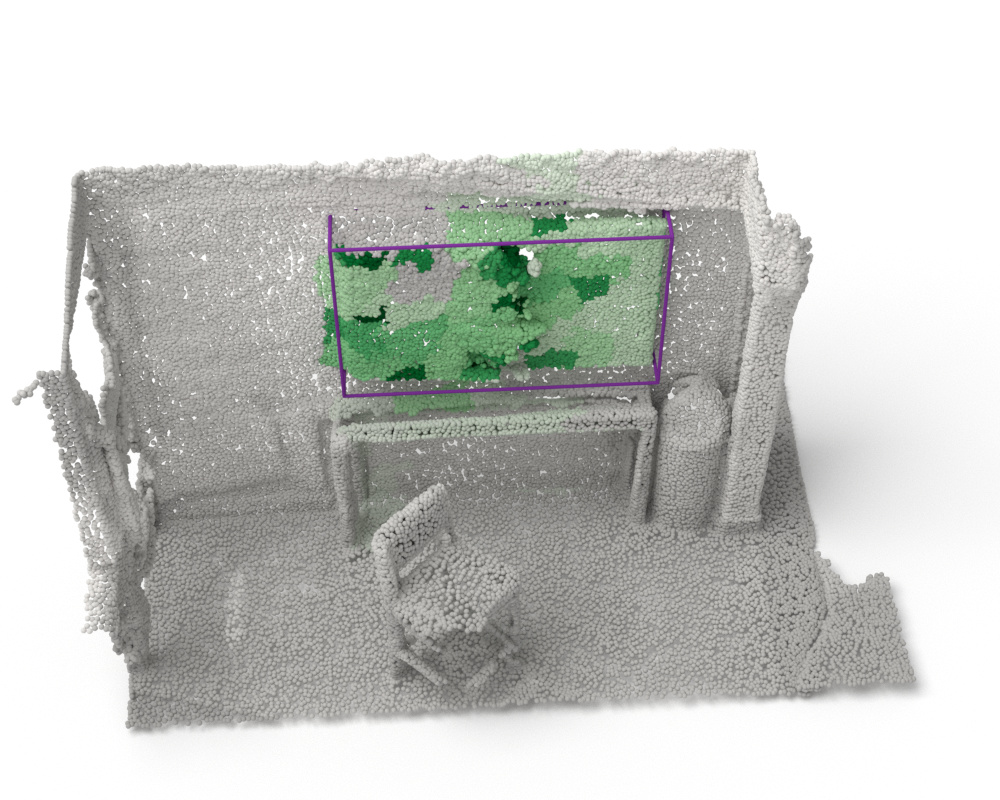}\llap{\raisebox{1.5pt}{\setlength{\fboxsep}{0.8pt}\colorbox{white}{\scriptsize\bfseries\color[HTML]{1B7837}48/128}\hspace{1.5pt}}} & \includegraphics[width=\diagnosticpanelwidth]{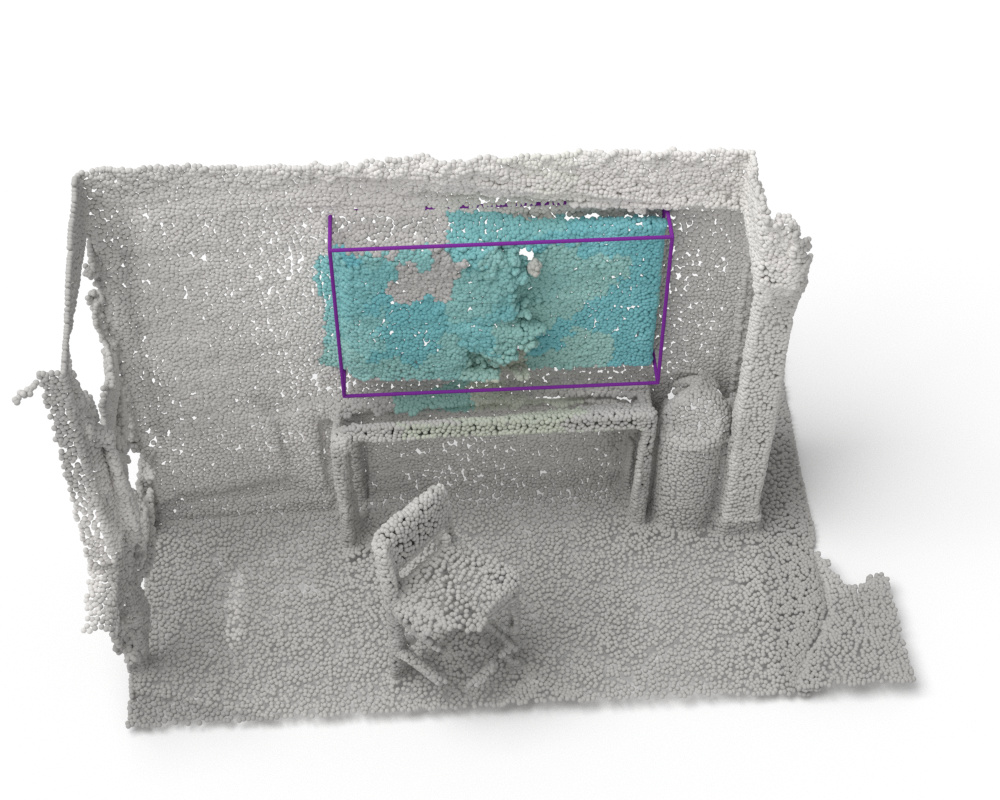}\llap{\raisebox{1.5pt}{\setlength{\fboxsep}{0.8pt}\colorbox{white}{\scriptsize\bfseries\color[HTML]{2166AC}98\%}\hspace{1.5pt}}}
\end{tabular}\par\vspace{2pt}
\parbox[c][3\baselineskip][c]{\linewidth}{\centering\footnotesize ``the \textcolor[HTML]{7B3294}{\textbf{bed}} is located to the right of the television. the \textcolor[HTML]{7B3294}{\textbf{bed}} is covered with blankets. the \textcolor[HTML]{7B3294}{\textbf{bed}} is behind~the~chair.''}
\par\vspace{1pt}
\begin{tabular}{@{}c@{\hspace{3pt}}c@{\hspace{3pt}}c@{\hspace{3pt}}c@{}}
\includegraphics[width=\diagnosticpanelwidth]{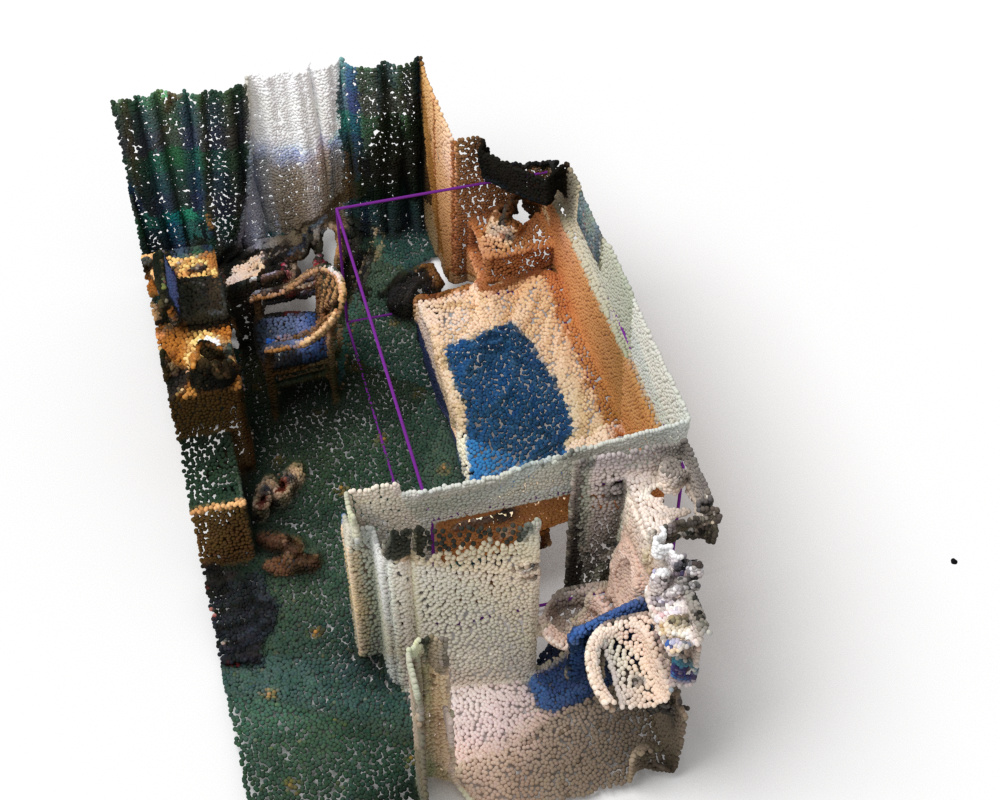} & \includegraphics[width=\diagnosticpanelwidth]{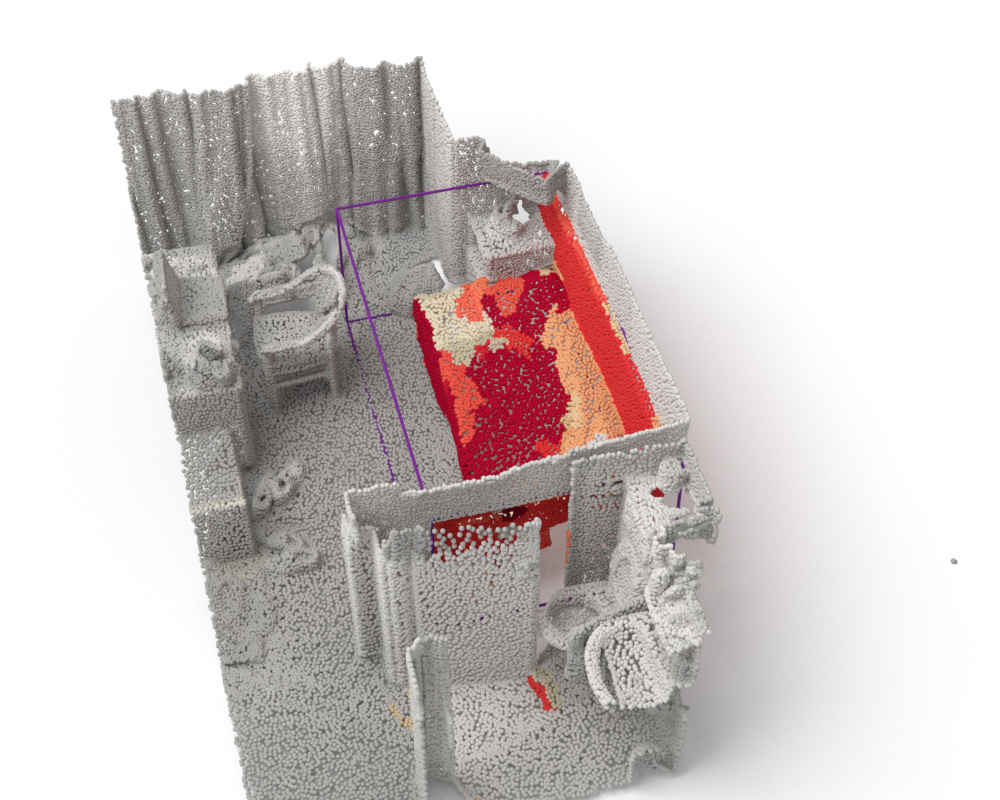}\llap{\raisebox{1.5pt}{\setlength{\fboxsep}{0.8pt}\colorbox{white}{\scriptsize\bfseries\color[HTML]{B2182B}81\%}\hspace{1.5pt}}} & \includegraphics[width=\diagnosticpanelwidth]{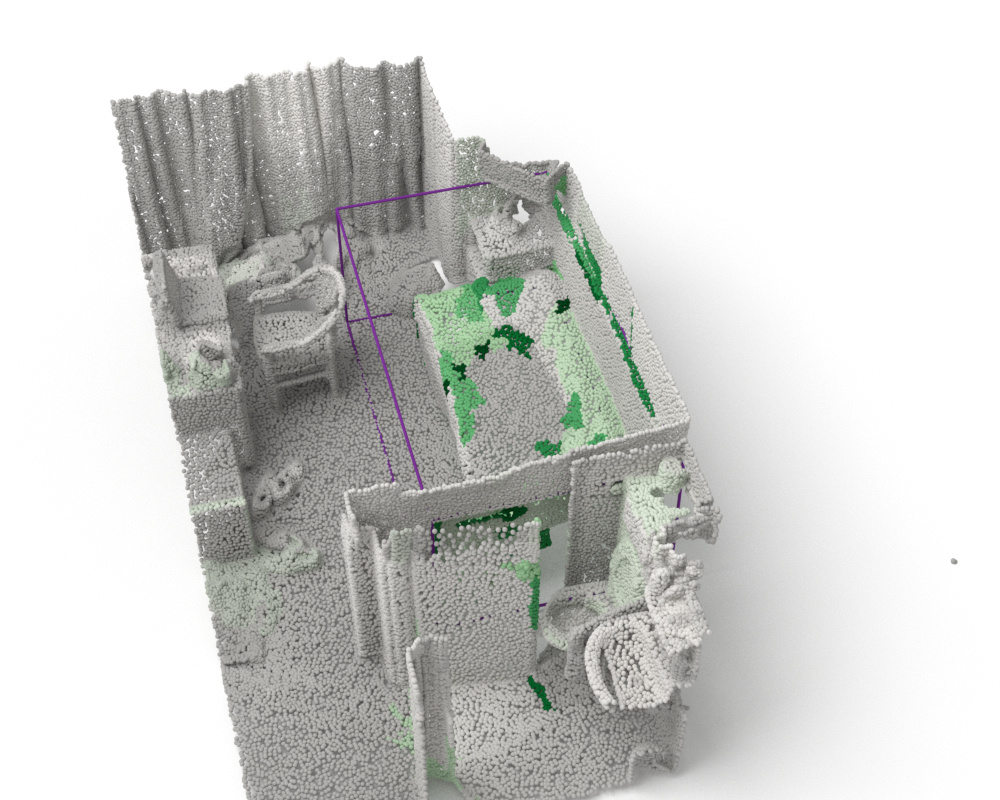}\llap{\raisebox{1.5pt}{\setlength{\fboxsep}{0.8pt}\colorbox{white}{\scriptsize\bfseries\color[HTML]{1B7837}45/128}\hspace{1.5pt}}} & \includegraphics[width=\diagnosticpanelwidth]{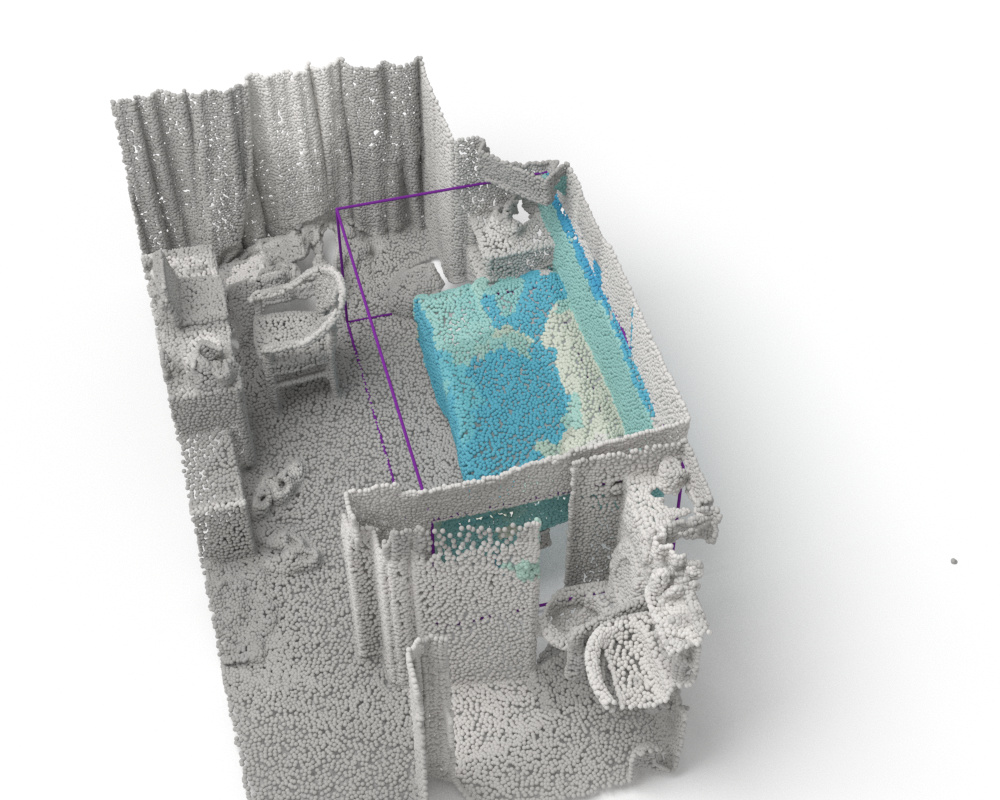}\llap{\raisebox{1.5pt}{\setlength{\fboxsep}{0.8pt}\colorbox{white}{\scriptsize\bfseries\color[HTML]{2166AC}85\%}\hspace{1.5pt}}}
\end{tabular}\par\vspace{2pt}
\end{subfigure}\par\vspace{3pt}
\par\vspace{2pt}\begin{tabular}{@{}c@{\hspace{10pt}}c@{\hspace{10pt}}c@{}}
\begin{tabular}{@{}c@{}}\includegraphics[width=.235\textwidth,height=.55em]{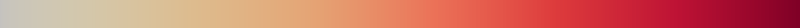}\\[-.5pt]\makebox[.235\textwidth]{\footnotesize $1{\times}$\hfill $\psi_s$/unif.\hfill $100{\times}$}\end{tabular} & \begin{tabular}{@{}c@{}}\includegraphics[width=.235\textwidth,height=.55em]{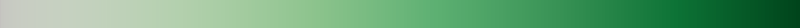}\\[-.5pt]\makebox[.235\textwidth]{\footnotesize $1{\times}$\hfill resolution\hfill $50{\times}$}\end{tabular} & \begin{tabular}{@{}c@{}}\includegraphics[width=.235\textwidth,height=.55em]{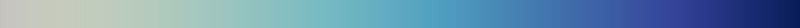}\\[-.5pt]\makebox[.235\textwidth]{\footnotesize $1{\times}$\hfill $r_k$/unif.\hfill $30{\times}$}\end{tabular}
\end{tabular}\par
\vspace{-2mm}
\caption{\textit{Successes and failure modes with Vicuna1.5-7B.} (a, left) IoUs of \ourmethod{}/w/o allocation, from top: 0.85/0.04, 0.75/0.17, 0.87/0.00, and 0.82/0.00. (b, right) Failure cases with mask IoUs below 0.25: relevance favors another instance of the target class in the top two rows, while relevance and attention focus on the target in the bottom two rows, yet mask prediction fails.}
\label{fig:grounding_diagnostics}
\vspace{-4mm}
\end{figure*}

\mypara{Multiple foveated regions.}
Allocation can foveate multiple regions simultaneously, not only the target. We measure an object's relevance as the mean of $S\psi_s$ over its
superpoints, a multiple of uniform relevance, and average token
resolution within each object with
point-count weights. We exclude walls, floors, and ceilings and report medians
over object--description pairs.
Among the same 476 descriptions, 326 have a target with distractors, a
median of four per target. These distractors receive a
median relevance of 4.8 times uniform and tokens 3.1 times finer than
average, against 8.1 and 4.1 for the target, and 92\% of them receive
finer-than-average tokens. Anchors, counted as the objects of other
classes named in the description, receive 0.17 times uniform relevance and tokens 1.1 times
finer than average, against 0.01 and 0.75 for the remaining objects.
Allocation thus gives fine tokens to the target and its distractors,
among which a description must choose, and more relevance to anchors
than to the rest of the scene.

\mypara{Comparison with \agbaseline{}.}
\Cref{fig:grounding_diagnostics}\subref{fig:grounding_qual_compare}
shows four of the same 476 descriptions that
\ourmethod{} segments with IoU at least 0.5 and \agbaseline{} with IoU
below 0.25, \supprev{with 4--14 of the 128 tokens containing target content.} For the keyboard, target attention is 42\% versus 13\% for
\agbaseline{}. For the sink, wardrobe, and futon, \agbaseline{} attends
to the target at least as much as \ourmethod{} but misses its mask, so
target attention alone does not ensure an accurate mask.

\mypara{Localization and decoding.}
\supprev{Across the same 476 referring descriptions, 188 yield a mask IoU below 0.25. These errors fall into three overlapping failure modes. In 35\% of these failures, relevance favors another instance of the target class. In 26\% (48 cases), target relevance is at least 40\%, and target attention also reaches 50\% in 46 of these cases, pointing primarily to mask prediction errors. In 11\% of failures, non-target objects dominate the pooling weights within tokens containing the target. \Cref{fig:grounding_diagnostics}\subref{fig:grounding_qual_failures} illustrates two examples each for the first two failure modes.}

\section{Discussion}
\label{sec:supp_limitations}

\supprev{\ourmethod{} is limited by the frozen 3D features and precomputed superpoints: it cannot allocate separate tokens within a superpoint, and merged groups can cross object boundaries. Finer spatial units and grouping that respects object boundaries are possible extensions. Efficient steering and merging kernels could further improve the accuracy--latency trade-off. Evaluation beyond ScanNet-based benchmarks and on longer dialogues remains open.}

\begingroup
\makeatletter
\setlength{\@fptop}{0pt}
\setlength{\@dblfptop}{0pt}
\makeatother
\clearpage
\endgroup

\end{document}